\ifdefined\pdfoutput\pdfoutput=1\fi
\documentclass[10pt, logo, copyright]{nvidiatechreport}

\usepackage{mdframed}
\usepackage[utf8]{inputenc} %
\usepackage[T1]{fontenc}    %

\usepackage{amsfonts}       %
\usepackage{nicefrac}       %
\usepackage{microtype}      %
\usepackage[dvipsnames]{xcolor}         %
\usepackage{multirow}
\usepackage{multicol}
\usepackage{graphicx}
\usepackage[numbers]{natbib}
\usepackage{tabto}
\usepackage{xspace}
\usepackage{amsmath}
\usepackage{adjustbox}
\usepackage{enumitem}
\usepackage{wrapfig}
\usepackage{booktabs}
\usepackage{footmisc}
\usepackage{titletoc}
\usepackage{float}

\usepackage{natbib}

\usepackage{hyperref}
\usepackage{url}
\usepackage{booktabs}
\usepackage{multirow}
\usepackage{enumitem}
\usepackage{adjustbox}
\usepackage{tabularx}
\usepackage{wrapfig}

\usepackage{multirow}
\usepackage{colortbl}
\usepackage{amsmath}
\usepackage{makecell}
\usepackage{hhline}
\usepackage{array}
\usepackage{diagbox}
\usepackage{graphicx}
\usepackage{adjustbox}

\usepackage{fp} %
\usepackage{pgfplots}\pgfplotsset{compat=1.18}
\usepgfplotslibrary{groupplots}
\usetikzlibrary{calc}
\usepackage{xcolor}
\usepackage{tikz}
\usetikzlibrary{arrows.meta,calc,patterns}
\usepackage{pgfplots}
\pgfplotsset{compat=1.18}
\usepgfplotslibrary{fillbetween}
\usepackage[most]{tcolorbox}
\definecolor{wamaccent}{HTML}{76B900} %
\definecolor{wamaccenttext}{HTML}{4E7A00} %
\definecolor{wamtint}{HTML}{F6FAEE} %
\usepackage{pifont}
\newcommand{\cmark}{\ding{51}}
\newcommand{\xmark}{\ding{55}}
\newcounter{takeaway}
\newenvironment{takeaway}[1]{%
  \refstepcounter{takeaway}%
  \begin{tcolorbox}[
    breakable,
    enhanced,
    colback=wamtint,
    colframe=wamtint,
    borderline west={2.5pt}{0pt}{wamaccent},
    arc=1.5pt,
    boxrule=0pt,
    left=8pt, right=8pt, top=6pt, bottom=6pt,
    before skip=8pt, after skip=10pt,
    fonttitle=\bfseries\color{wamaccenttext},
    title={Takeaway~\thetakeaway: #1},
    coltitle=wamaccenttext,
    attach title to upper={\quad},
  ]
}{%
  \end{tcolorbox}
}
\usepackage[acronym,nomain]{glossaries}
\glsdisablehyper          %
\newacronym{wam}{WAM}{world action model}
\newacronym{vla}{VLA}{vision-language-action model}
\newacronym{vlm}{VLM}{vision-language model}
\newacronym{vae}{VAE}{variational autoencoder}
\newacronym{dit}{DiT}{diffusion transformer}
\newacronym{mot}{MoT}{Mixture-of-Transformers}
\newacronym{ema}{EMA}{exponential moving average}
\newacronym{idm}{IDM}{inverse dynamics model}          %

\newcommand{\motrynn}{WAMology-1 (no history)}
\newcommand{\motrynnhist}{WAMology-1}
\newcommand{\dinowam}{WAMology-1-DINO}

\input{figures/tikz/style/vamfig.tex}
\vamfigtheme{paper}

\title{WAMology: What Matters in World Action Modeling}

\author{Elie Aljalbout\textsuperscript{\dag}, Moritz Reuss\textsuperscript{\dag}, Alperen Degirmenci, Jenai Xuning Yang, Yashraj Narang, and Fabio Ramos}

\correspondingauthor{X}

\begin{abstract}
\textbf{Abstract:} 
World action models (WAMs) jointly predict future video and actions, typically building on pretrained language-conditioned video models to yield generalist robot policies. Because WAMs are expensive to train, their numerous design choices remain largely under-studied, and new models often inherit them from prior work. We perform a large-scale study of WAMs, training over 200 policies and running over 3 million closed-loop trials on four benchmarks: LIBERO-based suites, RoboDojo, RoboLab, and MolmoSpaces. We first disentangle the three components that define WAMs: video pretraining, the joint video loss, and the conditioning of actions on the predicted future. Our findings show that, first, removing the video loss barely affects LIBERO but reduces RoboLab success from 38\% to 3\% when training on DROID. Second, video pretraining matters most under strong visual perturbations in low-data regimes, but its importance relative to the other components diminishes as data scales. Third, conditioning on future observations matters most for generalization. We also find that the choice of architecture for coupling video and action barely affects success but affects computational cost, whereas observation history and frozen vision-language model features strongly improve success. Visual representations also matter: heavy spatial compression in the video encoder hides the benefit of larger backbones, and semantic targets yield strong WAMs \textit{even without video pretraining}. Combining these findings, our 1.3B WAM trained only on DROID reaches 49.9\% on RoboLab and 53.6\% on MolmoSpaces, ranking first on both and outperforming larger policies that rely on robot mid-training, with $15\times$ less training compute than the next-best model. On RoboDojo, the same recipe ranks first among policies without robot pretraining. We hope that our findings and recipe help the community build strong and efficient WAMs.
\vspace{2mm}
\end{abstract}

\colorlet{vamBadge}{vamOursDark!80!black}
\DeclareRobustCommand{\teaserbadge}[2]{\tikz[baseline=(tb.base)]\node[circle,fill=#1,draw=white,line width=.5pt,text=white,font=\fontsize{6.5}{7}\selectfont\bfseries\sffamily,inner sep=0pt,minimum size=3.3mm] (tb) {#2};}

\makeatletter
\newcommand{\projecturl}{https://research.nvidia.com/labs/srl/projects/wamology/}

\renewcommand{\maketitle}{\bgroup\setlength{\parindent}{0pt}
	\begin{adjustwidth}{0pt}{0pt}
		\begin{flushleft}
			{
				{\raggedright \titlefont \@title\par}%
				\vskip11pt
				{\raggedright \@author\par}
				\vskip6pt
				{\raggedright\small \textbf{Project page:} \href{\projecturl}{\texttt{\projecturl}}\par}
				\vskip12pt%
			}%
		\end{flushleft}
	\end{adjustwidth}
	\egroup
	\begin{center}
		\scalebox{0.93}{\colorlet{vamBadge}{vamOursDark!80!black}%
\begin{tikzpicture}[x=1cm,y=1cm,
  lab/.style={font=\scriptsize,text=vamMuted,inner sep=1pt},
  box/.style={draw=vamInk,fill=vamBlockFill,line width=.6pt,rounded corners=2pt,inner sep=2pt},
  arr/.style={draw=vamMuted,line width=.8pt,-{Latex[length=1.6mm,width=1.4mm]}},
  badge/.style={circle,fill=#1,draw=white,line width=.6pt,text=white,font=\scriptsize\bfseries\sffamily,inner sep=0pt,minimum size=3.8mm},
  rowbadge/.style={circle,fill=#1,draw=white,line width=.45pt,text=white,font=\fontsize{5.5}{6}\selectfont\bfseries\sffamily,inner sep=0pt,minimum size=2.9mm},
  ptitle/.style={font=\footnotesize,text=vamInk,anchor=base,inner sep=1pt}]
\draw[vamRule,line width=.8pt,rounded corners=4pt] (-0.15,0.163) rectangle (17.65,7.256);
\draw[vamMuted!55,line width=1.4pt,line cap=round] (8.475,0.362) -- (8.475,7.106);
\node[ptitle] (tl) at (4.175,6.926) {\textbf{Design Axes}};
\node[ptitle] (tr) at (13.05,6.926) {\textbf{RoboLab-120 Zero-Shot Success (\%)}};
\draw[vamMuted!55,line width=1.3pt,line cap=round] ([yshift=-2.5pt]tl.base west) -- ([yshift=-2.5pt]tl.base east);
\draw[vamMuted!55,line width=1.3pt,line cap=round] ([yshift=-2.5pt]tr.base west) -- ([yshift=-2.5pt]tr.base east);
\node[inner sep=0,anchor=south west,opacity=.55] at (0.240,5.494) {\includegraphics[width=1.3cm]{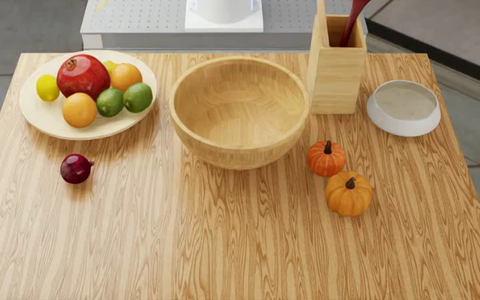}};
\draw[vamMuted,line width=.6pt,rounded corners=.6pt] (0.240,5.494) rectangle (1.540,6.306);
\node[inner sep=0,anchor=south west,opacity=.55] at (0.120,5.374) {\includegraphics[width=1.3cm]{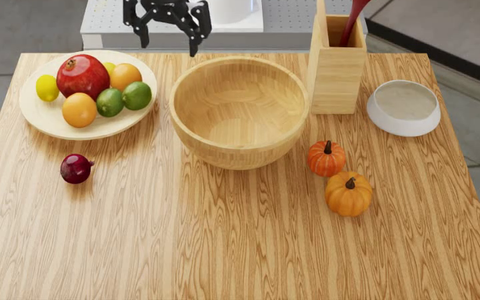}};
\draw[vamMuted,line width=.6pt,rounded corners=.6pt] (0.120,5.374) rectangle (1.420,6.186);
\node[inner sep=0,anchor=south west] at (0.000,5.254) {\includegraphics[width=1.3cm]{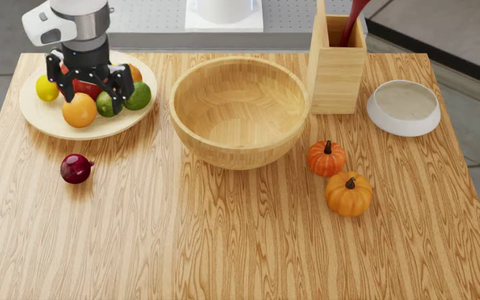}};
\draw[vamMuted,line width=.6pt,rounded corners=.6pt] (0.000,5.254) rectangle (1.300,6.066);
\node[lab,anchor=north west] (histlab) at (0.0,5.214) {History};
\node[badge=vamBadge,anchor=west] at ([xshift=0.05cm]histlab.east) {6};
\node[inner sep=0,anchor=south west] at (0.000,2.726) {\includegraphics[width=1.54cm]{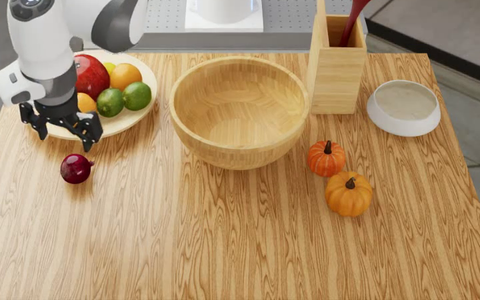}};
\draw[vamInk,line width=.6pt,rounded corners=.6pt] (0.000,2.726) rectangle (1.540,3.689);
\node[lab,anchor=north west] at (0.0,2.686) {Observation};
\node[box,text width=1.45cm,align=left,minimum height=.95cm,anchor=south west,font=\scriptsize\itshape] (lang) at (0,0.333) {``Put the onion in the wood bowl''};
\draw[box] (1.9,2.062) -- (3.55,2.212) -- (3.55,6.234) -- (1.9,6.384) -- cycle;
\node[lab,font=\scriptsize\bfseries,text=vamInk] at (2.705,4.229) {Tokenizer};
\node[badge=vamBadge,anchor=center] at (2.51,3.769) {4};
\node[badge=vamBadge,anchor=center] at (2.91,3.769) {5};
\node[box,minimum width=1.36cm,minimum height=.6cm] (vlm) at (2.725,0.958) {};
\node[inner sep=0,font=\scriptsize\bfseries,text=vamInk] at (2.505,0.958) {VLM};
\node[badge=vamBadge,anchor=center] at (3.125,0.958) {3};
\draw[arr] (1.58,5.600) -- (1.9,5.600);
\draw[arr] (1.58,3.208) -- (1.9,3.208);
\draw[arr] (1.75,3.208) -- (1.75,1.098) -- ([yshift=0.14cm]vlm.west);
\fill[vamMuted] (1.75,3.208) circle (.045);
\draw[arr] (lang.east |- 0,0.818) -- ([yshift=-0.14cm]vlm.west);
\draw[draw=vamVideoEdge,fill=vamVideoFill,line width=.8pt,rounded corners=2pt] (3.85,0.333) rectangle (5.75,6.256);
\node[lab,font=\footnotesize\bfseries,text=vamInk] at (4.8,4.93) {Video DiT};
\node[badge=vamBadge,anchor=center] at (4.60,4.51) {1};
\node[badge=vamBadge,anchor=center] at (5.00,4.51) {4};
\fill[vamVideoEdge!70] (4.12,3.467) rectangle (4.30,3.787);
\fill[vamVideoEdge!70] (4.36,3.467) rectangle (4.54,3.787);
\fill[vamVideoEdge!70] (4.60,3.467) rectangle (4.78,3.787);
\fill[vamVideoEdge!70] (4.84,3.467) rectangle (5.02,3.787);
\fill[vamVideoEdge!70] (5.08,3.467) rectangle (5.26,3.787);
\fill[vamVideoEdge!70] (5.32,3.467) rectangle (5.50,3.787);
\fill[vamVideoEdge!52] (4.12,2.470) rectangle (4.30,2.790);
\fill[vamVideoEdge!52] (4.36,2.470) rectangle (4.54,2.790);
\fill[vamVideoEdge!52] (4.60,2.470) rectangle (4.78,2.790);
\fill[vamVideoEdge!52] (4.84,2.470) rectangle (5.02,2.790);
\fill[vamVideoEdge!52] (5.08,2.470) rectangle (5.26,2.790);
\fill[vamVideoEdge!52] (5.32,2.470) rectangle (5.50,2.790);
\fill[vamVideoEdge!34] (4.12,1.472) rectangle (4.30,1.792);
\fill[vamVideoEdge!34] (4.36,1.472) rectangle (4.54,1.792);
\fill[vamVideoEdge!34] (4.60,1.472) rectangle (4.78,1.792);
\fill[vamVideoEdge!34] (4.84,1.472) rectangle (5.02,1.792);
\fill[vamVideoEdge!34] (5.08,1.472) rectangle (5.26,1.792);
\fill[vamVideoEdge!34] (5.32,1.472) rectangle (5.50,1.792);
\draw[arr] (3.55,4.322) -- (3.85,4.322);
\draw[arr] (vlm.east) -- (3.85,0.958);
\node[inner sep=0,anchor=south west,opacity=.55] at (6.340,4.629) {\includegraphics[width=1.5cm]{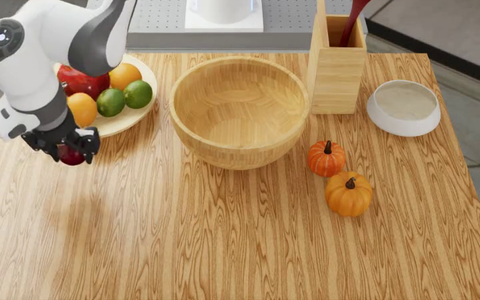}};
\draw[vamMuted,line width=.6pt,rounded corners=.6pt] (6.340,4.629) rectangle (7.840,5.567);
\node[inner sep=0,anchor=south west,opacity=.55] at (6.220,4.509) {\includegraphics[width=1.5cm]{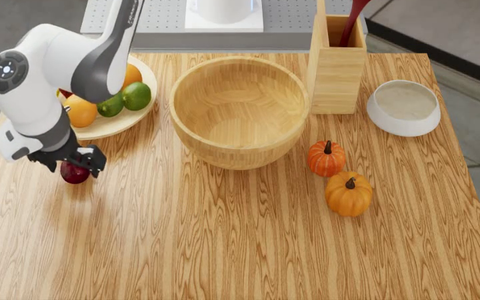}};
\draw[vamMuted,line width=.6pt,rounded corners=.6pt] (6.220,4.509) rectangle (7.720,5.447);
\node[inner sep=0,anchor=south west] at (6.100,4.389) {\includegraphics[width=1.5cm]{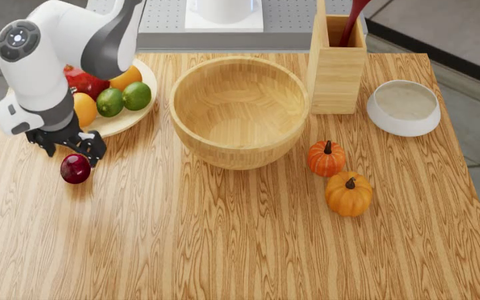}};
\draw[vamMuted,line width=.6pt,rounded corners=.6pt] (6.100,4.389) rectangle (7.600,5.327);
\node[badge=vamBadge,anchor=center] at (5.96,5.796) {1};
\node[lab,anchor=west] at (6.15,5.796) {Predicted future};
\draw[arr] (5.75,4.858) -- (6.1,4.858);
\node[draw=vamActionEdge,fill=vamActionFill,line width=.8pt,rounded corners=2pt,minimum width=1.3cm,minimum height=.8cm,font=\scriptsize\bfseries,align=center] (ah) at (6.7,0.958) {Action\\[-1pt]head};
\draw[arr] (5.75,0.958) -- (ah.west);
\node[badge=vamBadge,anchor=center] at (5.900,1.318) {2};
\draw[arr] (6.85,4.339) -- (ah.north -| 6.85,0);
\node[badge=vamBadge,anchor=center] at (6.85,2.873) {1};
\fill[vamActionEdge!85,rounded corners=.6pt] (7.66,1.203) rectangle (8.06,1.373);
\fill[vamActionEdge!70,rounded corners=.6pt] (7.66,0.983) rectangle (8.06,1.153);
\fill[vamActionEdge!55,rounded corners=.6pt] (7.66,0.763) rectangle (8.06,0.933);
\fill[vamActionEdge!40,rounded corners=.6pt] (7.66,0.543) rectangle (8.06,0.713);
\node[lab,font=\scriptsize,anchor=south,align=center] at (7.86,1.408) {action\\[-0.5pt]chunk};
\draw[arr] (ah.east) -- (7.62,0.958);
\draw[vamGrid,line width=.4pt] (11.631,4.715) -- (11.631,5.875);
\draw[vamGrid,line width=.4pt] (11.812,4.715) -- (11.812,5.875);
\draw[vamGrid,line width=.4pt] (11.994,4.715) -- (11.994,5.875);
\draw[vamGrid,line width=.4pt] (12.175,4.715) -- (12.175,5.875);
\draw[vamGrid,line width=.4pt] (16.191,4.425) -- (16.191,5.875);
\draw[vamGrid,line width=.4pt] (16.373,4.425) -- (16.373,5.875);
\draw[vamGrid,line width=.4pt] (16.554,4.425) -- (16.554,5.875);
\draw[vamGrid,line width=.4pt] (16.735,4.425) -- (16.735,5.875);
\draw[vamGrid,line width=.4pt] (11.631,2.134) -- (11.631,3.444);
\draw[vamGrid,line width=.4pt] (11.812,2.134) -- (11.812,3.444);
\draw[vamGrid,line width=.4pt] (11.994,2.134) -- (11.994,3.444);
\draw[vamGrid,line width=.4pt] (12.175,2.134) -- (12.175,3.444);
\draw[vamGrid,line width=.4pt] (16.191,2.134) -- (16.191,3.444);
\draw[vamGrid,line width=.4pt] (16.373,2.134) -- (16.373,3.444);
\draw[vamGrid,line width=.4pt] (16.554,2.134) -- (16.554,3.444);
\draw[vamGrid,line width=.4pt] (16.735,2.134) -- (16.735,3.444);
\draw[vamGrid,line width=.4pt] (11.631,0.333) -- (11.631,0.913);
\draw[vamGrid,line width=.4pt] (11.812,0.333) -- (11.812,0.913);
\draw[vamGrid,line width=.4pt] (11.994,0.333) -- (11.994,0.913);
\draw[vamGrid,line width=.4pt] (12.175,0.333) -- (12.175,0.913);
\draw[vamGrid,line width=.4pt] (16.191,0.333) -- (16.191,0.913);
\draw[vamGrid,line width=.4pt] (16.373,0.333) -- (16.373,0.913);
\draw[vamGrid,line width=.4pt] (16.554,0.333) -- (16.554,0.913);
\draw[vamGrid,line width=.4pt] (16.735,0.333) -- (16.735,0.913);
\node[badge=vamBadge,anchor=center] at (8.77,6.206) {1};
\node[anchor=north west,inner sep=0,font=\footnotesize\bfseries,text=vamInk] at (8.980,6.306) {World modeling};
\node[anchor=east,inner sep=0,font=\scriptsize,text=vamInk] at (11.370,5.730) {Full WAM};
\fill[vamOurs] (11.450,5.640) rectangle (12.146,5.820);
\node[anchor=west,inner sep=0,font=\scriptsize,text=vamInk] at (12.196,5.730) {38.4};
\node[anchor=east,inner sep=0,font=\scriptsize,text=vamInk] at (11.370,5.440) {No video pretraining};
\fill[vamBaseline] (11.450,5.350) rectangle (11.773,5.530);
\node[anchor=west,inner sep=0,font=\scriptsize,text=vamInk] at (11.823,5.440) {17.8};
\node[anchor=east,inner sep=0,font=\scriptsize,text=vamInk] at (11.370,5.150) {No future conditioning};
\fill[vamBaseline] (11.450,5.060) rectangle (11.702,5.240);
\node[anchor=west,inner sep=0,font=\scriptsize,text=vamInk] at (11.752,5.150) {13.9};
\node[anchor=east,inner sep=0,font=\scriptsize,text=vamInk] at (11.370,4.860) {No video loss};
\fill[vamBaseline] (11.450,4.770) rectangle (11.497,4.950);
\node[anchor=west,inner sep=0,font=\scriptsize,text=vamInk] at (11.547,4.860) {2.6};
\draw[vamMuted,line width=.5pt] (11.450,4.715) -- (11.450,5.875);
\node[badge=vamBadge,anchor=center] at (13.33,6.206) {2};
\node[anchor=north west,inner sep=0,font=\footnotesize\bfseries,text=vamInk] at (13.540,6.306) {Video--action coupling};
\node[anchor=east,inner sep=0,font=\scriptsize,text=vamInk] at (15.930,5.730) {MoT};
\fill[vamOurs] (16.010,5.640) rectangle (16.590,5.820);
\node[anchor=west,inner sep=0,font=\scriptsize,text=vamInk] at (16.640,5.730) {32.0};
\node[anchor=east,inner sep=0,font=\scriptsize,text=vamInk] at (15.930,5.440) {Token Sequence};
\fill[vamOurs!82!white] (16.010,5.350) rectangle (16.568,5.530);
\node[anchor=west,inner sep=0,font=\scriptsize,text=vamInk] at (16.618,5.440) {30.8};
\node[anchor=east,inner sep=0,font=\scriptsize,text=vamInk] at (15.930,5.150) {Action Image};
\fill[vamOurs!68!white] (16.010,5.060) rectangle (16.567,5.240);
\node[anchor=west,inner sep=0,font=\scriptsize,text=vamInk] at (16.617,5.150) {30.7};
\node[anchor=east,inner sep=0,font=\scriptsize,text=vamInk] at (15.930,4.860) {Fused Token};
\fill[vamOurs!54!white] (16.010,4.770) rectangle (16.543,4.950);
\node[anchor=west,inner sep=0,font=\scriptsize,text=vamInk] at (16.593,4.860) {29.4};
\node[anchor=east,inner sep=0,font=\scriptsize,text=vamInk] at (15.930,4.570) {Intermediate};
\fill[vamOurs!40!white] (16.010,4.480) rectangle (16.523,4.660);
\node[anchor=west,inner sep=0,font=\scriptsize,text=vamInk] at (16.573,4.570) {28.3};
\draw[vamMuted,line width=.5pt] (16.010,4.425) -- (16.010,5.875);
\draw[vamRule,line width=.4pt] (8.6,4.130) -- (17.5,4.130);
\node[badge=vamBadge,anchor=center] at (8.77,3.775) {3};
\node[anchor=north west,inner sep=0,font=\footnotesize\bfseries,text=vamInk] at (8.980,3.875) {VLM prior};
\node[anchor=east,inner sep=0,font=\scriptsize,text=vamInk] at (11.370,3.154) {Action Image};
\fill[vamBaseline] (11.450,3.209) rectangle (12.006,3.389);
\node[anchor=west,inner sep=0,font=\scriptsize,text=vamInk] at (12.056,3.299) {30.7};
\fill[vamOurs] (11.450,2.919) rectangle (12.146,3.099);
\node[anchor=west,inner sep=0,font=\scriptsize,text=vamInk] at (12.196,3.009) {38.4};
\node[anchor=east,inner sep=0,font=\scriptsize,text=vamInk] at (11.370,2.424) {MoT};
\fill[vamBaseline] (11.450,2.479) rectangle (12.030,2.659);
\node[anchor=west,inner sep=0,font=\scriptsize,text=vamInk] at (12.080,2.569) {32.0};
\fill[vamOurs] (11.450,2.189) rectangle (12.226,2.369);
\node[anchor=west,inner sep=0,font=\scriptsize,text=vamInk] at (12.276,2.279) {42.8};
\draw[vamMuted,line width=.5pt] (11.450,2.134) -- (11.450,3.444);
\node[anchor=north east,inner sep=0,font=\scriptsize,text=vamMuted] at (12.940,2.064) {\tikz[baseline=-.55ex]\fill[vamBaseline] (0,-.07) rectangle (.2,.09);\,no VLM\enspace\tikz[baseline=-.55ex]\fill[vamOurs] (0,-.07) rectangle (.2,.09);\,VLM};
\node[badge=vamBadge,anchor=center] at (13.33,3.775) {4};
\node[anchor=north west,inner sep=0,font=\footnotesize\bfseries,text=vamInk] at (13.540,3.875) {VAE \& DiT\,{\normalfont\fontsize{6.2}{7}\selectfont\color{vamMuted}(from scratch)}};
\node[anchor=east,inner sep=0,font=\scriptsize,text=vamInk] at (15.930,3.154) {1.3B DiT};
\fill[vamBaseline] (16.010,3.209) rectangle (16.235,3.389);
\node[anchor=west,inner sep=0,font=\scriptsize,text=vamInk] at (16.285,3.299) {12.4};
\fill[vamOurs] (16.010,2.919) rectangle (16.304,3.099);
\node[anchor=west,inner sep=0,font=\scriptsize,text=vamInk] at (16.354,3.009) {16.2};
\node[anchor=east,inner sep=0,font=\scriptsize,text=vamInk] at (15.930,2.424) {5B DiT};
\fill[vamBaseline] (16.010,2.479) rectangle (16.304,2.659);
\node[anchor=west,inner sep=0,font=\scriptsize,text=vamInk] at (16.354,2.569) {16.2};
\fill[vamOurs] (16.010,2.189) rectangle (16.414,2.369);
\node[anchor=west,inner sep=0,font=\scriptsize,text=vamInk] at (16.464,2.279) {22.3};
\draw[vamMuted,line width=.5pt] (16.010,2.134) -- (16.010,3.444);
\node[anchor=north east,inner sep=0,font=\scriptsize,text=vamMuted] at (17.500,2.064) {\tikz[baseline=-.55ex]\fill[vamBaseline] (0,-.07) rectangle (.2,.09);\,120\enspace\tikz[baseline=-.55ex]\fill[vamOurs] (0,-.07) rectangle (.2,.09);\,480 tokens};
\draw[vamRule,line width=.4pt] (8.6,1.599) -- (17.5,1.599);
\node[badge=vamBadge,anchor=center] at (8.77,1.244) {5};
\node[anchor=north west,inner sep=0,font=\footnotesize\bfseries,text=vamInk] at (8.980,1.344) {Visual target\,{\normalfont\fontsize{6.2}{7}\selectfont\color{vamMuted}(from scratch)}};
\node[anchor=east,inner sep=0,font=\scriptsize,text=vamInk] at (11.370,0.768) {Wan VAE latents};
\fill[vamBaseline] (11.450,0.678) rectangle (11.774,0.858);
\node[anchor=west,inner sep=0,font=\scriptsize,text=vamInk] at (11.824,0.768) {17.9};
\node[anchor=east,inner sep=0,font=\scriptsize,text=vamInk] at (11.370,0.478) {DINOv2 features};
\fill[vamOurs] (11.450,0.388) rectangle (12.021,0.568);
\node[anchor=west,inner sep=0,font=\scriptsize,text=vamInk] at (12.071,0.478) {31.5};
\draw[vamMuted,line width=.5pt] (11.450,0.333) -- (11.450,0.913);
\node[badge=vamBadge,anchor=center] at (13.33,1.244) {6};
\node[anchor=north west,inner sep=0,font=\footnotesize\bfseries,text=vamInk] at (13.540,1.344) {Observation history};
\node[anchor=east,inner sep=0,font=\scriptsize,text=vamInk] at (15.930,0.768) {Without history};
\fill[vamBaseline] (16.010,0.678) rectangle (16.706,0.858);
\node[anchor=west,inner sep=0,font=\scriptsize,text=vamInk] at (16.756,0.768) {38.4};
\node[anchor=east,inner sep=0,font=\scriptsize,text=vamInk] at (15.930,0.478) {With history};
\fill[vamOurs] (16.010,0.388) rectangle (16.824,0.568);
\node[anchor=west,inner sep=0,font=\scriptsize,text=vamInk] at (16.874,0.478) {44.9};
\draw[vamMuted,line width=.5pt] (16.010,0.333) -- (16.010,0.913);
\draw[vamRule,line width=.4pt] (13.050,0.333) -- (13.050,6.306);
\end{tikzpicture}%
}%
        		\captionsetup{hypcap=false}%
		\captionof{figure}{\textbf{We study the design space of world action models (WAMs) along six axes.} Removing the video loss makes WAMs collapse, and removing video pretraining or the conditioning of the action head on the predicted future sharply lowers success~\teaserbadge{vamBadge}{1}. Across joint architectures, the choice of video--action coupling~\teaserbadge{vamBadge}{2} changes success by at most 3.7 points. Feeding frozen VLM features into the video DiT~\teaserbadge{vamBadge}{3} improves zero-shot generalization, as does encoding observations into more tokens, especially with a larger DiT~\teaserbadge{vamBadge}{4}. When training from scratch without video pretraining, predicting DINOv2 features instead of Wan VAE latents~\teaserbadge{vamBadge}{5} raises success by 13.6 points. Observation history~\teaserbadge{vamBadge}{6} improves success further. Bars report mean zero-shot RoboLab-120~\citep{yang2026robolab} success (\%) across seeds for WAMs trained solely on DROID~\citep{khazatsky2024droid}.}
		\label{fig:teaser}
	\end{center}
	\vskip6pt%

	{%
		{\abscontent}
	}%
	\thispagestyle{firststyle}
}
\makeatother

\begin{document}
\maketitle

\section{Introduction}

Large models pretrained on internet-scale data have transformed natural language processing and computer vision, and robot learning now follows the same approach.
Instead of designing a separate policy for each task, recent work trains a single end-to-end policy that maps camera images, proprioception, and a language instruction directly to robot actions~\cite{brohan2023rt1,brohan2023rt2,octo2024,kim2024openvla,black2024pi0}.
Following the recipe of language and vision models, these policies start from a model pretrained on non-robot data and are post-trained on large and diverse robot datasets~\cite{oxe2024,khazatsky2024droid}, which yields generalist policies that transfer to new objects, environments, and instructions.

Although these policies are all called ``end-to-end'', they differ strongly in their design.
One major design decision is the pretrained backbone.
Most commonly, the policy is initialized from a \gls{vlm}, so that action generation builds on its semantic understanding and reasoning capabilities~\cite{brohan2023rt2,kim2024openvla,black2024pi0}; such policies are called \glspl{vla}.
More recently, generative video models have been adopted as policy backbones, because they provide a learned dynamics prior for manipulation~\cite{hu2025vpp,kim2026cosmospolicy,ye2026dreamzero}.
Policies built on such backbones that jointly model video and actions are commonly called \glspl{wam}.
Designing a \gls{wam} also involves defining how video and actions are coupled within the model architecture, how much video pretraining is needed, in which representation space the video is predicted, how much observation history the model sees, and which future horizon and granularity it predicts.

Across all these design decisions, it remains unclear which choices matter for \gls{wam} performance.
Training \glspl{wam} at scale is expensive, so new work often builds on prior architectures and existing recipes and modifies only a small part of them.
For the same reason, re-implementing baselines is rarely feasible and comparisons are often based on the numbers reported in the respective papers.
Two \glspl{wam} therefore typically differ in many choices at once, in both training and evaluation, and a comparison between them cannot attribute the difference in success to any single choice.
As a consequence, our understanding of what matters among the design choices for building \glspl{wam} is limited and biased toward the choices that existing recipes already make.

In this work, we study the design space of \glspl{wam} in a controlled setting.
We define a shared reference configuration and vary one design choice at a time while measuring the effect of each choice on downstream performance and training cost (Figure~\ref{fig:teaser}).
With more than 200 trained robot foundation models and more than 3 million evaluation rollouts, this is, to our knowledge, the largest controlled study of \gls{wam} design for robotic manipulation.
We train on simulated demonstrations from LIBERO~\cite{liu2023libero} and RoboDojo~\cite{chen2026robodojo} and on real-world teleoperation data from DROID~\cite{khazatsky2024droid}.
We evaluate in domain, under the perturbations of LIBERO-Plus~\cite{fei2025liberoplus}, LIBERO-PRO~\cite{zhou2025liberopro}, and LIBERO-MAX~\cite{zhang2026liberomax}, and zero-shot in the RoboLab~\cite{yang2026robolab}, MolmoSpaces~\cite{kim2026molmospaces}, and MolmoSpaces-CommonSense~\cite{guru2026molmospacescs} simulation benchmarks and on a real robot.

The importance of a design choice often depends on the scale and diversity of the training data and on the evaluation conditions.
We organize our findings around six questions.
(i)~\textbf{What is the role of world modeling in WAMs?} Video pretraining, the joint video-action loss, and conditioning the action head on the predicted future each improve success, but their relative importance shifts with the training data and the benchmark (Section~\ref{sec:world_modeling}).
Video pretraining matters most under strong visual perturbations, whereas on DROID, removing the video loss costs nearly twice as much success as removing video pretraining.
Conditioning on the predicted future barely changes success on standard LIBERO, consistent with Fast-\gls{wam}~\citep{yuan2026fastwam}, but it is the largest single component on DROID.
(ii)~\textbf{How should video and actions be coupled?} Many recent \glspl{wam} primarily contribute a new coupling architecture~\citep{ye2026dreamzero, bi2025motus, zhu2025uwm, li2025uva, li2026lingbotva, ma2026dit4dit}, but this choice mainly determines compute cost and inference time, not success (Section~\ref{sec:architectures}).
(iii)~\textbf{Does a frozen \gls{vlm} complement a pretrained video model?} Although video backbones are typically proposed as an alternative to \gls{vlm} backbones~\citep{du2023unipi, wu2024gr1, hu2025vpp, pai2025mimicvideo, ye2026dreamzero}, the two priors are complementary, and frozen \gls{vlm} features improve generalization to unseen objects and instructions at little additional training compute (Section~\ref{sec:vlm_prior}).
(iv)~\textbf{How do backbone size and VAE compression interact?} Heavy spatial compression in the video VAE hides the benefit of larger DiTs by limiting fine-grained perception (Section~\ref{sec:vae_backbone}).
(v)~\textbf{Which visual features should a \gls{wam} predict?} Without video pretraining, predicting frozen DINOv2 features instead of VAE latents strongly improves success, enough to outperform $\pi_{0.5}$~\citep{pi2025pi05} and DreamZero~\citep{ye2026dreamzero} on RoboLab-120 when training only on DROID (Section~\ref{sec:visual_rep}).
(vi)~\textbf{Is observation history useful beyond memory tasks?} A sparse observation history improves or matches success on every challenging benchmark, in part by letting the policy recover from failed grasps (Section~\ref{sec:sequence_design}).

Combining these findings, we pair a pretrained 1.3B video backbone with a frozen \gls{vlm} and a sparse observation history, and train it jointly on video and actions using only the target dataset.
Trained only on real-world DROID data, our best model reaches $49.9\%$ on RoboLab-120 and $53.6\%$ on MolmoSpaces.
On RoboLab-120, it outperforms state-of-the-art models that rely on large-scale robot mid-training, such as Cosmos~3-Nano~\citep{nvidia2026cosmos3} ($36.8\%$) and $\pi_{0.5}$ ($28.0\%$).
On RoboDojo, the same recipe without the \gls{vlm} achieves the highest success among policies trained only on RoboDojo data (Section~\ref{sec:recipe}).

In summary, our contributions are as follows:
\begin{itemize}
    \item \textbf{A controlled study of the \gls{wam} design space across data regimes.} Starting from a shared reference configuration, we vary one design axis at a time under matched data, training, and multi-seed evaluation, and report compute alongside success. We evaluate on multiple simulated benchmarks with different scales of training data and validate our main results in real-world experiments.
    \item \textbf{Findings and recommendations.} We distill the results into findings on what matters for \glspl{wam} and into practical recommendations for building \glspl{wam} under a limited compute budget (Appendix~\ref{app:recommendations}).
    \item \textbf{A high-performing, efficient \gls{wam} recipe.} We combine the best choice along each axis into a single recipe that, without robot mid-training, ranks first among open-weight policies on RoboLab-120 and MolmoSpaces and first among policies without robot pretraining on RoboDojo, at a fraction of the compute of the next-best model.
    \item \textbf{Code and model release.} We will release our code and trained models.
\end{itemize}

Our goal is to identify principles of \gls{wam} design that hold across robots, tasks, and datasets.

\section{Related Work}
\label{sec:relatedwork}

\paragraph{World Action Models.}
Text-conditioned video models capture how scenes evolve under language instructions, which can narrow the gap from language to physical motion~\citep{du2023unipi,tian2025seer}.
\Glspl{wam} build on this by initializing robot policies from pretrained video generators instead of the \glspl{vlm} used by most \glspl{vla}~\citep{brohan2023rt2,kim2024openvla,black2024pi0,pi2025pi05}.
\glspl{wam} follow three main formulations for turning video models into policies.
First, inverse-dynamics \glspl{wam} stage future prediction before action decoding.
Early methods decouple the two stages in pixel space: they generate an RGB video plan, and robot actions are then recovered either directly with a learned inverse dynamics model~\citep{du2023unipi} or geometrically by estimating object motion from dense correspondences between frames~\citep{ko2024avdc}.
In both cases, errors in the generated video propagate directly to the actions.
Related methods replace full RGB plans with compact motion targets such as point tracks~\citep{wen2024atm} or pretrain on unsupervised latent actions extracted from video~\citep{ye2025lapa}.
In contrast, end-to-end variants condition an action head directly on predicted future latents or intermediate video features~\citep{tian2025seer,hu2025vpp}.
Second, joint-prediction \glspl{wam} generate future observations and actions together rather than staging video before control, either in an autoregressive transformer~\citep{wu2024gr1} or by jointly denoising both modalities~\citep{guo2024pad,zhu2025uwm,li2025uva}.
Third, representation-only \glspl{wam} keep video supervision during training (or rely on pretrained video features alone) and skip future video generation at test time, which removes the cost of iteratively denoising the video tokens~\citep{yuan2026fastwam}.
Other works reduce this cost by distilling the \gls{wam} into a few-step generator~\citep{li2026driftwam} or into a smaller model~\citep{qiu2026vid2wam}.

Recent \glspl{wam} scale these formulations to large pretrained video \glspl{dit}, and each typically changes several design choices at once.
VPP~\citep{hu2025vpp} first fine-tunes a video model on manipulation videos and then trains an action head on its intermediate predictive features, while mimic-video~\citep{pai2025mimicvideo} and DiT4DiT~\citep{ma2026dit4dit} decode actions with a separate action network that cross-attends to intermediate video-\gls{dit} features.
Cosmos Policy~\citep{kim2026cosmospolicy} leaves the video backbone unchanged and encodes actions, robot state, and values as additional latent frames, which also enables planning.
DreamZero~\citep{ye2026dreamzero} appends action tokens to the video sequence of a 14B video model, denoises both jointly, and combines this design with diverse robot data to transfer zero-shot to new tasks and environments.
Cosmos~3~\citep{nvidia2026cosmos3} uses the same token-sequence coupling within an omnimodal world model that pairs the video model with a \gls{vlm} and is mid-trained on large robot datasets.
Motus~\citep{bi2025motus} adopts the Mixture-of-Transformers (MoT) design~\citep{liang2025mot} of $\pi_0$, in which a parallel action expert exchanges information with the video \gls{dit} through shared attention, adds a \gls{vlm} expert, and pretrains on heterogeneous data through latent actions.
LingBot-VA~\citep{li2026lingbotva} uses MoT in a causal, autoregressive formulation with long observation context, Long-WAM~\citep{huang2026longwam} further scales the context of \glspl{wam}, and Fast-WAM~\citep{yuan2026fastwam} builds on MoT but skips future video generation at test time.
Other works change the space in which the future is predicted, using V-JEPA latents~\citep{zhang2026vjepapolicy} or decoder-free JEPA latents~\citep{hegde2026lewam} instead of VAE latents.

Because each of these works changes the backbone, data mixture, and evaluation protocol together with its proposed design, performance differences cannot be attributed to any single choice.
We isolate the world-modeling components, coupling architectures, representation spaces, \gls{vlm} priors, and sequence designs under a shared backbone, dataset, compute budget, and evaluation protocol.

\paragraph{Systematic Studies of Robot Foundation Models.}
Controlled empirical studies in robot learning have examined offline human demonstrations~\citep{mandlekar2021matters}, pretrained visual representations~\citep{majumdar2023cortexbench}, action spaces~\citep{aljalbout2024actionspace}, generative control objectives~\citep{pan2026muchado}, and data scaling~\citep{lin2025datascaling}.
For \glspl{vla}, studies have compared \gls{vlm} backbones and policy heads~\citep{li2024robovlms}, \gls{vlm} and world-modeling co-training objectives~\citep{cotraininglbm2025,ma2026wmvla}, gradient flow into the \gls{vlm}~\citep{driess2025ki}, and evaluation protocols~\citep{trilbm2025}.

Controlled studies of \glspl{wam} remain scarce.
While Zhang et al.~\citep{zhang2026wamrobust} benchmark the perturbation robustness and latency of published \glspl{wam} and \glspl{vla} across heterogeneous recipes, only a few works ablate \gls{wam} design choices under matched training conditions.
Closest to ours, OpenWAM-$\alpha$ ablates pretrained video backbones, visual encoders, stream interactions, and embodied co-training on RoboTwin~2.0~\citep{wang2026openwam}.
Tang et al.~\citep{tang2026wamdesign} compare causal structures, latent spaces, and training objectives closed-loop on LIBERO, LIBERO-Plus, and RoboCasa-GR1, alongside offline action error on DROID.
On LIBERO and RoboTwin~2.0, Fast-WAM~\citep{yuan2026fastwam} finds that skipping test-time video generation changes success by under one percentage point, whereas removing the training video loss costs four to eight points.

However, these controlled \gls{wam} ablations run closed-loop evaluations in the simulation benchmarks that also provided the training demonstrations, and both Fast-WAM and Tang et al.~\citep{tang2026wamdesign} note scaling to larger real-world datasets as an open direction.
We extend this line of work in three ways.
First, we scale controlled ablations from simulated benchmarks (LIBERO and RoboDojo) to real-world DROID demonstrations evaluated zero-shot in simulation on RoboLab-120 and MolmoSpaces.
While our results on LIBERO and LIBERO-Plus agree with Fast-WAM and Tang et al.~\citep{tang2026wamdesign}, on DROID both the video loss and test-time future conditioning play a much larger role (Section~\ref{sec:world_modeling}).
Second, we treat video pretraining as a controlled variable by training pretrained and randomly initialized video backbones under matched data and compute, each with and without the video loss, alongside joint versus two-stage adaptation.
Third, we separate the effect of VAE spatial compression from \gls{dit} size, and we study prediction targets for training without video pretraining, sparse observation history, and frozen \gls{vlm} features under zero-shot transfer.
Together, these findings extend prior studies and lead to the recommendations in Appendix~\ref{app:recommendations}.
\section{Preliminaries}
\label{sec:preliminaries}

In this section, we formulate the problem, describe the latent video diffusion backbones that \glspl{wam} build on, and define the shared \gls{wam} formulation that all variants in Section~\ref{sec:experiments} follow.

\subsection{Problem Formulation}
\label{sec:problem}

We study language-conditioned visuomotor policies trained by imitation learning.
We assume a dataset $\mathcal{D}$ of demonstration episodes, where each episode is annotated with one or more language instructions that describe the same task.
During training, we sample one of them as the instruction $\ell$; at test time, $\ell$ is fixed for the whole episode.
At time $t$, the policy receives the instruction $\ell$, the current camera observation $o_t$ from one or more views (optionally with a history of past observations $o_{<t}$), and optionally the robot proprioception $p_t$.
From these inputs, it predicts a chunk of $H$ future actions $a_{t:t+H} \in \mathbb{R}^{H \times d_a}$, whose action dimension $d_a$ depends on the embodiment and the action representation (Appendix~\ref{app:action_repr}).
The goal is to learn a policy $\pi_\theta(a_{t:t+H} \mid \ell, o_{\le t}, p_t)$ from $\mathcal{D}$ that completes the instructed task in closed loop, including in scenes and on tasks that are not part of $\mathcal{D}$.
At test time, the policy executes only the first $K \le H$ actions of each chunk and then predicts a new chunk from the latest observation~\citep{zhao2023act,chi2023diffusion}.

\subsection{Latent Video Diffusion Backbones}
\label{sec:video_backbones}

Modern video generators denoise videos in the learned latent space of a \gls{vae}~\citep{rombach2022ldm, wan2025, nvidia2026cosmos3} rather than in pixel space.
The causal video \glspl{vae} of the Wan family~\citep{wan2025} encode the first frame of a clip alone and every following group of four frames into one latent frame, so a clip of $1 + 4k$ frames becomes $1 + k$ latent frames.
Each latent frame is also compressed spatially by a factor $f$ per side.
The \gls{dit}~\citep{peebles2023dit} then splits each latent frame into $2 \times 2$ patches, so an $H_\text{img} \times W_\text{img}$ image yields $H_\text{img} W_\text{img} / (2f)^2$ tokens per latent frame.
It processes all tokens of the clip with full spatio-temporal self-attention, attends to the text embeddings of the instruction through cross-attention, and is conditioned on the noise level through adaptive normalization.
We use two backbones from this family.
Wan~2.1 (1.3B) uses a \gls{vae} with $f = 8$, while Wan~2.2 (5B) uses a \gls{vae} with $f = 16$.
For example, two $192 \times 320$ camera views concatenated into one canvas give $480$ tokens per latent frame with Wan~2.1, but only $120$ with Wan~2.2.
The number of tokens is therefore set by the \gls{vae} and the input resolution, and not by the parameter count of the \gls{dit}.
Because \gls{dit} compute grows with the number of tokens, this fourfold reduction in tokens per latent frame offsets the larger parameter count of the 5B model: at the same input resolution, it requires fewer training FLOPs per sample than the 1.3B model (Appendix Table~\ref{tab:wam_efficiency}).

\subsection{World Action Models}
\label{sec:wam}

We study the class of robot foundation models commonly referred to as world action models (\glspl{wam}) or video-action models.
While definitions vary across the literature, we define a \gls{wam} as a policy that jointly models future visual dynamics and actions and that is typically initialized from a pretrained video generation model.
We focus on the dominant family of modern \glspl{wam} built on flow-matching video \glspl{dit} paired with a causal video \gls{vae}, and additionally evaluate alternative visual target spaces in Section~\ref{sec:visual_rep}.

Given the language instruction $\ell$, the observed camera frames, and optionally the proprioception $p_t$, a \gls{wam} predicts the action chunk $a = a_{t:t+H}$ together with latent representations of the future camera frames.
We refer to the observed frames as the \emph{context} and to the predicted frames as the \emph{future}.
During training, the frozen causal \gls{vae} encodes the clip into clean context latents $c_{\text{vis}}$ followed by $L$ future latent frames $v$, which cover the action horizon at a temporal stride of $s$ camera frames.
Both the future video latents $v$ and the actions $a$ are trained with flow matching~\citep{lipman2023flowmatching,liu2023rectifiedflow}, with noise levels $\sigma_v \in [0, 1]$ and $\sigma_a \in [0, 1]$.
For each stream, the model receives a linear interpolation between the clean target ($\sigma = 0$) and Gaussian noise ($\sigma = 1$) and predicts the velocity between them.
Only $v$ and $a$ are noised: the context latents $c_{\text{vis}}$ are always given without noise and are excluded from the loss.
Depending on how the actions are coupled to the video backbone (Section~\ref{sec:coupling}), $\sigma_a$ and $\sigma_v$ are either tied ($\sigma_a = \sigma_v$) or sampled independently.
The overall objective combines the two streams:
\begin{equation}
    \mathcal{L} = \lambda_v \mathcal{L}_{\text{video}} + \lambda_a \mathcal{L}_{\text{action}},
    \label{eq:joint_loss}
\end{equation}
where setting $\lambda_v = 0$ recovers action-only training and $\lambda_a = 0$ recovers video-only adaptation.
At inference, the policy requires only $c_{\text{vis}}$ and generates both $v$ and $a$ by integrating the predicted velocity from pure noise ($\sigma = 1$) to clean targets ($\sigma = 0$), without decoding the video latents to pixels.
We use two Euler steps on the LIBERO benchmarks and four on all other benchmarks.
\section{Experimental Setup}
\label{sec:setup}

Section~\ref{sec:experiments} investigates six main design dimensions of \glspl{wam}: the core world-modeling components, video--action coupling architectures, frozen \gls{vlm} conditioning, backbone and \gls{vae} scale, visual target representations, and sequence design (with action representations and training schedules ablated in the appendix).
In this section, we describe the shared protocol under which we study these components, the training data, the evaluation benchmarks, and how we measure performance and compute.
We introduce the specific variants for each axis directly alongside their empirical results in Section~\ref{sec:experiments}.

\subsection{Controlled Study Protocol}
\label{sec:protocol}

\begin{figure*}[t]
\centering
\resizebox{\linewidth}{!}{\input{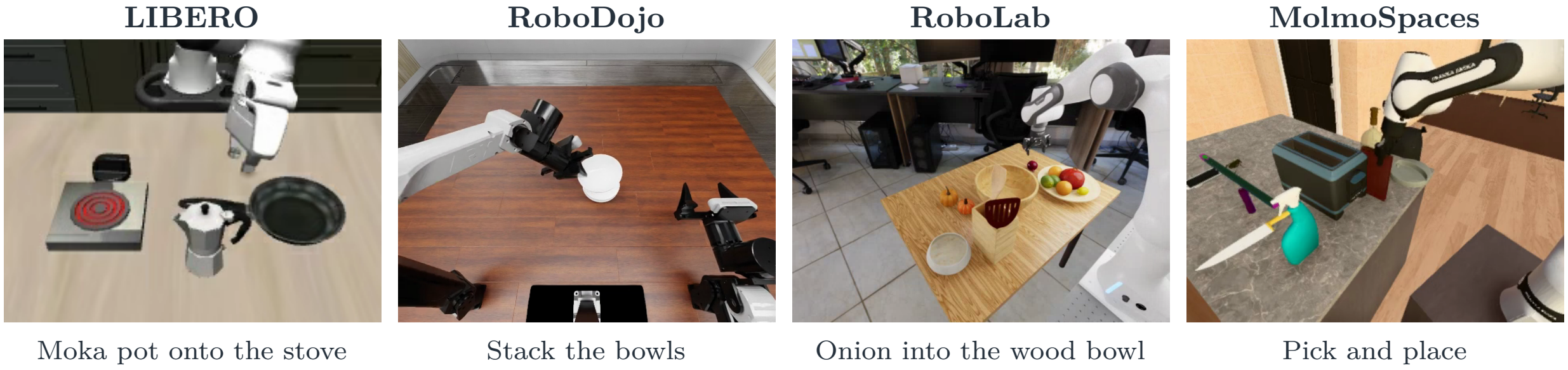}}
\caption{\textbf{Simulation benchmarks.} Example scenes from the main static camera of each simulation benchmark:
LIBERO (single-arm Franka; LIBERO-Long tasks shown, frames from the public demonstrations), RoboDojo (bimanual ARX-X5),
RoboLab (Franka in the DROID setup, cluttered tabletop scenes) and MolmoSpaces (Franka in procedurally generated house
scenes).}
\label{fig:benchmark_overview}
\end{figure*}

Exhaustively evaluating the Cartesian product of all \gls{wam} design axes is computationally prohibitive.
Following prior empirical design studies~\citep{karamcheti2024prismatic}, we define a shared reference configuration: a Wan~2.1 (1.3B) backbone~\citep{wan2025} that is pretrained on video generation and then trained jointly on video and action prediction with flow matching, without robot mid-training.
From this reference configuration, we vary one design axis at a time under matched data, optimization, and multi-seed evaluation.
We choose the Wan family for four reasons.
First, Wan models are the most common backbone of recent \glspl{wam}~\citep{yuan2026fastwam,wang2026openwam,miao2026internw0,bi2025motus}, so our findings apply directly to these models.
Second, the weights are openly available, which makes the study reproducible.
Third, Wan models are general-purpose video generators that were not pretrained on robot data, which avoids hidden robotic mid-training in the backbone.
Fourth, the family offers two model sizes with different \glspl{vae} (Section~\ref{sec:video_backbones}), which lets us study backbone size and latent compression within one family, and the 1.3B model is small enough to train every variant with multiple seeds.
In Section~\ref{sec:recipe}, we combine the best choice from each axis into a single \gls{wam} recipe and evaluate it against state-of-the-art \glspl{vla} and \glspl{wam} across several community benchmarks to verify our findings.

\subsection{Training Data}
\label{sec:training_data}

We train on three separate data sources and never mix them within one model (Table~\ref{tab:train_eval}).
For DROID~\citep{khazatsky2024droid}, all models train on real-robot teleoperation data and are evaluated zero-shot in simulation, which tests transfer across both the real-to-sim gap and unseen tasks.
We train on the filtered DROID dataset from DreamZero~\citep{ye2026dreamzero}, which uses an idle filter to remove sequences during which the robot does not move.
For RoboDojo~\citep{chen2026robodojo} and LIBERO~\citep{liu2023libero}, models train on the simulated demonstrations provided with the benchmark.
Unless an ablation tests random initialization, all models start directly from the video-pretrained backbone, i.e., none of them is mid-trained on other robot data before training on its data source.

\begin{table}[t]
\centering
\small
\setlength{\tabcolsep}{4pt}
\begin{tabular}{@{}l l l r@{}}
\toprule
Training data & Embodiment & Evaluated on & Episodes per eval \\
\midrule
LIBERO (4 suites) & Franka, single arm & LIBERO & 2{,}000 \\
 & & LIBERO-Plus & 10{,}030 \\
 & & LIBERO-PRO & 24{,}000 \\
 & & LIBERO-MAX & 8{,}000 pairs \\
\midrule
RoboDojo demonstrations & ARX-X5, bimanual & RoboDojo & 2{,}100 \\
\midrule
DROID (real) & Franka, single arm & RoboLab-40 & 800 \\
 & & RoboLab-120 & 1{,}200 \\
 & & MolmoSpaces & 8{,}915 \\
 & & MolmoSpaces-CommonSense & 6{,}500 \\
\bottomrule
\end{tabular}
\caption{\textbf{Training data and evaluation benchmarks.} Each model trains on one data source and is evaluated on the benchmarks in the same block.}
\label{tab:train_eval}
\end{table}

\subsection{Simulation Benchmarks}
\label{sec:benchmarks}

A single benchmark gives an incomplete picture of a policy: saturated or narrow evaluation setups hide differences in semantic grounding, memory, and robustness.
We therefore evaluate on four simulation benchmark families (Figure~\ref{fig:benchmark_overview}).
Together, they cover single-arm and bimanual control, training on a few hundred simulated demonstrations and on large-scale real-robot data, and evaluation both on the training tasks and zero-shot on unseen tasks and scenes.

\begin{itemize}
    \item \textbf{LIBERO family (low-data training and robustness).}
    We train on the demonstrations of the four standard LIBERO suites (Spatial, Object, Goal, and Long)~\citep{liu2023libero}.
    We evaluate the same checkpoints on the original LIBERO suites and, without further training, on LIBERO-Plus~\citep{fei2025liberoplus}, LIBERO-PRO~\citep{zhou2025liberopro}, and LIBERO-MAX~\citep{zhang2026liberomax}.
    These three benchmarks perturb the original tasks (camera, lighting, layout, instruction, and dynamics) and measure how robust a policy is to changes it has not seen in training (see Appendix Figure~\ref{fig:libero_perturbations} for visualizations across all LIBERO variants).

    \item \textbf{RoboDojo (bimanual precision, memory, and long-horizon).}
    RoboDojo~\citep{chen2026robodojo} is a 42-task benchmark for the bimanual ARX-X5 robot with five diagnostic categories: Memory, Generalization, Precision, Long-Horizon, and Open-Ended.
    We train on the official release of 3{,}500 RoboDojo demonstrations (100 trajectories for each of 35 tasks) and evaluate across all 42 tasks under the RoboDojo Verified protocol~\citep{robodojo2026verified}.
    The Open-Ended category tests zero-shot transfer to unseen objects and language-specified goals (seven of its eight tasks have no training demonstrations).

    \item \textbf{RoboLab (DROID real-to-sim, tabletop manipulation).}
    Our primary large-scale benchmark is RoboLab-120~\citep{yang2026robolab}, a real-to-sim suite of 120 Franka manipulation tasks in cluttered tabletop scenes with diverse objects and instructions.
    We train all models only on the real DROID dataset~\citep{khazatsky2024droid} and evaluate them zero-shot in simulation.
    Because evaluating all 120 tasks for every checkpoint is expensive, intermediate ablations use a 40-task subset (\emph{RoboLab-40}; task list in Table~\ref{tab:robolab40_tasks}).
    RoboLab-40 success correlates with RoboLab-120 success with Pearson $r = 0.98$ and Spearman $\rho = 0.97$ (Appendix~\ref{app:robolab40}).
    RoboLab-40 is therefore sufficient to compare design choices during training, but it does not resolve differences of a few points, so we report all final comparisons on RoboLab-120.

    \item \textbf{MolmoSpaces (DROID real-to-sim, unseen house scenes and commonsense).}
    To test visual and semantic generalization further from the training distribution, we evaluate the same DROID-trained checkpoints zero-shot on MolmoSpaces~\citep{kim2026molmospaces,deshpande2026molmobot}, which has 9 manipulation tasks in procedurally generated house scenes.
    We also evaluate on MolmoSpaces-CommonSense~\citep{guru2026molmospacescs}, which has 7 commonsense reasoning splits, including occluded and covered targets.
    We do not evaluate its eighth split, Pick with Affordance, because its grasp annotations are not public.
\end{itemize}

\begin{figure}[t]
    \centering
    \begin{tikzpicture}[
      rimg/.style={inner sep=0pt,anchor=north west},
      rcap/.style={font=\fontsize{8}{9.5}\selectfont,text=vamInk,anchor=north,align=center,text width=\rcw,inner xsep=0pt}]
    \pgfmathsetlengthmacro{\rgap}{0.18cm}
    \pgfmathsetlengthmacro{\rcw}{(0.99\linewidth-3*\rgap)/4}
    \pgfmathsetlengthmacro{\rch}{0.5*\rcw}%
    \pgfmathsetlengthmacro{\rcg}{0.08cm}
    \pgfmathsetlengthmacro{\rrg}{0.08cm+2*0.335cm+0.25cm}%
    \pgfmathsetlengthmacro{\rx}{0*(\rcw+\rgap)}
    \pgfmathsetlengthmacro{\ry}{-0*(\rch+\rrg)}
    \node[rimg] at (\rx,\ry) {\includegraphics[width=\rcw,height=\rch]{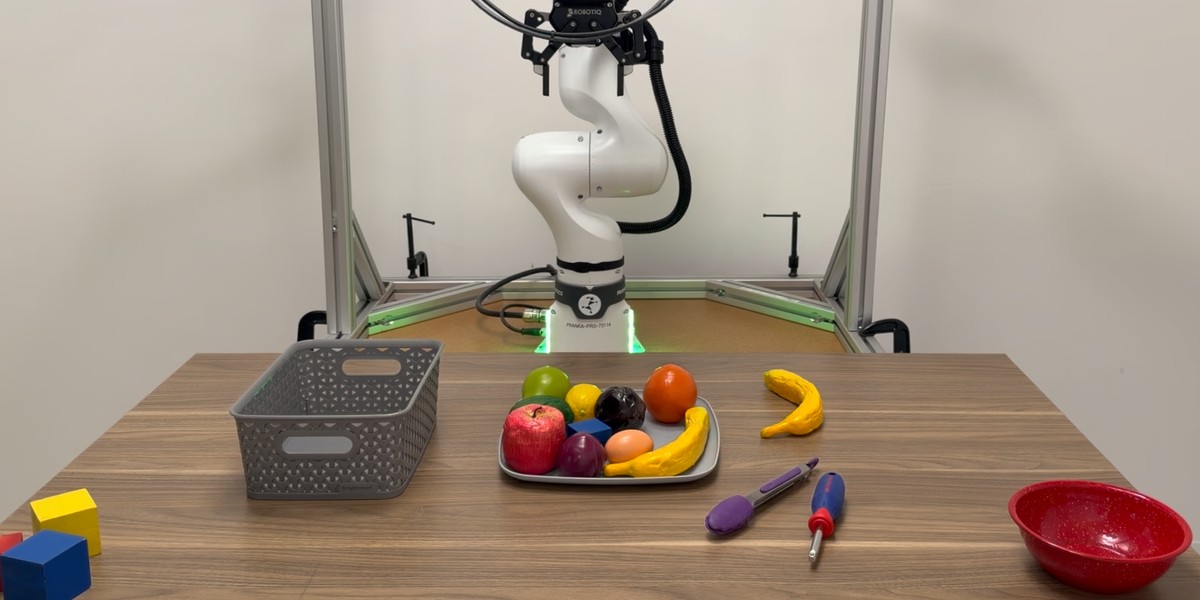}};
    \node[rcap] at ({\rx+0.5*\rcw},{\ry-\rch-\rcg}) {``Put the lemon in the basket''};
    \pgfmathsetlengthmacro{\rx}{1*(\rcw+\rgap)}
    \pgfmathsetlengthmacro{\ry}{-0*(\rch+\rrg)}
    \node[rimg] at (\rx,\ry) {\includegraphics[width=\rcw,height=\rch]{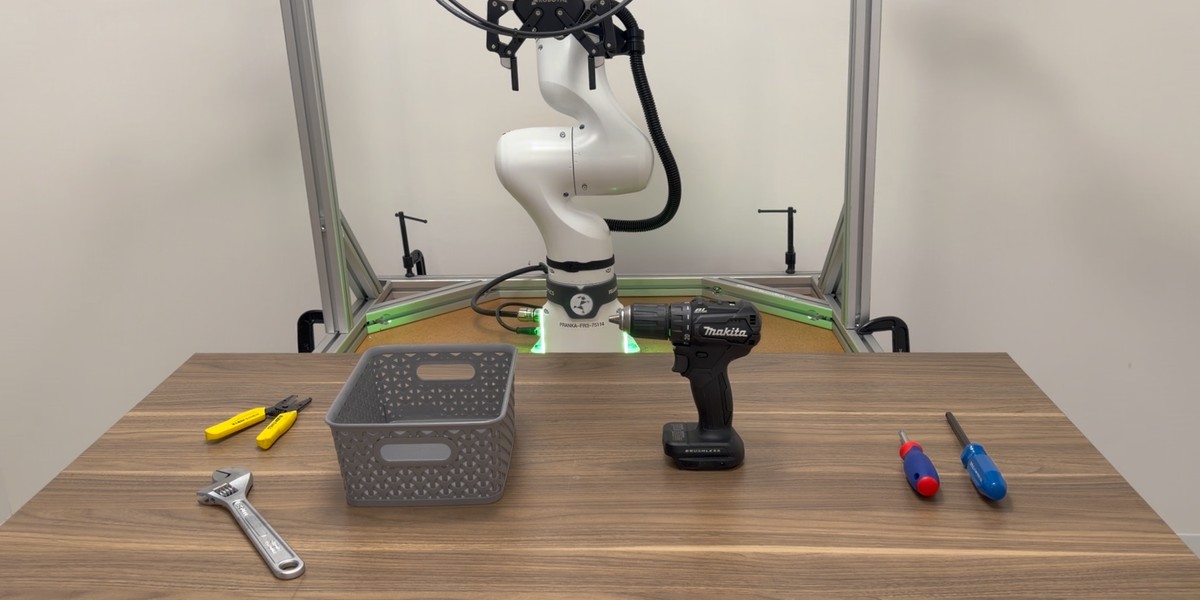}};
    \node[rcap] at ({\rx+0.5*\rcw},{\ry-\rch-\rcg}) {``Put the black drill in the bin''};
    \pgfmathsetlengthmacro{\rx}{2*(\rcw+\rgap)}
    \pgfmathsetlengthmacro{\ry}{-0*(\rch+\rrg)}
    \node[rimg] at (\rx,\ry) {\includegraphics[width=\rcw,height=\rch]{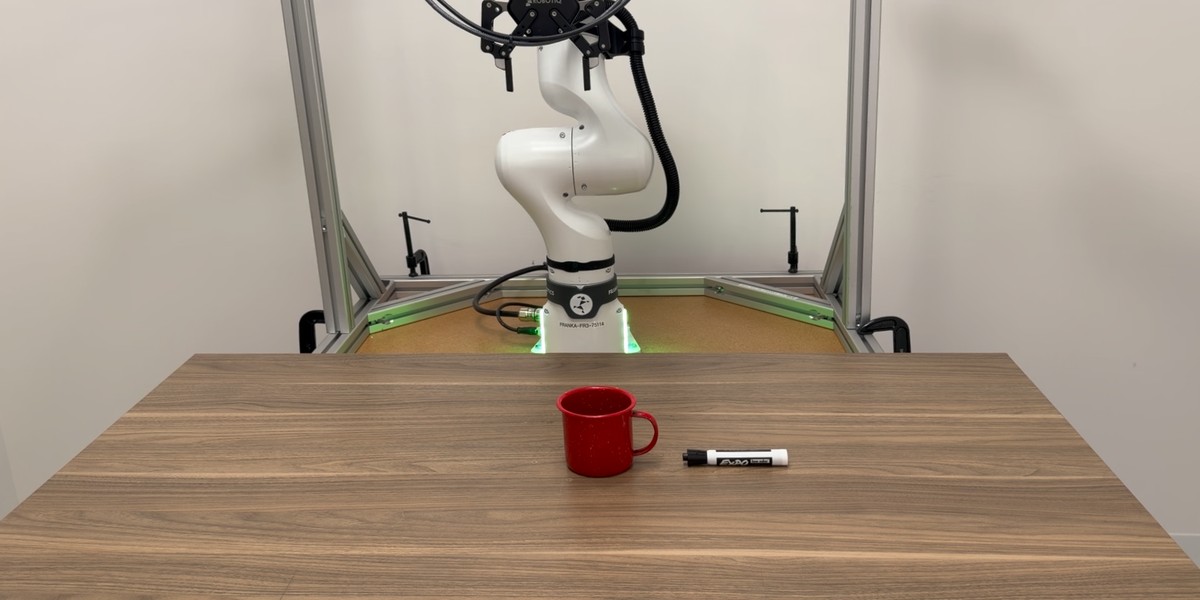}};
    \node[rcap] at ({\rx+0.5*\rcw},{\ry-\rch-\rcg}) {``Put the marker in the cup''};
    \pgfmathsetlengthmacro{\rx}{3*(\rcw+\rgap)}
    \pgfmathsetlengthmacro{\ry}{-0*(\rch+\rrg)}
    \node[rimg] at (\rx,\ry) {\includegraphics[width=\rcw,height=\rch]{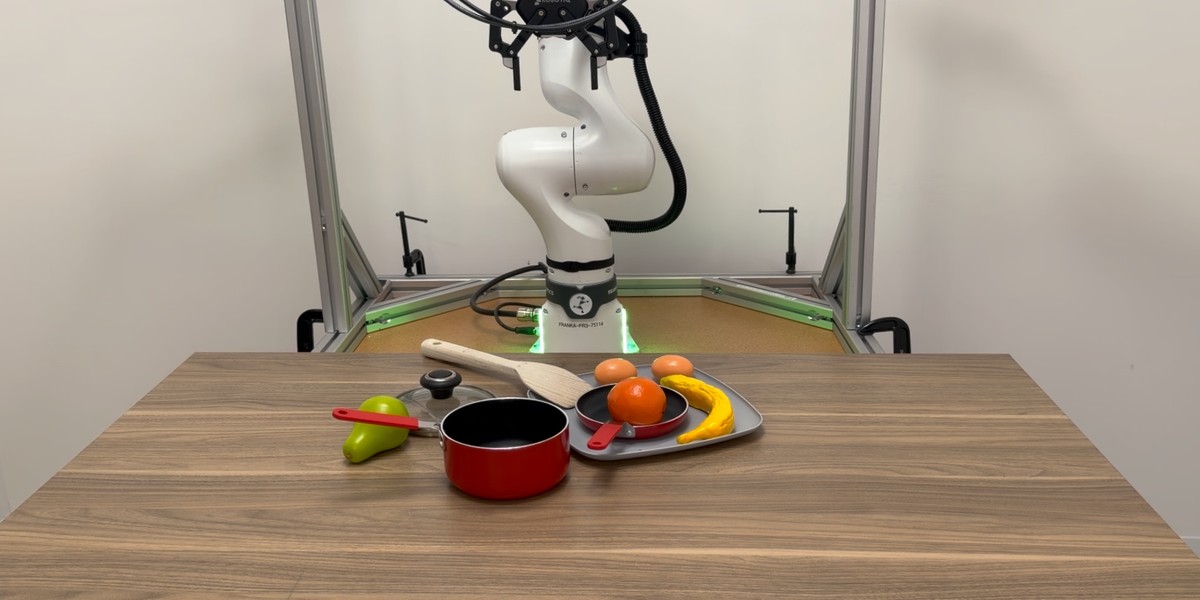}};
    \node[rcap] at ({\rx+0.5*\rcw},{\ry-\rch-\rcg}) {``Put the orange in the pot, then close the lid on the pot''};
    \pgfmathsetlengthmacro{\rx}{0*(\rcw+\rgap)}
    \pgfmathsetlengthmacro{\ry}{-1*(\rch+\rrg)}
    \node[rimg] at (\rx,\ry) {\includegraphics[width=\rcw,height=\rch]{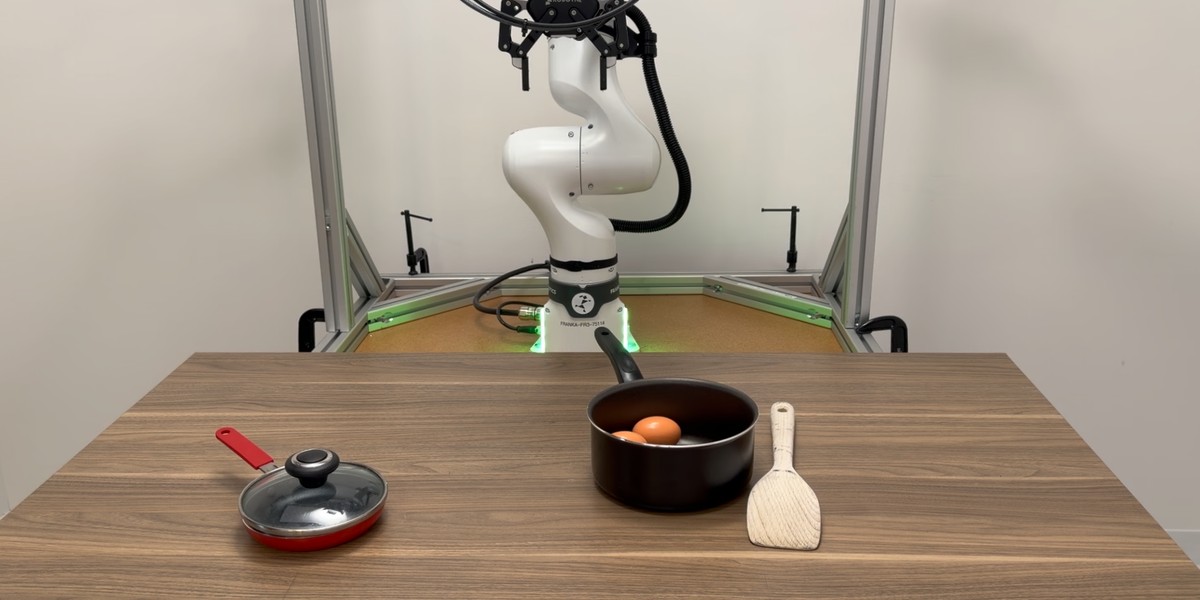}};
    \node[rcap] at ({\rx+0.5*\rcw},{\ry-\rch-\rcg}) {``Pick up the spatula and stir the black pot''};
    \pgfmathsetlengthmacro{\rx}{1*(\rcw+\rgap)}
    \pgfmathsetlengthmacro{\ry}{-1*(\rch+\rrg)}
    \node[rimg] at (\rx,\ry) {\includegraphics[width=\rcw,height=\rch]{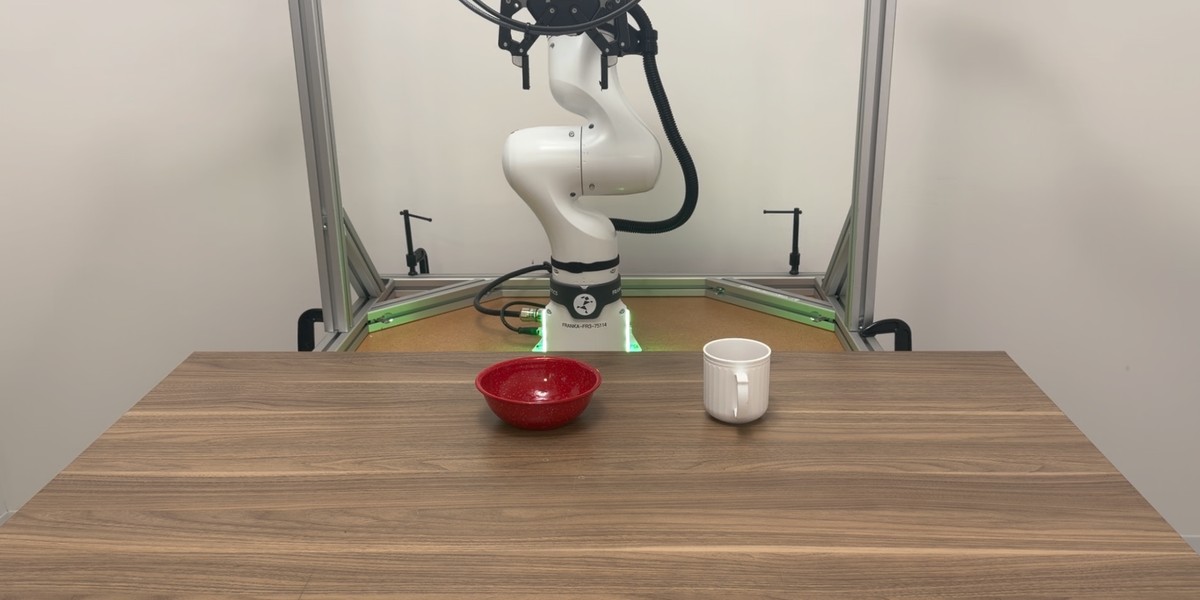}};
    \node[rcap] at ({\rx+0.5*\rcw},{\ry-\rch-\rcg}) {``Pour the beans from the cup into the bowl''};
    \pgfmathsetlengthmacro{\rx}{2*(\rcw+\rgap)}
    \pgfmathsetlengthmacro{\ry}{-1*(\rch+\rrg)}
    \node[rimg] at (\rx,\ry) {\includegraphics[width=\rcw,height=\rch]{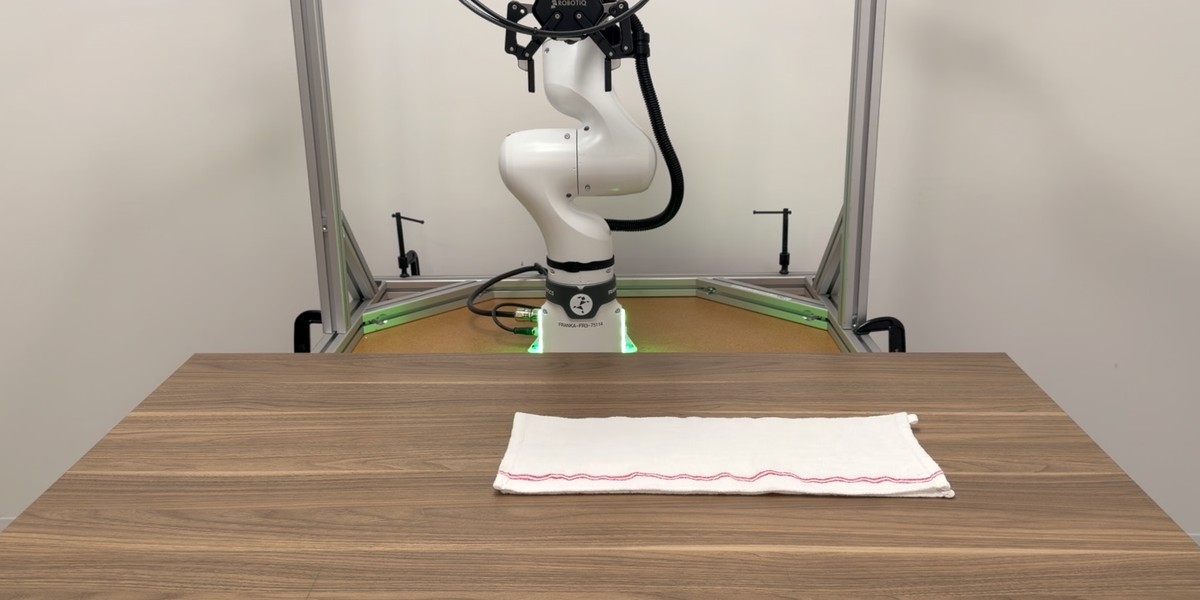}};
    \node[rcap] at ({\rx+0.5*\rcw},{\ry-\rch-\rcg}) {``Fold the towel in half''};
    \pgfmathsetlengthmacro{\rx}{3*(\rcw+\rgap)}
    \pgfmathsetlengthmacro{\ry}{-1*(\rch+\rrg)}
    \node[rimg] at (\rx,\ry) {\includegraphics[width=\rcw,height=\rch]{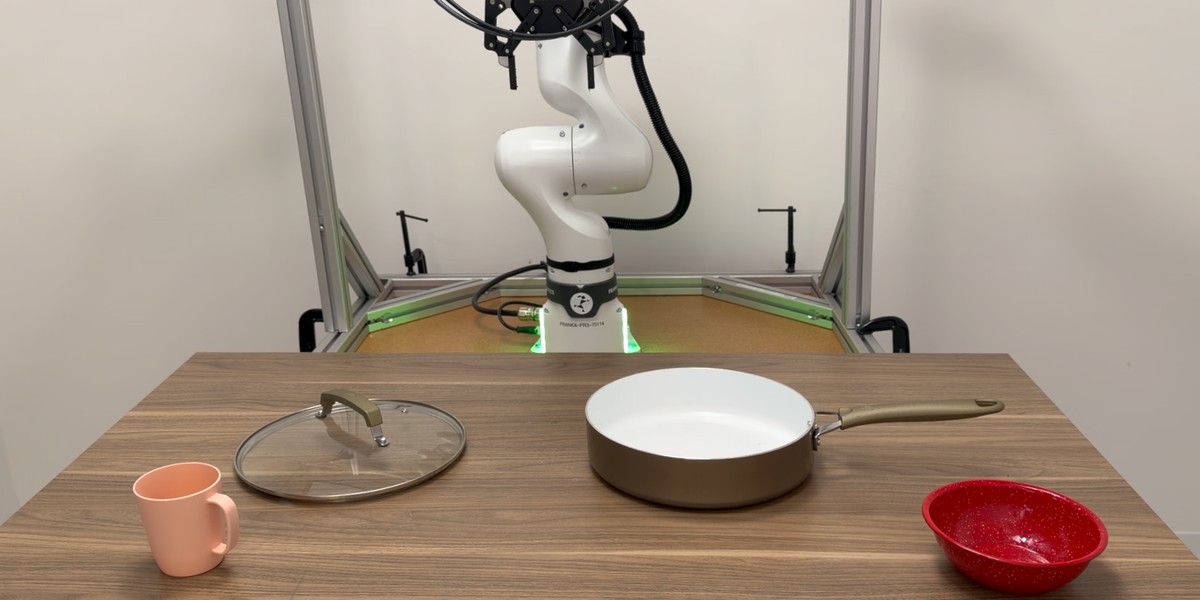}};
    \node[rcap] at ({\rx+0.5*\rcw},{\ry-\rch-\rcg}) {``Put the lid on the pan''};
    \end{tikzpicture}
    \caption{
        \textbf{Zero-shot evaluation on eight real-robot tasks.}
        Each panel shows a representative initial condition and the language instruction provided to the policy.
        The tasks test manipulation in clutter, generalization to an unseen object (the black drill), precise placement, multi-step manipulation, tool use, pouring, and deformable-object manipulation.
        We evaluate all policies on a Franka arm in the DROID configuration~\citep{khazatsky2024droid}, with two static external cameras and a wrist camera, without fine-tuning on data from this setup.
        For each task, all policies are evaluated on the same 20 initial conditions with varying object poses.
    }
    \label{fig:real_setup}
\end{figure}

\subsection{Real World Experiments}
\label{sec:real_setup}

We additionally evaluate three of our DROID-trained \glspl{wam} zero-shot on a real Franka robot in the DROID configuration~\citep{khazatsky2024droid}, which has two static external cameras and one wrist camera (Figure~\ref{fig:real_setup}).
No policy is fine-tuned on data from this setup.
We compare our models against the public DROID fine-tuned checkpoints of $\pi_{0.5}$~\citep{pi2025pi05}, DreamZero~\citep{ye2026dreamzero}, and Cosmos~3-Nano~\citep{nvidia2026cosmos3}.

We evaluate each policy on eight tasks with 20 trials per task (Appendix Table~\ref{tab:rw_tasks}).
Each task is specified by a language instruction and a success criterion, and a trial counts as a failure if the criterion is not met within the time limit of 60\,s or 120\,s.
We also report a progress score, which is the fraction of the three or four progress stages of a task that the policy completes.
For each task, we define 20 initial conditions that vary the pose of the objects in the scene, with small changes to the relative object positions between trials.
Every policy is evaluated on the same initial conditions.
To avoid ordering bias, we randomize the order of the policies within each initial condition and fix it before the experiment.

All models are served from one NVIDIA GB300 GPU.
Our \glspl{wam} use four denoising steps.
The model with observation history executes 15 actions per chunk before it replans, and the models without history execute 24.
The baselines are served with their released serving configurations.
All policies are executed synchronously, so the robot waits for each action chunk before it continues.

\subsection{Training and Evaluation Protocol}
\label{sec:eval_protocol}
\label{sec:training_details}

All our \glspl{wam} use AdamW with a learning rate of $10^{-4}$ for the backbone and the action modules, a 2{,}000-step linear warm-up, weight decay $0.01$, gradient clipping at a global norm of $1.0$, and bfloat16 mixed precision.
We train every configuration with three seeds on DROID and LIBERO and with two seeds on RoboDojo.
Unless a table or figure states otherwise, we report DROID-trained models at the fixed 60k checkpoint, RoboDojo models at 20k, and LIBERO models at 5k, as the mean over seeds (three for the world-modeling ablation of Section~\ref{sec:world_modeling}).
On DROID, models without history execute 24 actions per chunk and models with history execute 15.
Table~\ref{tab:hparams_shared} in the appendix lists all remaining settings.

During training, we keep an \gls{ema} of the weights with decay $0.999$, and all main results in this paper use the \gls{ema} weights.
We chose this after a preliminary comparison: across 96 checkpoints for which we evaluated both the \gls{ema} and the raw training weights, the \gls{ema} weights score higher in 92 cases (Appendix~\ref{app:ema_raw}).
Each evaluation runs the number of episodes listed in Table~\ref{tab:train_eval}.
This corresponds to 50 episodes per task on LIBERO and RoboDojo (split into 25 standard and 25 randomized episodes on RoboDojo's 12 Generalization tasks), 10 episodes per task on RoboLab-120, and 20 on the RoboLab-40 subset.
All other benchmarks define a fixed evaluation set, which we follow.

We report the success rate under each benchmark's own success criterion as the mean and standard deviation across seeds.
Depending on the experiment, we report either a fixed training step or the best of the evaluated checkpoints; each figure and table states which.
All \glspl{wam} use 2 denoising steps on the LIBERO benchmarks and 4 denoising steps on RoboDojo and on the DROID-trained benchmarks (RoboLab and MolmoSpaces).
The number of executed actions per chunk is listed in Table~\ref{tab:hparams_shared}.
Numbers for external baselines are taken from the papers that we cite next to each baseline in the result tables, unless we state that we evaluated the model ourselves.

\section{What Matters in World Action Modeling}
\label{sec:experiments}

Starting from the shared reference configuration and evaluation protocol of Section~\ref{sec:setup}, we vary one \gls{wam} design axis at a time under matched data and optimization budgets, and track task success, training cost, and inference speed.
The study progresses from the core world-modeling premise to cross-modal architecture, visual tokenization, and temporal sequence design:
\begin{itemize}[leftmargin=*, itemsep=1pt, topsep=3pt]
    \item \textbf{Role of world modeling} (Section~\ref{sec:world_modeling}): pretrained video weights, the joint video loss, and future-frame conditioning.
    \item \textbf{Video--action coupling} (Section~\ref{sec:architectures}): six architectures for integrating actions into the video backbone.
    \item \textbf{\gls{vlm} conditioning} (Section~\ref{sec:vlm_prior}): whether a frozen \gls{vlm} improves generalization over a video backbone alone.
    \item \textbf{Backbone scale vs.\ \gls{vae} compression} (Section~\ref{sec:vae_backbone}): \gls{dit} size versus spatial token count.
    \item \textbf{Visual representation target} (Section~\ref{sec:visual_rep}): pixel-\gls{vae} latents versus semantic features and point tracks, trained from scratch.
    \item \textbf{Sequence design} (Section~\ref{sec:sequence_design}): sparse observation history, future horizon, and temporal stride.
\end{itemize}
Section~\ref{sec:recipe} then combines our findings along all six axes into a single \gls{wam} recipe.

\subsection{Role of World Modeling}
\label{sec:world_modeling}

\glspl{wam} introduce three main changes to how generalist policies are built.
First, they initialize from pretrained generative video backbones, which shifts pretraining from static semantic understanding toward visual dynamics and future prediction.
Second, they train jointly on video and action prediction rather than supervising actions alone, so the video objective shapes the shared representations of the policy.
Third, they can condition action generation on predicted future frames and cast control as an inverse dynamics problem guided by the video model.
In standard \glspl{wam}, these three components, \textbf{pretrained video weights, the joint video loss, and future-frame conditioning}, are bundled together, so it remains unclear how much each of them contributes to performance and how this contribution changes with the data regime.

\paragraph{Experimental design.}
We isolate the three components with five models that share the same data, training budget, and architecture.
All five use a Wan~2.1 (1.3B) \gls{dit} with a separate action \gls{dit} that cross-attends to intermediate video features (the \textsc{Intermediate} design of Section~\ref{sec:architectures}), and all are conditioned on frozen features of the embodied \gls{vlm} RynnBrain~1.1 (2B)~\citep{li2026rynnbrain11} (Section~\ref{sec:vlm_prior}).
This \gls{wam} architecture has a one-way read from the video stream to the action head, so each component can be removed without changing the rest of the model.
\begin{itemize}[leftmargin=*, itemsep=1pt, topsep=3pt]
    \item \textbf{Full \gls{wam}} keeps all three components: pretrained Wan weights, the joint video and action loss, and an action head that reads the predicted future frames.
    \item \textbf{No video pretraining} starts from random Wan weights instead of pretrained ones and keeps the joint loss and future-conditioned action head.
    \item \textbf{No future conditioning} keeps the pretrained weights and the joint loss, but its action head reads a second backbone pass over the context frames only during both training and inference. The video stream and its loss stay unchanged. This setup resembles Fast-\gls{wam}~\citep{yuan2026fastwam}.\footnote{We also validated the corresponding findings with the original Fast-\gls{wam} mechanism. We report the variant above because, in our architecture, it changes only which frames the action head reads and therefore yields the more controlled comparison.}
    \item \textbf{No video loss} keeps the pretrained weights, drops the video loss, and feeds only the context frames to the action head.
    \item \textbf{Action only} drops both video pretraining and the video loss and trains the model from scratch.
\end{itemize}
All five models follow the shared training and evaluation protocol of Section~\ref{sec:setup}, except that we extend LIBERO training to 20k steps so that randomly initialized models can converge, and evaluate the final checkpoint.
The three data sources span $1.7\text{k}$ to $57.8\text{k}$ demonstrations, but they also differ in embodiment, task difficulty, and test-time shift, so we read the cross-regime trend as descriptive rather than as a controlled scaling law.

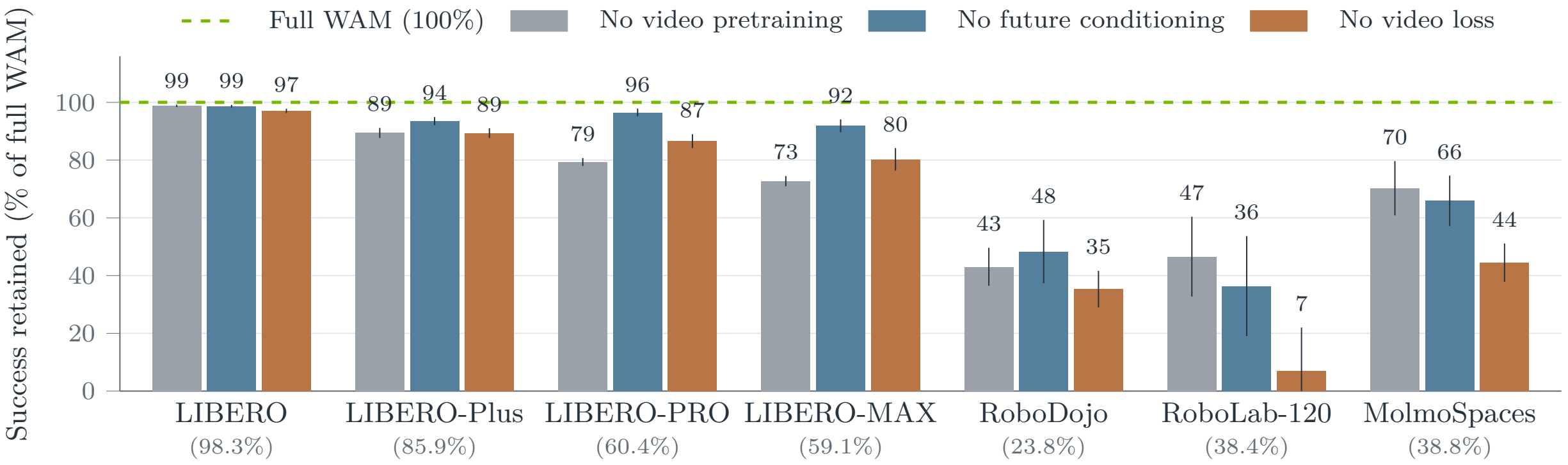
\begin{figure}[t]
    \centering
    \scalebox{0.93}{\begin{tikzpicture}
\newcommand{\fullLibero}{98.3}%
\newcommand{\fullLiberoPlus}{85.9}%
\newcommand{\fullLiberoPro}{60.4}%
\newcommand{\fullLiberoMax}{59.1}%
\newcommand{\fullRoboDojo}{23.8}%
\newcommand{\fullRoboLab}{38.4}%
\newcommand{\fullMolmo}{38.8}%

\newcommand{\wmRetBar}[6]{%
  \pgfmathsetmacro{\wmR}{(1 - (#3)/(#2))*100}%
  \pgfmathsetmacro{\wmRlo}{max(0,(1 - (#5)/(#2))*100)}%
  \pgfmathsetmacro{\wmRhi}{min(100,(1 - (#4)/(#2))*100)}%
  \pgfmathsetmacro{\wmLbl}{max(\wmR,\wmRhi)+2.0}%
  \pgfmathsetmacro{\wmXa}{(#1)-0.12}%
  \pgfmathsetmacro{\wmXb}{(#1)+0.12}%
  \pgfmathsetmacro{\wmStr}{int(round(\wmR))}%
  \edef\wmCmd{%
    \noexpand\fill[#6] (axis cs:\wmXa,0) rectangle (axis cs:\wmXb,\wmR);%
    \noexpand\draw[vamInk,line width=.4pt] (axis cs:#1,\wmRlo) -- (axis cs:#1,\wmRhi);%
    \noexpand\node[font=\noexpand\fontsize{7}{8}\noexpand\selectfont,text=vamInk,anchor=south] at (axis cs:#1,\wmLbl) {\wmStr};%
  }\wmCmd%
}

\begin{axis}[vam conv, width=17.6cm, height=5.3cm, clip=false, xmin=0.45, xmax=7.55,
  ymin=0, ymax=116, ytick={0,20,40,60,80,100},
  xtick={1,...,7},
  xticklabels={%
    {LIBERO\\[-1pt]{\scriptsize\color{vamMuted}(\fullLibero\%)}},%
    {LIBERO-Plus\\[-1pt]{\scriptsize\color{vamMuted}(\fullLiberoPlus\%)}},%
    {LIBERO-PRO\\[-1pt]{\scriptsize\color{vamMuted}(\fullLiberoPro\%)}},%
    {LIBERO-MAX\\[-1pt]{\scriptsize\color{vamMuted}(\fullLiberoMax\%)}},%
    {RoboDojo\\[-1pt]{\scriptsize\color{vamMuted}(\fullRoboDojo\%)}},%
    {RoboLab-120\\[-1pt]{\scriptsize\color{vamMuted}(\fullRoboLab\%)}},%
    {MolmoSpaces\\[-1pt]{\scriptsize\color{vamMuted}(\fullMolmo\%)}}%
  },
  xticklabel style={font=\small,text=vamInk,align=center}, major x tick style={draw=none},
  ylabel={Success retained (\% of full WAM)}, ymajorgrids, xmajorgrids=false,
  legend columns=4, legend style={at={(0.5,1.03)},anchor=south,font=\footnotesize,column sep=8pt}]
\addlegendimage{line legend,vamOurs,dashed,line width=1.0pt}\addlegendentry{Full WAM (100\%)}
\addlegendimage{area legend,fill=vamBaseline,draw=vamBaseline}\addlegendentry{No video pretraining}
\addlegendimage{area legend,fill=vamVideoEdge,draw=vamVideoEdge}\addlegendentry{No future conditioning}
\addlegendimage{area legend,fill=vamTrain,draw=vamTrain}\addlegendentry{No video loss}

\draw[vamOurs,dashed,line width=1.0pt] (axis cs:0.45,100) -- (axis cs:7.55,100);

\wmRetBar{0.73}{\fullLibero}{1.20}{0.79}{1.61}{vamBaseline}
\wmRetBar{1.00}{\fullLibero}{1.33}{0.86}{1.80}{vamVideoEdge}
\wmRetBar{1.27}{\fullLibero}{2.92}{2.19}{3.64}{vamTrain}
\wmRetBar{1.73}{\fullLiberoPlus}{9.10}{7.60}{10.59}{vamBaseline}
\wmRetBar{2.00}{\fullLiberoPlus}{5.58}{4.37}{6.79}{vamVideoEdge}
\wmRetBar{2.27}{\fullLiberoPlus}{9.16}{7.71}{10.62}{vamTrain}
\wmRetBar{2.73}{\fullLiberoPro}{12.49}{11.65}{13.33}{vamBaseline}
\wmRetBar{3.00}{\fullLiberoPro}{2.12}{1.31}{2.93}{vamVideoEdge}
\wmRetBar{3.27}{\fullLiberoPro}{8.12}{6.67}{9.57}{vamTrain}
\wmRetBar{3.73}{\fullLiberoMax}{16.13}{15.08}{17.18}{vamBaseline}
\wmRetBar{4.00}{\fullLiberoMax}{4.81}{3.49}{6.13}{vamVideoEdge}
\wmRetBar{4.27}{\fullLiberoMax}{11.67}{9.36}{13.97}{vamTrain}
\wmRetBar{4.73}{\fullRoboDojo}{13.56}{11.99}{15.12}{vamBaseline}
\wmRetBar{5.00}{\fullRoboDojo}{12.30}{9.69}{14.91}{vamVideoEdge}
\wmRetBar{5.27}{\fullRoboDojo}{15.40}{13.89}{16.91}{vamTrain}
\wmRetBar{5.73}{\fullRoboLab}{20.53}{15.21}{25.84}{vamBaseline}
\wmRetBar{6.00}{\fullRoboLab}{24.44}{17.79}{31.10}{vamVideoEdge}
\wmRetBar{6.27}{\fullRoboLab}{35.75}{29.95}{41.55}{vamTrain}
\wmRetBar{6.73}{\fullMolmo}{11.54}{7.90}{15.19}{vamBaseline}
\wmRetBar{7.00}{\fullMolmo}{13.23}{9.84}{16.62}{vamVideoEdge}
\wmRetBar{7.27}{\fullMolmo}{21.55}{18.97}{24.12}{vamTrain}
\end{axis}
\end{tikzpicture}%
}%
    \caption{\textbf{Video pretraining matters most under the visual perturbations of LIBERO, whereas the video loss matters most on RoboDojo and DROID.}
    Each bar shows the success of a model with one component removed, as a percentage of full-\gls{wam} success ($100\%$), so lower bars indicate a larger drop; absolute full-\gls{wam} success is given in parentheses.
    Removing the video loss also removes future conditioning, since no predicted future is left to condition on.
    LIBERO policies are evaluated in domain and on three perturbed variants, and RoboDojo policies in domain, both after 20k steps; DROID policies are evaluated zero-shot on RoboLab-120 and MolmoSpaces after 60k steps.
    Error bars show 95\% Welch CIs over three seeds, normalized by full-\gls{wam} success.}
    \label{fig:wm_effects}
\end{figure}

Figure~\ref{fig:wm_effects} shows the success that each ablated model retains relative to the full \gls{wam}, so a lower bar means that the removed component matters more.
No video pretraining and No future conditioning each remove a single component.
No video loss also removes future conditioning, because without the video loss there is no predicted future to read, so its bar shows the combined effect of both.

\paragraph{All three components help, and saturated benchmarks hide their effect.}
Removing any of the three components lowers success on all seven suites, and every 95\% CI excludes zero (Figure~\ref{fig:wm_effects}; full numbers in Appendix Figure~\ref{fig:wm_sr}).
Standard LIBERO masks the difference: a pretrained backbone trained only on actions (\textbf{No video loss}) still retains $97\%$ of full-\gls{wam} success ($95.4\%$ vs.\ $98.3\%$).
This share drops with perturbation strength to $80\%$ on LIBERO-MAX.
It drops much further on RoboDojo ($35\%$) and RoboLab-120 ($7\%$, or $2.6\%$ vs.\ $38.4\%$).
On MolmoSpaces, dropping the video loss lowers this share to $44\%$ without a collapse, but the ranking matches RoboLab-120: removing video pretraining costs the least of the three components, and dropping the video loss costs the most.

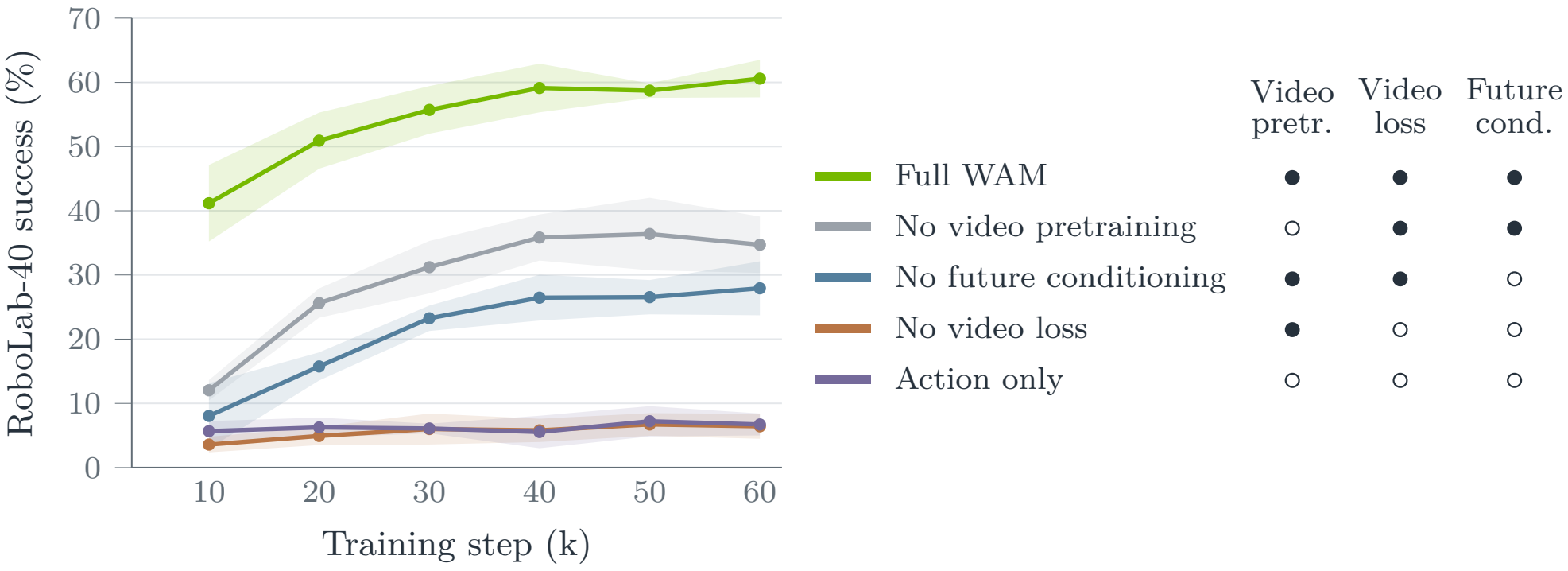
\begin{figure}[t]
    \centering
    \scalebox{0.93}{\begin{tikzpicture}
\begin{axis}[vam conv, width=7.4cm, height=5.6cm, clip=false, xmin=3, xmax=62, xtick={10,20,...,60},
  xlabel={Training step (k)}, ylabel={RoboLab-40 success (\%)}, ymin=0, ymax=70, ytick={0,10,...,70},
  ymajorgrids, xmajorgrids=false]
\addplot[name path=uA0,draw=none,forget plot] coordinates {(10,47.13) (20,55.29) (30,59.42) (40,62.91) (50,59.84) (60,63.50)};
\addplot[name path=lA0,draw=none,forget plot] coordinates {(10,35.21) (20,46.55) (30,52.00) (40,55.33) (50,57.58) (60,57.66)};
\addplot[vamOurs,fill opacity=.14,draw=none,forget plot] fill between[of=uA0 and lA0];
\addplot[vamOurs,line width=1.1pt,mark=*,mark size=1.0pt] coordinates {(10,41.17) (20,50.92) (30,55.71) (40,59.12) (50,58.71) (60,60.58)};
\addplot[name path=uA1,draw=none,forget plot] coordinates {(10,13.63) (20,27.90) (30,35.29) (40,39.42) (50,42.03) (60,39.10)};
\addplot[name path=lA1,draw=none,forget plot] coordinates {(10,10.45) (20,23.34) (30,27.13) (40,32.24) (50,30.73) (60,30.32)};
\addplot[vamBaseline,fill opacity=.14,draw=none,forget plot] fill between[of=uA1 and lA1];
\addplot[vamBaseline,line width=1.1pt,mark=*,mark size=1.0pt] coordinates {(10,12.04) (20,25.62) (30,31.21) (40,35.83) (50,36.38) (60,34.71)};
\addplot[name path=uE5,draw=none,forget plot] coordinates {(10,13.14) (20,17.94) (30,25.23) (40,30.02) (50,29.21) (60,32.12)};
\addplot[name path=lE5,draw=none,forget plot] coordinates {(10,2.94) (20,13.56) (30,21.27) (40,22.90) (50,23.87) (60,23.72)};
\addplot[vamVideoEdge,fill opacity=.14,draw=none,forget plot] fill between[of=uE5 and lE5];
\addplot[vamVideoEdge,line width=1.1pt,mark=*,mark size=1.0pt] coordinates {(10,8.04) (20,15.75) (30,23.25) (40,26.46) (50,26.54) (60,27.92)};
\addplot[name path=uE5vw0,draw=none,forget plot] coordinates {(10,4.79) (20,6.33) (30,8.41) (40,7.60) (50,8.47) (60,8.36)};
\addplot[name path=lE5vw0,draw=none,forget plot] coordinates {(10,2.37) (20,3.51) (30,3.59) (40,3.98) (50,4.95) (60,4.48)};
\addplot[vamTrain,fill opacity=.14,draw=none,forget plot] fill between[of=uE5vw0 and lE5vw0];
\addplot[vamTrain,line width=1.1pt,mark=*,mark size=1.0pt] coordinates {(10,3.58) (20,4.92) (30,6.00) (40,5.79) (50,6.71) (60,6.42)};
\addplot[name path=uA2,draw=none,forget plot] coordinates {(10,7.23) (20,7.79) (30,6.83) (40,8.07) (50,9.57) (60,8.42)};
\addplot[name path=lA2,draw=none,forget plot] coordinates {(10,4.11) (20,4.71) (30,5.33) (40,3.01) (50,4.85) (60,5.00)};
\addplot[vamFrozen,fill opacity=.14,draw=none,forget plot] fill between[of=uA2 and lA2];
\addplot[vamFrozen,line width=1.1pt,mark=*,mark size=1.0pt] coordinates {(10,5.67) (20,6.25) (30,6.08) (40,5.54) (50,7.21) (60,6.71)};
\node[anchor=west,font=\footnotesize,text=vamInk,inner sep=0pt] at (rel axis cs:1.05,0.5) {%
\setlength{\tabcolsep}{3pt}\renewcommand{\arraystretch}{1.2}%
\begin{tabular}{@{}c l c c c@{}}
   &  & \shortstack{Video\\pretr.} & \shortstack{Video\\loss} & \shortstack{Future\\cond.} \\[2pt]
  \textcolor{vamOurs}{\rule[0.35ex]{5mm}{2.4pt}} & Full WAM & \tikz[baseline=-0.6ex]\fill[vamInk] (0,0) circle (1.9pt); & \tikz[baseline=-0.6ex]\fill[vamInk] (0,0) circle (1.9pt); & \tikz[baseline=-0.6ex]\fill[vamInk] (0,0) circle (1.9pt); \\[1.5pt]
  \textcolor{vamBaseline}{\rule[0.35ex]{5mm}{2.4pt}} & No video pretraining & \tikz[baseline=-0.6ex]\draw[vamInk,line width=.45pt] (0,0) circle (1.7pt); & \tikz[baseline=-0.6ex]\fill[vamInk] (0,0) circle (1.9pt); & \tikz[baseline=-0.6ex]\fill[vamInk] (0,0) circle (1.9pt); \\[1.5pt]
  \textcolor{vamVideoEdge}{\rule[0.35ex]{5mm}{2.4pt}} & No future conditioning & \tikz[baseline=-0.6ex]\fill[vamInk] (0,0) circle (1.9pt); & \tikz[baseline=-0.6ex]\fill[vamInk] (0,0) circle (1.9pt); & \tikz[baseline=-0.6ex]\draw[vamInk,line width=.45pt] (0,0) circle (1.7pt); \\[1.5pt]
  \textcolor{vamTrain}{\rule[0.35ex]{5mm}{2.4pt}} & No video loss & \tikz[baseline=-0.6ex]\fill[vamInk] (0,0) circle (1.9pt); & \tikz[baseline=-0.6ex]\draw[vamInk,line width=.45pt] (0,0) circle (1.7pt); & \tikz[baseline=-0.6ex]\draw[vamInk,line width=.45pt] (0,0) circle (1.7pt); \\[1.5pt]
  \textcolor{vamFrozen}{\rule[0.35ex]{5mm}{2.4pt}} & Action only & \tikz[baseline=-0.6ex]\draw[vamInk,line width=.45pt] (0,0) circle (1.7pt); & \tikz[baseline=-0.6ex]\draw[vamInk,line width=.45pt] (0,0) circle (1.7pt); & \tikz[baseline=-0.6ex]\draw[vamInk,line width=.45pt] (0,0) circle (1.7pt); \\[1.5pt]
\end{tabular}
};
\end{axis}
\end{tikzpicture}%
}%
    \caption{\textbf{Only models that keep the video loss improve as training on DROID continues.} Both models trained without the video loss stay below $8\%$ success at every checkpoint, whereas the full \gls{wam} keeps improving to $60.6\%$ and the model without video pretraining plateaus near $35\%$. RoboLab-40 success over 60k steps of training on DROID, evaluated every 10k steps; lines show the mean over three seeds and bands $\pm 1$ standard deviation.}
    \label{fig:wm_curves}
\end{figure}

\paragraph{Video pretraining.}
Video pretraining (Wan~2.1 initialization) is the most important component under the strong visual perturbations of LIBERO-PRO and LIBERO-MAX ($+12.5$ and $+16.1$ points; Figure~\ref{fig:wm_effects}), where random initialization collapses on glare and visual noise ($7.8\%$ vs.\ $77.9\%$).
On DROID, random initialization learns more slowly and plateaus near $35\%$ on RoboLab-40 (Figure~\ref{fig:wm_curves}).
It loses $20.6$ points on RoboLab-120 and $11.5$ points on MolmoSpaces.
Pretraining is not sufficient on its own: without the video loss, pretrained and random initializations tie on RoboLab-120 ($2.6\%$ vs.\ $3.3\%$) and differ by only $3.7$ points on MolmoSpaces, so video pretraining helps mainly when the model keeps predicting video during policy training.

\paragraph{Joint video loss.}
The video loss helps on every benchmark and is necessary to learn on DROID, where both models without it stay below $8\%$ on RoboLab-40 (Figure~\ref{fig:wm_curves}).
No future conditioning and No video loss differ only in the video loss, so the gap between their bars in Figure~\ref{fig:wm_effects} isolates its effect.
Without the video loss, retained success falls from $36\%$ to $7\%$ on RoboLab-120 and from $66\%$ to $44\%$ on MolmoSpaces (absolute success rates in Appendix Figure~\ref{fig:wm_sr}).
The video loss also acts as a regularizer during training, since dropping it lowers the training action loss but raises the held-out action error (Appendix Figure~\ref{fig:wamwhy-offline}).

\paragraph{Future conditioning.}
Reading predicted future frames has a small impact on success on standard LIBERO ($+1.3$ points), matching the findings from Fast-\gls{wam}~\citep{yuan2026fastwam}.
Its effect is much larger on the other benchmarks.
Without future conditioning, models keep only $48\%$ of full-\gls{wam} success on RoboDojo, $36\%$ on RoboLab-120, and $66\%$ on MolmoSpaces (Figure~\ref{fig:wm_effects}), and future conditioning is the largest single component on both DROID benchmarks.
We hypothesize that future conditioning matters little when the training data suffice to fit the evaluation tasks, as on standard LIBERO, where policies trained only on its demonstrations come close to saturation.
RoboDojo is also evaluated mostly in domain, but its demonstrations do not suffice to fit its harder tasks, and the strongest RoboDojo policies rely on mid-training on other robot data~\citep{guo2026vpp2, miao2026internw0} (Appendix Table~\ref{tab:robodojo_leaderboard}).
This trend may change as video models and their intermediate representations improve.
Camera perturbation is the one setting where future conditioning hurts.
Unfamiliar viewpoints degrade the predicted video, so No future conditioning beats the full \gls{wam} on camera shifts across LIBERO-Plus ($+6.6$), LIBERO-PRO ($+18.7$), and LIBERO-MAX ($+3.8$).
Replacing the full \gls{wam}'s predicted future with pure noise at test time gives $26.3 \pm 1.4\%$ on RoboLab-120, between the full \gls{wam} ($38.4\%$) and No future conditioning ($13.9\%$), which splits the $24.4$-point gap into $12.0$ points from test-time video predictions and $12.4$ points from representation shaping during training.

Appendix~\ref{app:wm_controls} reports further initialization, supervision, and conditioning variants on DROID, including two-stage DROID video fine-tuning and a frozen backbone.

\begin{takeaway}{All three \gls{wam} components are essential, but saturated in-distribution benchmarks hide their impact.}
\label{tk:world_modeling}
Without the video loss, a pretrained model retains $97\%$ of full-\gls{wam} success on LIBERO, but only $35\%$ on RoboDojo, $7\%$ on RoboLab-120, and $44\%$ on MolmoSpaces.
On DROID, video pretraining helps only while the video loss stays active, and conditioning on predicted futures yields the largest zero-shot gain.
\end{takeaway}

\subsection{Coupling Video and Actions}
\label{sec:architectures}
\label{sec:coupling}

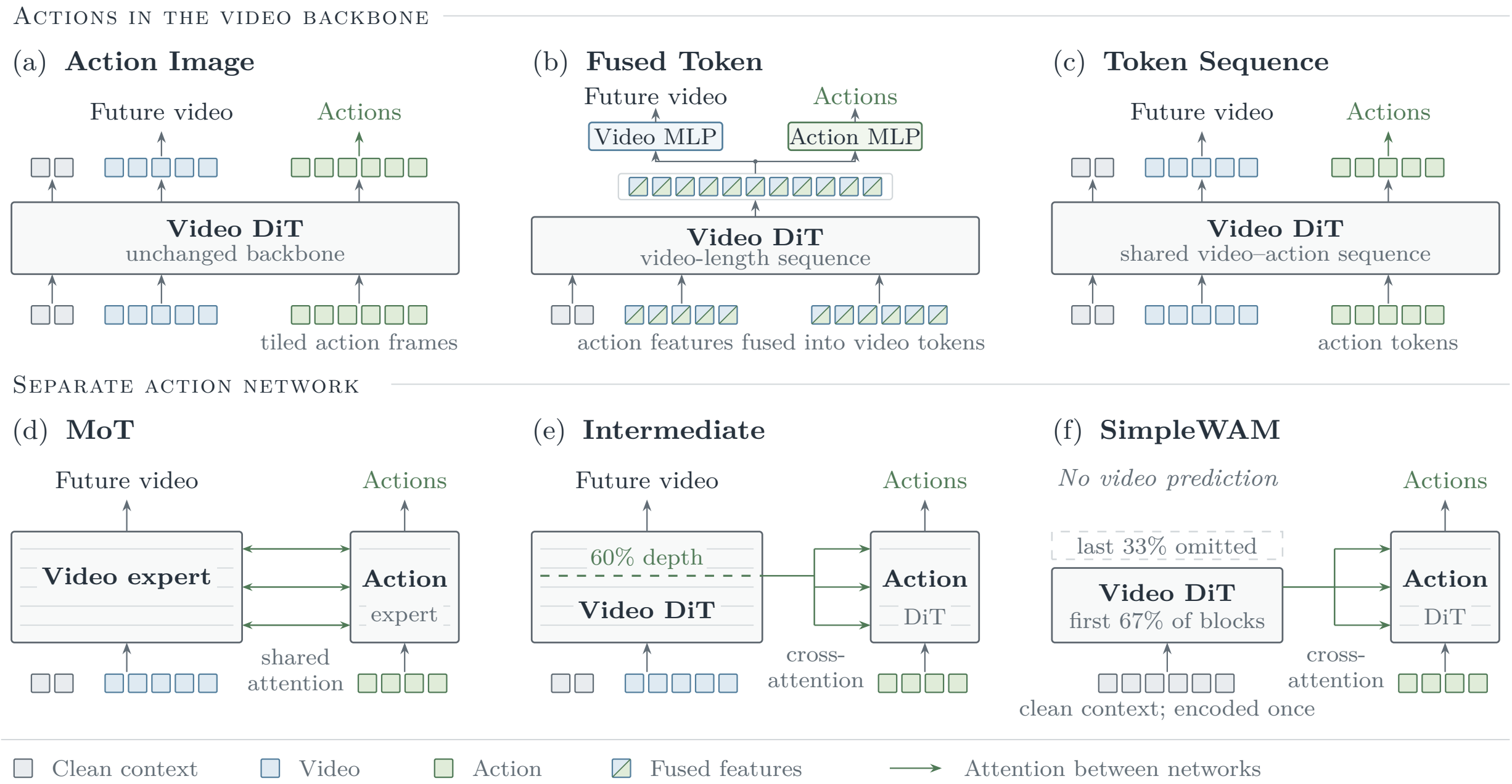
\begin{figure}[t]
    \centering
    \scalebox{0.93}{\providecommand{\VAMReadoutDepth}{60\%}%
\providecommand{\VAMKeptDepth}{67\%}%
\providecommand{\VAMRemovedDepth}{33\%}%
\begingroup%
\tikzset{%
  vam arrow/.style={-{Stealth[length=1.35mm,width=1mm]},draw=vamMuted,line width=.45pt},%
  vam coupling/.style={vam arrow,draw=vamActionEdge},%
  vam block/.style={draw=vamInk!75,fill=vamInk!3,line width=.55pt,rounded corners=1pt},%
  vam small/.style={font=\fontsize{7.5}{8.5}\selectfont,text=vamMuted},%
  vam title/.style={font=\fontsize{9}{11}\selectfont\bfseries,anchor=west},%
  vam token/.style={line width=.45pt,rounded corners=.45pt},%
}%
\newcommand{\vamtokens}[5]{%
  \foreach \i in {1,...,#3}{%
    \pgfmathsetmacro{\xx}{#1+(\i-1)*.27}%
    \draw[vam token,fill=#4,draw=#5] (\xx,#2-.105) rectangle ++(.21,.21);%
  }}%
\newcommand{\vamfused}[3]{%
  \foreach \i in {1,...,#3}{%
    \pgfmathsetmacro{\xx}{#1+(\i-1)*.27}%
    \fill[vamVideoFill] (\xx,#2-.105) rectangle ++(.21,.21);%
    \fill[vamActionFill] (\xx,#2-.105) -- ++(.21,0) -- ++(0,.21) -- cycle;%
    \draw[vam token,draw=vamVideoEdge] (\xx,#2-.105) rectangle ++(.21,.21);%
    \draw[draw=vamActionEdge,line width=.35pt] (\xx,#2-.105) -- ++(.21,.21);%
  }}%
\newcommand{\vamheading}[2]{\node[vam title] at (0,3.55) {\textnormal{(#1)}\enspace #2};}%
\newcommand{\vamtrunk}[1]{%
  \draw[vam block] (.12,1.12) rectangle (5.28,1.95);%
  \node[font=\fontsize{8}{9.5}\selectfont\bfseries] at (2.7,1.65) {Video DiT};%
  \node[vam small] at (2.7,1.34) {#1};}%
\newcommand{\vamoutputs}[2]{%
  \node at (#1,3.00) {Future video};%
  \node[text=vamActionEdge] at (#2,3.00) {Actions};}%
\newcommand{\vamtower}[5]{%
  \draw[vam block] (#1,1.12) rectangle (#2,2.40);%
  \foreach \yy in {1.32,1.54,1.76,1.98,2.20}{%
    \draw[vamRule,line width=.35pt] (#1+.10,\yy) -- (#2-.10,\yy);%
  }%
  \node[fill=vamInk!3,inner sep=1.5pt,font=\fontsize{8}{9.5}\selectfont\bfseries,align=center] at ({(#1+#2)/2},1.86) {#3};%
  \node[vam small,fill=vamInk!3,inner sep=1.5pt] at ({(#1+#2)/2},1.42) {#4};%
  \draw[vam arrow] ({(#1+#2)/2},.78) -- ({(#1+#2)/2},1.12);%
  \draw[vam arrow] ({(#1+#2)/2},2.40) -- ({(#1+#2)/2},2.77);%
  \node[text=#5] at ({(#1+#2)/2},3.00) {\ifdim #1cm>3cm Actions\else Future video\fi};%
}%
\begin{tikzpicture}[x=1cm,y=1cm,font=\fontsize{8}{9.5}\selectfont,text=vamInk]
\path[use as bounding box] (-.05,-4.85) rectangle (17.5,4.25);
\node[anchor=west,font=\fontsize{8}{10}\selectfont\scshape] at (0,4.10)
  {Actions in the video backbone};
\draw[vamRule] (5.10,4.10) -- (17.40,4.10);
\node[anchor=west,font=\fontsize{8}{10}\selectfont\scshape] at (0,-.15)
  {Separate action network};
\draw[vamRule] (4.50,-.15) -- (17.40,-.15);
\begin{scope}
  \vamheading{a}{Action Image}
  \vamtrunk{unchanged backbone}
  \foreach \yy in {.65,2.35}{
    \vamtokens{.35}{\yy}{2}{vamContext}{vamMuted}
    \vamtokens{1.20}{\yy}{5}{vamVideoFill}{vamVideoEdge}
    \vamtokens{3.35}{\yy}{6}{vamActionFill}{vamActionEdge}
  }
  \foreach \xx in {.59,1.85,4.13}{
    \draw[vam arrow] (\xx,.78) -- (\xx,1.12);
    \draw[vam arrow] (\xx,1.95) -- (\xx,2.22);
  }
  \draw[vam arrow] (1.85,2.48) -- (1.85,2.77);
  \draw[vam coupling] (4.13,2.48) -- (4.13,2.77);
  \vamoutputs{1.85}{4.13}
  \node[vam small] at (4.13,.34) {tiled action frames};
\end{scope}
\begin{scope}[shift={(6,0)}]
  \vamheading{b}{Fused Token}
  \draw[vam block] (.12,1.12) rectangle (5.28,1.78);
  \node[font=\fontsize{8}{9.5}\selectfont\bfseries] at (2.7,1.55) {Video DiT};
  \node[vam small] at (2.7,1.29) {video-length sequence};
  \vamtokens{.35}{.65}{2}{vamContext}{vamMuted}
  \vamfused{1.20}{.65}{5}
  \vamfused{3.35}{.65}{6}
  \foreach \xx in {.59,1.85,4.13}{\draw[vam arrow] (\xx,.78) -- (\xx,1.12);}
  \draw[vam arrow] (2.7,1.78) -- (2.7,1.98);
  \draw[draw=vamRule,line width=.45pt,rounded corners=1pt] (1.12,1.98) rectangle (4.28,2.28);
  \vamfused{1.245}{2.13}{11}
  \draw[draw=vamMuted,line width=.45pt] (2.7,2.28) -- (2.7,2.42);
  \fill[vamMuted] (2.7,2.42) circle (.025);
  \draw[vam arrow] (2.7,2.42) -| (1.55,2.55);
  \draw[vam arrow] (2.7,2.42) -| (3.85,2.55);
  \draw[vam block,draw=vamVideoEdge,fill=vamVideoFill!45] (.78,2.55) rectangle (2.32,2.87);
  \draw[vam block,draw=vamActionEdge,fill=vamActionFill!45] (3.08,2.55) rectangle (4.62,2.87);
  \node[font=\fontsize{7.5}{9}\selectfont] at (1.55,2.71) {Video MLP};
  \node[font=\fontsize{7.5}{9}\selectfont] at (3.85,2.71) {Action MLP};
  \draw[vam arrow] (1.55,2.87) -- (1.55,3.04);
  \draw[vam arrow] (3.85,2.87) -- (3.85,3.04);
  \node at (1.55,3.18) {Future video};
  \node[text=vamActionEdge] at (3.85,3.18) {Actions};
  \node[vam small] at (3.00,.34) {action features fused into video tokens};
\end{scope}
\begin{scope}[shift={(12,0)}]
  \vamheading{c}{Token Sequence}
  \vamtrunk{shared video--action sequence}
  \foreach \yy in {.65,2.35}{
    \vamtokens{.35}{\yy}{2}{vamContext}{vamMuted}
    \vamtokens{1.20}{\yy}{5}{vamVideoFill}{vamVideoEdge}
    \vamtokens{3.35}{\yy}{5}{vamActionFill}{vamActionEdge}
  }
  \foreach \xx in {.59,1.85,4.00}{
    \draw[vam arrow] (\xx,.78) -- (\xx,1.12);
    \draw[vam arrow] (\xx,1.95) -- (\xx,2.22);
  }
  \draw[vam arrow] (1.85,2.48) -- (1.85,2.77);
  \draw[vam coupling] (4.00,2.48) -- (4.00,2.77);
  \vamoutputs{1.85}{4.00}
  \node[vam small] at (4.00,.34) {action tokens};
\end{scope}
\begin{scope}[shift={(0,-4.25)}]
  \vamheading{d}{MoT}
  \vamtower{.12}{2.78}{Video expert}{}{vamInk}
  \vamtower{4.03}{5.28}{Action}{expert}{vamActionEdge}
  \vamtokens{.35}{.65}{2}{vamContext}{vamMuted}
  \vamtokens{1.20}{.65}{5}{vamVideoFill}{vamVideoEdge}
  \vamtokens{4.12}{.65}{4}{vamActionFill}{vamActionEdge}
  \foreach \yy in {1.32,1.76,2.20}{
    \draw[{Stealth[length=1.2mm]}-{Stealth[length=1.2mm]},draw=vamActionEdge,line width=.5pt] (2.78,\yy) -- (4.03,\yy);
  }
  \node[vam small,align=center] at (3.40,.81) {shared\\attention};
\end{scope}
\begin{scope}[shift={(6,-4.25)}]
  \vamheading{e}{Intermediate}
  \vamtower{.12}{2.78}{}{}{vamInk}
  \node[fill=vamInk!3,inner sep=1.5pt,font=\fontsize{8}{9.5}\selectfont\bfseries] at (1.45,1.50) {Video DiT};
  \vamtower{4.03}{5.28}{Action}{DiT}{vamActionEdge}
  \vamtokens{.35}{.65}{2}{vamContext}{vamMuted}
  \vamtokens{1.20}{.65}{5}{vamVideoFill}{vamVideoEdge}
  \vamtokens{4.12}{.65}{4}{vamActionFill}{vamActionEdge}
  \draw[draw=vamActionEdge,dashed,line width=.65pt] (.22,1.89) -- (2.78,1.89);
  \node[vam small,text=vamActionEdge,fill=vamInk!3,inner sep=1pt] at (1.45,2.09) {\VAMReadoutDepth\ depth};
  \draw[draw=vamActionEdge,line width=.5pt] (2.78,1.89) -- (3.38,1.89);
  \draw[draw=vamActionEdge,line width=.5pt] (3.38,2.20) -- (3.38,1.32);
  \foreach \yy in {1.32,1.76,2.20}{\draw[vam coupling] (3.38,\yy) -- (4.03,\yy);}
  \node[vam small,align=center] at (3.40,.81) {cross-\\attention};
\end{scope}
\begin{scope}[shift={(12,-4.25)}]
  \vamheading{f}{SimpleWAM}
  \vamtower{4.03}{5.28}{Action}{DiT}{vamActionEdge}
  \draw[vam block] (.12,1.12) rectangle (2.78,1.98);
  \node[font=\fontsize{8}{9.5}\selectfont\bfseries] at (1.45,1.70) {Video DiT};
  \node[vam small] at (1.45,1.38) {first \VAMKeptDepth\ of blocks};
  \draw[draw=vamRule,dashed,line width=.5pt] (.12,2.08) rectangle (2.78,2.40);
  \node[vam small,font=\fontsize{7.5}{8.5}\selectfont] at (1.45,2.24) {last \VAMRemovedDepth\ omitted};
  \node[vam small,font=\fontsize{8}{9}\selectfont\itshape] at (1.45,3.00) {No video prediction};
  \vamtokens{.66}{.65}{6}{vamContext}{vamMuted}
  \vamtokens{4.12}{.65}{4}{vamActionFill}{vamActionEdge}
  \draw[vam arrow] (1.45,.78) -- (1.45,1.12);
  \draw[draw=vamActionEdge,line width=.5pt] (2.78,1.76) -- (3.38,1.76);
  \draw[draw=vamActionEdge,line width=.5pt] (3.38,1.32) -- (3.38,2.20);
  \foreach \yy in {1.32,1.76,2.20}{\draw[vam coupling] (3.38,\yy) -- (4.03,\yy);}
  \node[vam small,align=center] at (3.40,.81) {cross-\\attention};
  \node[vam small] at (1.45,.34) {clean context; encoded once};
\end{scope}
\draw[vamRule] (0,-4.25) -- (17.40,-4.25);
\vamtokens{.15}{-4.58}{1}{vamContext}{vamMuted}
\node[anchor=west,vam small] at (.46,-4.58) {Clean context};
\vamtokens{3.00}{-4.58}{1}{vamVideoFill}{vamVideoEdge}
\node[anchor=west,vam small] at (3.31,-4.58) {Video};
\vamtokens{5.00}{-4.58}{1}{vamActionFill}{vamActionEdge}
\node[anchor=west,vam small] at (5.31,-4.58) {Action};
\vamfused{7.05}{-4.58}{1}
\node[anchor=west,vam small] at (7.36,-4.58) {Fused features};
\draw[vam coupling] (10.25,-4.58) -- (10.85,-4.58);
\node[anchor=west,vam small] at (10.98,-4.58) {Attention between networks};
\end{tikzpicture}%
\endgroup%
} %
    \caption{\textbf{The six studied \gls{wam} architectures differ in how they couple action prediction with the video model.} In (a)--(c), the video backbone processes the actions directly. In (d)--(f), a separate action network predicts the actions.}
    \label{fig:architectures}
\end{figure}

Section~\ref{sec:world_modeling} showed that joint video--action modeling is essential for \gls{wam} performance.
We now study how video and actions are coupled within the policy architecture.
Many recent \glspl{wam} propose a new architecture for this coupling~\citep{ye2026dreamzero, bi2025motus, zhu2025uwm, li2025uva, li2026lingbotva, ma2026dit4dit}.
However, each paper trains its architecture with a different backbone, dataset, and evaluation protocol.
As a result, many of these architectures have not been compared under matched conditions.
We therefore ask: \textit{How does the choice of coupling architecture affect downstream performance and compute?}
We compare six architectures (Figure~\ref{fig:architectures}) that share the same pretrained Wan~2.1 (1.3B) backbone, training data, and flow-matching objective (Equation~\ref{eq:joint_loss}).

We group the six architectures into two families: in (a)--(c), the video backbone processes the actions directly; in (d)--(f), a separate action network predicts the actions.

\begin{enumerate}[label=(\alph*), leftmargin=*, itemsep=1pt, topsep=3pt]
    \item \textbf{Action Image} tiles the action chunk into one extra video latent frame, leaving the backbone unchanged (following Cosmos Policy~\citep{kim2026cosmospolicy}).
    \item \textbf{Fused Token} injects action embeddings into the video tokens via a gated projection without changing sequence length, then decodes actions with a lightweight head (inspired by UVA~\citep{li2025uva}).
    \item \textbf{Token Sequence} appends one token per action timestep to the video sequence and denoises both jointly (following DreamZero and Cosmos~3~\citep{ye2026dreamzero, nvidia2026cosmos3}).
    \item \textbf{Mixture of Transformers (MoT)} pairs every second video block with a narrower action expert via asymmetric shared self-attention, where actions attend to video but video does not attend to actions (following~\citep{liang2025mot, bi2025motus, li2026lingbotva, yuan2026fastwam}).
    \item \textbf{Intermediate} attaches a separate Action-\gls{dit} trained from scratch that cross-attends to features from an intermediate backbone layer (following VPP and mimic-video~\citep{hu2025vpp, pai2025mimicvideo}).
    \item \textbf{Simple\gls{wam}} drops future video prediction ($\lambda_v = 0$) from Intermediate, encoding only the clean context once per chunk to test whether pretrained video features alone suffice.
\end{enumerate}

\begin{table*}[t]
\centering
\resizebox{\textwidth}{!}{%
\begin{tabular}{l ccccc c cc c}
\toprule
 & \multicolumn{5}{c}{LIBERO family} & & \multicolumn{2}{c}{DROID-trained} & \\
\cmidrule(lr){2-6}\cmidrule(lr){8-9}
Architecture & LIBERO & Plus & PRO & MAX base & MAX dyn. & RoboDojo & RL-120 & MolmoSp. & Avg. \\
\midrule
Action Image            & 98.1 & \textbf{85.0} & \textbf{61.3} & \textbf{79.7} & \textbf{61.5} & \textbf{14.6} & 30.7 & 32.1 & \textbf{40.8} \\
Intermediate            & 98.3 & 83.7 & 60.8 & 78.4 & 60.1 & 14.1 & 28.3 & 32.1 & 39.5 \\
Mixture of Transformers & \textbf{98.5} & 82.3 & 59.8 & 77.5 & 60.2 & 14.3 & \textbf{32.0} & \textbf{33.6} & 40.7 \\
Token Sequence          & 97.9 & 82.5 & 57.5 & 76.5 & 57.4 & \textbf{14.6} & 30.8 & 32.3 & 39.9 \\
Fused Token             & 97.4 & 82.2 & 60.0 & 76.9 & 59.2 & 11.5 & 29.4 & 30.8 & 38.7 \\
\midrule
SimpleWAM & 96.7 & 75.1 & 48.2 & 66.1 & 44.7 & 1.7 & 1.3 & 16.1 & 23.0 \\
\bottomrule
\end{tabular}%
}
\caption{\textbf{All five architectures that keep future video prediction average within 2.1 points of each other.
Dropping video prediction (SimpleWAM) lowers success on every benchmark.}
Success rate (\%) with the Wan~2.1 (1.3B) backbone across the LIBERO family, RoboDojo, RoboLab-120 (\texttt{RL-120}), and MolmoSpaces (\texttt{MolmoSp.}), totaling ${\sim}$50k evaluation rollouts per seed (protocol details in Section~\ref{sec:benchmarks}).
\texttt{RL-120}: mean over three seeds of each seed's best checkpoint; \texttt{MolmoSp.}: mean over three seeds at 60k steps (\textsc{SimpleWAM}: 10k steps, see Appendix~\ref{app:coupling_results}).
RoboDojo: official full protocol (2{,}100 episodes) at 20k steps.
\texttt{Avg.}: equal-weight mean of the LIBERO-family average, RoboDojo, and \texttt{RL-120}.}
\label{tab:integration}\label{tab:video_action_coupling}
\end{table*}

\paragraph{Results.}
Across roughly 50{,}000 evaluation rollouts per seed (Table~\ref{tab:video_action_coupling}; DROID training curves in Appendix Figure~\ref{fig:novlm-integrations}), no single coupling architecture dominates.
The five joint video--action architectures stay within $4.1$ points of each other on every benchmark, and we see only two clear patterns.
First, \textsc{Simple\gls{wam}}, which drops future video prediction, is the weakest design on every benchmark: its average falls to $23.0\%$ (vs.\ $38.7\%$--$40.8\%$ for the joint designs) and its RoboLab-120 success to $1.3\%$.
Second, \textsc{Fused Token} is the weakest joint design ($38.7\%$ average, $2.1$ points below \textsc{Action Image} at $40.8\%$).
The remaining four designs lie within $1.3$ points on average ($39.5\%$--$40.8\%$), and \textsc{Action Image} ($40.8\%$) and \textsc{MoT} ($40.7\%$) lead their respective families.
We therefore carry both forward as our family representatives.

\paragraph{Efficiency.}
Because task success is nearly flat across the joint designs, compute and serving latency decide the choice (Appendix Table~\ref{tab:wam_efficiency}).
Four of the five require nearly identical training compute ($25.0$--$25.2$\,TFLOPs per sample), while \textsc{Action Image} adds $19\%$ training FLOPs for its extra action frame.
On one H100 with \texttt{torch.compile}, the single-backbone models serve fastest ($148$--$156$\,ms per chunk), whereas \textsc{MoT} is the slowest ($230$\,ms).

\begin{takeaway}{The video--action coupling architecture barely affects success; choose it for simplicity and compute.}
\label{tk:coupling}
All five joint architectures average within $2.1$ points across the LIBERO family, RoboDojo, and RoboLab-120, whereas \textsc{Simple\gls{wam}}, which removes future video prediction, is the weakest design on every benchmark.
Single-backbone designs serve up to $1.6\times$ faster than \textsc{MoT} ($148$ vs.\ $230$\,ms per chunk).
\end{takeaway}

\subsection{Conditioning on a Frozen VLM}
\label{sec:vlm_prior}

\begin{figure}[t]
  \centering
  \resizebox{\linewidth}{!}{\begingroup
\tikzset{
  hyb arrow/.style={-{Stealth[length=1.35mm,width=1mm]},draw=vamMuted,line width=.48pt},
  hyb vlm arrow/.style={-{Stealth[length=1.3mm,width=.95mm]},draw=vamFrozen,line width=.55pt},
  hyb act arrow/.style={-{Stealth[length=1.35mm,width=1mm]},draw=vamActionEdge,line width=.5pt},
  hyb shared/.style={{Stealth[length=1.2mm,width=.95mm]}-{Stealth[length=1.2mm,width=.95mm]},draw=vamActionEdge,line width=.5pt},
  hyb block/.style={draw=vamInk!75,fill=vamInk!3,line width=.55pt,rounded corners=1pt},
  hyb frozen/.style={draw=vamFrozen,fill=vamFrozenFill,dashed,line width=.55pt,rounded corners=1pt},
  hyb small/.style={font=\fontsize{7}{8.2}\selectfont,text=vamMuted},
  hyb title/.style={font=\fontsize{9}{11}\selectfont\bfseries,anchor=west,text=vamInk},
  hyb token/.style={line width=.45pt,rounded corners=.45pt},
}
\newcommand{\hybtokens}[5]{%
  \foreach \i in {1,...,#3}{%
    \pgfmathsetmacro{\xx}{#1+(\i-1)*.27}%
    \draw[hyb token,fill=#4,draw=#5] (\xx,#2-.105) rectangle ++(.21,.21);%
  }%
}
\newcommand{\hybdiamond}[2]{%
  \draw[draw=vamMuted,fill=white,line width=.48pt]
    (#1,#2+.115) -- (#1+.115,#2) -- (#1,#2-.115) -- (#1-.115,#2) -- cycle;%
}
\newcommand{\hyblayers}[3]{%
  \foreach \yy in {1.68,1.90,2.12,2.34,2.56}{%
    \draw[#3,line width=.35pt] (#1+.10,\yy) -- (#2-.10,\yy);%
  }%
}
\begin{tikzpicture}[x=1cm,y=1cm,font=\fontsize{8}{9.5}\selectfont,text=vamInk]
\path[use as bounding box] (-0.06,-0.98) rectangle (17.34,4.12);

\begin{scope}
  \node[hyb title] at (0.04,3.84) {\textnormal{(a)}\enspace Hybrid WAM + frozen VLM};

  \draw[hyb frozen] (0.04,0.70) rectangle (2.42,1.18);
  \node[font=\fontsize{7.3}{8.5}\selectfont\bfseries,text=vamFrozen] at (1.23,0.94) {Vision encoder};

  \draw[hyb frozen] (0.04,1.48) rectangle (2.96,2.76);
  \hyblayers{0.04}{2.96}{vamFrozen!35}
  \node[fill=vamFrozenFill,inner sep=1.5pt,font=\fontsize{8}{9.2}\selectfont\bfseries,text=vamFrozen]
    at (1.50,2.24) {RynnBrain LM};
  \node[hyb small,fill=vamFrozenFill,inner sep=1.2pt,text=vamFrozen]
    at (1.50,1.84) {frozen VLM (2B)};

  \hybtokens{0.86}{0.30}{3}{vamContext}{vamMuted}
  \hybtokens{2.45}{0.30}{2}{white}{vamMuted!80}
  \draw[hyb arrow] (1.23,0.44) -- (1.23,0.70);
  \draw[hyb arrow] (1.23,1.18) -- (1.23,1.48);
  \draw[hyb arrow] (2.69,0.44) -- (2.69,1.48);
  \node[hyb small] at (1.23,-0.04) {camera views\strut};
  \node[hyb small] at (2.69,-0.04) {instr.\strut};

  \foreach \yy in {1.76,1.98,2.20,2.42}{%
    \draw[hyb vlm arrow] (2.96,\yy) -- (3.34,\yy);%
  }

  \draw[hyb block] (3.34,1.52) rectangle (4.38,2.72);
  \node[font=\fontsize{7.3}{8.2}\selectfont\bfseries,align=center] at (3.86,2.28) {Layer\\[-1pt]fusion};
  \node[font=\fontsize{6.6}{7.6}\selectfont,text=vamMuted] at (3.86,1.74) {4 layers};

  \foreach \yy in {1.68,2.12,2.56}{%
    \draw[hyb vlm arrow] (4.38,\yy) -- (5.50,\yy);%
  }
  \node[hyb small,text=vamFrozen,align=center] at (4.94,3.00) {zero-init\\[-1pt]cross-attn};
  \node[hyb small,text=vamFrozen,align=center] at (4.94,1.14) {every 2nd\\[-1pt]block};

  \draw[hyb block] (5.50,1.48) rectangle (7.96,2.76);
  \hyblayers{5.50}{7.96}{vamRule}
  \node[fill=vamInk!3,inner sep=1.5pt,font=\fontsize{8}{9.2}\selectfont\bfseries]
    at (6.73,2.24) {Video expert};
  \node[hyb small,fill=vamInk!3,inner sep=1.2pt]
    at (6.73,1.84) {pretrained DiT};

  \hybtokens{5.70}{0.30}{2}{vamContext}{vamMuted}
  \hybtokens{6.48}{0.30}{5}{vamVideoFill}{vamVideoEdge}
  \draw[hyb arrow] (5.94,0.44) -- (5.94,1.48);
  \draw[hyb arrow] (7.12,0.44) -- (7.12,1.48);
  \draw[hyb arrow] (6.73,2.76) -- (6.73,3.12);
  \node at (6.73,3.34) {Future video};
  \node[hyb small] at (6.73,-0.04) {context + noisy video\strut};

  \foreach \yy in {1.68,2.12,2.56}{%
    \draw[hyb shared] (7.96,\yy) -- (9.08,\yy);%
  }
  \node[hyb small,align=center] at (8.52,1.14) {shared\\[-1pt]attention};

  \draw[hyb block] (9.08,1.48) rectangle (10.48,2.76);
  \hyblayers{9.08}{10.48}{vamRule}
  \node[fill=vamInk!3,inner sep=1.5pt,font=\fontsize{8}{9.2}\selectfont\bfseries,align=center]
    at (9.78,2.12) {Action\\[-1pt]expert};

  \hybdiamond{9.24}{0.30}
  \hybtokens{9.56}{0.30}{3}{vamActionFill}{vamActionEdge}
  \draw[hyb arrow] (9.78,0.44) -- (9.78,1.48);
  \draw[hyb act arrow] (9.78,2.76) -- (9.78,3.12);
  \node[text=vamActionEdge] at (9.78,3.34) {Actions};
  \node[hyb small] at (9.78,-0.04) {proprio + actions\strut};
\end{scope}

\draw[vamRule,line width=.5pt] (11.12,-0.22) -- (11.12,3.94);

\begin{scope}[shift={(11.48,0)}]
  \node[hyb title] at (0.04,3.84) {\textnormal{(b)}\enspace RynnBrain VLA baseline};

  \draw[hyb block] (0.04,0.70) rectangle (2.42,1.18);
  \node[font=\fontsize{7.3}{8.5}\selectfont\bfseries] at (1.23,0.94) {Vision encoder};

  \draw[hyb block] (0.04,1.48) rectangle (2.96,2.76);
  \hyblayers{0.04}{2.96}{vamRule}
  \node[fill=vamInk!3,inner sep=1.5pt,font=\fontsize{8}{9.2}\selectfont\bfseries]
    at (1.50,2.24) {RynnBrain LM};
  \node[hyb small,fill=vamInk!3,inner sep=1.2pt]
    at (1.50,1.84) {fully fine-tuned (2B)};
  \node[font=\fontsize{7.6}{9}\selectfont\itshape,text=vamMuted] at (1.50,3.34) {No video prediction};

  \hybtokens{0.86}{0.30}{3}{vamContext}{vamMuted}
  \hybtokens{2.45}{0.30}{2}{white}{vamMuted!80}
  \draw[hyb arrow] (1.23,0.44) -- (1.23,0.70);
  \draw[hyb arrow] (1.23,1.18) -- (1.23,1.48);
  \draw[hyb arrow] (2.69,0.44) -- (2.69,1.48);
  \node[hyb small] at (1.23,-0.04) {camera views\strut};
  \node[hyb small] at (2.69,-0.04) {instr.\strut};

  \foreach \yy in {1.76,1.98,2.20,2.42}{%
    \draw[hyb vlm arrow] (2.96,\yy) -- (3.30,\yy);%
  }

  \draw[hyb block] (3.30,1.52) rectangle (4.14,2.72);
  \node[font=\fontsize{7.3}{8.2}\selectfont\bfseries,align=center] at (3.72,2.28) {Layer\\[-1pt]fusion};
  \node[font=\fontsize{6.6}{7.6}\selectfont,text=vamMuted] at (3.72,1.74) {4 layers};

  \foreach \yy in {1.68,2.12,2.56}{%
    \draw[hyb vlm arrow] (4.14,\yy) -- (4.66,\yy);%
  }
  \node[hyb small,text=vamFrozen,align=center] at (4.40,3.00) {cross-attn\\[-1pt]every block};

  \draw[hyb block] (4.66,1.48) rectangle (5.80,2.76);
  \hyblayers{4.66}{5.80}{vamRule}
  \node[fill=vamInk!3,inner sep=1.5pt,font=\fontsize{8}{9.2}\selectfont\bfseries,align=center]
    at (5.23,2.12) {Action\\[-1pt]expert};

  \hybdiamond{4.82}{0.30}
  \hybtokens{5.02}{0.30}{3}{vamActionFill}{vamActionEdge}
  \draw[hyb arrow,dashed] (4.82,0.415) -- (4.82,1.48);
  \draw[hyb arrow] (5.29,0.44) -- (5.29,1.48);
  \node[hyb small,fill=white,inner sep=.8pt] at (4.82,0.98) {AdaLN};
  \draw[hyb act arrow] (5.23,2.76) -- (5.23,3.12);
  \node[text=vamActionEdge] at (5.23,3.34) {Actions};
  \node[hyb small,anchor=east] at (5.84,-0.04) {proprio + noisy actions\strut};
\end{scope}
\draw[vamRule,line width=.5pt] (0.04,-0.38) -- (17.24,-0.38);

\hybtokens{0.08}{-0.72}{1}{vamContext}{vamMuted}
\node[anchor=west,hyb small] at (0.37,-0.72) {Clean context / views\strut};

\hybtokens{3.36}{-0.72}{1}{white}{vamMuted!80}
\node[anchor=west,hyb small] at (3.65,-0.72) {Language\strut};

\hybtokens{5.22}{-0.72}{1}{vamVideoFill}{vamVideoEdge}
\node[anchor=west,hyb small] at (5.51,-0.72) {Video\strut};

\hybtokens{6.66}{-0.72}{1}{vamActionFill}{vamActionEdge}
\node[anchor=west,hyb small] at (6.95,-0.72) {Action\strut};

\hybdiamond{8.26}{-0.72}
\node[anchor=west,hyb small] at (8.46,-0.72) {Proprio\strut};

\draw[hyb frozen] (9.84,-0.83) rectangle (10.18,-0.61);
\node[anchor=west,hyb small] at (10.26,-0.72) {Frozen\strut};

\draw[hyb vlm arrow] (11.54,-0.72) -- (12.10,-0.72);
\node[anchor=west,hyb small] at (12.18,-0.72) {VLM features\strut};

\draw[hyb shared] (14.24,-0.72) -- (14.84,-0.72);
\node[anchor=west,hyb small] at (14.92,-0.72) {Shared attention\strut};

\end{tikzpicture}
\endgroup}
  \caption{\textbf{Conditioning a WAM on a frozen VLM vs.\ a VLA baseline.} \textbf{(a)}~Intermediate features from four layers of frozen RynnBrain~1.1 (2B) (vision encoder and language model both frozen) pass through a trainable layer-fusion module into every second Video-DiT block via a zero-initialized cross-attention branch (shown here for MoT; the same branch attaches to Action Image). \textbf{(b)}~Our VLA baseline drops the video DiT and future video prediction. It fine-tunes the full RynnBrain VLM (vision encoder and language model) together with a flow-matching action expert. In every block, the action expert cross-attends to a learned fusion of four LM layers.}
  \label{fig:hybrid}\label{fig:vla}
\end{figure}
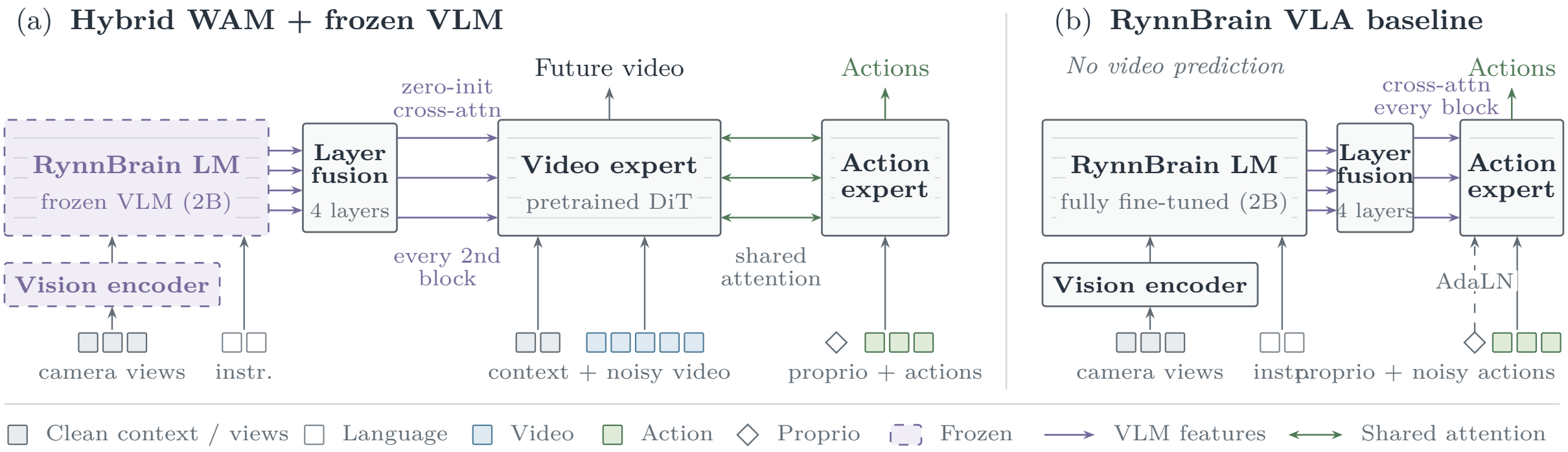

Video backbones provide a prior over visual dynamics, whereas \glspl{vlm} provide a semantic prior over objects and language.
Prior work does not isolate whether these two priors are complementary under matched conditions.
InternW0-$\Delta$~\citep{miao2026internw0} adds a frozen \gls{vlm} as conditioning for the action expert and ablates it on a single benchmark, but includes no \gls{vlm}-only policy built on the same \gls{vlm}.
Motus~\citep{bi2025motus} builds the \gls{vlm} into a three-expert design and ablates only its pretraining stages, so the contribution of the \gls{vlm} is not separated from robot pretraining.
OpenWAM-$\alpha$~\citep{wang2026openwam} compares a \gls{vlm}-augmented variant against its \gls{vlm}-free counterpart only on seen tasks, where the two perform the same, and omits the \gls{vlm} from all further experiments.

\paragraph{Setup.}
We condition the \gls{wam} on features from a frozen RynnBrain~1.1 (2B), an embodied \gls{vlm}~\citep{li2026rynnbrain11}.
Features from four RynnBrain layers are fused through a learned projection and fed into every second video block via a parallel cross-attention branch (Figure~\ref{fig:hybrid}a).
We initialize the output projection of this branch with zeros. 
Thus, the branch starts as a no-op and the video backbone adapts gradually without disrupting its pretrained weights.
The branch attaches identically to any coupling architecture.
For the \textbf{\gls{vla} baseline} (Figure~\ref{fig:hybrid}b), we pair the same RynnBrain~1.1 backbone with a flow-matching action expert in the style of GR00T and FLOWER~\citep{nvidia2025gr00tn1,reuss2025flower} that cross-attends to the fused \gls{vlm} features in every block.
We fine-tune the full \gls{vlm} together with the action expert, because this outperformed a frozen \gls{vlm} on every benchmark.

\begin{table*}[t]
\centering
\small
\setlength{\tabcolsep}{3.8pt}
\begin{tabular}{@{}l cc c cc c cc c cc c cc c cc@{}}
\toprule
 & \multicolumn{2}{c}{LIBERO-Plus} & & \multicolumn{2}{c}{LIBERO-PRO} & & \multicolumn{2}{c}{RoboDojo$^{\S}$} & & \multicolumn{2}{c}{RL-120} & & \multicolumn{2}{c}{Molmo} & & \multicolumn{2}{c}{Molmo-CS} \\
\cmidrule(lr){2-3}\cmidrule(lr){5-6}\cmidrule(lr){8-9}\cmidrule(lr){11-12}\cmidrule(lr){14-15}\cmidrule(lr){17-18}
\textbf{Architecture} & -- & +VLM & & -- & +VLM & & -- & +VLM & & -- & +VLM & & -- & +VLM & & -- & +VLM \\
\midrule
Action Img & \textbf{85.0} & 83.9 & & \textbf{61.3} & 59.0 & & 14.6 & 14.6 & & 30.7 & 38.4 & & 32.1 & 38.8 & & 18.2 & 21.5 \\
MoT        & 83.1 & 83.4 & & 60.7 & 60.0 & & 14.3 & \textbf{15.3} & & 32.0 & \textbf{42.8} & & 33.6 & \textbf{40.6} & & 18.1 & \textbf{22.4} \\
\midrule
VLA        &      & 76.2 & &      & 56.8 & &      & 6.0  & &      & 17.6 & &      & 28.6 & &      & 10.8 \\
\bottomrule
\end{tabular}
\caption{\textbf{Frozen VLM conditioning improves zero-shot generalization to unseen objects and instructions, but brings no gain on benchmarks that reuse training instructions.}
Success rate (\%) with the Wan~2.1 (1.3B) backbone, without (\texttt{--}) and with (\texttt{+VLM}) frozen RynnBrain~1.1 (2B) features and without observation history; mean over three seeds (RoboDojo: two).
\texttt{RL-120}: RoboLab-120; \texttt{Molmo-CS}: MolmoSpaces-CommonSense.
\texttt{VLA} fine-tunes the same RynnBrain end to end with an action head and no video model.
Best result per benchmark in \textbf{bold}.}
\label{tab:vlm_ablation}
\end{table*}

\paragraph{Results.}
Table~\ref{tab:vlm_ablation} shows two results.
First, the \gls{vlm}-only \gls{vla} trails even the video-only \glspl{wam} on all six benchmarks (for example, $17.6\%$ vs.\ $30.7\%$--$32.0\%$ on RoboLab-120 and $6.0\%$ vs.\ $14.3\%$--$14.6\%$ on RoboDojo).
This result indicates that semantic priors alone do not replace video dynamics under single-dataset training.
Second, adding frozen RynnBrain features to a \gls{wam} improves zero-shot DROID transfer to unseen objects and novel instructions: averaged across \textsc{Action Image} and \textsc{MoT}, success rises by $9.3$ points on RoboLab-120, $6.9$ points on MolmoSpaces, and $3.8$ points on MolmoSpaces-CommonSense.

In contrast, on LIBERO-Plus, LIBERO-PRO, and RoboDojo, where test episodes reuse training instructions, the \gls{vlm} brings no gain.
For \textsc{MoT}, success changes by at most $1.0$ points.
For \textsc{Action Image}, success is unchanged on RoboDojo and drops by $1.1$ points on LIBERO-Plus and $2.3$ points on LIBERO-PRO.
OpenWAM-$\alpha$ reports a similarly small change of $+0.24$ points on in-domain RoboTwin~2.0~\citep{wang2026openwam}.
The \gls{vlm} adds only $5\%$--$6\%$ training FLOPs.
Its main cost is at serving time ($+57$--$65$\,ms and $+4.3$\,GiB on one H100 with \texttt{torch.compile}; Table~\ref{tab:wam_efficiency}, Appendix~\ref{app:efficiency}).

\begin{takeaway}{A frozen \gls{vlm} prior improves zero-shot generalization but brings no gain on seen instructions.}
\label{tk:vlm}
Conditioning on frozen RynnBrain~1.1 (2B) outperforms both video-only \glspl{wam} and a fine-tuned \gls{vla} baseline on zero-shot DROID transfer and adds only $5\%$--$6\%$ training FLOPs.
On benchmarks that reuse training instructions, success changes by at most $1.0$ points for \textsc{MoT} and drops by up to $2.3$ points for \textsc{Action Image}.
\end{takeaway}

\subsection{Backbone Size and VAE Spatial Compression}
\label{sec:vae_backbone}
\begin{figure}[t]
  \centering
  \resizebox{\linewidth}{!}{%
\begin{tikzpicture}
\begin{axis}[vam conv, scale only axis, height=3.4cm, ymin=0, width=4.2cm, xmin=7, xmax=63, xtick={10,20,...,60}, xlabel={Training step (k)}, at={(0cm,0cm)}, anchor=north west, title={(a) DiT from scratch},
  ymax=50, ytick={0,10,...,50}, ylabel={RoboLab-40 success (\%)},
  legend columns=4, legend style={at={(2.0,1.30)}, anchor=south, font=\footnotesize, column sep=6pt}]
\addlegendimage{area legend, fill=vamOurs, draw=vamOurs}\addlegendentry{480 video tokens}
\addlegendimage{area legend, fill=vamBaseline, draw=vamBaseline}\addlegendentry{120 video tokens}
\addlegendimage{vamInk, solid, line width=1.1pt}\addlegendentry{5B DiT}
\addlegendimage{vamInk, dashed, line width=1.1pt}\addlegendentry{1.3B DiT}
\addplot[fill=vamOurs, vam band, forget plot] coordinates {(10,16.40) (20,28.80) (30,38.80) (40,40.40) (50,42.90) (60,35.20) (60,29.50) (50,37.10) (40,39.20) (30,34.20) (20,27.50) (10,13.40)} -- cycle;
\addplot[vamOurs, solid, mark=none, forget plot] coordinates {(10,14.90) (20,28.15) (30,36.50) (40,39.80) (50,40.00) (60,32.35)};
\addplot[vamOurs, only marks, mark=*, mark options={fill=vamOurs,solid}, forget plot] coordinates {(10,14.90) (20,28.15) (30,36.50) (40,39.80) (50,40.00) (60,32.35)};
\addplot[fill=vamBaseline, vam band, forget plot] coordinates {(10,12.10) (20,24.50) (30,31.00) (40,33.90) (50,32.00) (60,30.00) (60,26.40) (50,26.00) (40,29.80) (30,25.90) (20,23.00) (10,12.00)} -- cycle;
\addplot[vamBaseline, solid, mark=none, forget plot] coordinates {(10,12.05) (20,23.75) (30,28.45) (40,31.85) (50,29.00) (60,28.20)};
\addplot[vamBaseline, only marks, mark=*, mark options={fill=vamBaseline,solid}, forget plot] coordinates {(10,12.05) (20,23.75) (30,28.45) (40,31.85) (50,29.00) (60,28.20)};
\addplot[fill=vamOurs, vam band, forget plot] coordinates {(10,12.40) (20,21.90) (30,25.20) (40,30.10) (50,31.60) (60,30.50) (60,27.90) (50,29.20) (40,25.60) (30,23.80) (20,16.50) (10,11.50)} -- cycle;
\addplot[vamOurs, dashed, mark=none, forget plot] coordinates {(10,11.95) (20,19.20) (30,24.50) (40,27.85) (50,30.40) (60,29.20)};
\addplot[vamOurs, only marks, mark=*, mark options={fill=vamOurs,solid}, forget plot] coordinates {(10,11.95) (20,19.20) (30,24.50) (40,27.85) (50,30.40) (60,29.20)};
\addplot[fill=vamBaseline, vam band, forget plot] coordinates {(10,9.00) (20,13.80) (30,22.20) (40,26.90) (50,32.40) (60,29.60) (60,19.50) (50,20.50) (40,19.80) (30,19.50) (20,13.80) (10,4.80)} -- cycle;
\addplot[vamBaseline, dashed, mark=none, forget plot] coordinates {(10,6.90) (20,13.80) (30,20.85) (40,23.35) (50,26.45) (60,24.55)};
\addplot[vamBaseline, only marks, mark=*, mark options={fill=vamBaseline,solid}, forget plot] coordinates {(10,6.90) (20,13.80) (30,20.85) (40,23.35) (50,26.45) (60,24.55)};
\end{axis}
\begin{axis}[vam conv, scale only axis, height=3.4cm, ymin=0, width=4.2cm, xmin=7, xmax=63, xtick={10,20,...,60}, xlabel={Training step (k)}, at={(5.4cm,0cm)}, anchor=north west, title={(b) Pretrained DiT},
  ymin=30, ymax=75, ytick={30,40,...,70}]
\addplot[fill=vamOurs, vam band, forget plot] coordinates {(10,62.40) (20,65.50) (30,69.60) (40,72.50) (50,69.00) (60,71.50) (60,63.10) (50,67.25) (40,65.75) (30,63.80) (20,59.40) (10,47.10)} -- cycle;
\addplot[vamOurs, solid, mark=none, forget plot] coordinates {(10,56.67) (20,63.23) (30,66.67) (40,69.88) (50,68.42) (60,68.20)};
\addplot[vamOurs, only marks, mark=*, mark options={fill=vamOurs,solid}, forget plot] coordinates {(10,56.67) (20,63.23) (30,66.67) (40,69.88) (50,68.42) (60,68.20)};
\addplot[fill=vamBaseline, vam band, forget plot] coordinates {(10,54.80) (20,62.00) (30,62.50) (40,64.50) (50,66.80) (60,61.10) (60,58.90) (50,56.60) (40,59.60) (30,61.40) (20,56.80) (10,52.60)} -- cycle;
\addplot[vamBaseline, solid, mark=none, forget plot] coordinates {(10,53.93) (20,60.07) (30,62.13) (40,62.43) (50,62.63) (60,60.27)};
\addplot[vamBaseline, only marks, mark=*, mark options={fill=vamBaseline,solid}, forget plot] coordinates {(10,53.93) (20,60.07) (30,62.13) (40,62.43) (50,62.63) (60,60.27)};
\addplot[fill=vamOurs, vam band, forget plot] coordinates {(10,59.60) (20,67.10) (30,70.50) (40,70.90) (50,70.60) (60,70.25) (60,65.40) (50,67.90) (40,68.80) (30,66.00) (20,62.60) (10,55.50)} -- cycle;
\addplot[vamOurs, dashed, mark=none, forget plot] coordinates {(10,57.30) (20,64.77) (30,68.43) (40,69.97) (50,69.23) (60,68.62)};
\addplot[vamOurs, only marks, mark=*, mark options={fill=vamOurs,solid}, forget plot] coordinates {(10,57.30) (20,64.77) (30,68.43) (40,69.97) (50,69.23) (60,68.62)};
\addplot[fill=vamBaseline, vam band, forget plot] coordinates {(10,49.40) (20,53.80) (30,54.90) (40,51.90) (50,50.90) (60,49.80) (60,48.20) (50,47.80) (40,51.40) (30,52.80) (20,49.10) (10,43.10)} -- cycle;
\addplot[vamBaseline, dashed, mark=none, forget plot] coordinates {(10,46.70) (20,51.60) (30,54.10) (40,51.63) (50,48.97) (60,49.13)};
\addplot[vamBaseline, only marks, mark=*, mark options={fill=vamBaseline,solid}, forget plot] coordinates {(10,46.70) (20,51.60) (30,54.10) (40,51.63) (50,48.97) (60,49.13)};
\end{axis}
\begin{axis}[vam conv, scale only axis, height=3.4cm, ymin=0, width=6.6cm, at={(11.2cm,0cm)}, anchor=north west, title={(c) RoboLab-120 (best checkpoint)},
  xmin=0.4, xmax=9.6, xmajorgrids=false, ymax=60, ytick={0,10,...,60}, ylabel={RoboLab-120 success (\%)},
  xtick={1,2,3.2,4.2,5.8,6.8,8,9}, xticklabels={480,120,480,120,480,120,480,120},
  x tick label style={font=\footnotesize,color=vamInk}, clip=false]
\draw[vamMuted, densely dotted, line width=.5pt] (axis cs:5.0,0) -- (axis cs:5.0,60);
\node[font=\footnotesize,text=vamInk] at (axis cs:1.5,-8) {5B};
\node[font=\footnotesize,text=vamInk] at (axis cs:3.7,-8) {1.3B};
\node[font=\footnotesize,text=vamInk] at (axis cs:6.3,-8) {5B};
\node[font=\footnotesize,text=vamInk] at (axis cs:8.5,-8) {1.3B};
\node[font=\small\bfseries,text=vamInk] at (axis cs:2.6,-14) {From scratch};
\node[font=\small\bfseries,text=vamInk] at (axis cs:7.4,-14) {Pretrained};
\fill[vamOurs] (axis cs:0.62,0) rectangle (axis cs:1.38,22.30);
\addplot[only marks,mark=*,mark size=1.1pt,mark options={fill=white,draw=vamInk,line width=.35pt},forget plot] coordinates {(0.84,23.50) (1.16,21.10)};
\node[font=\footnotesize,text=vamInk,anchor=south] at (axis cs:1.0,25.10) {22.3};
\fill[vamBaseline] (axis cs:1.62,0) rectangle (axis cs:2.38,16.20);
\addplot[only marks,mark=*,mark size=1.1pt,mark options={fill=white,draw=vamInk,line width=.35pt},forget plot] coordinates {(1.84,18.60) (2.16,13.80)};
\node[font=\footnotesize,text=vamInk,anchor=south] at (axis cs:2.0,20.20) {16.2};
\fill[vamOurs] (axis cs:2.82,0) rectangle (axis cs:3.58,16.20);
\addplot[only marks,mark=*,mark size=1.1pt,mark options={fill=white,draw=vamInk,line width=.35pt},forget plot] coordinates {(3.04,15.20) (3.36,17.20)};
\node[font=\footnotesize,text=vamInk,anchor=south] at (axis cs:3.2,18.80) {16.2};
\fill[vamBaseline] (axis cs:3.82,0) rectangle (axis cs:4.58,12.40);
\addplot[only marks,mark=*,mark size=1.1pt,mark options={fill=white,draw=vamInk,line width=.35pt},forget plot] coordinates {(4.04,9.20) (4.36,15.60)};
\node[font=\footnotesize,text=vamInk,anchor=south] at (axis cs:4.2,17.20) {12.4};
\fill[vamOurs] (axis cs:5.42,0) rectangle (axis cs:6.18,42.87);
\addplot[only marks,mark=*,mark size=1.1pt,mark options={fill=white,draw=vamInk,line width=.35pt},forget plot] coordinates {(5.58,46.60) (5.80,40.00) (6.02,42.00)};
\node[font=\footnotesize,text=vamInk,anchor=south] at (axis cs:5.8,48.20) {42.9};
\fill[vamBaseline] (axis cs:6.42,0) rectangle (axis cs:7.18,41.73);
\addplot[only marks,mark=*,mark size=1.1pt,mark options={fill=white,draw=vamInk,line width=.35pt},forget plot] coordinates {(6.58,40.90) (6.80,43.00) (7.02,41.30)};
\node[font=\footnotesize,text=vamInk,anchor=south] at (axis cs:6.8,44.60) {41.7};
\fill[vamOurs] (axis cs:7.62,0) rectangle (axis cs:8.38,46.50);
\addplot[only marks,mark=*,mark size=1.1pt,mark options={fill=white,draw=vamInk,line width=.35pt},forget plot] coordinates {(7.78,44.80) (8.00,49.90) (8.22,44.80)};
\node[font=\footnotesize,text=vamInk,anchor=south] at (axis cs:8.0,51.50) {46.5};
\fill[vamBaseline] (axis cs:8.62,0) rectangle (axis cs:9.38,32.67);
\addplot[only marks,mark=*,mark size=1.1pt,mark options={fill=white,draw=vamInk,line width=.35pt},forget plot] coordinates {(8.78,33.80) (9.00,32.30) (9.22,31.90)};
\node[font=\footnotesize,text=vamInk,anchor=south] at (axis cs:9.0,35.40) {32.7};
\end{axis}
\end{tikzpicture}%
}
  \caption{\textbf{Higher spatial VAE compression hurts WAM performance, whereas larger DiT scale helps.}
  \textbf{(a)} DROID-trained WAMs with randomly initialized 1.3B and 5B DiTs (conditioned on frozen RynnBrain
  features), each paired with either the Wan\,2.1 or the Wan\,2.2 VAE across two seeds. Here the VAE sets the token count, as the
  $8{\times}$ spatial compression of the Wan\,2.1 VAE yields 480 video tokens per latent and the $16{\times}$ compression of the Wan\,2.2 VAE yields 120.
  \textbf{(b)} Pretrained Wan\,2.1 (1.3B) and Wan\,2.2 (5B) WAMs with their native VAEs. Here the input image resolution sets the token count,
  as we halve the input resolution per side for Wan\,2.1 to obtain 120 tokens and double it per side for Wan\,2.2 to obtain 480 tokens.
  \textbf{(c)} Full RoboLab-120 success of the models in (a) and (b), evaluated at each seed's best RoboLab-40 checkpoint
  (bar = seed mean, dots = seeds).
  Lines are the seed mean (two seeds in (a); three in (b)); band = seed range.}
  \label{fig:vae_tokens}
\end{figure}
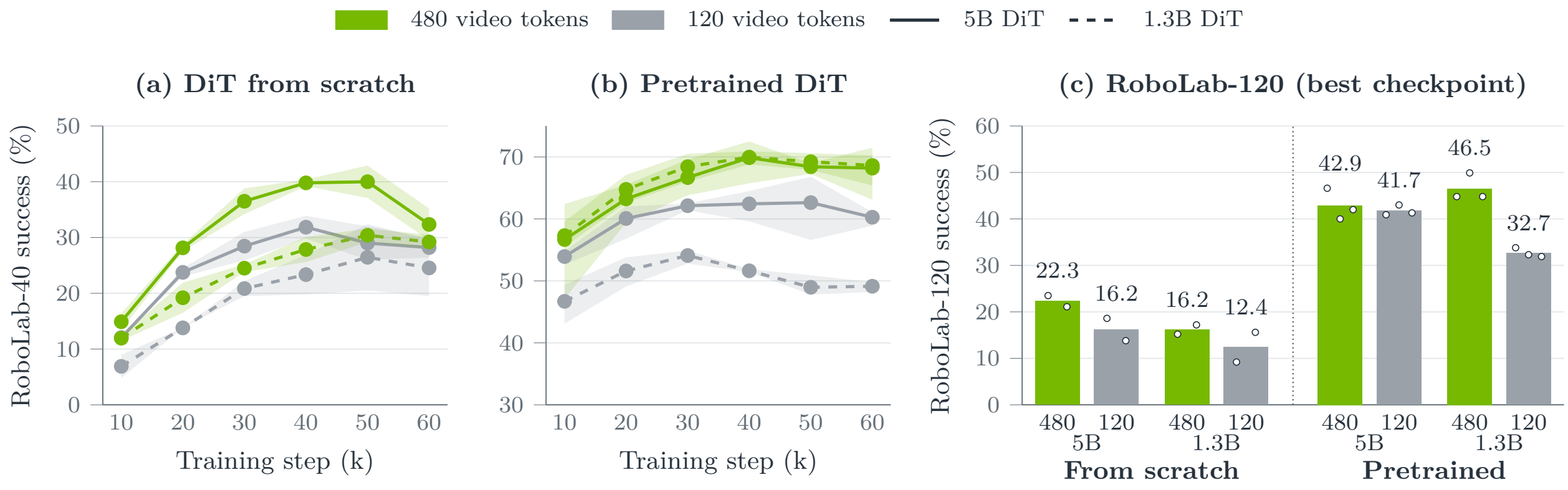

Pretrained video releases change \gls{dit} size and \gls{vae} spatial compression together, which confounds their effects on manipulation.
We disentangle the two using Wan~2.1 (1.3B \gls{dit}, $8\times$ spatial \gls{vae}, 480 tokens per latent at default resolution) and Wan~2.2 (5B \gls{dit}, $16\times$ spatial \gls{vae}, 120 tokens per latent).
All runs in this section train \textsc{MoT} on DROID with sparse observation history (Section~\ref{sec:sequence_design}) and frozen RynnBrain conditioning, which lets from-scratch \glspl{dit} learn reliably. RoboLab numbers in this section use the best RoboLab-40 checkpoint of each seed.

\paragraph{Spatial compression drives performance.}
Because swapping VAEs breaks pretrained weights, we isolate the tokenizer by training 1.3B and 5B \glspl{dit} from scratch with each \gls{vae} (Figure~\ref{fig:vae_tokens}a,c).
At both model sizes, the $8\times$ \gls{vae} (480 tokens) outperforms the $16\times$ \gls{vae} (120 tokens): RoboLab-120 success rises from $12.4\%$ to $16.2\%$ at 1.3B and from $16.2\%$ to $22.3\%$ at 5B.
Pretrained weights show the same sensitivity (Figure~\ref{fig:vae_tokens}b,c).
Halving the input resolution of Wan~2.1 (1.3B) per side, from 480 to 120 tokens, lowers success from $46.5\%$ to $32.7\%$.
This partly explains why pretrained Wan~2.2 (5B) trails the smaller Wan~2.1 (1.3B) at default resolution ($41.7\%$ vs.\ $46.5\%$): its $16\times$ compression discards spatial detail needed in cluttered tabletop scenes.
Upsampling the input does not recover this detail.
When we upsample the input of Wan~2.2 (5B) by $2\times$ per side to reach 480 tokens, success rises by only $1.2$ points to $42.9\%$, at three times the training cost of Wan~2.1 (1.3B) ($124.0$ vs.\ $41.2$\,TFLOPs per sample).
This suggests that the pretrained 5B model gains little from additional tokens when they come from upsampling the same input.

\paragraph{Scaling \gls{dit} capacity.}
Controlling for token count reveals where larger \glspl{dit} help.
From scratch, the 5B \gls{dit} beats the 1.3B \gls{dit} under both VAEs ($16.2\%$ vs.\ $12.4\%$ at 120 tokens; $22.3\%$ vs.\ $16.2\%$ at 480 tokens; Figure~\ref{fig:vae_tokens}c).
With pretrained weights, the 5B model also leads clearly at 120 tokens ($41.7\%$ vs.\ $32.7\%$).
However, doubling input resolution so Wan~2.2 (5B) matches 480 tokens only ties Wan~2.1 (1.3B) on RoboLab-40 ($70.4\%$ vs.\ $70.7\%$) and is $3.6$ points below it on RoboLab-120 (Figure~\ref{fig:vae_tokens}b,c).

\paragraph{Compute trade-off.}
Training compute scales more steeply with token count than with \gls{dit} parameters (Appendix Table~\ref{tab:wam_efficiency}).
Under our full \textsc{MoT} recipe, 5B at 120 tokens costs less than 1.3B at 480 tokens ($31.2$ vs.\ $41.2$\,TFLOPs per sample; $293$ vs.\ $365$\,ms on an H100).
In comparison, 5B at 480 tokens costs $124.0$\,TFLOPs ($531$\,ms) and does not outperform 1.3B at its native resolution.
With pretrained weights, spending FLOPs on spatial tokens therefore yields higher manipulation performance than scaling \gls{dit} parameters.
From scratch, 5B at 120 tokens and 1.3B at 480 tokens reach the same RoboLab-120 success ($16.2\%$).

\begin{takeaway}{Heavy \gls{vae} compression hides \gls{dit} scale, and spatial tokens are the higher-leverage compute axis.}
\label{tk:vae}
Across both from-scratch VAEs and pretrained resolutions, preserving 480 tokens per latent outperforms 120 tokens (e.g., $46.5\%$ vs.\ $32.7\%$ for pretrained 1.3B on RoboLab-120).
Larger 5B \glspl{dit} consistently win from scratch and at 120 tokens, but upscaling Wan~2.2 (5B) to 480 tokens costs $3\times$ the FLOPs of Wan~2.1 (1.3B) without improving RoboLab-120 success ($42.9\%$ vs.\ $46.5\%$).
\end{takeaway}

\subsection{Role of Visual Representation}
\label{sec:visual_rep}

\begin{figure}[t]
    \centering
    \scalebox{0.93}{\input{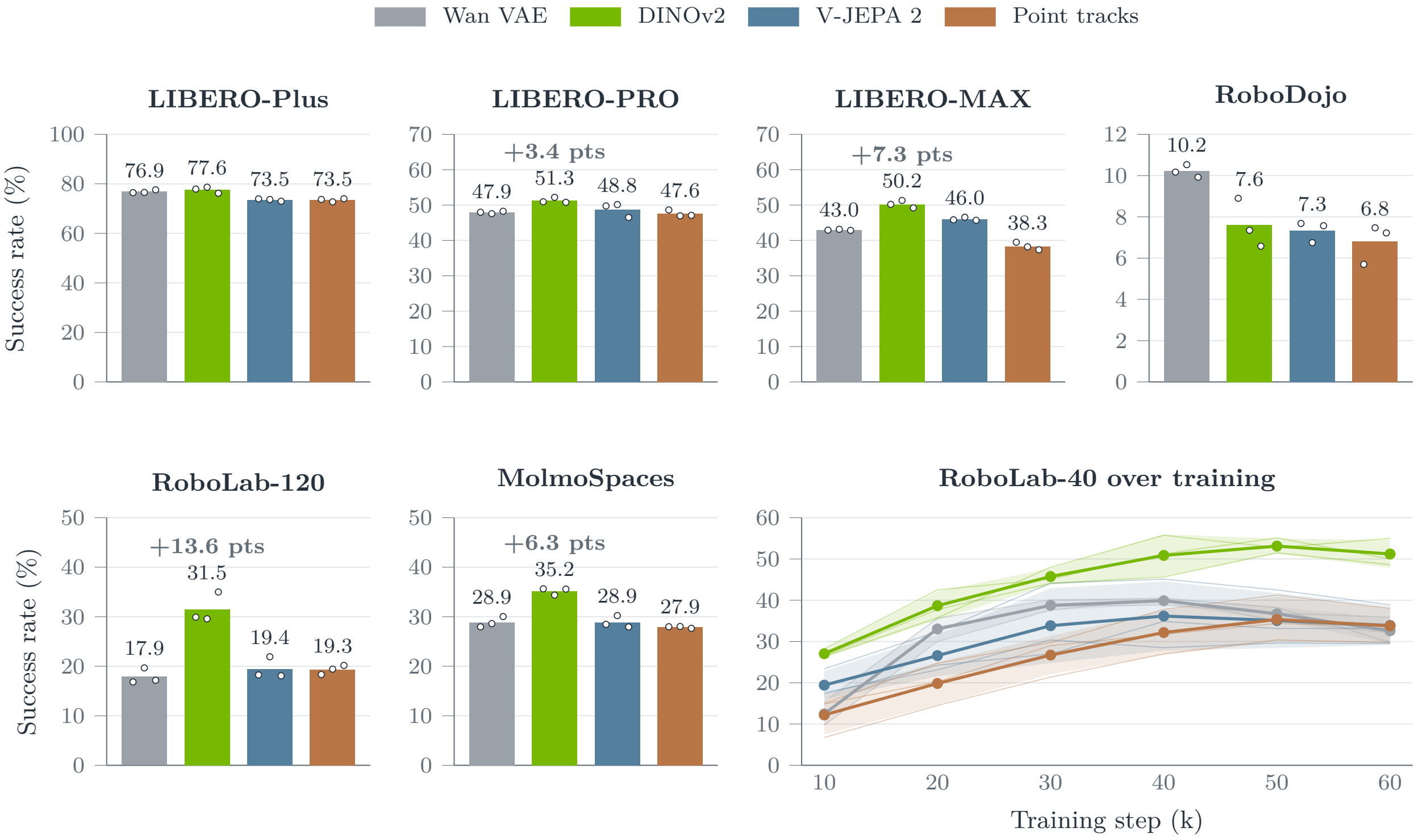}}%
    \caption{\textbf{Predicting DINOv2 features outperforms pixel-\gls{vae} latents under distribution shift and on 5B DROID.} Top: 1.3B \gls{dit} at 20k steps on LIBERO and RoboDojo. Bottom: 5B \gls{dit} at 60k steps on DROID and RoboLab-40 training curves. Bars show three-seed means (dots = seeds; gains above bars mark 95\% Welch CIs of DINOv2 over Wan \gls{vae} excluding zero); curves show mean $\pm$ 1 s.d.}
    \label{fig:visual_rep}
\end{figure}

Pretrained video models lock a \gls{wam} to a pixel-reconstruction \gls{vae} that preserves texture and lighting regardless of control relevance.
Training the video \gls{dit} from scratch removes this constraint and lets us ask which visual target future video models should predict when pixel decoding is not needed.

\paragraph{Targets.}
We compare four future-stream targets on a randomly initialized Intermediate \gls{dit} with frozen RynnBrain conditioning (1.3B on LIBERO and RoboDojo; 5B Wan~2.2 on DROID, with 1.3B in Appendix~\ref{app:visual_rep_13b}):
(i)~\textbf{Wan VAE} pixel latents (Wan~2.1 at 1.3B; Wan~2.2 with $1\times 1$ patchify at 5B),
(ii)~\textbf{DINOv2} patch features from frozen DINOv2-L with registers~\citep{oquab2024dinov2},
(iii)~\textbf{V-JEPA~2} per-frame patch features from frozen ViT-L~\citep{assran2025vjepa2}, and
(iv)~\textbf{Point tracks} predicting 2D motion and visibility per token from frozen CoTracker3~\citep{karaev2025cotracker3} with a Wan \gls{vae} context frame.
For DINOv2 and V-JEPA~2, normalized patch features are projected to 128 channels via training-set PCA and stacked across four frames per latent.
All four targets share the same frame timing and 16-pixel token grid, and the three alternatives use less encoder compute than the Wan \gls{vae} ($3.0$--$5.0$ vs.\ $5.7$--$8.2$\,TFLOPs per sample) at the cost of not having a pixel decoder.

\paragraph{Downstream performance.}
On LIBERO with the 1.3B DiT, semantic features pull ahead as visual shift increases (Figure~\ref{fig:visual_rep}, top): standard LIBERO ($95$--$97\%$) and LIBERO-Plus ($77.6\%$ vs.\ $76.9\%$) show no gain for DINOv2 over Wan VAE, whereas DINOv2 improves LIBERO-PRO by $+3.4$ points and LIBERO-MAX by $+7.3$ points ($50.2\%$ vs.\ $43.0\%$), with V-JEPA~2 in between and point tracks trailing ($-4.6$ on MAX).
On RoboDojo, where all from-scratch models remain near $10\%$, Wan \gls{vae} leads DINOv2 ($10.2\%$ vs.\ $7.6\%$), so semantic targets are not universally better on narrow in-domain setups.

On DROID with the 5B \gls{dit}, DINOv2 outperforms the Wan \gls{vae} on both zero-shot benchmarks (Figure~\ref{fig:visual_rep}, bottom): RoboLab-120 rises from $17.9\%$ to $31.5\%$ and MolmoSpaces from $28.9\%$ to $35.2\%$.
V-JEPA~2 and point tracks stay within $1.6$ points of Wan \gls{vae} on both benchmarks.
Trained from scratch on DROID alone, the best of three 5B DINOv2 seeds reaches $35.0\%$ on RoboLab-120 (mean $31.5\%$).
This surpasses the pretrained, mid-trained $\pi_{0.5}$ ($28.0\%$) and DreamZero ($25.7\%$), and sits only $1.8$ points below Cosmos~3-Nano ($36.8\%$), all three of which report a single run~\citep{yang2026robolab}.
With the 1.3B \gls{dit} (Appendix~\ref{app:visual_rep_13b}), DINOv2 still gains $+8.5$ points on MolmoSpaces but shows high seed variance and no clear gap on RoboLab-120 ($+1.4$, 95\% CI $[-12.6, 15.4]$); because the baseline \gls{vae} also switches between Wan~2.1 and Wan~2.2, we do not attribute the 5B jump to \gls{dit} capacity alone.

\paragraph{Why semantic targets transfer better.}
Linear ridge probes on 4{,}500 held-out DROID windows (Appendix Figure~\ref{fig:visual_rep_probes}, Appendix~\ref{app:probes}) show that DINOv2 future latents expose robot geometry far more cleanly than Wan \gls{vae} latents (end-effector position $R^2 = 0.40$ vs.\ $0.16$; joint positions $0.17$ vs.\ $0.04$), whereas point tracks encode motion ($R^2 = 0.32$) but little static state ($0.09$).
Under real-to-sim transfer to RoboLab frames, only the DINOv2 context probe still predicts end-effector position ($R^2 = 0.32$, $r = 0.69$), while the Wan \gls{vae} probe fails completely ($R^2 = -1.13$, $r \approx 0$).
On future latents, DINOv2 transfers joint positions best ($r = 0.39$) and point tracks transfer joint motion best ($r = 0.57$), yet point tracks do not beat Wan VAE, so transferable motion alone is insufficient.
Because DiT-feature probes still decode in-domain actions best for Wan \gls{vae} (Appendix~\ref{app:probes}), the evidence points to domain-invariant scene and robot geometry as the main advantage of DINOv2, though with four targets we read this as a consistent pattern rather than causal proof.

\begin{takeaway}{Without video pretraining, semantic targets beat pixel latents under distribution shift.}
\label{tk:visual_rep}
At matched token counts from scratch, predicting frozen DINOv2 features beats predicting Wan \gls{vae} latents on perturbed LIBERO ($+7.3$ on MAX) and 5B DROID transfer ($+13.6$ on RoboLab-120, reaching $31.5\%$), while pixel latents match or lead on narrow in-domain tasks.
Linear probes confirm that DINOv2 preserves robot geometry across the real-to-sim shift where pixel latents collapse.
\end{takeaway}

\subsection{Sequence Design}
\label{sec:sequence_design}

\begin{figure*}[t]
\centering
\begingroup%
\colorlet{hInk}{vamInk}\colorlet{hMuted}{vamMuted}\colorlet{hRule}{vamRule}\colorlet{hClean}{vamContext}%
\colorlet{hGreen}{vamVideoEdge}\colorlet{hFutFill}{vamVideoFill}%
\tikzset{%
  ha/.style={-{Stealth[length=1.4mm,width=1mm]},draw=hMuted,line width=.5pt},%
  hf/.style={draw=hMuted,fill=hClean,line width=.45pt,rounded corners=.6pt,minimum width=.45cm,minimum height=.34cm,inner sep=0pt,font=\fontsize{7}{8.5}\selectfont},%
  hs/.style={font=\fontsize{7}{8.5}\selectfont,text=hMuted,align=center},%
  hl/.style={draw=hMuted,fill=hClean,line width=.55pt,rounded corners=1pt,minimum width=1.62cm,minimum height=.54cm,inner sep=1pt},%
}%
\newcommand{\hfour}[7]{%
  \node[hf,draw=#6,fill=#7] at (#1-.72,1.38) {\scalebox{.8}{$#2$}};%
  \node[hf,draw=#6,fill=#7] at (#1-.24,1.38) {\scalebox{.8}{$#3$}};%
  \node[hf,draw=#6,fill=#7] at (#1+.24,1.38) {\scalebox{.8}{$#4$}};%
  \node[hf,draw=#6,fill=#7] at (#1+.72,1.38) {\scalebox{.8}{$#5$}};%
  \draw[draw=#6,line width=.45pt] (#1-.95,1.13) -- (#1-.95,1.03) -- (#1+.95,1.03) -- (#1+.95,1.13);%
  \draw[ha,draw=#6] (#1,1.03) -- (#1,.62);%
}%
\newcommand{\hfourcur}[5]{%
  \node[hf] at (#1-.72,1.38) {\scalebox{.8}{$#2$}};%
  \node[hf] at (#1-.24,1.38) {\scalebox{.8}{$#3$}};%
  \node[hf] at (#1+.24,1.38) {\scalebox{.8}{$#4$}};%
  \node[hf,draw=hInk,line width=.75pt] at (#1+.72,1.38) {\scalebox{.9}{$#5$}};%
  \draw[draw=hMuted,line width=.45pt] (#1-.95,1.13) -- (#1-.95,1.03) -- (#1+.95,1.03) -- (#1+.95,1.13);%
  \draw[ha] (#1,1.03) -- (#1,.62);%
}%
\newcommand{\hone}[3]{%
  \node[hf,draw=#3,minimum width=.52cm] at (#1,1.38) {\scalebox{.9}{$#2$}};%
  \draw[ha] (#1,1.18) -- (#1,.62);%
}%
\newcommand{\hclean}[2]{\node[hl] at (#1,.33) {\raisebox{.4pt}{$z_{#2}$: clean}};}%
\newcommand{\hfuture}[6]{%
  \hfour{#1}{#3}{#4}{#5}{#6}{hGreen}{hFutFill}%
  \node[hl,draw=hGreen,fill=hFutFill] at (#1,.33) {\raisebox{.5pt}{$z_{#2}$: video}};%
  \draw[hGreen,dashed,line width=.5pt] (#1-.68,.11) -- (#1+.68,.11);%
}%
\resizebox{\textwidth}{!}{%
\begin{tikzpicture}[x=1cm,y=1cm,font=\fontsize{8}{9.5}\selectfont,text=hInk]
\path[use as bounding box] (0,-.52) rectangle (14.72,5.36);

\begin{scope}[shift={(0,4.36)}]
  \node[anchor=west,font=\fontsize{9}{11}\selectfont\bfseries] at (.15,.40) {Timeline};

  \draw[draw=hMuted,line width=.55pt] (2.05,.40) -- (2.80,.40);
  \draw[draw=hMuted,line width=.55pt] (2.74,.31) -- (2.86,.49);
  \draw[draw=hMuted,line width=.55pt] (2.90,.31) -- (3.02,.49);
  \draw[ha,line width=.55pt] (2.96,.40) -- (10.75,.40);

  \filldraw[draw=hMuted,fill=hClean,line width=.55pt] (2.35,.40) circle (.065);
  \node[hs,font=\fontsize{7.5}{8.5}\selectfont] at (2.35,.11) {$0$\,s};
  \node[hs] at (2.35,.72) {first frame};

  \foreach \k in {1,...,7}{%
    \pgfmathsetmacro{\xx}{8.27-0.72*\k}%
    \filldraw[draw=hMuted,fill=hClean,line width=.5pt] (\xx,.40) circle (.058);%
  }
  \filldraw[draw=hInk,fill=hInk,line width=.55pt] (8.27,.40) circle (.072);
  \node[hs,font=\fontsize{7.5}{8.5}\selectfont] at (3.23,.11) {$-7$\,s};
  \node[hs,font=\fontsize{7.5}{8.5}\selectfont,text=hInk,fill=white,inner sep=1pt] at (8.27,.11) {$t$};
  \node[hs] at (5.75,.72) {8 past frames, 1\,s apart};

  \foreach \k in {1,...,12}{%
    \pgfmathsetmacro{\xx}{8.27+0.144*\k}%
    \draw[draw=hGreen,line width=.6pt] (\xx,.33) -- (\xx,.47);%
  }
  \node[hs,font=\fontsize{7.5}{8.5}\selectfont,text=hGreen] at (10.00,.11) {$+2.4$\,s};
  \node[hs,text=hGreen,anchor=west] at (8.42,.72) {12 future frames, 0.2\,s apart};
\end{scope}

\draw[hRule] (.15,4.24) -- (14.62,4.24);
\draw[hRule,dashed,line width=.6pt] (8.27,.30) -- (8.27,4.16);

\begin{scope}[shift={(0,2.28)}]
  \node[anchor=west,font=\fontsize{9}{11}\selectfont\bfseries] at (.15,1.26) {No history};
  \node[hs,anchor=west,align=left] at (.15,.72) {Default\\1 clean latent};
  \hone{7.10}{t}{hInk}\hclean{7.10}{0}
  \hfuture{9.44}{1}{+3}{+6}{+9}{+12}
  \hfuture{11.54}{2}{+15}{+18}{+21}{+24}
  \hfuture{13.64}{3}{+27}{+30}{+33}{+36}
\end{scope}

\draw[hRule] (.15,2.20) -- (14.62,2.20);

\begin{scope}[shift={(0,.26)}]
  \node[anchor=west,font=\fontsize{9}{11}\selectfont\bfseries] at (.15,1.38) {9-frame};
  \node[anchor=west,font=\fontsize{9}{11}\selectfont\bfseries] at (.15,1.05) {history};
  \node[hs,anchor=west,align=left] at (.15,.56) {3 clean latents};
  \hone{3.05}{0}{hMuted}\hclean{3.05}{0}
  \hfour{5.00}{-105}{-90}{-75}{-60}{hMuted}{hClean}\hclean{5.00}{1}
  \hfourcur{7.10}{-45}{-30}{-15}{t}\hclean{7.10}{2}
  \hfuture{9.44}{3}{+3}{+6}{+9}{+12}
  \hfuture{11.54}{4}{+15}{+18}{+21}{+24}
  \hfuture{13.64}{5}{+27}{+30}{+33}{+36}
\end{scope}

\draw[hRule] (.15,.18) -- (14.62,.18);
\node[hs,anchor=west] at (.15,-.22) {$t$: current step;\enspace $\pm k$: frame at step $t \pm k$};
\draw[draw=hMuted,fill=hClean,line width=.55pt,rounded corners=.6pt] (8.55,-.33) rectangle ++(.42,.22);
\node[hs,anchor=west] at (9.05,-.22) {Clean context};
\draw[draw=hGreen,fill=hFutFill,line width=.55pt,rounded corners=.6pt] (11.27,-.33) rectangle ++(.42,.22);
\draw[hGreen,dashed,line width=.48pt] (11.32,-.29) -- (11.64,-.29);
\node[hs,anchor=west] at (11.77,-.22) {Noised future video};
\end{tikzpicture}%
}%
\endgroup
\caption{\textbf{Observation history adds two clean context latents ahead of the three future video latents.}
Top: the timeline of a 15\,Hz rollout marks the first episode frame, eight past frames ending at the current step $t$ and spaced 15 steps ($1$\,s) apart, and twelve future frames spaced 3 steps ($0.2$\,s) apart over a 36-step ($2.4$\,s) horizon.
Middle: without history, the current frame is encoded as one clean latent $z_0$.
Bottom: with history, we prepend the first episode frame and the past frames, following VPP2. The causal VAE encodes the first frame alone and then four frames per latent, so the context becomes three clean latents ($z_0$ to $z_2$) and $t$ is the last frame of $z_2$.}
\label{fig:history-packing}
\end{figure*}
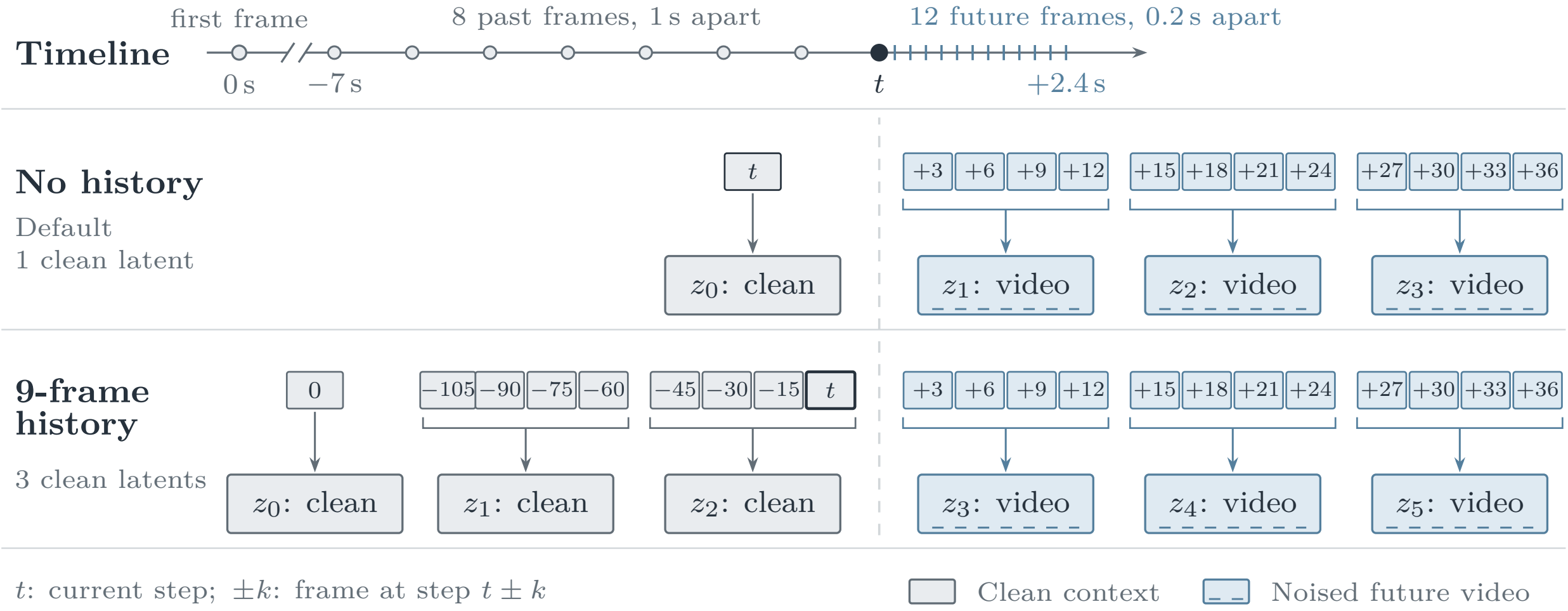

We next study the temporal context and prediction horizon of a \gls{wam}: how much observation history it should condition on, and how far and how densely into the future it should predict.

\paragraph{Sparse observation history.}
Default \glspl{wam} condition only on the current frame (one clean context latent), so occluded objects and task progress remain unobservable.
Following VPP2~\citep{guo2026vpp2} and the closely related Long-\gls{wam}~\citep{huang2026longwam}, we prepend the first frame of the episode plus eight past frames spaced 1\,s apart ending at the current step (Figure~\ref{fig:history-packing}).
Because the causal \gls{vae} encodes the first frame alone and groups subsequent frames in fours, this 7\,s history fits into three clean context latents instead of one ($1{,}440$ vs.\ $480$ context tokens for Wan~2.1).
We use the same sampling grid at test time.

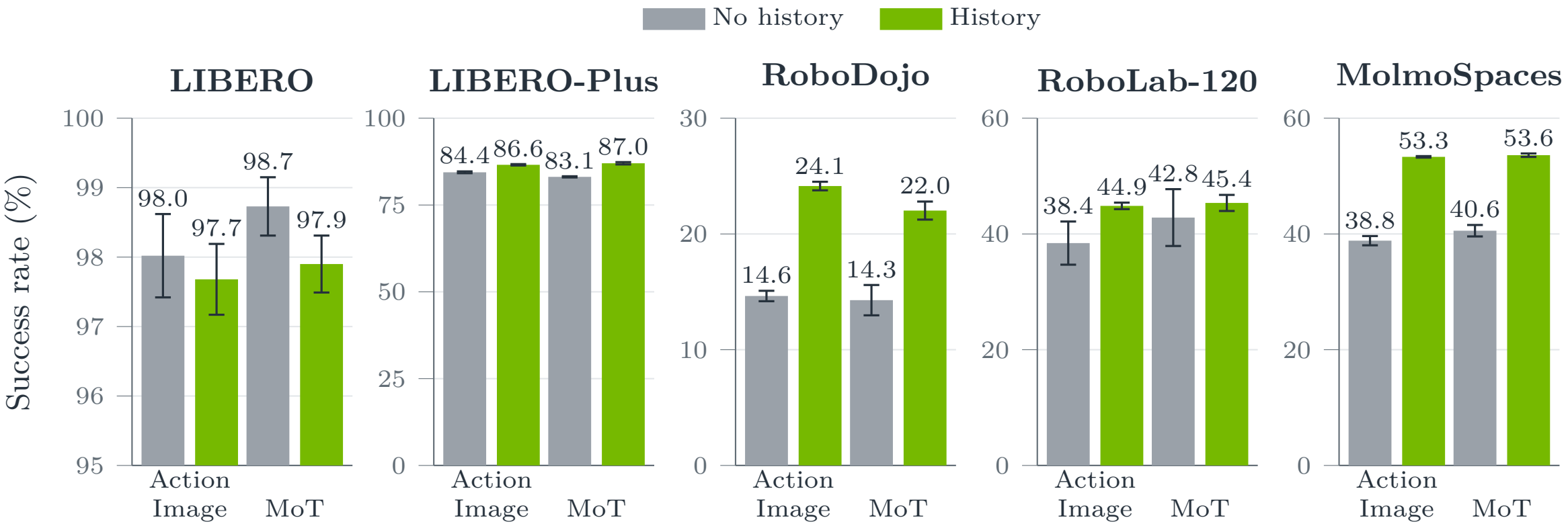
\begin{figure*}[t]
\centering
\begingroup
\pgfplotsset{
  vam plot/.style={axis x line*=bottom, axis y line*=left,
    x axis line style={color=vamMuted}, y axis line style={color=vamMuted},
    xtick style={draw=none}, ytick style={color=vamMuted}, ytick align=outside,
    ymajorgrids, grid style={color=vamGrid,line width=.4pt},
    tick label style={font=\scriptsize,color=vamMuted}, label style={font=\small,color=vamInk},
    title style={font=\small\bfseries,color=vamInk},
    legend style={draw=none,fill=none,font=\small,text=vamInk}},
  vam bars/.style={vam plot,
    legend image code/.code={\draw[##1,draw=none] (0cm,-0.1cm) rectangle (0.32cm,0.12cm);}},
  vam baseline/.style={fill=vamBaseline,draw=none,color=vamBaseline},
  vam ours/.style={fill=vamOurs,draw=none,color=vamOurs}}
\newcommand{\histval}[4]{\node[font=\scriptsize,text=vamInk,anchor=south,inner sep=1pt]
  at ([xshift=#1,yshift=1pt]axis cs:#2,#3) {#4};}
\newcommand{\histerr}[4]{%
  \draw[vamInk,line width=.6pt] ([xshift=#1]axis cs:#2,#3-#4) -- ([xshift=#1]axis cs:#2,#3+#4);
  \draw[vamInk,line width=.6pt] ([xshift=#1-2.2pt]axis cs:#2,#3-#4) -- ([xshift=#1+2.2pt]axis cs:#2,#3-#4);
  \draw[vamInk,line width=.6pt] ([xshift=#1-2.2pt]axis cs:#2,#3+#4) -- ([xshift=#1+2.2pt]axis cs:#2,#3+#4);}
\begin{tikzpicture}
\begin{groupplot}[group style={group size=5 by 1, horizontal sep=0.8cm},
  vam bars, ybar, /pgf/bar width=12pt, width=3.75cm, height=5.0cm,
  xmin=-0.55, xmax=1.55, xtick={0,1}, xticklabels={{Action\\Image},MoT},
  xticklabel style={font=\scriptsize,color=vamInk,align=center,text height=1.5ex}, ymin=0,
  title style={font=\small\bfseries,color=vamInk,yshift=-2pt}, clip=false]
\nextgroupplot[title={LIBERO}, ymin=95, ymax=100, ytick={95,96,97,98,99,100}, ylabel={Success rate (\%)}, clip=true,
  legend to name=histlegend, legend columns=-1,
  legend style={font=\scriptsize,/tikz/every even column/.append style={column sep=8pt}}]
\addplot[vam baseline, bar shift=-7.5pt, area legend] coordinates {(0,98.02) (1,98.73)}; \addlegendentry{No history}
\addplot[vam ours, bar shift=7.5pt, area legend] coordinates {(0,97.68) (1,97.90)}; \addlegendentry{History}
\histerr{-7.5pt}{0}{98.02}{0.60}\histerr{-7.5pt}{1}{98.73}{0.42}\histerr{7.5pt}{0}{97.68}{0.51}\histerr{7.5pt}{1}{97.90}{0.41}
\histval{-7.5pt}{0}{98.62}{98.0}\histval{-7.5pt}{1}{99.15}{98.7}\histval{7.5pt}{0}{98.19}{97.7}\histval{7.5pt}{1}{98.31}{97.9}
\nextgroupplot[title={LIBERO-Plus}, ymax=100, ytick={0,25,50,75,100}]
\addplot[vam baseline, bar shift=-7.5pt] coordinates {(0,84.42) (1,83.11)};
\addplot[vam ours, bar shift=7.5pt] coordinates {(0,86.58) (1,87.02)};
\histerr{-7.5pt}{0}{84.42}{0.26}\histerr{-7.5pt}{1}{83.11}{0.17}\histerr{7.5pt}{0}{86.58}{0.20}\histerr{7.5pt}{1}{87.02}{0.34}
\histval{-7.5pt}{0}{84.68}{84.4}\histval{-7.5pt}{1}{83.28}{83.1}\histval{7.5pt}{0}{86.78}{86.6}\histval{7.5pt}{1}{87.36}{87.0}
\nextgroupplot[title={RoboDojo}, ymax=30, ytick={0,10,20,30}]
\addplot[vam baseline, bar shift=-7.5pt] coordinates {(0,14.64) (1,14.28)};
\addplot[vam ours, bar shift=7.5pt] coordinates {(0,24.14) (1,22.02)};
\histerr{-7.5pt}{0}{14.64}{0.45}\histerr{-7.5pt}{1}{14.28}{1.31}\histerr{7.5pt}{0}{24.14}{0.37}\histerr{7.5pt}{1}{22.02}{0.78}
\histval{-7.5pt}{0}{15.09}{14.6}\histval{-7.5pt}{1}{15.59}{14.3}\histval{7.5pt}{0}{24.51}{24.1}\histval{7.5pt}{1}{22.80}{22.0}
\nextgroupplot[title={RoboLab-120}, ymax=60, ytick={0,20,40,60}]
\addplot[vam baseline, bar shift=-7.5pt] coordinates {(0,38.42) (1,42.83)};
\addplot[vam ours, bar shift=7.5pt] coordinates {(0,44.85) (1,45.36)};
\histerr{-7.5pt}{0}{38.42}{3.73}\histerr{-7.5pt}{1}{42.83}{4.91}\histerr{7.5pt}{0}{44.85}{0.56}\histerr{7.5pt}{1}{45.36}{1.39}
\histval{-7.5pt}{0}{42.15}{38.4}\histval{-7.5pt}{1}{47.74}{42.8}\histval{7.5pt}{0}{45.41}{44.9}\histval{7.5pt}{1}{46.75}{45.4}
\nextgroupplot[title={MolmoSpaces}, ymax=60, ytick={0,20,40,60}]
\addplot[vam baseline, bar shift=-7.5pt] coordinates {(0,38.84) (1,40.56)};
\addplot[vam ours, bar shift=7.5pt] coordinates {(0,53.32) (1,53.61)};
\histerr{-7.5pt}{0}{38.84}{0.80}\histerr{-7.5pt}{1}{40.56}{0.99}\histerr{7.5pt}{0}{53.32}{0.13}\histerr{7.5pt}{1}{53.61}{0.30}
\histval{-7.5pt}{0}{39.64}{38.8}\histval{-7.5pt}{1}{41.55}{40.6}\histval{7.5pt}{0}{53.45}{53.3}\histval{7.5pt}{1}{53.91}{53.6}
\end{groupplot}
\node[anchor=south] at ($(group c1r1.north west)!0.5!(group c5r1.north east)+(0,0.6)$) {\pgfplotslegendfromname{histlegend}};
\end{tikzpicture}
\endgroup
\caption{\textbf{Observation history improves or matches performance across challenging benchmarks, while slightly hurting saturated standard LIBERO.}
Success rate (\%) of Action Image and MoT WAMs (Wan~2.1 1.3B) with single-frame input (No history) vs.\ our three-latent sparse history (History) across LIBERO (note the zoomed $[95, 100]$ y-axis), LIBERO-Plus, RoboDojo, and zero-shot DROID real-to-sim evaluations on RoboLab-120 and MolmoSpaces (with frozen RynnBrain conditioning).
Bars show seed means with $\pm 1$ s.d.\ error bars where multiple seeds are evaluated.}
\label{fig:history_ablation}
\end{figure*}

Across \textsc{Action Image} and \textsc{MoT}, sparse history improves or matches performance on every challenging benchmark while staying within $0.8$ points on saturated LIBERO (Figure~\ref{fig:history_ablation}, see a detailed breakdown in Appendix Tables~\ref{tab:history_per_category}--\ref{tab:history_robolab_mo40}).
Across both models, success rises by $2.2$--$3.9$ points on LIBERO-Plus, $7.7$--$9.5$ points on RoboDojo, and $13.0$--$14.5$ points on MolmoSpaces.
On RoboDojo, memory tasks are responsible for large parts of the gain (solving \emph{cover blocks} and more than doubling \emph{match and pick from conveyor}), yet Generalization and Long-Horizon also improve for both models.
On RoboLab-120, history lifts \textsc{Action Image} by $6.5$ points (from $38.4\%$ to $44.9\%$) and \textsc{MoT} by $2.5$ points (from $42.8\%$ to $45.4\%$), a gain within the seed spread of \textsc{MoT} without history.
Per-task breakdowns (Appendix Table~\ref{tab:history_robolab_mo40}) show that history helps strongly on single-object picking, stacking, and spatial placement tasks, whereas clutter- and attribute-heavy selection tasks show no measurable gain.

Across RoboLab and MolmoSpaces, the largest gains occur on stacking and bin placement, where single-frame policies repeatedly retry the same missed grasp until timeout.
Adding history roughly halves empty grasps per episode (from $4.4$ to $2.1$ for \textsc{Action Image} and from $3.9$ to $2.2$ for \textsc{MoT}), reduces object drops, and shortens successful rollouts.
On RoboLab, this gain comes from the recent frames rather than frame 0, which suggests that history acts primarily as closed-loop feedback that lets the policy detect and correct failed grasps.
History is our costliest add-on in training compute: it expands the video sequence by $50\%$, raises training FLOPs by $51\%$--$59\%$, and adds $15$--$74$\,ms to compiled H100 latency at unchanged peak memory (Appendix Table~\ref{tab:wam_efficiency})

Beyond the observation history, the prediction horizon also affects success: predicting three future latents at stride 3 ($2.4$\,s) outperforms both shorter and longer horizons on DROID by $4.5$ to $8.8$ points on RoboLab-40 (single seed; Appendix~\ref{app:horizon}).

\begin{takeaway}{Sparse observation history improves success on memory and contact-rich tasks, and the imagination horizon has a clear optimum.}
\label{tk:sequence}
A three-latent history improves challenging benchmarks by up to $9.5$ points on RoboDojo and $14.5$ points on MolmoSpaces, at $51\%$--$59\%$ more training FLOPs.
The gain coincides with fewer empty-grasp retries per episode (from $4.4$ to $2.1$) and is largest on tasks that require short-term memory.
\end{takeaway}

\section{The WAMology-1 Recipe}
\label{sec:recipe}

Combining the strongest choices from Section~\ref{sec:experiments} gives one compact recipe: a pretrained Wan~2.1 (1.3B) backbone with $8\times$ spatial \gls{vae} (480 tokens per latent), frozen RynnBrain~1.1 (2B) conditioning, a three-latent sparse observation history, and three predicted future latents at stride 3 ($2.4$\,s).
We train it under the shared optimization and \gls{ema} protocol of Section~\ref{sec:setup}, starting from public video weights and \textbf{training solely on each target dataset without robot pretraining or mid-training} using a learning rate of $10^{-4}$ with 2{,}000 warmup steps and cosine decay.
We refer to this recipe as \motrynnhist{}.
It works with either of the two leading coupling architectures of Section~\ref{sec:architectures}, \textsc{MoT} and \textsc{Action Image}, and the experiments use \textsc{MoT}.
We compare our \gls{wam} against leading open-weight \glspl{vla} and \glspl{wam} on zero-shot DROID transfer (RoboLab-120, MolmoSpaces, MolmoSpaces-CommonSense) and RoboDojo, with full perturbed-LIBERO comparisons in Appendix Tables~\ref{tab:libero-plus-full-table}--\ref{tab:libero_pro}.

\usetikzlibrary{patterns}%
\begin{figure*}[t]
\centering
\colorlet{cbgreen}{vamOurs}
\colorlet{cbgreenlight}{vamVideoEdge}
\definecolor{cbgrey}{HTML}{C9C9D1}
\definecolor{cbedge}{HTML}{8D8D99}
\definecolor{cbink}{HTML}{1F2430}
\tikzset{
  cbmot/.style={fill=cbgreen},
  cbaimg/.style={fill=cbgreenlight},
  cbpre/.style={fill=cbgrey},
  cbnopre/.style={draw=cbedge, line width=0.3pt, pattern=north east lines, pattern color=cbedge},
  cbgrid/.style={black!8, line width=0.3pt},
  cbaxis/.style={cbink, line width=0.4pt},
  cbtick/.style={font=\fontsize{7}{8}\selectfont, anchor=north, inner sep=1.5pt, text=cbink},
  cblabel/.style={font=\fontsize{7}{8}\selectfont, anchor=east, inner sep=2pt, text=cbink},
  cbourlabel/.style={cblabel, font=\fontsize{7}{8}\selectfont\bfseries, text=cbgreen},
  cbval/.style={font=\fontsize{7}{8}\selectfont, anchor=west, inner sep=1.5pt, text=black!60},
  cbourval/.style={cbval, font=\fontsize{7}{8}\selectfont\bfseries, text=cbgreen},
  cbaimglabel/.style={cbourlabel, text=cbgreenlight},
  cbaimgval/.style={cbourval, text=cbgreenlight},
  cbbadge/.style={font=\fontsize{7}{8}\selectfont\bfseries, anchor=south west, text=white, fill=cbgreen, rounded corners=1.5pt, inner sep=2pt},
  cbtitle/.style={font=\fontsize{7}{8}\selectfont\bfseries, anchor=south west, inner sep=0pt, text=cbink},
}
\begin{tikzpicture}
\begin{scope}[shift={(0.67\linewidth,0pt)}, x=0.004500\linewidth, y=9.818pt]
\draw[cbgrid] (0,0) -- (0,11);
\node[cbtick] at (0,0) {0};
\draw[cbgrid] (20,0) -- (20,11);
\node[cbtick] at (20,0) {20};
\draw[cbgrid] (40,0) -- (40,11);
\node[cbtick] at (40,0) {40};
\draw[cbgrid] (60,0) -- (60,11);
\node[cbtick] at (60,0) {60};
\draw[cbaxis] (0,0) -- (60,0);
\node[cbtick, yshift=-9pt] at (30.0,0) {success rate (\%)};
\path[cbmot] (0,10.15) rectangle (49.9,10.85);
\node[cbourlabel] at (0,10.5) {WAMology-1};
\node[cbourval] at (49.9,10.5) {49.9};
\path[cbpre] (0,9.15) rectangle (46.2,9.85);
\node[cblabel] at (0,9.5) {Praxis-1 (27.3B)};
\node[cbval] at (46.2,9.5) {46.2};
\path[cbpre] (0,8.15) rectangle (42.9,8.85);
\node[cblabel] at (0,8.5) {FLUX 3 Action (7B)};
\node[cbval] at (42.9,8.5) {42.9};
\path[cbpre] (0,7.15) rectangle (36.8,7.85);
\node[cblabel] at (0,7.5) {Cosmos 3-Nano (16B)};
\node[cbval] at (36.8,7.5) {36.8};
\path[cbpre] (0,6.15) rectangle (28.0,6.85);
\node[cblabel] at (0,6.5) {$\pi_{0.5}$ (3.3B)};
\node[cbval] at (28.0,6.5) {28.0};
\path[cbnopre] (0,5.15) rectangle (25.7,5.85);
\node[cblabel] at (0,5.5) {DreamZero (14B)};
\node[cbval] at (25.7,5.5) {25.7};
\path[cbpre] (0,4.15) rectangle (22.9,4.85);
\node[cblabel] at (0,4.5) {Cosmos 3-Edge (4B)};
\node[cbval] at (22.9,4.5) {22.9};
\path[cbpre] (0,3.15) rectangle (15.5,3.85);
\node[cblabel] at (0,3.5) {$\pi_0$-FAST (3B)};
\node[cbval] at (15.5,3.5) {15.5};
\path[cbpre] (0,2.15) rectangle (7.2,2.85);
\node[cblabel] at (0,2.5) {GR00T N1.6 (3B)};
\node[cbval] at (7.2,2.5) {7.2};
\path[cbpre] (0,1.15) rectangle (5.0,1.85);
\node[cblabel] at (0,1.5) {$\pi_0$ (3.3B)};
\node[cbval] at (5.0,1.5) {5.0};
\path[cbnopre] (0,0.15) rectangle (3.4,0.85);
\node[cblabel] at (0,0.5) {PaliGemma-binning (3B)};
\node[cbval] at (3.4,0.5) {3.4};
\node[cbbadge, yshift=3pt, xshift=-0.15\linewidth] at (0,11) {\#1 of 11};
\node[cbtitle, yshift=14pt, xshift=-0.15\linewidth] at (0,11) {RoboLab-120 $\cdot$ open weights};
\end{scope}
\begin{scope}[shift={(0.17\linewidth,-170pt)}, x=0.004219\linewidth, y=10.800pt]
\draw[cbgrid] (0,0) -- (0,10);
\node[cbtick] at (0,0) {0};
\draw[cbgrid] (20,0) -- (20,10);
\node[cbtick] at (20,0) {20};
\draw[cbgrid] (40,0) -- (40,10);
\node[cbtick] at (40,0) {40};
\draw[cbgrid] (60,0) -- (60,10);
\node[cbtick] at (60,0) {60};
\draw[cbaxis] (0,0) -- (64,0);
\node[cbtick, yshift=-9pt] at (32.0,0) {success rate (\%)};
\path[cbmot] (0,9.15) rectangle (53.6,9.85);
\node[cbourlabel] at (0,9.5) {WAMology-1};
\node[cbourval] at (53.6,9.5) {53.6};
\path[cbpre] (0,8.15) rectangle (49.5,8.85);
\node[cblabel] at (0,8.5) {ZoeInside-VLA};
\node[cbval] at (49.5,8.5) {49.5};
\path[cbpre] (0,7.15) rectangle (39.0,7.85);
\node[cblabel] at (0,7.5) {Cosmos 3-Nano};
\node[cbval] at (39.0,7.5) {39.0};
\path[cbpre] (0,6.15) rectangle (38.6,6.85);
\node[cblabel] at (0,6.5) {WALL-OSS-0.5};
\node[cbval] at (38.6,6.5) {38.6};
\path[cbpre] (0,5.15) rectangle (27.8,5.85);
\node[cblabel] at (0,5.5) {PRTS-Droid};
\node[cbval] at (27.8,5.5) {27.8};
\path[cbpre] (0,4.15) rectangle (25.9,4.85);
\node[cblabel] at (0,4.5) {MolmoAct2};
\node[cbval] at (25.9,4.5) {25.9};
\path[cbpre] (0,3.15) rectangle (22.8,3.85);
\node[cblabel] at (0,3.5) {Psi-R2};
\node[cbval] at (22.8,3.5) {22.8};
\path[cbpre] (0,2.15) rectangle (22.4,2.85);
\node[cblabel] at (0,2.5) {FoveaVLA-Dual};
\node[cbval] at (22.4,2.5) {22.4};
\path[cbpre] (0,1.15) rectangle (17.8,1.85);
\node[cblabel] at (0,1.5) {$\pi_{0.5}$};
\node[cbval] at (17.8,1.5) {17.8};
\path[cbpre] (0,0.15) rectangle (10.2,0.85);
\node[cblabel] at (0,0.5) {LAP-VLA};
\node[cbval] at (10.2,0.5) {10.2};
\node[cbbadge, yshift=3pt, xshift=-0.15\linewidth] at (0,10) {\#1 of 10};
\node[cbtitle, yshift=14pt, xshift=-0.15\linewidth] at (0,10) {MolmoSpaces $\cdot$ 9-task mean};
\end{scope}
\begin{scope}[shift={(0.67\linewidth,-170pt)}, x=0.008710\linewidth, y=18.000pt]
\draw[cbgrid] (0,0) -- (0,6);
\node[cbtick] at (0,0) {0};
\draw[cbgrid] (10,0) -- (10,6);
\node[cbtick] at (10,0) {10};
\draw[cbgrid] (20,0) -- (20,6);
\node[cbtick] at (20,0) {20};
\draw[cbgrid] (30,0) -- (30,6);
\node[cbtick] at (30,0) {30};
\draw[cbaxis] (0,0) -- (31,0);
\node[cbtick, yshift=-9pt] at (15.5,0) {success rate (\%)};
\path[cbmot] (0,5.15) rectangle (26.2,5.85);
\node[cbourlabel] at (0,5.5) {WAMology-1};
\node[cbourval] at (26.2,5.5) {26.2};
\path[cbpre] (0,4.15) rectangle (7.5,4.85);
\node[cblabel] at (0,4.5) {$\pi_{0.5}$};
\node[cbval] at (7.5,4.5) {7.5};
\path[cbpre] (0,3.15) rectangle (7.2,3.85);
\node[cblabel] at (0,3.5) {MolmoAct2};
\node[cbval] at (7.2,3.5) {7.2};
\path[cbnopre] (0,2.15) rectangle (6.6,2.85);
\node[cblabel] at (0,2.5) {DreamZero};
\node[cbval] at (6.6,2.5) {6.6};
\path[cbpre] (0,1.15) rectangle (3.3,1.85);
\node[cblabel] at (0,1.5) {$\pi_0$-FAST};
\node[cbval] at (3.3,1.5) {3.3};
\path[cbpre] (0,0.15) rectangle (1.9,0.85);
\node[cblabel] at (0,0.5) {$\pi_0$};
\node[cbval] at (1.9,0.5) {1.9};
\node[cbbadge, yshift=3pt, xshift=-0.15\linewidth] at (0,6) {\#1 of 6};
\node[cbtitle, yshift=14pt, xshift=-0.15\linewidth] at (0,6) {MolmoSpaces-CS};
\end{scope}
\begin{scope}[shift={(0.17\linewidth,0pt)}, x=0.005400\linewidth, y=8.307pt]
\draw[cbgrid] (0,0) -- (0,13);
\node[cbtick] at (0,0) {0};
\draw[cbgrid] (20,0) -- (20,13);
\node[cbtick] at (20,0) {20};
\draw[cbgrid] (40,0) -- (40,13);
\node[cbtick] at (40,0) {40};
\draw[cbaxis] (0,0) -- (50,0);
\node[cbtick, yshift=-9pt] at (25.0,0) {success rate (\%)};
\path[cbpre] (0,12.15) rectangle (42.35,12.85);
\node[cblabel] at (0,12.5) {Logic-S0.5};
\node[cbval] at (42.35,12.5) {42.4};
\path[cbpre] (0,11.15) rectangle (32.26,11.85);
\node[cblabel] at (0,11.5) {VPP2};
\node[cbval] at (32.26,11.5) {32.3};
\path[cbpre] (0,10.15) rectangle (23.91,10.85);
\node[cblabel] at (0,10.5) {InternW0-$\Delta$};
\node[cbval] at (23.91,10.5) {23.9};
\path[cbmot] (0,9.15) rectangle (23.80,9.85);
\node[cbourlabel] at (0,9.5) {WAMology-1};
\node[cbourval] at (23.80,9.5) {23.8};
\path[cbpre] (0,8.15) rectangle (19.34,8.85);
\node[cblabel] at (0,8.5) {DM0.5};
\node[cbval] at (19.34,8.5) {19.3};
\path[cbpre] (0,7.15) rectangle (14.88,7.85);
\node[cblabel] at (0,7.5) {Galaxea G0.5};
\node[cbval] at (14.88,7.5) {14.9};
\path[cbpre] (0,6.15) rectangle (13.93,6.85);
\node[cblabel] at (0,6.5) {Xiaomi-Robotics-1};
\node[cbval] at (13.93,6.5) {13.9};
\path[cbpre] (0,5.15) rectangle (11.92,5.85);
\node[cblabel] at (0,5.5) {OpenWAM-$\alpha$};
\node[cbval] at (11.92,5.5) {11.9};
\path[cbnopre] (0,4.15) rectangle (10.34,4.85);
\node[cblabel] at (0,4.5) {HWM-CogWAM};
\node[cbval] at (10.34,4.5) {10.3};
\path[cbnopre] (0,3.15) rectangle (9.27,3.85);
\node[cblabel] at (0,3.5) {SimpleMemVLA};
\node[cbval] at (9.27,3.5) {9.3};
\path[cbnopre] (0,2.15) rectangle (8.87,2.85);
\node[cblabel] at (0,2.5) {ResWAM};
\node[cbval] at (8.87,2.5) {8.9};
\path[cbpre] (0,1.15) rectangle (8.8,1.85);
\node[cblabel] at (0,1.5) {Hy-Embodied-0.5};
\node[cbval] at (8.8,1.5) {8.8};
\path[cbpre] (0,0.15) rectangle (8.04,0.85);
\node[cblabel] at (0,0.5) {Spatial Forcing};
\node[cbval] at (8.04,0.5) {8.0};
\node[cbbadge, yshift=3pt, xshift=-0.15\linewidth] at (0,13) {\#1 of 4 w/o robot pretraining};
\node[cbtitle, yshift=14pt, xshift=-0.15\linewidth] at (0,13) {RoboDojo $\cdot$ overall success};
\end{scope}
\end{tikzpicture}

\vspace{2pt}
{\fontsize{7.5}{9}\selectfont
\tikz[baseline=0.2ex]\path[cbmot] (0,0) rectangle (0.32,0.16);~WAMology-1 (1.3B)\quad
\tikz[baseline=0.2ex]\path[cbnopre] (0,0) rectangle (0.32,0.16);~No robot pretraining or mid-training\quad
\tikz[baseline=0.2ex]\path[cbpre] (0,0) rectangle (0.32,0.16);~Robot pretraining or mid-training (or not reported)
}
\caption{\textbf{One 1.3B recipe without robot pretraining ranks first on RoboLab-120 and on both MolmoSpaces evaluations, and first of four models without robot pretraining on RoboDojo.}
We show the success rates of our recipe (WAMology-1, green) against models with (grey) and without (hatched) robot pretraining or mid-training.
RoboLab-120 includes open-weight policies that do not train on RoboLab data, and MolmoSpaces-CS denotes MolmoSpaces-CommonSense.
Our results are self-evaluated, and baseline results are taken from the respective leaderboards and papers.}
\label{fig:community_benchmarks}
\end{figure*}
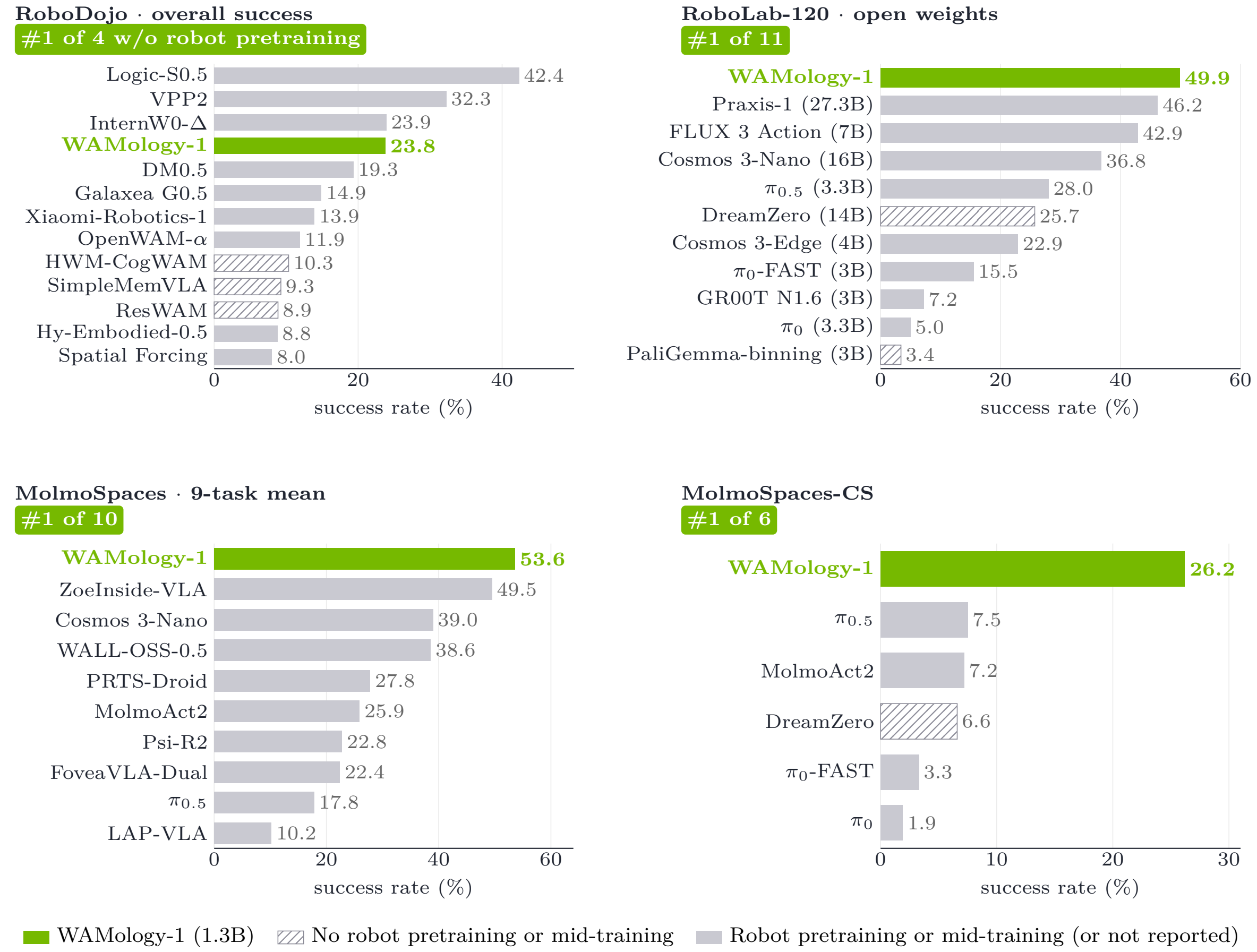
\begin{figure}[t]
\centering
\colorlet{paretogreen}{vamOurs}%
\colorlet{paretogreenlight}{vamVideoEdge}%
\colorlet{paretogrey}{vamGreyDark}
\colorlet{paretoink}{vamInk}
\pgfplotsset{
  paretoaxis/.style={
    width=0.62\linewidth, height=0.36\linewidth, scale only axis,
    xmin=0.08, xmax=300, ymin=0,
    xlabel={training compute (ZFLOPs $=10^{21}$ FLOPs, log scale)},
    axis x line*=bottom, axis y line*=left,
    grid=major, grid style={vamGrid},
    tick label style={font=\footnotesize}, label style={font=\footnotesize},
    title style={font=\small, at={(0,1)}, anchor=south west, yshift=24pt, inner sep=0pt},
    clip=false,
  },
  paretotop/.style={
    width=0.395\linewidth, height=0.34\linewidth, scale only axis,
    ymin=0, axis x line*=top, axis y line=none,
    xlabel={$\approx$ GB300 GPU-days at 40\% of dense BF16 peak},
    tick label style={font=\footnotesize}, label style={font=\footnotesize},
  },
}
\tikzset{
  front/.style={paretoink, line width=0.6pt},
  basebar/.style={paretogrey, line width=1pt},
  lowerarrow/.style={paretogrey, ->, line width=0.6pt},
  basedot/.style={circle, fill=paretogrey, draw=white, line width=0.4pt, inner sep=1.5pt},
  motdot/.style={circle, fill=paretogreen, draw=white, line width=0.5pt, inner sep=2.4pt},
  aimgdot/.style={rectangle, rotate=45, fill=paretogreenlight, draw=white, line width=0.5pt, inner sep=2.9pt},
  baselabel/.style={font=\footnotesize, text=paretoink, inner sep=1pt},
  ourlabel/.style={font=\footnotesize\bfseries, text=vamOursDark, inner sep=1pt},
}
\begin{tikzpicture}
\begin{axis}[xmode=log, paretoaxis, at={(0,0)}, ymax=58, ylabel={RoboLab-120 success rate (\%)}]
\draw[front, dashed] (axis cs:0.4368,0) -- (axis cs:0.4368,15.5) -- (axis cs:0.4993,15.5);
\draw[front, dashed] (axis cs:0.4993,15.5) -- (axis cs:0.4993,28) -- (axis cs:2.51,28);
\draw[front] (axis cs:2.51,28) -- (axis cs:2.51,49.9) -- (axis cs:300,49.9);
\node[basedot] at (axis cs:38.3,46.2) {};
\node[baselabel, anchor=west] at (axis cs:43,46.2) {Praxis-1 (27.3B)};
\draw[basebar] (axis cs:42.64,36.8) -- (axis cs:129,36.8);
\draw[basebar, line width=0.8pt] (axis cs:42.64,36.1) -- (axis cs:42.64,37.5);
\draw[basebar, line width=0.8pt] (axis cs:129,36.1) -- (axis cs:129,37.5);
\node[basedot] at (axis cs:74.17,36.8) {};
\node[baselabel, anchor=north] at (axis cs:74.17,35.6) {Cosmos 3-Nano (16B)};
\node[basedot] at (axis cs:17.14,25.7) {};
\node[baselabel] at (axis cs:17.14,29.22) {DreamZero (14B)};
\draw[lowerarrow] (axis cs:3.874,21.62) -- (axis cs:8.648,21.62);
\node[basedot] at (axis cs:3.459,22.9) {};
\node[baselabel, anchor=north] at (axis cs:3.459,20.5) {Cosmos 3-Edge (4B)};
\draw[lowerarrow] (axis cs:0.5592,26.72) -- (axis cs:1.248,26.72);
\node[basedot] at (axis cs:0.4993,28) {};
\node[baselabel, anchor=south west] at (axis cs:0.3096,28.9) {$\pi_{0.5}$ (3.3B)};
\draw[lowerarrow] (axis cs:0.4893,14.22) -- (axis cs:1.092,14.22);
\node[basedot] at (axis cs:0.4368,15.5) {};
\node[baselabel, anchor=west] at (axis cs:1.179,14.2) {$\pi_0$-FAST (3B)};
\node[motdot] at (axis cs:2.51,49.9) {};
\node[ourlabel, anchor=east] at (axis cs:2.19,49.9) {WAMology-1 (1.3B)};
\draw[vamOursDark, <->, line width=0.7pt] (axis cs:2.51,53.5) -- (axis cs:38.3,53.5);
\draw[vamOursDark, densely dotted, line width=0.4pt] (axis cs:2.51,51.1) -- (axis cs:2.51,53.5);
\draw[vamOursDark, densely dotted, line width=0.4pt] (axis cs:38.3,47.4) -- (axis cs:38.3,53.5);
\node[ourlabel] at (axis cs:9.8,55.9) {about 15$\times$ less compute (49.9\% vs.\ 46.2\%)};
\end{axis}

\end{tikzpicture}

\vspace{2pt}
{\footnotesize
\tikz[baseline=-0.6ex]\node[motdot] {};~WAMology-1\quad
\tikz[baseline=-0.6ex]{\draw[basebar] (0,0)--(0.5,0); \node[basedot] at (0.25,0) {};}~Baseline\quad
\tikz[baseline=-0.6ex]\draw[lowerarrow] (0,0)--(0.5,0);~Lower bound\quad
\tikz[baseline=-0.6ex]\draw[front] (0,0)--(0.5,0);~Pareto front
}
\caption{\textbf{Our 1.3B recipe exceeds the success rate of the best open-weight policy on RoboLab-120 with about 15 times less training compute.}
We plot success rate against robot-stage training compute (robot mid-training plus DROID training), estimated for every model as $6 \cdot N \cdot T$ backbone FLOPs (Appendix~\ref{app:compute}).
Our model is charged up to its evaluated checkpoint.
Bars mark ranges where a training stage is only partly reported, and arrows mark lower bounds, where a training stage is unreported.}
\label{fig:pareto_compute}
\end{figure}
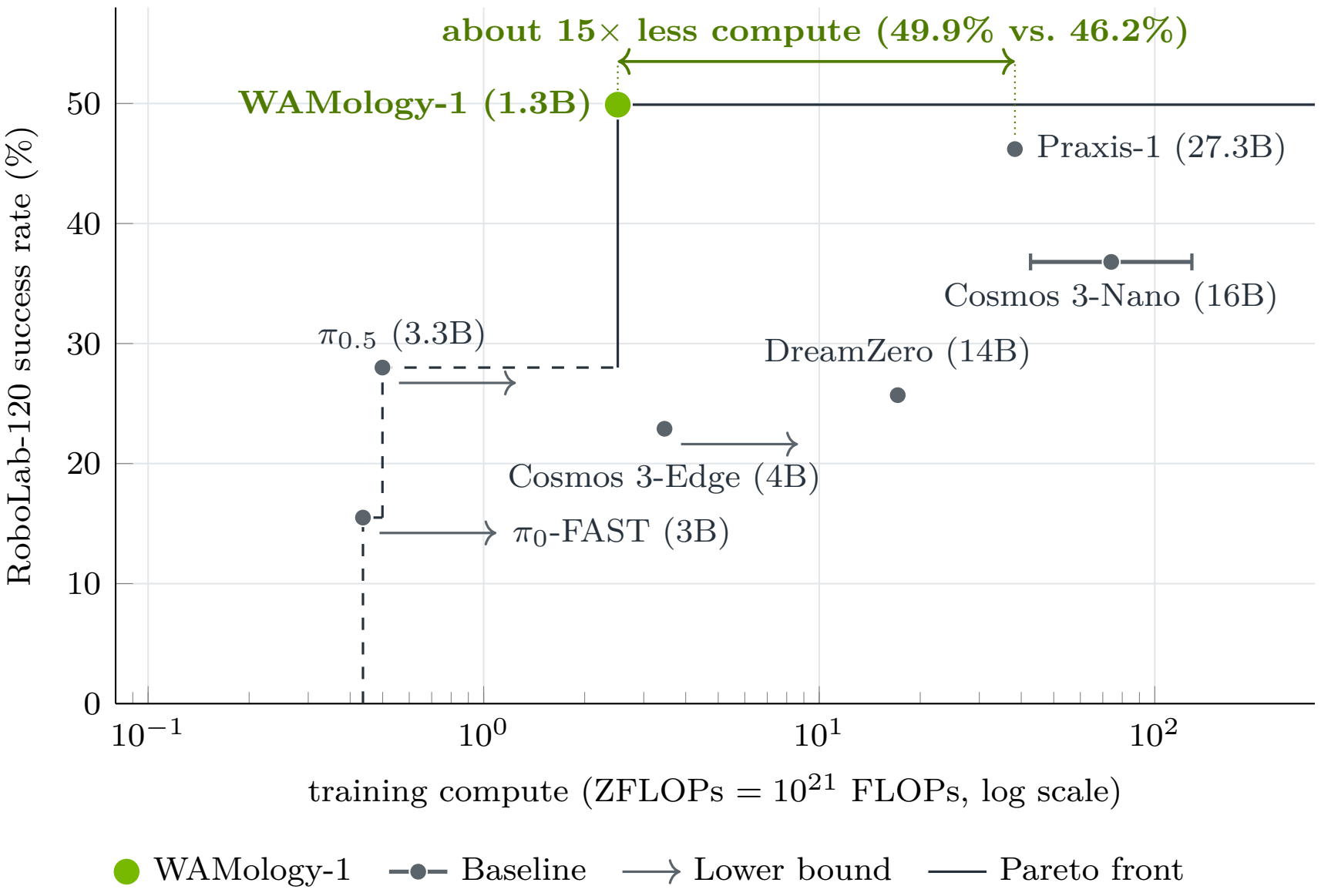

\subsection{Performance in Simulated Benchmarks}
Figure~\ref{fig:community_benchmarks} summarizes the results.
On RoboLab-120, \motrynnhist{} ($49.9\%$) ranks first among open-weight zero-shot models without RoboLab training data.
It surpasses Praxis-1~\citep{gupta2026praxis} ($46.2\%$, a 27B MoE with $2.8$B active parameters mid-trained on 2.2--3.3T tokens of egocentric human and robot video) by $3.7$ points.
It also surpasses FLUX~3 Action~\citep{bfl2026flux3} ($42.9\%$, a 7B model mid-trained for 724k steps on gaming, egocentric, handheld, and 14-embodiment teleoperation data), Cosmos~3-Nano~\citep{nvidia2026cosmos3} ($36.8\%$), and $\pi_{0.5}$~\citep{pi2025pi05} ($28.0\%$)~\citep{yang2026robolab}.

The same recipe trained on DROID transfers zero-shot to MolmoSpaces: on the 9-task mean, \motrynnhist{} ($53.6\%$) outperforms the strongest baseline, ZoeInside-\gls{vla} ($49.5\%$), as well as Cosmos~3-Nano ($39.0\%$).
On MolmoSpaces-CommonSense, it reaches $26.2\%$ and outperforms the best baseline $\pi_{0.5}$ ($7.5\%$) by $18.7$ points ($3.5\times$) on tasks that require commonsense reasoning over occluded and covered targets.
On RoboDojo, \motrynnhist{} ($23.8\%$) leads all models without robot pretraining (next best: $10.3\%$) and matches InternW0-$\Delta$~\citep{miao2026internw0} ($23.9\%$, a 5B Wan~2.2 \gls{mot} model with frozen RynnBrain, pretrained on over 20{,}000 hours of robot and human data across 256 A800 GPUs).
Large robot-pretrained models still lead RoboDojo overall, with VPP2~\citep{guo2026vpp2} (Wan~14B) at $32.3\%$ and the top leaderboard entry at $42.4\%$.

\paragraph{Total training compute.}
Figure~\ref{fig:pareto_compute} plots RoboLab-120 success against robot-stage training compute (robot mid-training plus benchmark fine-tuning), estimated as $6 \cdot N \cdot T$ backbone FLOPs (Appendix~\ref{app:compute}).
\motrynnhist{} uses $2.5$\,ZFLOPs up to its evaluated checkpoint versus about $38$\,ZFLOPs for Praxis-1, and it reaches higher success with about $15\times$ less compute.
On RoboDojo, it uses $0.41$\,ZFLOPs to match InternW0-$\Delta$ ($\ge 17.3$\,ZFLOPs, ${\ge}42\times$ more compute), while VPP2 gains $8.5$ points at $\ge 19.7$\,ZFLOPs (${>}48\times$ more compute).
Our recipe thus defines the low-compute Pareto front on both benchmarks.

\paragraph{Per-sample compute and serving profile.}
Appendix Table~\ref{tab:wam_efficiency} breaks down per-sample training FLOPs, compiled H100 serving latency, and GPU memory across our design axes.
Three trade-offs stand out.
First, token count governs training FLOPs more than parameter count: sparse history ($+50\%$ video tokens) adds $51\%$--$59\%$ FLOPs, frozen RynnBrain adds only $5\%$--$6\%$, and a 5B \gls{dit} at 120 tokens costs less to train than a 1.3B \gls{dit} at 480 tokens ($31.2$ vs.\ $41.2$\,TFLOPs).
Second, serving latency does not mirror training FLOPs: single-backbone designs serve fastest ($148$--$156$\,ms), \textsc{\gls{mot}} is slower ($230$\,ms), and the frozen \gls{vlm} adds $57$--$65$\,ms despite its small FLOP share.
Third, the full recipe remains practical on one H100 GPU.
In the benchmark setting, it serves an action chunk in $365$\,ms ($20.7$\,GiB).
In a low-latency setting with two denoising steps and context-only \gls{vae} encoding, this time drops to $208$\,ms, or about $5$\,Hz chunk updates.

Overall, a 1.3B video backbone with this recipe outperforms mid-trained policies with 7B to 27B parameters on RoboLab-120, with about $15\times$ less robot-stage training compute than the strongest of them.

\subsection{Real-World Results}
\label{sec:rw}

Following the protocol of Section~\ref{sec:real_setup}, we evaluate three of our models on the real robot: \motrynnhist{}, the recipe model; \motrynn{}, the same model without observation history; and \dinowam{}, which is trained from scratch on DROID alone and predicts DINOv2 features instead of \gls{vae} latents (Section~\ref{sec:visual_rep}).
The eight tasks are listed in Appendix Table~\ref{tab:rw_tasks}.

Table~\ref{tab:rw_results} shows the results.
\motrynnhist{} achieves the highest average success rate ($80\%$), ahead of DreamZero ($71\%$), Cosmos~3-Nano ($62\%$), and $\pi_{0.5}$ ($46\%$).
The gap is largest on stirring ($80\%$ vs.\ $60\%$ for the next best policy), pouring ($85\%$ vs.\ $55\%$), and the multi-step orange and lid task ($70\%$ vs.\ $40\%$).
On the single-step pick-and-place tasks, the gaps are smaller, and \motrynnhist{} is not the best policy on drill in bin ($90\%$ vs.\ $100\%$) and marker in cup ($75\%$ vs.\ $80\%$).

Most of this advantage comes with observation history.
\motrynn{} reaches $61\%$ on average, and the model with history reaches $80\%$, with the largest improvements on the same three tasks.
The two models also differ in the number of actions executed per chunk (15 with history and 24 without).
Towel folding is the exception: the model without history succeeds in all 20 trials, and the model with history in 15.

\dinowam{} reaches $45\%$ and is close to $\pi_{0.5}$ ($46\%$), although its \gls{dit} is trained from scratch on DROID alone.
Appendix Table~\ref{tab:policy-metrics-per-task} reports the progress score, end-effector speed, and jerk for each task.
\begin{table*}[t]
\centering
\small
\setlength{\tabcolsep}{2pt}
\begin{tabular*}{\textwidth}{@{\extracolsep{\fill}}l c cccccccc c c@{}}
\toprule
 & & \multicolumn{8}{c}{Success rate per task (\%) $\uparrow$} & Average & Inference \\
\cmidrule(lr){3-10}
Policy & History & Fruit & Drill & Marker & \makecell{Orange\\ \& lid} & Stir & Pour & Towel & \makecell{Pan\\ lid} & (\%) $\uparrow$ & (ms) $\downarrow$ \\
\midrule
$\pi_{0.5}$   & --         & 50.0 & 70.0 & 65.0 & 15.0 & 5.0 & 20.0 & 65.0 & 80.0 & 46.3 & \textbf{17} \\
Cosmos~3-Nano & --        & 55.0 & \textbf{100.0} & 65.0 & 5.0 & 40.0 & 35.0 & \textbf{100.0} & \textbf{95.0} & 61.9 & 399 \\
DreamZero     & \checkmark & 60.0 & 95.0 & \textbf{80.0} & 35.0 & 60.0 & 55.0 & \textbf{100.0} & 85.0 & 71.3 & 1974 \\
\midrule
WAMology-1-DINO & --         & 40.0 & 50.0 & 70.0 & 40.0 & 20.0 & 15.0 & 70.0 & 55.0 & 45.0 & 156 \\
WAMology-1 (MoT)    & --         & \textbf{70.0} & 65.0 & \textbf{80.0} & 35.0 & 10.0 & 45.0 & \textbf{100.0} & 80.0 & 60.6 & 238 \\
WAMology-1 (MoT)    & \checkmark & \textbf{70.0} & 90.0 & 75.0 & \textbf{70.0} & \textbf{80.0} & \textbf{85.0} & 75.0 & \textbf{95.0} & \textbf{80.0} & 237 \\
\bottomrule
\end{tabular*}
\caption{\textbf{WAMology-1 with observation history reaches the highest average success rate on the real robot.} We report the success rate on each task over 20 initial conditions, the average success rate over all 160 trials, and the mean model inference time per action chunk on an NVIDIA GB300. \emph{History} marks policies that condition on past observations. WAMology-1-DINO is trained from scratch on DROID and predicts DINOv2 features (Section~\ref{sec:visual_rep}). A pouring trial counts as a success when at least 80\% of the beans reach the bowl. The best value in each column is in bold. Table~\ref{tab:policy-metrics-per-task} reports progress scores, motion metrics, and confidence intervals for each task.}
\label{tab:rw_results}
\end{table*}
\section{Conclusion}
\label{sec:conclusion}

We presented a large-scale systematic study of the world action model design space across three data sources.
We performed in-domain, perturbed, and zero-shot closed-loop evaluations in simulation, and we validated our findings in real-world experiments on a Franka robot.
Our results separate the design choices that drive task success from those that matter mainly for compute and simplicity.

The world-modeling components matter most: video pretraining, the video loss, and test-time future conditioning all improve success.
However, small, saturated benchmarks such as LIBERO hide much of their effect.
The effect becomes clear when we train on the larger DROID dataset and evaluate zero-shot on the more challenging RoboLab and MolmoSpaces benchmarks.
On RoboDojo and DROID, removing the video loss hurts more than skipping video pretraining, although video pretraining is usually credited as the main driver of \gls{wam} success.

Observation history, VAE spatial compression, semantic prediction targets, and frozen \gls{vlm}  features also strongly affect success.
Semantic targets are valuable when the video backbone is trained from scratch: a 5B DiT trained from scratch on DROID to predict frozen DINOv2 features instead of Wan VAE latents reaches up to $35.0\%$ on RoboLab-120 and outperforms the pretrained $\pi_{0.5}$ and DreamZero.
In contrast, in a controlled comparison that matches data and all other components, the coupling architecture changes inference time and training cost far more than success.
Most training hyperparameters change success by only a few percentage points, and no single action representation dominates across setups.

Combining the most effective choice along each axis yields a single \gls{wam} recipe.
Trained only on DROID, our 1.3B model reaches $49.9\%$ on RoboLab-120 and $53.6\%$ on MolmoSpaces.
It ranks first on both benchmarks and outperforms larger policies that rely on robot mid-training, with $15\times$ less training compute than the next-best model.
On RoboDojo, the same recipe without the \gls{vlm} achieves the highest success among policies without robot pretraining.
On a real Franka robot, the recipe model reaches $80\%$ average success on eight tasks, ahead of DreamZero ($71\%$), Cosmos~3-Nano ($62\%$), and $\pi_{0.5}$ ($46\%$).

Our study also has limitations that point to natural next steps.
First, varying one axis at a time isolates the effect of each design choice and makes a study of this scale tractable, and a natural extension is to study how some of these choices interact.
Second, our experiments focus on Wan video diffusion backbones up to 5B parameters and single-dataset training with up to 350 hours of robot data.
Whether the same trade-offs hold at larger scales such as Wan~14B or under multi-embodiment robot mid-training remains open.

Our findings suggest several directions for future work.
Because the coupling architecture mainly sets compute cost, we encourage future work to compare new architectures under matched data and training conditions, and to direct architecturals toward compute-efficient, real-time-capable models.
The benefit of sparse observation history calls for better memory mechanisms that handle both short- and long-term context.
Finally, the surprisingly competitive results of semantic prediction targets even without video pretraining motivate revisiting visual representation learning for robotics.
Such representations and tokenizers should preserve the fine-grained spatial and semantic detail needed for control, instead of reusing those built for computer vision and pixel reconstruction.

\section*{Acknowledgments}
We thank Ankit Goyal, Daniel Palenicek, and Jiaxu Xing for helpful discussions, and Anqi Li, Claudia P\'erez-D'Arpino, and Rowland O'Flaherty for their feedback on the manuscript.

{
  \small
  \bibliographystyle{unsrt}
  \bibliography{bibliography}
}

\appendix
\newpage
\startcontents[appendix]
\section*{Appendix Contents}
\printcontents[appendix]{}{1}{\setcounter{tocdepth}{2}}

\section{Practical Recommendations}
\label{app:recommendations}

We summarize the findings of Section~\ref{sec:experiments} as recommendations for building a WAM under a limited compute budget.
Each recommendation points to the section that holds the evidence.

\begin{enumerate}
    \item \textbf{Keep all three world-modeling components.} Start from pretrained video weights, keep the video loss, and let the action head read the predicted future. On DROID, removing any one of them costs between $21.5$ and $32.7$ points on RoboLab-40, and pretrained weights help only when the video loss stays on (Section~\ref{sec:world_modeling}).
    \item \textbf{Do not judge design choices on saturated benchmarks alone.} Standard LIBERO hides most of what these components contribute; perturbed benchmarks and zero-shot transfer from large real datasets reveal it (Section~\ref{sec:world_modeling}).
    \item \textbf{Choose the coupling architecture for simplicity and compute.} The five architectures that keep future video prediction perform within about two points of each other, while their serving latency differs by up to $1.6\times$. Removing future video prediction altogether, as in SimpleWAM, degrades success on every benchmark (Section~\ref{sec:architectures}).
    \item \textbf{Add a frozen VLM when the test instructions or objects are new.} It improves zero-shot transfer for about $5\%$ more training FLOPs, but it adds 57--65\,ms of serving latency and does not help on tasks with seen instructions (Section~\ref{sec:vlm_prior}).
    \item \textbf{Spend compute on spatial tokens before parameters.} Heavy spatial compression in the video VAE hides the benefit of a larger DiT; at a fixed compute budget, more tokens per latent improve manipulation more than a larger backbone (Section~\ref{sec:vae_backbone}).
    \item \textbf{Predict semantic features when training the video backbone from scratch.} Predicting frozen DINOv2 features instead of VAE latents helps under strong distribution shift and, with a 5B DiT, on DROID (Section~\ref{sec:visual_rep}).
    \item \textbf{Add a sparse observation history.} The first frame plus eight past frames one second apart improve or match success on every challenging benchmark, mainly because the policy can recover from failed grasps. It is the most expensive addition we study, with $51$--$59\%$ more training FLOPs (Section~\ref{sec:sequence_design}).
    \item \textbf{Predict about 2.4\,s into the future.} Three future latents at stride 3 outperform both fewer and more latents and both narrower and wider strides (Appendix~\ref{app:sequence_design}).
    \item \textbf{Fine-tune public video weights jointly on robot data.} Joint video--action fine-tuning outperforms a separate robot video adaptation stage followed by action training (Appendix~\ref{sec:recipe_hparams}).
    \item \textbf{Choose the action representation per setup.} Relative actions work best on DROID and absolute end-effector actions on RoboDojo (Appendix~\ref{app:action_repr}).
    \item \textbf{Evaluate the EMA weights.} They outperform the raw training weights in 92 of 96 paired checkpoints (Appendix~\ref{app:ema_raw}).
    \item \textbf{Use a task subset to compare design choices during training.} RoboLab-40 ranks models like RoboLab-120, but it cannot separate models within a few points of each other (Appendix~\ref{app:robolab40}).
\end{enumerate}

\section{Model Details}
\label{app:model_details}

\subsection{Video--Action Coupling Architectures}
\label{app:integrations}

This section details how each of the six architectures of Section~\ref{sec:architectures} (Figure~\ref{fig:architectures}) adds actions to the Wan~2.1 (1.3B) video DiT.
The figures show the DROID configuration: two camera views, one clean context latent, three noisy future latents, and a chunk of 36 eight-dimensional actions.
The first three architectures process the actions inside the video backbone, and the last three use a separate action network.

\subsubsection{Action Image}

\begin{figure*}[t]
\centering
\newcommand{\wamrow}[4]{\foreach \i in {1,...,#4}{\node[#1] at ({#2+(\i-(#4+1)/2)*0.32},#3) {};}}
\newcommand{\wamvids}[2]{\foreach \x in {7.65,8.75,9.85}{\wamrow{#1}{\x}{#2}{3}}}
\newcommand{\wammask}[3]{%
  \begin{scope}[shift={(#1,#2)}]
  \foreach \v [count=\k from 0] in {#3}{%
    \pgfmathtruncatemacro{\r}{\k/3}\pgfmathtruncatemacro{\c}{mod(\k,3)}%
    \ifnum\v=1 \fill[vamMuted] (\c*0.2,-\r*0.2) rectangle ++(0.18,0.18);
    \else \draw[vamRule,line width=0.4pt] (\c*0.2,-\r*0.2) rectangle ++(0.18,0.18); \fi}
  \foreach \l [count=\k from 0] in {c,v,a}{%
    \node[vam/small,font=\fontsize{7.5}{8.5}\selectfont] at (\k*0.2+0.09,0.3) {\l};
    \node[vam/small,font=\fontsize{7.5}{8.5}\selectfont] at (-0.12,-\k*0.2+0.09) {\l};}
  \node[vam/small] at (0.29,-0.72) {attention};
  \end{scope}}
\newcommand{\wamrung}[4]{\node[minimum width=0.85cm,minimum height=0.24cm,inner sep=0pt,rounded corners=.45pt,line width=.45pt,#3] (#4) at #1 {\fontsize{7.5}{8}\selectfont #2};}

\resizebox{\textwidth}{!}{%
\begin{tikzpicture}[x=1cm,y=1cm,font=\fontsize{8}{9.5}\selectfont,text=vamInk,line cap=round]
  \node[vam/title] at (0,4.55) {How actions enter};
  \foreach \r in {0,...,11}{\foreach \c in {0,...,7}{\fill[vamActionFill] (0.2+\c*0.11,0.85+\r*0.11) rectangle ++(0.095,0.095);}}
  \node[vam/label] at (0.64,0.45) {action chunk\\$36{\times}8$};
  \draw[vam/arrow] (1.3,1.5)--(2.75,1.5) node[midway,above,vam/small] {flatten} node[midway,below,vam/small] {repeat $\times$106};
  \fill[vamActionFill,rounded corners=2pt] (2.9,0.95) rectangle (4.0,2.05);
  \node[vam/label] at (3.45,0.45) {one latent\\$16{\times}48{\times}40$};
  \node[vam/small,text width=3.6cm] at (1.9,3.3) {the action chunk is reshaped into a frame of the same shape as a video latent};
  \draw[vam/divider] (4.5,0)--(4.5,4.7);
  \node[vam/title] at (4.9,4.55) {Action Image};
  \wamrow{vam/context token}{6.35}{0.75}{3} \wamvids{vam/video token}{0.75} \wamrow{vam/action token}{13.0}{0.75}{3}
  \node[vam/label] at (6.35,0.3) {context}; \node[vam/label] at (8.75,0.3) {noisy future video};
  \node[vam/label] at (13.0,0.3) {noisy action latent};
  \node[vam/block,minimum width=8.9cm,minimum height=1.4cm] (D) at (10.15,2.05) {};
  \node[font=\fontsize{8}{9.5}\selectfont\bfseries] at (10.15,2.25) {Video DiT}; \node[vam/small] at (10.15,1.85) {unchanged Wan2.1, 30 blocks; one sequence of 2400 tokens};
  \foreach \x in {6.35,7.65,8.75,9.85,13.0}{\draw[vam/arrow] (\x,0.92)--(\x,1.35);}
  \wamvids{vam/video token}{3.35} \wamrow{vam/action token}{13.0}{3.35}{3}
  \foreach \x in {7.65,8.75,9.85,13.0}{\draw[vam/arrow] (\x,2.75)--(\x,3.2);}
  \node[vam/label] at (8.75,3.8) {video velocity};
  \node[vam/label] at (13.0,3.8) {actions $36{\times}8$\\[-1pt]\textcolor{vamMuted}{(mean over copies)}};
  \node[vam/label,anchor=east] at (5.6,2.05) {text,\\proprio}; \draw[vam/arrow] (5.6,2.05)--(5.7,2.05);
  \wammask{15.2}{2.4}{1,1,0, 1,1,0, 1,1,1}
\end{tikzpicture}}
\caption{\textbf{Action Image: actions are repeated until they become one more video latent.} The 36-step action chunk is
flattened and repeated to fill a frame with the shape of a video latent. The unchanged video DiT denoises it together with the three future video latents. After denoising the actions are read back by averaging the copies. 
Video and context tokens do not attend to the action latent (mask: rows attend to columns). 
Action Image does not introduce any new DiT parameters.}
\label{fig:int_action_image}
\end{figure*}
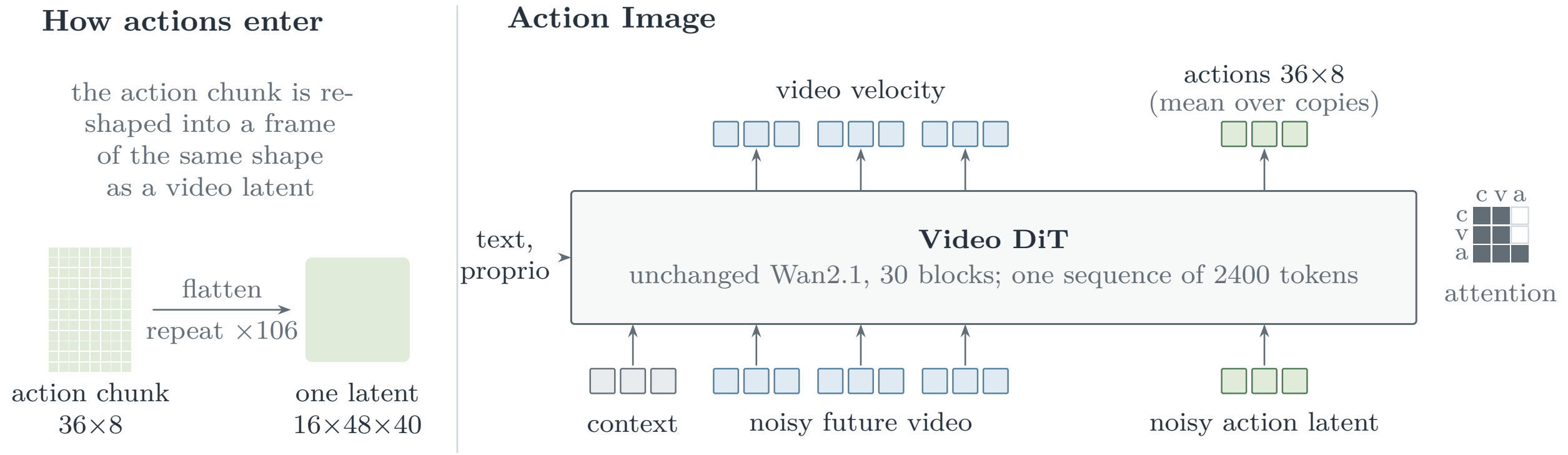

Action Image adds no new DiT parameters (Figure~\ref{fig:int_action_image}).
The action chunk is flattened and repeated until it fills one frame with the shape of a video latent, and the unchanged video DiT denoises this frame together with the future video latents.
The actions are read back by averaging the copies.

\subsubsection{Fused Token}

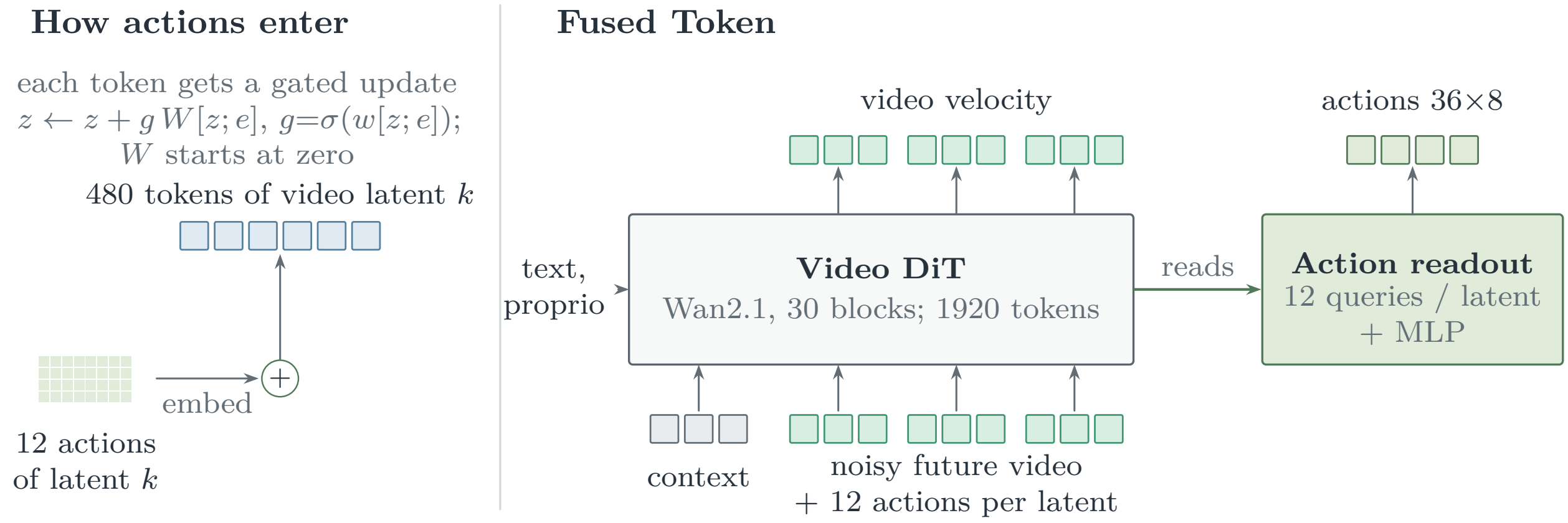
\begin{figure*}[t]
\centering
\newcommand{\wamrow}[4]{\foreach \i in {1,...,#4}{\node[#1] at ({#2+(\i-(#4+1)/2)*0.32},#3) {};}}
\newcommand{\wamvids}[2]{\foreach \x in {7.65,8.75,9.85}{\wamrow{#1}{\x}{#2}{3}}}
\newcommand{\wammask}[3]{%
  \begin{scope}[shift={(#1,#2)}]
  \foreach \v [count=\k from 0] in {#3}{%
    \pgfmathtruncatemacro{\r}{\k/3}\pgfmathtruncatemacro{\c}{mod(\k,3)}%
    \ifnum\v=1 \fill[vamMuted] (\c*0.2,-\r*0.2) rectangle ++(0.18,0.18);
    \else \draw[vamRule,line width=0.4pt] (\c*0.2,-\r*0.2) rectangle ++(0.18,0.18); \fi}
  \foreach \l [count=\k from 0] in {c,v,a}{%
    \node[vam/small,font=\fontsize{7.5}{8.5}\selectfont] at (\k*0.2+0.09,0.3) {\l};
    \node[vam/small,font=\fontsize{7.5}{8.5}\selectfont] at (-0.12,-\k*0.2+0.09) {\l};}
  \node[vam/small] at (0.29,-0.72) {attention};
  \end{scope}}
\newcommand{\wamrung}[4]{\node[minimum width=0.85cm,minimum height=0.24cm,inner sep=0pt,rounded corners=.45pt,line width=.45pt,#3] (#4) at #1 {\fontsize{7.5}{8}\selectfont #2};}

\resizebox{\textwidth}{!}{%
\begin{tikzpicture}[x=1cm,y=1cm,font=\fontsize{8}{9.5}\selectfont,text=vamInk,line cap=round]
  \node[vam/title] at (0,4.55) {How actions enter};
  \foreach \r in {0,...,3}{\foreach \c in {0,...,7}{\fill[vamActionFill] (0.2+\c*0.11,1.0+\r*0.11) rectangle ++(0.095,0.095);}}
  \node[vam/label] at (0.64,0.45) {12 actions\\of latent $k$};
  \draw[vam/arrow] (1.3,1.22)--(2.25,1.22) node[midway,below,vam/small] {embed};
  \node[circle,draw=vamActionEdge,fill=white,inner sep=0.6pt,font=\fontsize{7}{8.5}\selectfont] (p) at (2.45,1.22) {$+$};
  \wamrow{vam/video token}{2.45}{2.55}{6}
  \draw[vam/arrow] (p.north)--(2.45,2.38);
  \node[vam/label] at (2.45,2.95) {480 tokens of video latent $k$};
  \node[vam/small,text width=4.1cm] at (2.05,3.65) {each token gets a gated update\\$z \leftarrow z + g\,W[z;e]$, $g{=}\sigma(w[z;e])$;\\$W$ starts at zero};
  \draw[vam/divider] (4.5,0)--(4.5,4.7);
  \node[vam/title] at (4.9,4.55) {Fused Token};
  \wamrow{vam/context token}{6.35}{0.75}{3} \wamvids{vam/fused token}{0.75}
  \node[vam/label] at (6.35,0.3) {context}; \node[vam/label] at (8.75,0.22) {noisy future video\\$+$ 12 actions per latent};
  \node[vam/block,minimum width=4.7cm,minimum height=1.4cm] (D) at (8.05,2.05) {};
  \node[font=\fontsize{8}{9.5}\selectfont\bfseries] at (8.05,2.25) {Video DiT}; \node[vam/small] at (8.05,1.85) {Wan2.1, 30 blocks; 1920 tokens};
  \foreach \x in {6.35,7.65,8.75,9.85}{\draw[vam/arrow] (\x,0.92)--(\x,1.35);}
  \node[vam/block,draw=vamActionEdge,fill=vamActionFill,minimum width=2.8cm,minimum height=1.4cm] (R) at (13.0,2.05) {};
  \node[font=\fontsize{8}{9.5}\selectfont\bfseries] at (13.0,2.3) {Action readout}; \node[vam/small] at (13.0,1.82) {12 queries / latent\\$+$ MLP};
  \draw[vam/coupling,line width=.7pt] (D.east)--(R.west) node[midway,above,vam/small] {reads};
  \wamvids{vam/fused token}{3.35} \wamrow{vam/action token}{13.0}{3.35}{4}
  \foreach \x in {7.65,8.75,9.85}{\draw[vam/arrow] (\x,2.75)--(\x,3.2);} \draw[vam/arrow] (13.0,2.75)--(13.0,3.2);
  \node[vam/label] at (8.75,3.8) {video velocity}; \node[vam/label] at (13.0,3.8) {actions $36{\times}8$};
  \node[vam/label,anchor=east] at (5.6,2.05) {text,\\proprio}; \draw[vam/arrow] (5.6,2.05)--(5.7,2.05);
\end{tikzpicture}}
\caption{\textbf{Fused Token: actions are injected into the video tokens.} The noisy actions are matched in time with one future latent each.
Then they are embedded and added to every token of that latent through a learned per-token gate. By merging the tokens the DiT sequence keeps its video length unchanged (1920 tokens). 
The video DiT predicts the video velocity, while  a 4-layer readout with 12 learned queries per latent cross-attends to the output video tokens and an
MLP predicts the actions. Video and action share one noise level.
}
\label{fig:int_fused_token}
\end{figure*}

Fused Token keeps the sequence at video length (Figure~\ref{fig:int_fused_token}).
The noisy actions of each future latent are embedded and added to every token of that latent through a learned gate, and a small readout with learned queries predicts the actions from the output video tokens.

\subsubsection{Token Sequence}

\begin{figure*}[t]
\centering
\newcommand{\wamrow}[4]{\foreach \i in {1,...,#4}{\node[#1] at ({#2+(\i-(#4+1)/2)*0.32},#3) {};}}
\newcommand{\wamvids}[2]{\foreach \x in {7.65,8.75,9.85}{\wamrow{#1}{\x}{#2}{3}}}
\newcommand{\wammask}[3]{%
  \begin{scope}[shift={(#1,#2)}]
  \foreach \v [count=\k from 0] in {#3}{%
    \pgfmathtruncatemacro{\r}{\k/3}\pgfmathtruncatemacro{\c}{mod(\k,3)}%
    \ifnum\v=1 \fill[vamMuted] (\c*0.2,-\r*0.2) rectangle ++(0.18,0.18);
    \else \draw[vamRule,line width=0.4pt] (\c*0.2,-\r*0.2) rectangle ++(0.18,0.18); \fi}
  \foreach \l [count=\k from 0] in {c,v,a}{%
    \node[vam/small,font=\fontsize{7.5}{8.5}\selectfont] at (\k*0.2+0.09,0.3) {\l};
    \node[vam/small,font=\fontsize{7.5}{8.5}\selectfont] at (-0.12,-\k*0.2+0.09) {\l};}
  \node[vam/small] at (0.29,-0.72) {attention};
  \end{scope}}
\newcommand{\wamrung}[4]{\node[minimum width=0.85cm,minimum height=0.24cm,inner sep=0pt,rounded corners=.45pt,line width=.45pt,#3] (#4) at #1 {\fontsize{7.5}{8}\selectfont #2};}

\resizebox{\textwidth}{!}{%
\begin{tikzpicture}[x=1cm,y=1cm,font=\fontsize{8}{9.5}\selectfont,text=vamInk,line cap=round]
  \node[vam/title] at (0,4.55) {How actions enter};
  \fill[vamContext] (0.2,2.2) rectangle (1.0,2.6);
  \fill[vamVideoFill] (1.0,2.2) rectangle (3.4,2.6);
  \fill[vamActionFill] (3.4,2.2) rectangle (4.0,2.6);
  \node[vam/label] at (0.6,2.85) {480}; \node[vam/label] at (2.2,2.85) {1440}; \node[vam/label] at (3.7,2.85) {36};
  \node[vam/small] at (0.6,1.95) {context}; \node[vam/small] at (2.2,1.95) {video}; \node[vam/small] at (3.7,1.95) {act.};
  \draw[{Bar[width=1.4mm]}-{Bar[width=1.4mm]},vamMuted,line width=.4pt] (0.2,1.72)--(3.4,1.72);
  \node[vam/small] at (1.8,1.4) {3D RoPE};
  \draw[{Bar[width=1.4mm]}-{Bar[width=1.4mm]},vamMuted,line width=.4pt] (3.4,1.72)--(4.0,1.72);
  \node[vam/small] at (3.7,1.4) {1D RoPE};
  \node[vam/small,text width=3.9cm] at (2.1,3.55) {each action step becomes one token (linear embedding), appended after the video};
  \node[vam/small] at (2.1,0.75) {actions share the video noise level};
  \draw[vam/divider] (4.5,0)--(4.5,4.7);
  \node[vam/title] at (4.9,4.55) {Token Sequence};
  \wamrow{vam/context token}{6.35}{0.75}{3} \wamvids{vam/video token}{0.75} \wamrow{vam/action token}{13.0}{0.75}{4}
  \node[vam/label] at (6.35,0.3) {context}; \node[vam/label] at (8.75,0.3) {noisy future video};
  \node[vam/label] at (13.0,0.3) {36 noisy action tokens};
  \node[vam/block,minimum width=8.9cm,minimum height=1.4cm] (D) at (10.15,2.05) {};
  \node[font=\fontsize{8}{9.5}\selectfont\bfseries] at (10.15,2.25) {Video DiT}; \node[vam/small] at (10.15,1.85) {Wan2.1, 30 blocks; one sequence of 1956 tokens};
  \foreach \x in {6.35,7.65,8.75,9.85,13.0}{\draw[vam/arrow] (\x,0.92)--(\x,1.35);}
  \wamvids{vam/video token}{3.35} \wamrow{vam/action token}{13.0}{3.35}{4}
  \foreach \x in {7.65,8.75,9.85,13.0}{\draw[vam/arrow] (\x,2.75)--(\x,3.2);}
  \node[vam/label] at (8.75,3.8) {video velocity}; \node[vam/label] at (13.0,3.8) {actions $36{\times}8$\\[-1pt]\textcolor{vamMuted}{(linear head)}};
  \node[vam/label,anchor=east] at (5.6,2.05) {text,\\proprio}; \draw[vam/arrow] (5.6,2.05)--(5.7,2.05);
  \wammask{15.2}{2.4}{1,1,0, 1,1,0, 1,1,1}
\end{tikzpicture}}
\caption{\textbf{Token Sequence: actions are denoised as separate tokens in the video sequence.} Each of the
noisy action steps is linearly embedded into one token and appended to the 1920 video token sequence. The
video DiT attends over all 1956 tokens, while video tokens keep Wan's 3D rotary positions and action tokens use additional 1D position embeddings. 
Video and context tokens do not attend to the action tokens. 
A linear head projects the action tokens to the action sequence.}
\label{fig:int_token_sequence}
\end{figure*}
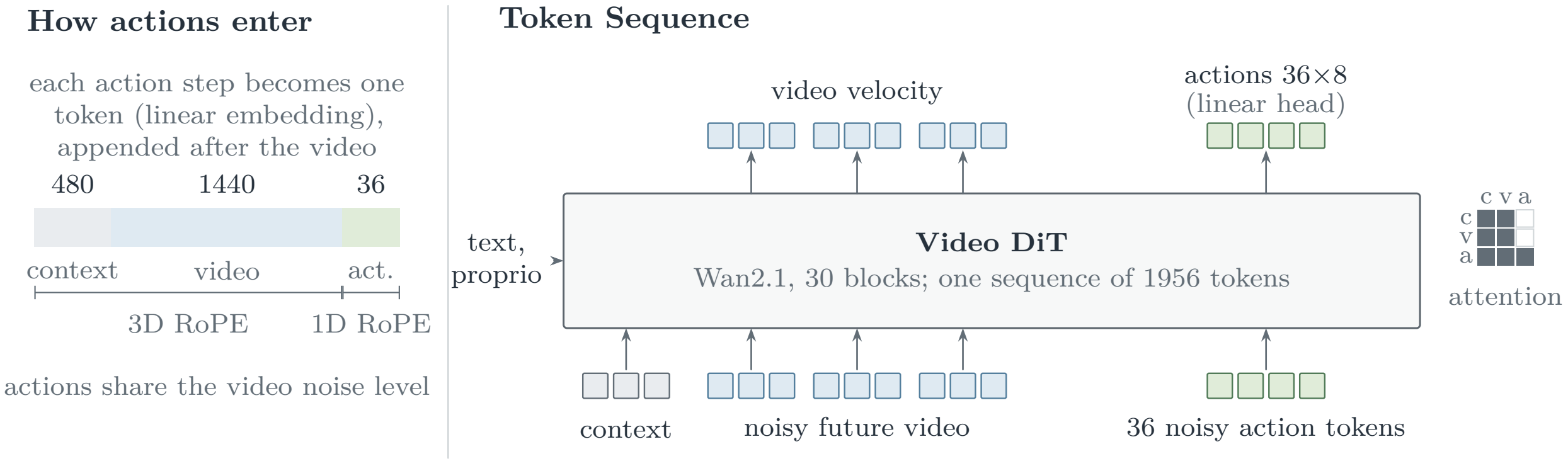

Token Sequence appends one token per action step to the video sequence (Figure~\ref{fig:int_token_sequence}).
The video DiT denoises both token types together, and a linear head maps the action tokens to actions.

\subsubsection{Mixture of Transformers (MoT)}

\begin{figure*}[t]
\centering
\newcommand{\wamrow}[4]{\foreach \i in {1,...,#4}{\node[#1] at ({#2+(\i-(#4+1)/2)*0.32},#3) {};}}
\newcommand{\wamvids}[2]{\foreach \x in {7.65,8.75,9.85}{\wamrow{#1}{\x}{#2}{3}}}
\newcommand{\wammask}[3]{%
  \begin{scope}[shift={(#1,#2)}]
  \foreach \v [count=\k from 0] in {#3}{%
    \pgfmathtruncatemacro{\r}{\k/3}\pgfmathtruncatemacro{\c}{mod(\k,3)}%
    \ifnum\v=1 \fill[vamMuted] (\c*0.2,-\r*0.2) rectangle ++(0.18,0.18);
    \else \draw[vamRule,line width=0.4pt] (\c*0.2,-\r*0.2) rectangle ++(0.18,0.18); \fi}
  \foreach \l [count=\k from 0] in {c,v,a}{%
    \node[vam/small,font=\fontsize{7.5}{8.5}\selectfont] at (\k*0.2+0.09,0.3) {\l};
    \node[vam/small,font=\fontsize{7.5}{8.5}\selectfont] at (-0.12,-\k*0.2+0.09) {\l};}
  \node[vam/small] at (0.29,-0.72) {attention};
  \end{scope}}
\newcommand{\wamrung}[4]{\node[minimum width=0.85cm,minimum height=0.24cm,inner sep=0pt,rounded corners=.45pt,line width=.45pt,#3] (#4) at #1 {\fontsize{7.5}{8}\selectfont #2};}

\resizebox{\textwidth}{!}{%
\begin{tikzpicture}[x=1cm,y=1cm,font=\fontsize{8}{9.5}\selectfont,text=vamInk,line cap=round]
  \node[vam/title] at (0,4.55) {How actions enter};
  \node[vam/small] at (0.75,2.08) {$\vdots$}; \node[vam/small] at (3.2,2.08) {$\vdots$};
  \foreach \lab/\y in {0/0.6,1/0.95,2/1.3,3/1.65,27/2.45,28/2.8,29/3.15}{%
     \wamrung{(0.75,\y)}{\lab}{fill=vamVideoFill,draw=vamVideoEdge}{}}
  \foreach \lab/\y in {0/0.6,1/1.3,14/2.8}{\wamrung{(3.2,\y)}{\lab}{fill=vamActionFill,draw=vamActionEdge}{}}
  \foreach \y in {0.6,1.3,2.8}{\draw[vam/coupling,line width=.7pt] (1.2,\y)--(2.75,\y);}
  \node[vam/label] at (0.75,3.5) {video blocks}; \node[vam/label] at (3.2,3.5) {action blocks};
  \node[vam/small,text width=4cm] at (2.0,4.05) {action block $j$ pairs with video block $2j$};
  \node[vam/small] at (2.0,0.2) {odd video blocks run alone};
  \draw[vam/divider] (4.5,0)--(4.5,4.7);
  \node[vam/title] at (4.9,4.55) {MoT};
  \wamrow{vam/context token}{6.35}{0.75}{3} \wamvids{vam/video token}{0.75} \wamrow{vam/action token}{13.0}{0.75}{4}
  \node[vam/label] at (6.35,0.3) {context}; \node[vam/label] at (8.75,0.3) {noisy future video};
  \node[vam/label] at (13.0,0.3) {36 noisy action tokens};
  \node[vam/block,minimum width=4.7cm,minimum height=1.4cm] (V) at (8.05,2.05) {};
  \node[font=\fontsize{8}{9.5}\selectfont\bfseries] at (8.05,2.25) {Video expert}; \node[vam/small] at (8.05,1.85) {Wan2.1, 30 blocks, $d{=}1536$};
  \node[vam/block,minimum width=2.8cm,minimum height=1.4cm] (A) at (13.0,2.05) {};
  \node[font=\fontsize{8}{9.5}\selectfont\bfseries] at (13.0,2.25) {Action expert}; \node[vam/small] at (13.0,1.85) {15 blocks, $d{=}1024$};
  \draw[vam/coupling,line width=.7pt] (V.east)--(A.west) node[midway,above,vam/small] {joint\\attn.};
  \foreach \x in {6.35,7.65,8.75,9.85,13.0}{\draw[vam/arrow] (\x,0.92)--(\x,1.35);}
  \wamvids{vam/video token}{3.35} \wamrow{vam/action token}{13.0}{3.35}{4}
  \foreach \x in {7.65,8.75,9.85,13.0}{\draw[vam/arrow] (\x,2.75)--(\x,3.2);}
  \node[vam/label] at (8.75,3.8) {video velocity}; \node[vam/label] at (13.0,3.8) {actions $36{\times}8$};
  \node[vam/label,anchor=east] at (5.6,2.05) {text,\\proprio}; \draw[vam/arrow] (5.6,2.05)--(5.7,2.05);
  \node[vam/label,anchor=west] at (15.0,2.05) {text,\\proprio}; \draw[vam/arrow] (15.0,2.05)--(14.4,2.05);
\end{tikzpicture}}
\caption{\textbf{MoT: a separate action expert shares attention with the video expert.} The action
expert (15 blocks, $d{=}1024$, initialized from the paired Wan blocks) processes 36 noisy action
tokens. Action block $j$ joins the self-attention of video block $2j$; action tokens attend to the
video tokens, but video tokens do not attend to the actions. Both experts receive the text and
proprioception conditioning. Actions have their own noise level.}
\label{fig:int_mot}
\end{figure*}
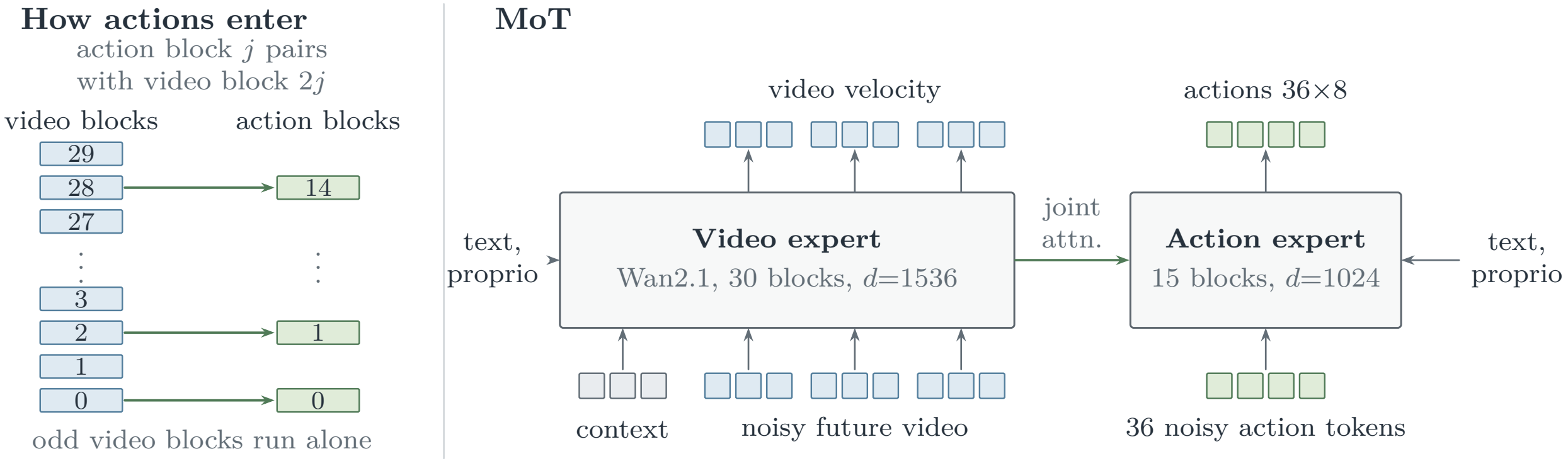

MoT adds a narrower action expert with its own weights (Figure~\ref{fig:int_mot}).
Each action block joins the self-attention of one video block, and the action tokens attend to the video tokens but not the other way around.

\subsubsection{Intermediate}

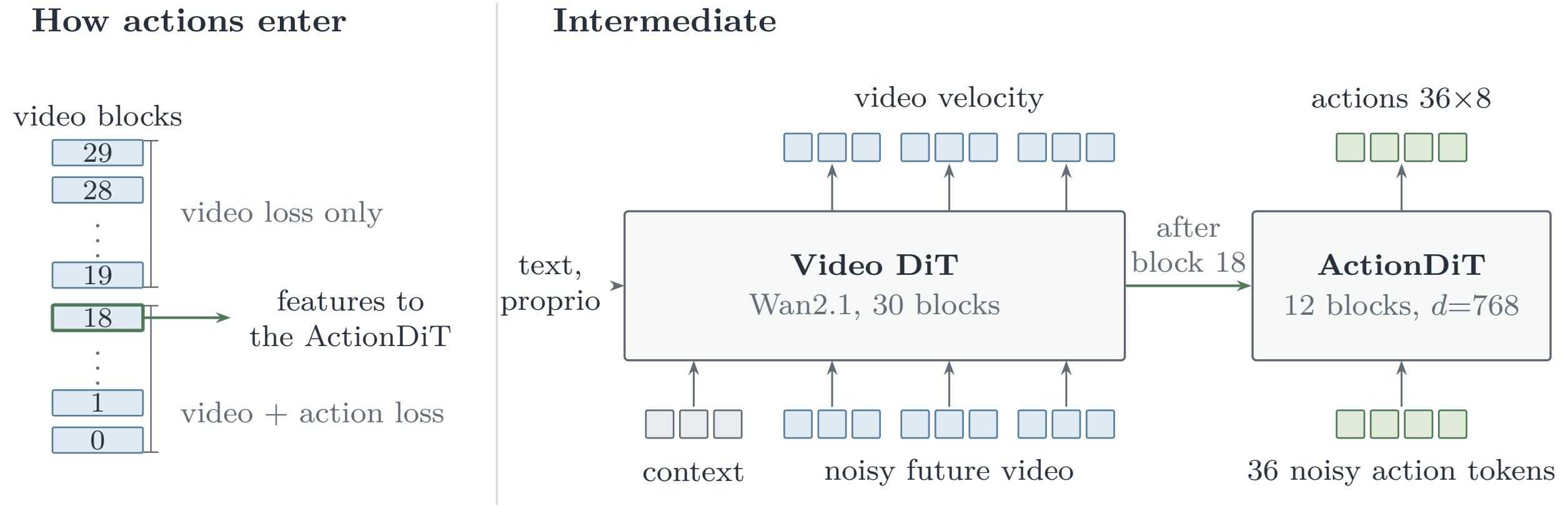
\begin{figure*}[t]
\centering
\newcommand{\wamrow}[4]{\foreach \i in {1,...,#4}{\node[#1] at ({#2+(\i-(#4+1)/2)*0.32},#3) {};}}
\newcommand{\wamvids}[2]{\foreach \x in {7.65,8.75,9.85}{\wamrow{#1}{\x}{#2}{3}}}
\newcommand{\wammask}[3]{%
  \begin{scope}[shift={(#1,#2)}]
  \foreach \v [count=\k from 0] in {#3}{%
    \pgfmathtruncatemacro{\r}{\k/3}\pgfmathtruncatemacro{\c}{mod(\k,3)}%
    \ifnum\v=1 \fill[vamMuted] (\c*0.2,-\r*0.2) rectangle ++(0.18,0.18);
    \else \draw[vamRule,line width=0.4pt] (\c*0.2,-\r*0.2) rectangle ++(0.18,0.18); \fi}
  \foreach \l [count=\k from 0] in {c,v,a}{%
    \node[vam/small,font=\fontsize{7.5}{8.5}\selectfont] at (\k*0.2+0.09,0.3) {\l};
    \node[vam/small,font=\fontsize{7.5}{8.5}\selectfont] at (-0.12,-\k*0.2+0.09) {\l};}
  \node[vam/small] at (0.29,-0.72) {attention};
  \end{scope}}
\newcommand{\wamrung}[4]{\node[minimum width=0.85cm,minimum height=0.24cm,inner sep=0pt,rounded corners=.45pt,line width=.45pt,#3] (#4) at #1 {\fontsize{7.5}{8}\selectfont #2};}

\resizebox{\textwidth}{!}{%
\begin{tikzpicture}[x=1cm,y=1cm,font=\fontsize{8}{9.5}\selectfont,text=vamInk,line cap=round]
  \node[vam/title] at (0,4.55) {How actions enter};
  \node[vam/small] at (0.75,1.38) {$\vdots$}; \node[vam/small] at (0.75,2.58) {$\vdots$};
  \foreach \lab/\y in {0/0.6,1/0.95,19/2.15,28/2.95,29/3.3}{%
     \wamrung{(0.75,\y)}{\lab}{fill=vamVideoFill,draw=vamVideoEdge}{}}
  \wamrung{(0.75,1.75)}{18}{fill=vamVideoFill,draw=vamActionEdge,line width=0.9pt}{b18}
  \draw[vam/coupling,line width=.7pt] (b18.east)--(2.0,1.75);
  \node[vam/label,anchor=west] at (2.05,1.75) {features to\\the ActionDiT};
  \draw[{Bar[width=1.4mm]}-{Bar[width=1.4mm]},vamMuted,line width=.4pt] (1.25,3.42)--(1.25,2.03);
  \node[vam/small,anchor=west] at (1.4,2.72) {video loss only};
  \draw[{Bar[width=1.4mm]}-{Bar[width=1.4mm]},vamMuted,line width=.4pt] (1.25,1.87)--(1.25,0.48);
  \node[vam/small,anchor=west] at (1.4,0.85) {video + action loss};
  \node[vam/label] at (0.75,3.65) {video blocks};
  \draw[vam/divider] (4.5,0)--(4.5,4.7);
  \node[vam/title] at (4.9,4.55) {Intermediate};
  \wamrow{vam/context token}{6.35}{0.75}{3} \wamvids{vam/video token}{0.75} \wamrow{vam/action token}{13.0}{0.75}{4}
  \node[vam/label] at (6.35,0.3) {context}; \node[vam/label] at (8.75,0.3) {noisy future video};
  \node[vam/label] at (13.0,0.3) {36 noisy action tokens};
  \node[vam/block,minimum width=4.7cm,minimum height=1.4cm] (V) at (8.05,2.05) {};
  \node[font=\fontsize{8}{9.5}\selectfont\bfseries] at (8.05,2.25) {Video DiT}; \node[vam/small] at (8.05,1.85) {Wan2.1, 30 blocks};
  \node[vam/block,minimum width=2.8cm,minimum height=1.4cm] (A) at (13.0,2.05) {};
  \node[font=\fontsize{8}{9.5}\selectfont\bfseries] at (13.0,2.25) {ActionDiT}; \node[vam/small] at (13.0,1.85) {12 blocks, $d{=}768$};
  \draw[vam/coupling,line width=.7pt] (V.east)--(A.west) node[midway,above,vam/small] {after\\block 18};
  \foreach \x in {6.35,7.65,8.75,9.85,13.0}{\draw[vam/arrow] (\x,0.92)--(\x,1.35);}
  \wamvids{vam/video token}{3.35} \wamrow{vam/action token}{13.0}{3.35}{4}
  \foreach \x in {7.65,8.75,9.85,13.0}{\draw[vam/arrow] (\x,2.75)--(\x,3.2);}
  \node[vam/label] at (8.75,3.8) {video velocity}; \node[vam/label] at (13.0,3.8) {actions $36{\times}8$};
  \node[vam/label,anchor=east] at (5.6,2.05) {text,\\proprio}; \draw[vam/arrow] (5.6,2.05)--(5.7,2.05);
\end{tikzpicture}}
\caption{\textbf{Intermediate: a separate action DiT reads intermediate latent video features.} The video
DiT runs all 30 blocks to predict the video velocity. The latent tokens after block 18 are passed uncompressed to an ActionDiT, which cross-attends to them while denoising the actions.
Text and proprioception reach it only through these features.
The action loss updates video blocks 0--18 and the ActionDiT.
Actions have their own noise level.}
\label{fig:int_intermediate}
\end{figure*}

Intermediate attaches a separate ActionDiT that cross-attends to the latent tokens of an intermediate block of the video DiT (Figure~\ref{fig:int_intermediate}).
The action loss updates only the video blocks up to that block, and the ActionDiT receives text and proprioception only through these features.

\subsubsection{SimpleWAM}

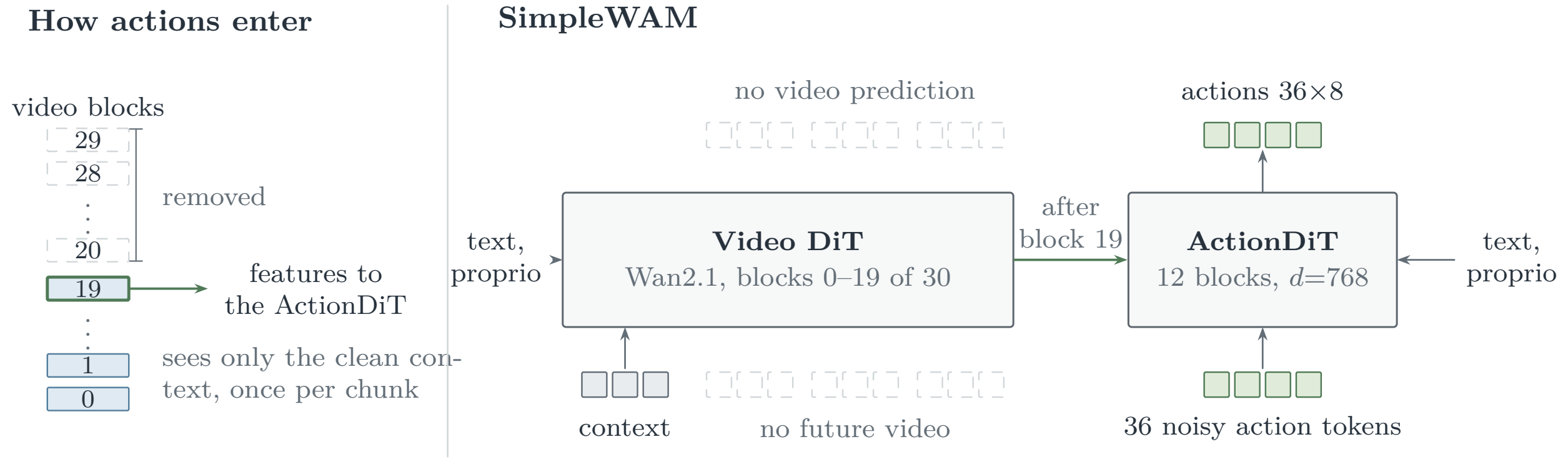
\begin{figure*}[t]
\centering
\newcommand{\wamrow}[4]{\foreach \i in {1,...,#4}{\node[#1] at ({#2+(\i-(#4+1)/2)*0.32},#3) {};}}
\newcommand{\wamvids}[2]{\foreach \x in {7.65,8.75,9.85}{\wamrow{#1}{\x}{#2}{3}}}
\newcommand{\wammask}[3]{%
  \begin{scope}[shift={(#1,#2)}]
  \foreach \v [count=\k from 0] in {#3}{%
    \pgfmathtruncatemacro{\r}{\k/3}\pgfmathtruncatemacro{\c}{mod(\k,3)}%
    \ifnum\v=1 \fill[vamMuted] (\c*0.2,-\r*0.2) rectangle ++(0.18,0.18);
    \else \draw[vamRule,line width=0.4pt] (\c*0.2,-\r*0.2) rectangle ++(0.18,0.18); \fi}
  \foreach \l [count=\k from 0] in {c,v,a}{%
    \node[vam/small,font=\fontsize{7.5}{8.5}\selectfont] at (\k*0.2+0.09,0.3) {\l};
    \node[vam/small,font=\fontsize{7.5}{8.5}\selectfont] at (-0.12,-\k*0.2+0.09) {\l};}
  \node[vam/small] at (0.29,-0.72) {attention};
  \end{scope}}
\newcommand{\wamrung}[4]{\node[minimum width=0.85cm,minimum height=0.24cm,inner sep=0pt,rounded corners=.45pt,line width=.45pt,#3] (#4) at #1 {\fontsize{7.5}{8}\selectfont #2};}

\resizebox{\textwidth}{!}{%
\begin{tikzpicture}[x=1cm,y=1cm,font=\fontsize{8}{9.5}\selectfont,text=vamInk,line cap=round]
  \node[vam/title] at (0,4.55) {How actions enter};
  \node[vam/small] at (0.75,1.38) {$\vdots$}; \node[vam/small] at (0.75,2.58) {$\vdots$};
  \foreach \lab/\y in {0/0.6,1/0.95,19/1.75}{\wamrung{(0.75,\y)}{\lab}{fill=vamVideoFill,draw=vamVideoEdge}{}}
  \foreach \lab/\y in {20/2.15,28/2.95,29/3.3}{\wamrung{(0.75,\y)}{\lab}{draw=vamRule,dashed}{}}
  \wamrung{(0.75,1.75)}{19}{fill=vamVideoFill,draw=vamActionEdge,line width=0.9pt}{b19}
  \draw[vam/coupling,line width=.7pt] (b19.east)--(2.0,1.75);
  \node[vam/label,anchor=west] at (2.05,1.75) {features to\\the ActionDiT};
  \draw[{Bar[width=1.4mm]}-{Bar[width=1.4mm]},vamMuted,line width=.4pt] (1.25,3.42)--(1.25,2.03);
  \node[vam/small,anchor=west] at (1.4,2.72) {removed};
  \node[vam/small,anchor=west,text width=3.2cm,align=left] at (1.4,0.85) {sees only the clean context, once per chunk};
  \node[vam/label] at (0.75,3.65) {video blocks};
  \draw[vam/divider] (4.5,0)--(4.5,4.7);
  \node[vam/title] at (4.9,4.55) {SimpleWAM};
  \wamrow{vam/context token}{6.35}{0.75}{3} \wamvids{vam/token,draw=vamRule,dashed}{0.75} \wamrow{vam/action token}{13.0}{0.75}{4}
  \node[vam/label] at (6.35,0.3) {context}; \node[vam/small] at (8.75,0.3) {no future video};
  \node[vam/label] at (13.0,0.3) {36 noisy action tokens};
  \node[vam/block,minimum width=4.7cm,minimum height=1.4cm] (V) at (8.05,2.05) {};
  \node[font=\fontsize{8}{9.5}\selectfont\bfseries] at (8.05,2.25) {Video DiT}; \node[vam/small] at (8.05,1.85) {Wan2.1, blocks 0--19 of 30};
  \node[vam/block,minimum width=2.8cm,minimum height=1.4cm] (A) at (13.0,2.05) {};
  \node[font=\fontsize{8}{9.5}\selectfont\bfseries] at (13.0,2.25) {ActionDiT}; \node[vam/small] at (13.0,1.85) {12 blocks, $d{=}768$};
  \draw[vam/coupling,line width=.7pt] (V.east)--(A.west) node[midway,above,vam/small] {after\\block 19};
  \draw[vam/arrow] (6.35,0.92)--(6.35,1.35); \draw[vam/arrow] (13.0,0.92)--(13.0,1.35);
  \wamvids{vam/token,draw=vamRule,dashed}{3.35} \wamrow{vam/action token}{13.0}{3.35}{4}
  \draw[vam/arrow] (13.0,2.75)--(13.0,3.2);
  \node[vam/small] at (8.75,3.8) {no video prediction}; \node[vam/label] at (13.0,3.8) {actions $36{\times}8$};
  \node[vam/label,anchor=east] at (5.6,2.05) {text,\\proprio}; \draw[vam/arrow] (5.6,2.05)--(5.7,2.05);
  \node[vam/label,anchor=west] at (15.0,2.05) {text,\\proprio}; \draw[vam/arrow] (15.0,2.05)--(14.4,2.05);
\end{tikzpicture}}
\caption{\textbf{SimpleWAM: the video DiT serves only as a feature encoder of the current observation.} Only blocks 0--19 of the video DiT are kept, and they encode only the clean context latent at noise level 0.
This encoding runs once per action chunk. 
An ActionDiT cross-attends to these features and to the text and proprioception while denoising the actions. 
No future video is predicted, and there is no video loss.
This makes SimpleWAM an ablation of video prediction during training.
}
\label{fig:int_simplewam}
\end{figure*}

SimpleWAM keeps only the early blocks of the video DiT and uses them as a feature encoder of the clean context, once per action chunk (Figure~\ref{fig:int_simplewam}).
An ActionDiT cross-attends to these features. The model predicts no future video and has no video loss.

\subsection{Camera Layouts}
\label{app:camera_layouts}

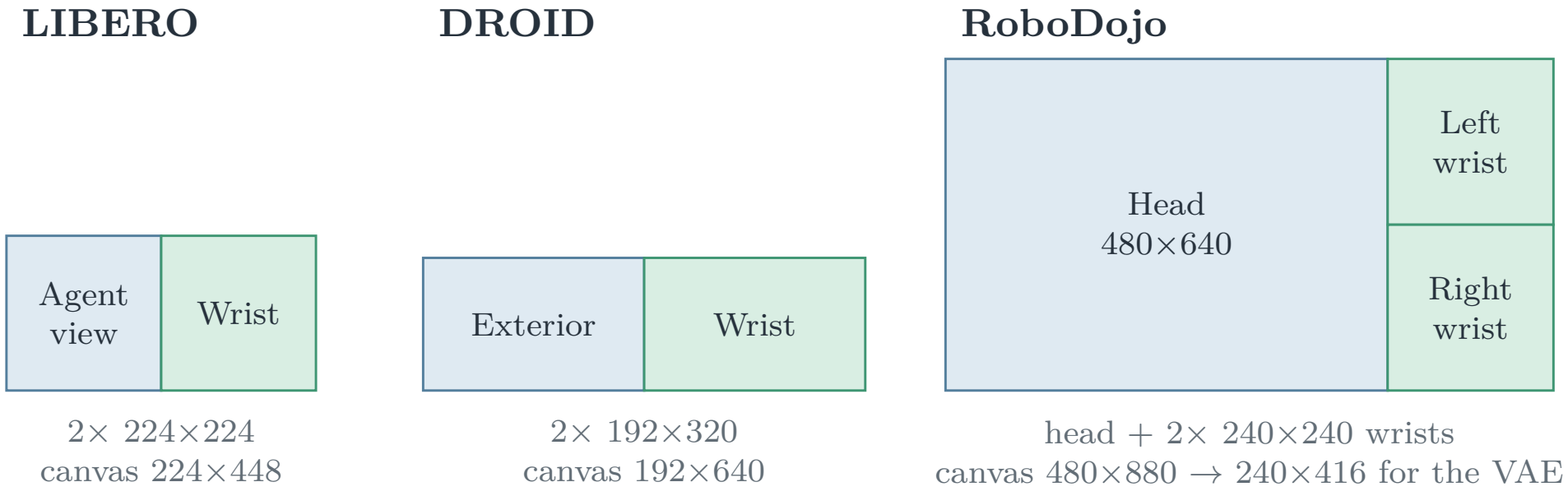
\begin{figure}[t]
\centering
\begin{tikzpicture}[x=1cm,y=1cm,font=\fontsize{8}{9.5}\selectfont,text=vamInk,
  cam/.style={draw=vamVideoEdge,fill=vamVideoFill,line width=.55pt,align=center},
  wrist/.style={draw=vamFuseEdge,fill=vamFuseFill,line width=.55pt,align=center},
  lab/.style={font=\fontsize{7.5}{9}\selectfont,text=vamInk,align=center},
  dim/.style={font=\fontsize{7.5}{9}\selectfont,text=vamMuted,align=center},
  hdr/.style={font=\fontsize{9}{11}\selectfont\bfseries,text=vamInk,anchor=base west}]
\def\s{0.005556} %
\begin{scope}[shift={(0,0)}]
  \node[hdr] at (0,2.85) {LIBERO};
  \draw[cam]   (0,0) rectangle (224*\s,224*\s) node[midway,lab] {Agent\\view};
  \draw[wrist] (224*\s,0) rectangle (448*\s,224*\s) node[midway,lab] {Wrist};
  \node[dim,anchor=north] at (224*\s,-0.12) {$2\times$ 224$\times$224\\canvas 224$\times$448};
\end{scope}
\begin{scope}[shift={(3.35,0)}]
  \node[hdr] at (0,2.85) {DROID};
  \draw[cam]   (0,0) rectangle (320*\s,192*\s) node[midway,lab] {Exterior};
  \draw[wrist] (320*\s,0) rectangle (640*\s,192*\s) node[midway,lab] {Wrist};
  \node[dim,anchor=north] at (320*\s,-0.12) {$2\times$ 192$\times$320\\canvas 192$\times$640};
\end{scope}
\begin{scope}[shift={(7.55,0)}]
  \node[hdr] at (0,2.85) {RoboDojo};
  \draw[cam]   (0,0) rectangle (640*\s,480*\s) node[midway,lab] {Head\\480$\times$640};
  \draw[wrist] (640*\s,240*\s) rectangle (880*\s,480*\s) node[midway,lab] {Left\\wrist};
  \draw[wrist] (640*\s,0) rectangle (880*\s,240*\s) node[midway,lab] {Right\\wrist};
  \node[dim,anchor=north] at (440*\s,-0.12) {head + $2\times$ 240$\times$240 wrists\\canvas 480$\times$880 $\rightarrow$ 240$\times$416 for the VAE};
\end{scope}
\end{tikzpicture}
\caption{\textbf{Overview of all camera canvases per benchmark.} All camera views of a timestep are concatenated in pixel space into one image that the
video VAE encodes in a single pass (drawn to scale). LIBERO places the agent and wrist views side by side
(224$\times$448). DROID places one exterior view next to the wrist view (192$\times$640).
RoboDojo places the 480$\times$640 head view next to the two 240$\times$240 wrist views stacked vertically
(480$\times$880), downscaled to 240$\times$416 before the VAE. The same layout is used in training and evaluation.}
\label{fig:camera_canvases}
\end{figure}

All camera views of a timestep are concatenated in pixel space into one image, which the video VAE encodes in a single pass (Figure~\ref{fig:camera_canvases}).
The same layout is used in training and evaluation.

\subsection{VLM Conditioning and VLA Baseline}
\label{app:vlm_arch}

Figure~\ref{fig:hybrid} shows both models of Section~\ref{sec:vlm_prior}.
In panel~(a), multi-layer features from frozen RynnBrain~1.1 (2B) enter every second block of the video DiT.
Panel~(b) shows our fine-tuned RynnBrain VLA baseline.

\subsection{Observation History}
\label{app:history_packing}

Figure~\ref{fig:history-packing} illustrates how the first frame of the episode and eight past observations spaced $1$\,s apart pack into three clean causal-VAE context latents (Section~\ref{sec:sequence_design}).

\section{Benchmarks and Evaluation Protocols}
\label{app:protocols}

\subsection{LIBERO}
\label{sec:libero-appendix}

\begin{table*}[t]
\centering
\small
\setlength{\tabcolsep}{5pt}
\begin{tabular}{@{}l p{3.6cm} p{3.6cm} p{4.0cm}@{}}
\toprule
\textbf{Hyperparameter} & \textbf{LIBERO} & \textbf{DROID} & \textbf{RoboDojo} \\
\midrule
\multicolumn{4}{@{}l}{\textit{Data}} \\
Training data & LIBERO (4 suites), successful demos & DROID & RoboDojo demonstrations \\
Cameras & agent-view + wrist & exterior + wrist & head + left and right wrist \\
Image resolution & $224\times224$ per view & $192\times320$ per view & $480\times640$ head, $240\times240$ wrists \\
Packed canvas & $224\times448$ & $192\times640$ & $480\times880$, resized to $240\times416$ \\
Video frames & 9 & 13 & 17 \\
Frame stride & 4 & 3 & 4 \\
Context latents & 1 & 1 & 3 \\
Predicted latents & 2 & 3 & 2 \\
Observation history & none & none & 8 frames (stride 25) + first frame \\
Action chunk & 32 steps & 36 steps & 32 steps \\
Action space & 7-D, EEF delta + gripper & 8-D, relative joint + gripper & 16-D, absolute EEF pose + gripper (two arms) \\
Proprioception & not used & joint + gripper (8-D) & EEF pose + gripper (16-D) \\
Proprioception dropout & -- & 0.1 & 0.1 \\
Text encoder & \multicolumn{3}{c}{UMT5 (Wan)} \\
Caption dropout & 10\% & none & none \\
Image augmentation & none & none & none \\
\midrule
\multicolumn{4}{@{}l}{\textit{Objective}} \\
Loss & \multicolumn{3}{c}{flow matching on video latents and actions} \\
Video loss weight & 1.0 & 1.0 & 1.0 \\
Action loss weight & 1.0 & 0.25 & 0.25 \\
Noise-level sampling & \multicolumn{3}{c}{uniform $\sigma$} \\
Timestep shift & per integration & 5 (video and action) & 5 (video and action) \\
Loss weighting & BSMNTW & uniform & uniform \\
\midrule
\multicolumn{4}{@{}l}{\textit{Optimisation}} \\
Optimizer & \multicolumn{3}{c}{AdamW} \\
$\beta_1$ & \multicolumn{3}{c}{0.9} \\
$\beta_2$ & \multicolumn{3}{c}{0.95} \\
$\epsilon$ & \multicolumn{3}{c}{$10^{-8}$} \\
Learning rate & \multicolumn{3}{c}{$1\times10^{-4}$ (backbone and action modules)} \\
Warm-up & \multicolumn{3}{c}{2{,}000 steps, linear} \\
LR schedule & constant & cosine over 200k steps & cosine over 20k steps \\
Minimum LR ratio & -- & 0.01 & 0.01 \\
Weight decay & \multicolumn{3}{c}{0.01} \\
Gradient clipping & \multicolumn{3}{c}{1.0 (global norm)} \\
Global batch size & 512 & 2{,}048 & 1{,}024 \\
GPUs & 8 & 16 & 16 \\
Precision & \multicolumn{3}{c}{bf16} \\
EMA (evaluated) & \multicolumn{3}{c}{fast, decay 0.999} \\
Training steps & 5k & 60k & 20k \\
Seeds & 42, 43, 44 & 42, 75, 94 & 42, 43 \\
\midrule
\multicolumn{4}{@{}l}{\textit{Inference}} \\
Denoising steps & 2 & 4 & 4 \\
Chunk length & 32 & 36 & 32 \\
Executed actions per chunk & 16 & 24 & 24 \\
\bottomrule
\end{tabular}
\caption{\textbf{Shared hyperparameters.} Settings common to all integrations on each benchmark;
integration-specific settings are listed in Table~\ref{tab:hparams_integration-libero}.
A value centered across the three columns is identical for all benchmarks.}
\label{tab:hparams_shared}
\end{table*}

\begin{table}[t]
\centering
\small
\begin{tabular}{lccc}
\toprule
\textbf{Integration} & \textbf{Shift (video / action)} & \textbf{5B: mb $\times$ acc} & \textbf{1.3B: mb $\times$ acc} \\
\midrule
Intermediate   & 5.0 / 1.0 & $8\times8$  & $4\times16$ \\
MoT            & 5.0 / 1.0 & $8\times8$  & $4\times16$ \\
Action Image & 3.0 / 3.0 & $4\times16$ & $4\times16$ \\
Token Sequence & 5.0 / 1.0 & $4\times16$ & $4\times16$ \\
Fused Token    & 5.0 / 5.0 & $4\times16$ & $4\times16$ \\
SimpleWAM      & 5.0 / 1.0 & $8\times8$  & $4\times16$ \\
\bottomrule
\end{tabular}
\caption{\textbf{Integration-specific settings on LIBERO.} Shift values are the flow-matching timestep shifts for the video and action noise schedules. Micro-batch $\times$ accumulation always gives the global batch of 512 on 8 GPUs.}
\label{tab:hparams_integration-libero}
\end{table}

\begin{figure}[tp]
  \centering
  \includegraphics[width=\linewidth]{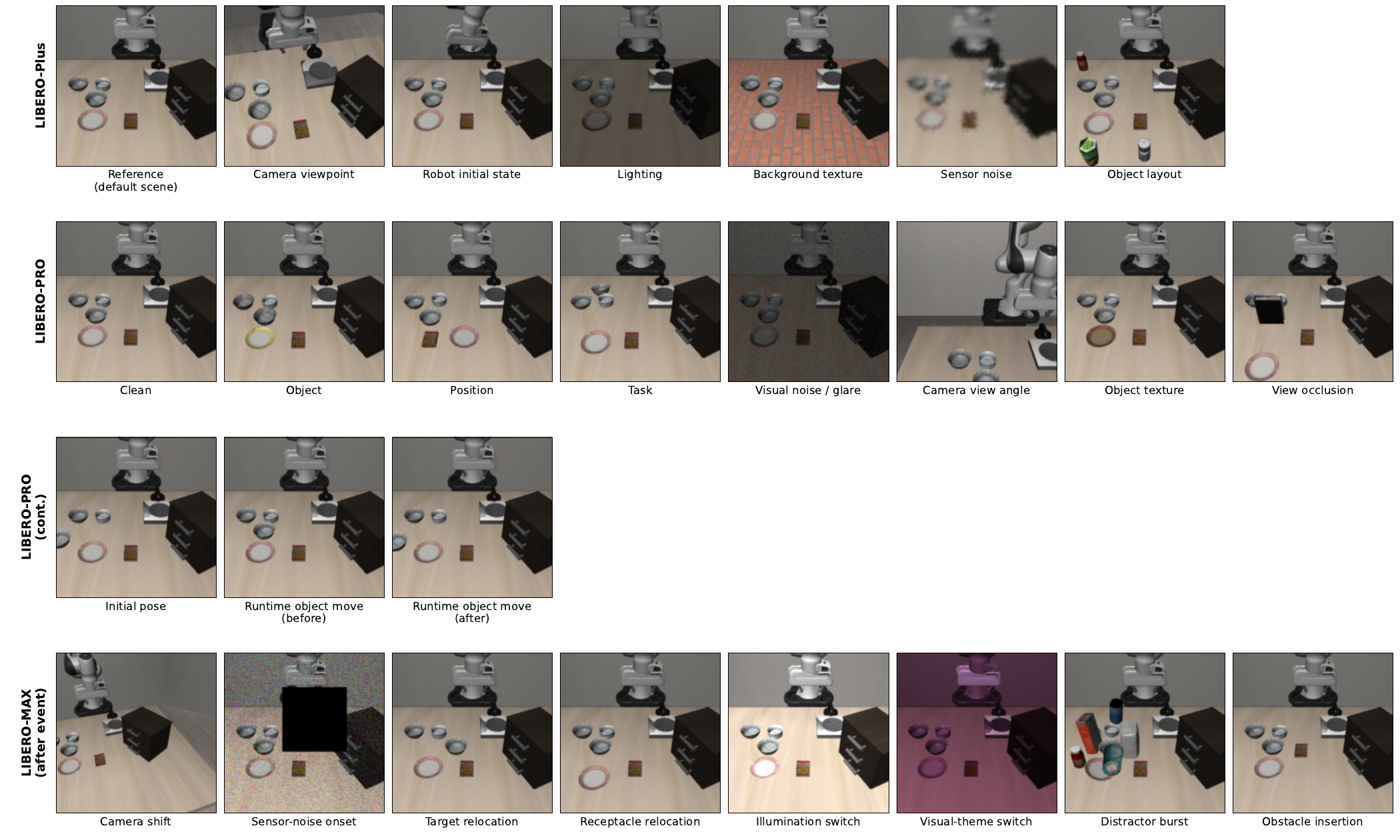}
  \caption{\textbf{LIBERO-Plus and LIBERO-PRO mostly perturb the scene before the
  episode starts, whereas LIBERO-MAX changes it during the episode.}
  All panels show the main static camera for the same LIBERO-Spatial task
  (``pick up the black bowl between the plate and the ramekin and place it on the plate'').
  \emph{LIBERO-Plus:} the default scene and six of its seven perturbation dimensions.
  \emph{LIBERO-PRO:} the clean scene and nine perturbation categories; for the runtime
  object move we show the scene before and after the move.
  \emph{LIBERO-MAX:} the scene after each of the eight events. Before the event, the scene
  matches the clean LIBERO-PRO panel, except for the distractor burst, whose episode starts
  from a LIBERO-Plus object-layout variant.
  We omit the language perturbations of LIBERO-Plus and LIBERO-PRO, which leave the scene
  unchanged, and the object-shape category of LIBERO-PRO, whose rendered scene is identical
  to the clean scene in our evaluation.
  LIBERO-Plus panels are early frames of evaluation rollouts. LIBERO-PRO and LIBERO-MAX
  panels are rendered without a policy, so the robot is at its start pose, and each
  LIBERO-MAX event, which normally fires when the gripper approaches an object, is
  triggered manually.}
  \label{fig:libero_perturbations}
\end{figure}

\textbf{Training.}
All \glspl{wam} are fine-tuned from the pretrained Wan video diffusion transformer, either Wan~2.1 (1.3B) or Wan~2.2 (5B), on the four standard LIBERO suites only, without any robot pretraining.
Each sample stacks the agent-view and wrist camera side by side ($224\times448$ pixels) and contains 9 frames at stride 4, which the Wan VAE encodes into one context latent and two predicted future latents.
The model is trained to predict these future latents together with a chunk of 32 future 7-D end-effector actions.
Video and actions are trained jointly with a flow-matching objective at equal loss weights.
We use AdamW with learning rate $10^{-4}$, a 2k-step linear warm-up followed by a constant rate, and a global batch of 512 on a single node of 8 GPUs.
We keep an EMA copy of the weights (decay 0.999).
All coupling architectures share these settings.
A detailed overview of all training hyperparameters is given in Table~\ref{tab:hparams_shared}, and the architecture-specific ones are summarized in Table~\ref{tab:hparams_integration-libero}.

\textbf{Shared evaluation protocol.}
We train every method using three seeds and evaluate the same three checkpoints on all LIBERO benchmarks below.
No model is trained or adapted on perturbed data, so LIBERO-Plus, LIBERO-MAX, and LIBERO-PRO all measure zero-shot robustness of a policy trained on the standard LIBERO demonstrations.
We report the 5k-step checkpoint with EMA weights for every method and seed.
We also tested the checkpoints at 10k, 15k, and 20k steps, but all variants already achieved their best result at 5k.
At test time, we run two denoising steps and execute 16 of the 32 predicted actions before replanning.
These settings are identical across all benchmarks and architectures, and all reported numbers are the mean over the three seeds.
The following subsections describe only the benchmark-specific details.

\subsubsection{LIBERO-Plus}
\label{sec:libero-plus}
\begin{table}
\centering
\small
\begin{tabular}{lcccccccc}
\toprule
 & \textbf{Camera} & \textbf{Robot} & \textbf{Language} & \textbf{Light} & \textbf{Background} & \textbf{Noise} & \textbf{Layout} & \textbf{Avg} \\
\midrule
\multicolumn{9}{c}{\textit{VLA}} \\
\midrule
$\pi_0$  & 13.8 & 6.0 & 58.8 & 85.0 & 81.4 & 79.0 & 68.9 & 53.6 \\
OpenVLA-OFT  & 56.4 & 31.9 & 79.5 & 88.7 & 93.3 & 75.8 & 74.2 & 69.6 \\
StarVLA  & 52.5 & 49.8 & 88.5 & 95.7 & 95.7 & 73.0 & 76.9 & 74.1 \\
ABot-M0  & 60.4 & 67.9 & 86.4 & 96.2 & 91.6 & 86.4 & 82.6 & 80.5 \\
$\pi_{0.5}$  & 78.4 & 73.6 & 80.8 & 96.2 & 94.1 & 89.0 & 84.5 & 84.4 \\
ACoT-VLA  & 72.6 & 82.6 & 87.5 & 97.7 & \underline{96.5} & 87.8 & \underline{88.1} & \underline{86.6} \\
Qwen-RobotManip  & \textbf{87.2} & 75.5 & 85.6 & 96.6 & \textbf{97.7} & \textbf{97.7} & 87.3 & \textbf{89.0} \\
\midrule
\multicolumn{9}{c}{\textit{WAM}} \\
\midrule
Fast-WAM  & 16.4 & 44.5 & 68.9 & 78.2 & 53.7 & 37.7 & 60.7 & 51.5 \\
Being-H0.7  & \underline{82.0} & 59.0 & 82.8 & 97.8 & 90.0 & 93.5 & \textbf{88.5} & 82.1 \\
Cosmos-Policy  & 75.8 & 63.3 & 81.7 & 96.5 & 88.9 & 92.7 & 82.2 & 82.2 \\
ImageWAM  & 80.8 & 50.3 & \underline{91.4} & \textbf{98.1} & 85.5 & \underline{93.8} & 80.5 & 83.1 \\
ABot-M0.5  & 70.5 & \textbf{87.4} & 88.6 & 94.0 & 89.7 & 75.5 & 85.2 & 83.4 \\
OpenWAM-$\alpha$ & 33.8 & 76.1 & 88.0 & 97.0 & 87.1 & 39.8 & 77.5 & 69.2 \\
\midrule
\multicolumn{9}{c}{\textit{Ours: Wan2.2-5B, LIBERO-only (5k, fast EMA, D2, 3 seeds)}} \\
\midrule
Action Image & 70.4 & \underline{86.5} & 88.7 & \underline{98.0} & 87.4 & 92.1 & 86.5 & \underline{86.6$\pm$0.8} \\
Intermediate & 73.6 & 78.2 & 90.6 & 97.5 & 84.1 & 92.2 & 86.3 & 85.7$\pm$0.7 \\
MoT & 69.4 & 81.3 & \textbf{92.1} & 97.7 & 84.9 & 87.6 & 86.4 & 85.1$\pm$0.3 \\
Token Sequence & 67.4 & 83.2 & 85.3 & 96.6 & 87.5 & 87.0 & 85.2 & 83.9$\pm$0.9 \\
Fused Token & 67.3 & 78.2 & 88.3 & 96.6 & 81.0 & 86.6 & 85.5 & 82.9$\pm$0.4 \\
SimpleWAM & 73.0 & 46.0 & 79.7 & 94.4 & 57.3 & 90.6 & 78.2 & 74.2$\pm$0.9 \\
\midrule
\multicolumn{9}{c}{\textit{Ours: Wan2.1-1.3B, LIBERO-only (5k, fast EMA, D2, 3 seeds)}} \\
\midrule
Action Image & 74.6 & 85.1 & 83.2 & 97.2 & 84.1 & 87.9 & 86.0 & 85.0$\pm$0.4 \\
Intermediate & 68.8 & 80.8 & 87.6 & 96.7 & 81.7 & 88.1 & 85.3 & 83.7$\pm$0.2 \\
Token Sequence & 64.1 & 84.3 & 84.6 & 96.5 & 87.1 & 81.7 & 84.8 & 82.5$\pm$0.7 \\
MoT & 67.1 & 79.4 & 84.3 & 96.8 & 85.4 & 83.2 & 85.1 & 82.3$\pm$0.5 \\
Fused Token & 66.3 & 79.8 & 86.7 & 95.5 & 82.0 & 85.0 & 84.2 & 82.2$\pm$0.5 \\
SimpleWAM & 75.2 & 53.3 & 73.1 & 92.8 & 64.0 & 89.3 & 78.6 & 75.1$\pm$0.5 \\
\bottomrule
\end{tabular}
\caption{\textbf{Evaluation results on LIBERO-Plus.} Success rate (\%) under seven perturbation dimensions (10{,}030 episodes in total). Baseline numbers are taken from the respective papers. Our rows (\emph{Ours}) are world-action models built on Wan2.2-5B and Wan2.1-1.3B with six ways of integrating the action stream into the video model. All of them are fine-tuned only on the four LIBERO suites, starting from the pretrained video model without any robot pretraining (no DROID). We report the checkpoint after 5k training steps with fast EMA weights (decay 0.999) and two denoising steps. Each of our values is the mean over three training seeds (42, 43, 44); Avg is episode-weighted over all 10{,}030 episodes and given as mean\,$\pm$\,standard deviation across seeds. \textbf{Bold} denotes the best and \underline{underline} the second-best value in each column across all methods.}
\label{tab:libero-plus-full-table}
\end{table}

LIBERO-Plus~\citep{fei2025liberoplus} perturbs the four LIBERO suites (Spatial, Object, Goal, and Long) along seven dimensions: camera viewpoint, robot initial state, language instruction, lighting, background texture, sensor noise, and object layout.
In total, it contains 10,030 perturbed task variants, and we evaluate each variant once.
We report the success rate per dimension and the total success rate (Table~\ref{tab:libero-plus-full-table}).
The total is episode-weighted, i.e., the number of successful episodes divided by 10,030, which matches the aggregation of the official evaluation code.
It is not the unweighted mean over the seven dimensions.
For the six non-language dimensions, the benchmark appends the variant identifier to the instruction string.
We remove this suffix and condition the policy on the original task instruction, while the Language dimension keeps its rephrased instructions.

\subsubsection{LIBERO-MAX}
\label{sec:libero-max}
\begin{table*}[t]
\centering
\small
\begin{tabular}{lccccccc}
\toprule
 & \textbf{Base} & \textbf{Dynamic} & \textbf{$\Delta$} & \textbf{Obs.} & \textbf{Geom.} & \textbf{App.} & \textbf{Path} \\
\midrule
\multicolumn{8}{c}{\textit{VLA}} \\
\midrule
$\pi_{0.5}$ & 79.7 & \underline{65.7} & -14.0 & -23.1 & -24.2 & -4.2 & -4.2 \\
OpenVLA-OFT & 64.3 & 43.2 & -21.1 & -32.0 & -33.6 & -10.3 & -6.8 \\
X-VLA & 62.6 & 37.7 & -24.9 & -43.0 & -52.4 & \textbf{-1.2} & -5.1 \\
Xiaomi-Robotics-0 & 70.3 & 52.0 & -18.3 & -25.2 & -37.7 & -5.7 & -3.9 \\
MolmoAct2 & 80.3 & \textbf{66.9} & \underline{-13.4} & -19.3 & -26.6 & -4.6 & \textbf{-1.8} \\
SmolVLA & 26.1 & 15.0 & \textbf{-11.1} & \underline{-16.6} & \underline{-21.2} & -3.3 & -2.7 \\
GR00T N1.7 & 69.3 & 50.0 & -19.3 & -24.6 & -45.0 & \underline{-2.2} & -8.3 \\
DM0.5 & 79.8 & 62.1 & -17.7 & -29.0 & -31.3 & -5.2 & -5.7 \\
\midrule
\multicolumn{8}{c}{\textit{VLA + WAM}} \\
\midrule
VLA-JEPA & 73.5 & 54.3 & -19.2 & -30.3 & -33.7 & -7.3 & -4.0 \\
\midrule
\multicolumn{8}{c}{\textit{WAM}} \\
\midrule
Cosmos-Policy & 77.4 & 59.3 & -18.1 & -25.2 & -35.8 & -6.3 & -4.6 \\
Fast-WAM & 42.0 & 24.0 & -18.0 & -35.6 & -27.5 & -3.9 & -6.1 \\
HiMem-WAM & 73.0 & 57.7 & -15.3 & \textbf{-13.3} & -39.8 & -4.3 & -3.3 \\
Light-WAM & 54.8 & 37.3 & -17.5 & -21.7 & -39.9 & -5.0 & \underline{-2.0} \\
DiT4DiT & 65.1 & 39.4 & -25.7 & -49.7 & -26.6 & -16.2 & -4.5 \\
\midrule
\multicolumn{8}{c}{\textit{Ours: Wan2.2-5B, LIBERO-only}} \\
\midrule
Action Image & \textbf{81.1$\pm$0.8} & 63.0$\pm$1.1 & -18.2 & -36.9 & -24.5 & -6.0 & -4.2 \\
Intermediate & \underline{80.4$\pm$0.4} & 63.6$\pm$0.3 & -16.8 & -31.0 & -24.7 & -5.7 & -5.6 \\
MoT & 79.6$\pm$0.2 & 63.0$\pm$0.4 & -16.6 & -32.5 & -22.7 & -5.7 & -5.0 \\
Token Sequence & 78.6$\pm$1.1 & 60.3$\pm$1.0 & -18.3 & -35.9 & -24.7 & -5.9 & -7.3 \\
Fused Token & 77.7$\pm$0.6 & 60.9$\pm$0.3 & -16.7 & -33.2 & -22.4 & -5.5 & -5.8 \\
SimpleWAM & 65.3$\pm$0.6 & 43.3$\pm$1.1 & -22.0 & -37.3 & -37.1 & -7.1 & -6.1 \\
\midrule
\multicolumn{8}{c}{\textit{Ours: Wan2.1-1.3B, LIBERO-only}} \\
\midrule
Action Image & 79.7$\pm$0.2 & 61.5$\pm$0.5 & -18.1 & -37.8 & -23.2 & -6.0 & -5.1 \\
Intermediate & 78.4$\pm$0.3 & 60.1$\pm$0.5 & -18.3 & -38.1 & -22.7 & -6.1 & -6.4 \\
MoT & 77.5$\pm$1.0 & 60.2$\pm$0.9 & -17.3 & -35.4 & \textbf{-21.1} & -6.3 & -6.1 \\
Token Sequence & 76.3$\pm$0.2 & 56.2$\pm$1.1 & -20.1 & -43.9 & -23.6 & -6.7 & -6.4 \\
Fused Token & 76.9$\pm$0.1 & 59.2$\pm$0.3 & -17.8 & -37.3 & -22.1 & -5.8 & -6.1 \\
SimpleWAM & 66.1$\pm$0.8 & 44.7$\pm$0.9 & -21.4 & -37.6 & -34.8 & -7.2 & -4.8 \\
\bottomrule
\end{tabular}
\caption{\textbf{Evaluation results on LIBERO-MAX.} Success rate (\%) on the full max8000 track: Base is the unperturbed control episode and Dynamic the paired episode with a mid-episode perturbation; $\Delta$ is Dynamic minus Base, and Obs./Geom./App./Path give $\Delta$ per perturbation family (observation, geometry, appearance/clutter, path constraint); higher (less negative) is better. Baseline numbers are taken from the respective papers. Values are means over three training seeds on all 8{,}000 pairs; Base and Dynamic are given as mean\,$\pm$\,standard deviation across seeds. $^\dagger$5B SimpleWAM is evaluated at its 10k checkpoint. \textbf{Bold}/\underline{underline}: best/second best per column across all methods.}
\label{tab:libero_max}
\end{table*}

While LIBERO-Plus perturbs the scene before the episode starts, LIBERO-MAX~\citep{zhang2026liberomax} changes the scene during execution.
The benchmark contains 8,000 cases, of which 5,600 are drawn from LIBERO-Plus and 2,400 from LIBERO-PRO, and each case is evaluated as a pair of rollouts.
The Base rollout runs the source case without any change.
The Dynamic rollout replays the Base actions until the end effector first approaches the target, then applies one persistent event and continues in the changed scene.
Both rollouts share the task, the instruction, the initial state, and the policy seed, so the event is the only difference between them.
The benchmark defines eight event types with 1,000 pairs each: target relocation, receptacle relocation, camera shift, sensor-noise onset, illumination switch, visual-theme switch, distractor burst, and obstacle insertion.
We use the full \texttt{max8000} track with all 8,000 pairs and report the Base success rate, the Dynamic success rate, and the drop between them (Table~\ref{tab:libero_max}).
Following the benchmark, cases that never reach the trigger stay in the Dynamic denominator.

\subsubsection{LIBERO-PRO}
\label{sec:libero-pro}
\begin{table*}[t]
\centering
\small
\begin{tabular}{lcccccc}
\toprule
 & \textbf{Object} & \textbf{Position} & \textbf{Semantic} & \textbf{Task} & \textbf{Avg} & \textbf{Full PRO} \\
\midrule
\multicolumn{7}{c}{\textit{VLA}} \\
\midrule
OpenVLA-OFT & 27.6 & 5.8 & 59.0 & 0.6 & 23.3 & -- \\
NORA & 70.5 & 0.0 & 86.2 & 0.0 & 39.2 & -- \\
MolmoAct & 76.0 & 1.5 & 85.8 & 1.5 & 41.2 & -- \\
$\pi_0$ & 90.5 & 0.0 & 90.5 & 0.0 & 45.2 & -- \\
X-VLA & 79.0 & 0.8 & 96.8 & 6.8 & 45.8 & -- \\
VLA-Adapter & 73.8 & 0.0 & 90.8 & 19.8 & 46.1 & -- \\
OpenVLA & \underline{93.0} & 0.0 & 97.2 & 0.0 & 47.6 & -- \\
SimVLA & 81.5 & 8.3 & \underline{98.8} & 6.0 & 48.6 & -- \\
HABILIS Brain 0 & 71.8 & 18.1 & 93.0 & 21.4 & 51.1 & -- \\
$\pi_{0.5}$ & \textbf{96.0} & 20.8 & 95.8 & 0.8 & 53.3 & -- \\
Quantile Head & 85.8 & 31.3 & 97.8 & 26.0 & 60.2 & -- \\
QuoVLA & 88.2 & 36.0 & \textbf{99.5} & 25.5 & 62.3 & -- \\
Continuous Reasoning & 84.6 & \underline{39.3} & 94.9 & \underline{37.1} & \underline{64.0} & -- \\
\midrule
\multicolumn{7}{c}{\textit{WAM}} \\
\midrule
PatchWAM & 80.8 & 8.8 & 96.8 & 5.0 & 47.9 & -- \\
Flex-$\pi$ & 87.2 & 11.8 & 98.2 & 5.0 & 50.6 & -- \\
GAM & 75.8 & 32.8 & 95.0 & \textbf{40.5} & 61.0 & -- \\
Phoenix-MWA (w. Pretrain) & 91.3 & \textbf{42.5} & 98.5 & 33.5 & \textbf{66.5} & -- \\
\midrule
\multicolumn{7}{c}{\textit{Ours: Wan2.2-5B, LIBERO-only}} \\
\midrule
Action Image & 81.4 & 15.7 & 95.8 & 26.2 & 54.8$\pm$0.9 & 61.2$\pm$0.9 \\
Intermediate & 81.7 & 12.3 & 96.7 & 23.5 & 53.5$\pm$0.6 & \textbf{61.8$\pm$0.3} \\
MoT & 84.5 & 14.1 & 97.6 & 24.5 & 55.2$\pm$0.4 & \underline{61.4$\pm$0.3} \\
Token Sequence & 80.3 & 14.7 & 92.2 & 23.2 & 52.6$\pm$2.2 & 59.5$\pm$1.1 \\
Fused Token & 80.9 & 15.7 & 96.0 & 22.5 & 53.8$\pm$0.3 & 60.7$\pm$0.6 \\
SimpleWAM$^\dagger$ & 68.3 & 0.7 & 81.0 & 15.1 & 41.3$\pm$0.1 & 47.7$\pm$0.7 \\
\midrule
\multicolumn{7}{c}{\textit{Ours: Wan2.1-1.3B, LIBERO-only}} \\
\midrule
Action Image & 80.0 & 20.3 & 94.7 & 25.0 & 55.0$\pm$0.2 & 61.3$\pm$0.2 \\
Intermediate & 81.2 & 18.6 & 96.3 & 24.0 & 55.0$\pm$0.6 & 60.8$\pm$0.7 \\
MoT & 81.8 & 17.2 & 96.1 & 21.6 & 54.2$\pm$0.4 & 59.8$\pm$1.0 \\
Token Sequence & 78.7 & 18.0 & 91.7 & 21.9 & 52.6$\pm$1.0 & 57.5$\pm$1.3 \\
Fused Token & 80.0 & 19.9 & 94.7 & 21.4 & 54.0$\pm$1.1 & 60.0$\pm$0.6 \\
SimpleWAM & 65.7 & 3.5 & 81.7 & 18.4 & 42.3$\pm$1.1 & 48.3$\pm$0.3 \\
\bottomrule
\end{tabular}
\caption{\textbf{Evaluation results on LIBERO-PRO.} Success rate (\%) under the four LIBERO-PRO generalization categories (object, position, semantic and task perturbations); Avg is their unweighted mean. Baseline numbers are taken from the respective papers. Our rows are world-action models on Wan2.2-5B and Wan2.1-1.3B with six action integrations, fine-tuned only on the four LIBERO suites from the pretrained video model without robot pretraining (no DROID), evaluated at the 5k-step checkpoint with fast EMA weights (decay 0.999) and two denoising steps. Values are means over three training seeds; Avg and Full PRO are given as mean\,$\pm$\,standard deviation across seeds. Full PRO is our episode-weighted success over all twelve LIBERO-PRO categories (23{,}999 valid cases), which published methods do not report. Episodes the benchmark's runtime object-move guard refused to run (at most 9 per checkpoint) are excluded from the denominator. $^\dagger$5B SimpleWAM is evaluated at its 10k checkpoint. \textbf{Bold}/\underline{underline}: best/second best per column across all methods.}
\label{tab:libero_pro}
\end{table*}

LIBERO-PRO~\citep{zhou2025liberopro} tests whether a policy solves the task or replays memorized trajectories.
It perturbs the LIBERO tasks in twelve categories, which include language instructions, object swaps, initial object positions, and task changes. Published methods report only these four (object, position, semantic, and task; Table~\ref{tab:libero_pro}).
We evaluate the full benchmark of 24,000 cases and report the success rate per category and over all cases.
One case is invalid in the released benchmark, so the denominator is 23,999.
In the runtime object-move category, the simulator moves an object during the episode and aborts the episode if no collision-free target pose exists.
This abort often happens after the policy has already completed the task.
We therefore retry each aborted episode once and exclude the episodes that abort again from the denominator.
At most 9 episodes per checkpoint are excluded this way (Table~\ref{tab:libero_pro}).

\subsection{RoboDojo}
\label{sec:robodojo}
\begin{figure}[t]
\centering
\begin{tikzpicture}
\begin{axis}[vam plot, xbar=0pt, bar width=9pt, width=7.0cm, height=7.1cm,
  xmin=0, xmax=26.4, xtick={0,5,...,25}, xmajorgrids, ymajorgrids=false,
  axis y line*=left, axis x line*=bottom, y axis line style={color=vamMuted},
  ymin=0.4, ymax=12.6, y dir=reverse, ytick={1,2,3,4,5,6,7,8,9,10,11,12},
  ytick style={draw=none}, yticklabel style={font=\small,color=vamMuted},
  yticklabels={{\textbf{Reference recipe}},{Joint video--action loss \textrightarrow{} action only},{Pretrained Wan \textrightarrow{} random init},{History context \textrightarrow{} current frame},{20k \textrightarrow{} 10k steps},{Flow head \textrightarrow{} L1 regression head},{Proprio token \textrightarrow{} none},{Uniform \textrightarrow{} gripper-event sampling},{LR decay to 20k \textrightarrow{} 200k cosine},{LR decay to 20k \textrightarrow{} 200k cosine, 40k steps},{2 \textrightarrow{} 3 future video latents},{8 \textrightarrow{} 4 history frames}},
  xlabel={RoboDojo success rate (\%)}, label style={font=\small,color=vamInk},
  clip=false]
\draw[vamInk,densely dashed,line width=.5pt] (axis cs:24.14,0.4) -- (axis cs:24.14,12.6);
\addplot[bar shift=0pt,fill=vamInk!75,draw=none] coordinates {(24.14,1)};
\addplot[bar shift=0pt,fill=vamOurs,draw=none] coordinates {(6.04,2)};
\addplot[bar shift=0pt,fill=vamOurs,draw=none] coordinates {(8.63,3)};
\addplot[bar shift=0pt,fill=vamVideoEdge,draw=none] coordinates {(15.52,4)};
\addplot[bar shift=0pt,fill=vamTrain,draw=none] coordinates {(19.29,5)};
\addplot[bar shift=0pt,fill=vamBaseline,draw=none] coordinates {(20.14,6)};
\addplot[bar shift=0pt,fill=vamVideoEdge,draw=none] coordinates {(21.41,7)};
\addplot[bar shift=0pt,fill=vamTrain,draw=none] coordinates {(22.24,8)};
\addplot[bar shift=0pt,fill=vamTrain,draw=none] coordinates {(22.68,9)};
\addplot[bar shift=0pt,fill=vamTrain,draw=none] coordinates {(24.43,10)};
\addplot[bar shift=0pt,fill=vamOurs,draw=none] coordinates {(22.94,11)};
\addplot[bar shift=0pt,fill=vamVideoEdge,draw=none] coordinates {(23.60,12)};
\draw[vamInk,line width=.5pt] (axis cs:23.88,1) -- (axis cs:24.40,1);
\filldraw[fill=white,draw=vamInk,line width=.4pt] (axis cs:24.40,1) circle (1.3pt);
\filldraw[fill=white,draw=vamInk,line width=.4pt] (axis cs:23.88,1) circle (1.3pt);
\draw[vamInk,line width=.5pt] (axis cs:5.31,2) -- (axis cs:6.77,2);
\filldraw[fill=white,draw=vamInk,line width=.4pt] (axis cs:5.31,2) circle (1.3pt);
\filldraw[fill=white,draw=vamInk,line width=.4pt] (axis cs:6.77,2) circle (1.3pt);
\draw[vamInk,line width=.5pt] (axis cs:7.58,3) -- (axis cs:9.69,3);
\filldraw[fill=white,draw=vamInk,line width=.4pt] (axis cs:7.58,3) circle (1.3pt);
\filldraw[fill=white,draw=vamInk,line width=.4pt] (axis cs:9.69,3) circle (1.3pt);
\draw[vamInk,line width=.5pt] (axis cs:14.63,4) -- (axis cs:16.40,4);
\filldraw[fill=white,draw=vamInk,line width=.4pt] (axis cs:14.63,4) circle (1.3pt);
\filldraw[fill=white,draw=vamInk,line width=.4pt] (axis cs:16.40,4) circle (1.3pt);
\draw[vamInk,line width=.5pt] (axis cs:19.21,5) -- (axis cs:19.38,5);
\filldraw[fill=white,draw=vamInk,line width=.4pt] (axis cs:19.38,5) circle (1.3pt);
\filldraw[fill=white,draw=vamInk,line width=.4pt] (axis cs:19.21,5) circle (1.3pt);
\draw[vamInk,line width=.5pt] (axis cs:22.84,11) -- (axis cs:23.04,11);
\filldraw[fill=white,draw=vamInk,line width=.4pt] (axis cs:22.84,11) circle (1.3pt);
\filldraw[fill=white,draw=vamInk,line width=.4pt] (axis cs:23.04,11) circle (1.3pt);
\draw[vamInk,line width=.5pt] (axis cs:21.81,12) -- (axis cs:24.56,12);
\filldraw[fill=white,draw=vamInk,line width=.4pt] (axis cs:21.81,12) circle (1.3pt);
\filldraw[fill=white,draw=vamInk,line width=.4pt] (axis cs:24.56,12) circle (1.3pt);
\filldraw[fill=white,draw=vamInk,line width=.4pt] (axis cs:24.44,12) circle (1.3pt);
\node[anchor=west,font=\small,text=vamInk,inner sep=0pt] at (axis cs:26.8,1) {\textbf{24.1}};
\node[anchor=west,font=\small,text=vamInk,inner sep=0pt] at (axis cs:26.8,2) {6.0 {\scriptsize\color{vamMuted}($-$18.1)}};
\node[anchor=west,font=\small,text=vamInk,inner sep=0pt] at (axis cs:26.8,3) {8.6 {\scriptsize\color{vamMuted}($-$15.5)}};
\node[anchor=west,font=\small,text=vamInk,inner sep=0pt] at (axis cs:26.8,4) {15.5 {\scriptsize\color{vamMuted}($-$8.6)}};
\node[anchor=west,font=\small,text=vamInk,inner sep=0pt] at (axis cs:26.8,5) {19.3 {\scriptsize\color{vamMuted}($-$4.8)}};
\node[anchor=west,font=\small,text=vamInk,inner sep=0pt] at (axis cs:26.8,6) {20.1 {\scriptsize\color{vamMuted}($-$4.0)}};
\node[anchor=west,font=\small,text=vamInk,inner sep=0pt] at (axis cs:26.8,7) {21.4 {\scriptsize\color{vamMuted}($-$2.7)}};
\node[anchor=west,font=\small,text=vamInk,inner sep=0pt] at (axis cs:26.8,8) {22.2 {\scriptsize\color{vamMuted}($-$1.9)}};
\node[anchor=west,font=\small,text=vamInk,inner sep=0pt] at (axis cs:26.8,9) {22.7 {\scriptsize\color{vamMuted}($-$1.5)}};
\node[anchor=west,font=\small,text=vamInk,inner sep=0pt] at (axis cs:26.8,10) {24.4 {\scriptsize\color{vamMuted}($+$0.3)}};
\node[anchor=west,font=\small,text=vamInk,inner sep=0pt] at (axis cs:26.8,11) {22.9 {\scriptsize\color{vamMuted}($-$1.2)}};
\node[anchor=west,font=\small,text=vamInk,inner sep=0pt] at (axis cs:26.8,12) {23.6 {\scriptsize\color{vamMuted}($-$0.5)}};
\end{axis}
\end{tikzpicture}
\caption{\textbf{RoboDojo ablations.} Success rate (official aggregation) of the reference recipe (top, dashed line)
and of each variant that changes one of its components; the grey number is the change in points. Reference: Wan2.1-1.3B
from public weights, joint video--action loss, absolute 16-D end-effector actions, 32-step chunks (24 executed),
history context (episode first frame plus 8 frames at 1\,s stride), cosine LR decayed to the 20k stop, step-20k
fast-EMA weights, 4 denoising steps; its bar is the mean of two training seeds (dots). Each variant is compared with
its own matched reference run (same integration and seed), and its bar shows the reference SR minus that measured
drop. Colors group the change: initialization and video coupling (green), context and conditioning (blue), action
representation (grey), optimization and data (orange). All bars use the full RoboDojo Verified protocol (54 variants, 2{,}100 episodes, simulator IK; SE $\approx$0.9
points). Dots are individual comparisons (two integrations, two training seeds, or three
integrations for history length) and the bar is their mean.}
\label{fig:robodojo_ablations}
\end{figure}
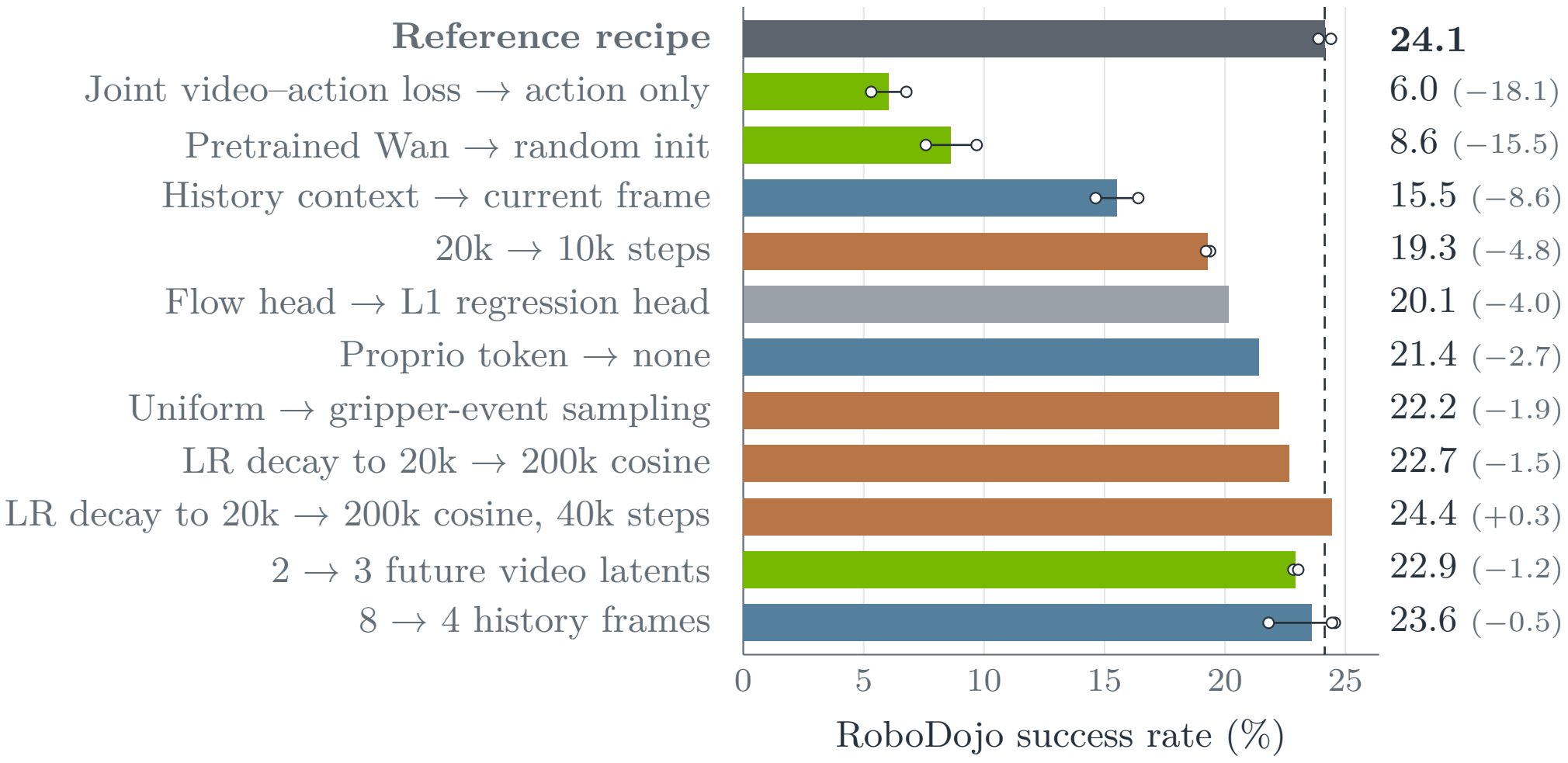

\textbf{Training.}
As on LIBERO, all \glspl{wam} are fine-tuned from the pretrained Wan video diffusion transformer, either Wan~2.1 (1.3B) or Wan~2.2 (5B), on the RoboDojo dataset without an extra robot mid-training stage.
The dataset contains 3{,}500 demonstrations on a bimanual ARX-X5 platform with one head camera and two wrist cameras.
The models predict a chunk of 32 future 16-D absolute end-effector actions.
Unless stated otherwise, all RoboDojo models receive the observation history of Appendix~\ref{app:history_packing} (Table~\ref{tab:hparams_shared}).
We train all models for 20k steps using a global batch size of 1024 and AdamW with learning rate $10^{-4}$.
The learning rate uses 2k linear warm-up steps and then follows a cosine decay to 1\% of its peak value at 20k steps.
We train two seeds per model.
Figure~\ref{fig:robodojo_ablations} reports single-component ablations of this recipe.

\textbf{Evaluation protocol.}
RoboDojo~\citep{chen2026robodojo} contains 42 simulation tasks, which are grouped into five capability dimensions: Generalization (12 tasks), Precision (8), Long-Horizon (8), Memory (6), and Open (8).
Each Generalization task is evaluated in a standard and a randomized variant, which results in 54 task configurations.
We follow the updated RoboDojo Verified protocol~\citep{robodojo2026verified}, which the benchmark authors released on December 1, 2026 after a code audit of the simulator and the task checks.
All reported numbers use the Verified code and assets, so they are not directly comparable to results obtained with earlier benchmark versions.
Following the official protocol, we evaluate 2{,}100 cases per model: 50 cases for each task outside Generalization, and 25 cases for each standard and each randomized Generalization variant.
The policy receives the official task instructions of the Verified release, and its end-effector actions are converted to joint commands by the inverse kinematics solver of the simulator.
We report the success rate, which is first averaged over the tasks within each dimension and then averaged over the five dimensions with equal weight.
At test time, we run 4 denoising steps and execute 24 of the 32 predicted actions before replanning.
All results use the 20k-step checkpoint and are averaged over the training seeds.
Table~\ref{tab:robodojo_leaderboard} compares our six coupling architectures with the official leaderboard.

\definecolor{ourrow}{RGB}{232,240,254}
\begin{table*}[p]
\centering
\setlength{\tabcolsep}{3.5pt}
\renewcommand{\arraystretch}{1.12}
\resizebox{\textwidth}{!}{%
\begin{tabular}{llcccccccc}
\toprule
Model & Type & Robot PT & Avg. & Avg.\ (w/o Open) & Generalization & Precision & Long-Horizon & Memory & Open \\
\midrule
Logic-S0.5 & WAM & \cmark & 48.40\,/\,42.35 & 54.50\,/\,47.15 & 45.65\,/\,39.33 & 44.37\,/\,37.33 & 60.61\,/\,44.92 & 67.38\,/\,67.00 & 23.98\,/\,23.17 \\
GigaBrain-0.8-WAM-Preview & WAM & \cmark & 45.38\,/\,39.43 & 50.91\,/\,43.52 & 53.51\,/\,46.28 & 42.82\,/\,33.25 & 52.04\,/\,39.42 & 55.28\,/\,55.11 & 23.25\,/\,23.08 \\
WALL-WM-2.0-Preview & WAM & \cmark & 44.80\,/\,38.51 & 54.49\,/\,46.95 & 46.01\,/\,38.06 & 44.70\,/\,38.17 & 57.58\,/\,42.25 & 69.68\,/\,69.33 & 6.02\,/\,4.75 \\
Era0 & VLA & \cmark & 43.80\,/\,38.58 & 49.75\,/\,43.44 & 47.87\,/\,41.67 & 43.26\,/\,36.08 & 50.16\,/\,39.67 & 57.70\,/\,56.33 & 20.03\,/\,19.17 \\
WorldScape Policy 2.5-Preview & WAM & \cmark & 42.45\,/\,36.05 & 48.56\,/\,40.62 & 42.47\,/\,36.44 & 44.26\,/\,36.00 & 44.55\,/\,27.83 & 62.94\,/\,62.22 & 18.03\,/\,17.75 \\
Motubrain 2.0 & WAM & \cmark & 41.28\,/\,33.91 & 49.95\,/\,40.91 & 46.62\,/\,39.17 & 44.90\,/\,35.83 & 55.06\,/\,35.75 & 53.23\,/\,52.89 & 6.61\,/\,5.92 \\
VPP2 & WAM & \cmark & 39.26\,/\,32.26 & 47.93\,/\,39.31 & 36.39\,/\,29.50 & 43.03\,/\,35.17 & 56.28\,/\,37.00 & 56.01\,/\,55.56 & 4.61\,/\,4.08 \\
Bagel-Robotics-1 & WAM & \cmark & 38.65\,/\,31.91 & 47.33\,/\,39.05 & 35.52\,/\,28.56 & 42.65\,/\,35.42 & 53.94\,/\,35.33 & 57.21\,/\,56.89 & 3.93\,/\,3.33 \\
Era0-Preview & VLA & \cmark & 38.63\,/\,33.52 & 46.23\,/\,40.05 & 42.55\,/\,36.06 & 38.23\,/\,31.83 & 48.98\,/\,38.42 & 55.17\,/\,53.89 & 8.21\,/\,7.42 \\
WALL-OSS-1.0-lite & VLA & \cmark & 37.78\,/\,30.42 & 42.04\,/\,33.12 & 46.66\,/\,37.94 & 38.16\,/\,29.08 & 49.94\,/\,32.25 & 33.39\,/\,33.22 & 20.76\,/\,19.58 \\
Awomo-0.5 & WAM & \cmark & 35.34\,/\,29.64 & 38.15\,/\,31.33 & 30.31\,/\,23.84 & 39.65\,/\,33.50 & 40.36\,/\,26.75 & 42.27\,/\,41.22 & 24.09\,/\,22.92 \\
Simate-beta & VLA & \cmark & 33.95\,/\,27.96 & 40.15\,/\,32.82 & 35.09\,/\,27.95 & 34.35\,/\,26.92 & 57.84\,/\,43.42 & 33.33\,/\,33.00 & 9.12\,/\,8.50 \\
Rex-M1 Preview & VLA & \cmark & 33.79\,/\,27.44 & 40.57\,/\,32.78 & 34.05\,/\,26.06 & 32.82\,/\,23.83 & 46.89\,/\,33.00 & 48.53\,/\,48.22 & 6.67\,/\,6.08 \\
HWM-0 Preview & VLM+WAM & \cmark & 32.81\,/\,27.17 & 39.38\,/\,32.45 & 27.00\,/\,21.11 & 37.60\,/\,29.92 & 46.02\,/\,32.08 & 46.91\,/\,46.67 & 6.55\,/\,6.08 \\
VPP2-Preview & WAM & \cmark & 31.40\,/\,25.62 & 37.79\,/\,30.67 & 31.34\,/\,24.62 & 33.75\,/\,25.58 & 35.31\,/\,22.17 & 50.78\,/\,50.33 & 5.83\,/\,5.42 \\
InternW0-$\Delta$ & WAM & \cmark & 30.77\,/\,23.91 & 35.76\,/\,27.34 & 30.09\,/\,22.78 & 31.98\,/\,23.25 & 46.29\,/\,29.33 & 34.67\,/\,34.00 & 10.84\,/\,10.17 \\
Liber-0 Preview & VLM+WAM & \cmark & 30.74\,/\,25.52 & 36.76\,/\,30.57 & 24.99\,/\,18.61 & 38.28\,/\,33.17 & 45.98\,/\,33.17 & 37.77\,/\,37.33 & 6.68\,/\,5.33 \\
\rowcolor{ourrow} \textbf{Ours}: Action Image & WAM & \xmark & 29.90\,/\,24.14 & 36.60\,/\,29.55 & 24.68\,/\,18.25 & 36.72\,/\,29.63 & 43.84\,/\,29.50 & 41.17\,/\,40.83 & 3.11\,/\,2.50 \\
Liber-0 Lite & WAM & \cmark & 29.24\,/\,24.23 & 35.78\,/\,29.64 & 25.36\,/\,19.11 & 36.60\,/\,31.08 & 45.50\,/\,32.92 & 35.68\,/\,35.44 & 3.06\,/\,2.58 \\
\rowcolor{ourrow} \textbf{Ours}: Token Sequence & WAM & \xmark & 29.11\,/\,23.16 & 35.95\,/\,28.67 & 25.65\,/\,19.50 & 37.71\,/\,29.88 & 44.03\,/\,29.13 & 36.41\,/\,36.17 & 1.76\,/\,1.13 \\
\rowcolor{ourrow} \textbf{Ours}: MoT & WAM & \xmark & 27.99\,/\,22.02 & 34.40\,/\,27.08 & 23.93\,/\,18.08 & 30.18\,/\,21.50 & 44.21\,/\,29.75 & 39.28\,/\,39.00 & 2.36\,/\,1.75 \\
\rowcolor{ourrow} \textbf{Ours}: Intermediate & WAM & \xmark & 27.97\,/\,22.33 & 34.22\,/\,27.42 & 24.44\,/\,18.92 & 32.68\,/\,24.50 & 43.03\,/\,29.75 & 36.75\,/\,36.50 & 2.97\,/\,2.00 \\
\rowcolor{ourrow} \textbf{Ours}: Fused Token & WAM & \xmark & 26.84\,/\,21.24 & 32.93\,/\,26.15 & 23.11\,/\,17.67 & 30.56\,/\,22.13 & 42.10\,/\,29.13 & 35.94\,/\,35.67 & 2.48\,/\,1.63 \\
DM0.5 & VLA & \cmark & 24.90\,/\,19.34 & 30.51\,/\,23.66 & 15.78\,/\,10.95 & 24.82\,/\,16.75 & 33.70\,/\,19.50 & 47.74\,/\,47.44 & 2.43\,/\,2.08 \\
Meituan-Robotics-0 & VLA & \cmark & 21.68\,/\,15.73 & 26.03\,/\,18.70 & 16.31\,/\,10.50 & 21.24\,/\,11.17 & 27.07\,/\,13.92 & 39.52\,/\,39.22 & 4.28\,/\,3.83 \\
ME-Brain-1.0 & VLA+WAM & \cmark & 21.67\,/\,15.99 & 25.63\,/\,18.65 & 21.81\,/\,15.34 & 24.23\,/\,15.92 & 32.96\,/\,20.58 & 23.53\,/\,22.78 & 5.83\,/\,5.33 \\
GalaxeaVLA (G0.5) & VLA & \cmark & 20.23\,/\,14.88 & 24.86\,/\,18.21 & 18.46\,/\,12.83 & 28.25\,/\,20.42 & 44.12\,/\,32.25 & 8.61\,/\,7.33 & 1.73\,/\,1.58 \\
Xiaomi-Robotics-1 & VLA & \cmark & 20.07\,/\,13.93 & 24.11\,/\,16.52 & 23.55\,/\,17.00 & 26.69\,/\,18.83 & 38.39\,/\,23.67 & 7.81\,/\,6.56 & 3.94\,/\,3.58 \\
MachEmbodied-U0 & WAM & \cmark & 17.78\,/\,11.51 & 21.27\,/\,13.59 & 16.08\,/\,8.78 & 24.20\,/\,16.67 & 36.66\,/\,22.25 & 8.16\,/\,6.67 & 3.78\,/\,3.17 \\
OpenWAM-$\alpha$ & WAM & \cmark & 17.18\,/\,11.92 & 21.13\,/\,14.63 & 20.71\,/\,14.84 & 18.45\,/\,9.25 & 34.93\,/\,25.33 & 10.41\,/\,9.11 & 1.41\,/\,1.08 \\
EWAM & WAM & \cmark & 15.20\,/\,9.37 & 18.72\,/\,11.52 & 15.12\,/\,9.67 & 22.15\,/\,12.33 & 30.23\,/\,18.08 & 7.39\,/\,6.00 & 1.12\,/\,0.75 \\
HWM-CogWAM & WAM & \xmark & 14.34\,/\,10.34 & 17.21\,/\,12.26 & 12.78\,/\,9.28 & 20.54\,/\,14.58 & 27.35\,/\,18.17 & 8.18\,/\,7.00 & 2.86\,/\,2.67 \\
Hy-Embodied-0.5-VLA & VLA & \cmark & 13.07\,/\,8.80 & 16.17\,/\,10.86 & 11.78\,/\,8.39 & 13.81\,/\,8.00 & 25.74\,/\,14.92 & 13.37\,/\,12.11 & 0.65\,/\,0.58 \\
KinRT & VLA & \cmark & 13.02\,/\,8.80 & 15.22\,/\,10.04 & 14.02\,/\,8.61 & 15.65\,/\,9.92 & 26.40\,/\,18.08 & 4.82\,/\,3.56 & 4.23\,/\,3.83 \\
ResWAM & WAM & \xmark & 12.67\,/\,8.87 & 15.47\,/\,10.76 & 8.12\,/\,5.50 & 19.03\,/\,13.00 & 25.78\,/\,16.75 & 8.93\,/\,7.78 & 1.48\,/\,1.33 \\
SimpleMemVLA & VLA & \xmark & 12.58\,/\,9.27 & 15.52\,/\,11.40 & 6.36\,/\,3.95 & 7.42\,/\,2.92 & 14.58\,/\,5.50 & 33.71\,/\,33.22 & 0.85\,/\,0.75 \\
Spatial Forcing & VLA & \cmark & 12.38\,/\,8.04 & 15.03\,/\,9.65 & 14.12\,/\,9.34 & 17.32\,/\,10.58 & 23.26\,/\,14.58 & 5.43\,/\,4.11 & 1.78\,/\,1.58 \\
\rowcolor{ourrow} \textbf{Ours}: SimpleWAM & WAM & \xmark & 9.23\,/\,6.04 & 11.50\,/\,7.52 & 5.33\,/\,3.17 & 15.14\,/\,8.63 & 9.05\,/\,3.13 & 16.49\,/\,15.17 & 0.16\,/\,0.13 \\
\bottomrule
\end{tabular}}
\caption{\textbf{RoboDojo simulation benchmark.} Each cell is \emph{Score\,/\,SR} (\%), sorted by average score.
Published entries are from the official RoboDojo Sim Leaderboard without agentic systems (update of 2026-12-10, entries
with an average score above 12). \colorbox{ourrow}{Shaded} rows are our six Wan2.1-1.3B integrations, trained on RoboDojo
data only and evaluated with the RoboDojo Verified protocol (2{,}100 episodes, simulator IK, 4 denoising steps, mean of
two training seeds). The leaderboard entries were evaluated before the Verified release.
Robot PT marks whether the initial checkpoint was pretrained on robot data before RoboDojo fine-tuning. Avg.\ is the mean over the five dimensions.}
\label{tab:robodojo_leaderboard}
\end{table*}

In the RoboDojo experiments of Sections~\ref{sec:world_modeling} and~\ref{sec:visual_rep}, 23 of 50{,}400 episodes end in a simulator or model error.
We count these episodes as failures, which changes no mean success rate by more than $0.13$ points.

\subsection{DROID, RoboLab, and MolmoSpaces}
\label{app:droid_protocol}

\textbf{Training.}
All \glspl{wam} are fine-tuned from the pretrained Wan video diffusion transformer on DROID~\citep{khazatsky2024droid} without any other robot data.
We use the exterior left camera and the wrist camera at $192 \times 320$ pixels each.
Each sample contains 13 frames at stride 3 (5\,Hz), which the Wan VAE encodes into one context latent and three predicted future latents.
The model is trained to predict these future latents together with a chunk of 36 future 8-D actions at 15\,Hz, so the video and the action chunk both span 2.4\,s.
An action consists of seven joint positions, expressed relative to the joint state at the start of the chunk, and a binary gripper command.
The model also receives the current joint and gripper state as proprioception.
We train on the filtered DROID release of DreamZero~\citep{ye2026dreamzero}, which removes idle segments with the idle filter of OpenPI~\citep{black2024pi0}.
We hold out 5\% of the episodes for validation.
We train all models for 60k steps with a global batch size of 2048 on 16 GB300 GPUs.
We use AdamW with learning rate $10^{-4}$, weight decay $0.01$, and gradient clipping at $1.0$.
The learning rate uses 2k linear warm-up steps and then follows a cosine schedule that is defined over 200k steps, so it is still at about 80\% of its peak when we stop at 60k steps.
We keep an EMA copy of the weights (decay 0.999) and train three seeds per model.
Models with observation history use the same recipe with three context latents (Appendix~\ref{app:history_packing}).

\textbf{RoboLab evaluation.}
RoboLab~\citep{yang2026robolab} contains 120 simulated tabletop tasks for a Franka robot in the DROID setup.
No model is trained on RoboLab data, so the benchmark measures zero-shot transfer from real DROID demonstrations to simulation.
RoboLab-120 evaluates each task with 10 episodes (1{,}200 episodes) and its default instruction.
During training, we evaluate the 40-task subset RoboLab-40 with 20 episodes per task (800 episodes, Appendix~\ref{app:robolab40}).
The policy receives the over-the-shoulder camera, the wrist camera, and the joint state.
At test time, we run four denoising steps and execute 24 of the 36 predicted actions before replanning.
Models with observation history execute 15 actions.
We evaluated both model types with 15 and with 24 executed actions.
Without history, executing 24 actions outperforms executing 15 on all 14 checkpoints that we evaluated with both settings, by $5.6$ to $10.8$ points on RoboLab-40 (mean $8.4$; four architectures with VLM, two seeds, 10k to 60k steps).
This agrees with recent work~\citep{zeng2026revisiting}, which finds that a longer observation context shifts the best execution horizon toward fewer executed actions, and that long open-loop execution mainly helps short-context policies trained on human demonstrations.
Unless stated otherwise, all results use the EMA weights of the 60k-step checkpoint and are averaged over the three training seeds.

\textbf{MolmoSpaces evaluation.}
MolmoSpaces~\citep{kim2026molmospaces} evaluates the same DROID checkpoints in procedurally generated indoor scenes, again without any training on benchmark data.
We follow the nine tasks of the public leaderboard: Open, Close, Pick-v1.5, three variants of Pick-v2 (classic renderer, Filament renderer, and randomized camera), Pick-and-Place-v2, Pick-and-Place-NextTo-v2, and Pick-and-Place-Color-v2.
Each task has 1{,}000 episodes, except Close with 915, which gives 8{,}915 episodes per model.
Following the leaderboard, an episode ends at its first success, and we report the unweighted mean of the nine per-task success rates.
The episode horizon is set by the benchmark and ranges from 20 to 40\,s.
The policy runs at 15\,Hz and commands absolute joint positions and a binary gripper.
MolmoSpaces instructions are lowercase and end with a period, while most DROID instructions are capitalized and have no final period.
We therefore capitalize the first letter and remove the final period, and leave the wording unchanged.
All other settings match the RoboLab evaluation.

\subsection{RoboLab-40 as a Proxy for RoboLab-120}
\label{app:robolab40}

RoboLab-40 is a fixed subset of 40 of the 120 RoboLab tasks (21 simple, 13 moderate, and 6 complex tasks in 23 scenes), evaluated with 20 episodes per task (800 episodes).
RoboLab-120 uses 10 episodes per task (1{,}200 episodes); some of the evaluations below use 20 (2{,}400 episodes).
All 40 tasks of RoboLab-40 are part of RoboLab-120, and Table~\ref{tab:robolab40_tasks} lists them with their default instructions so that the subset can be reused.

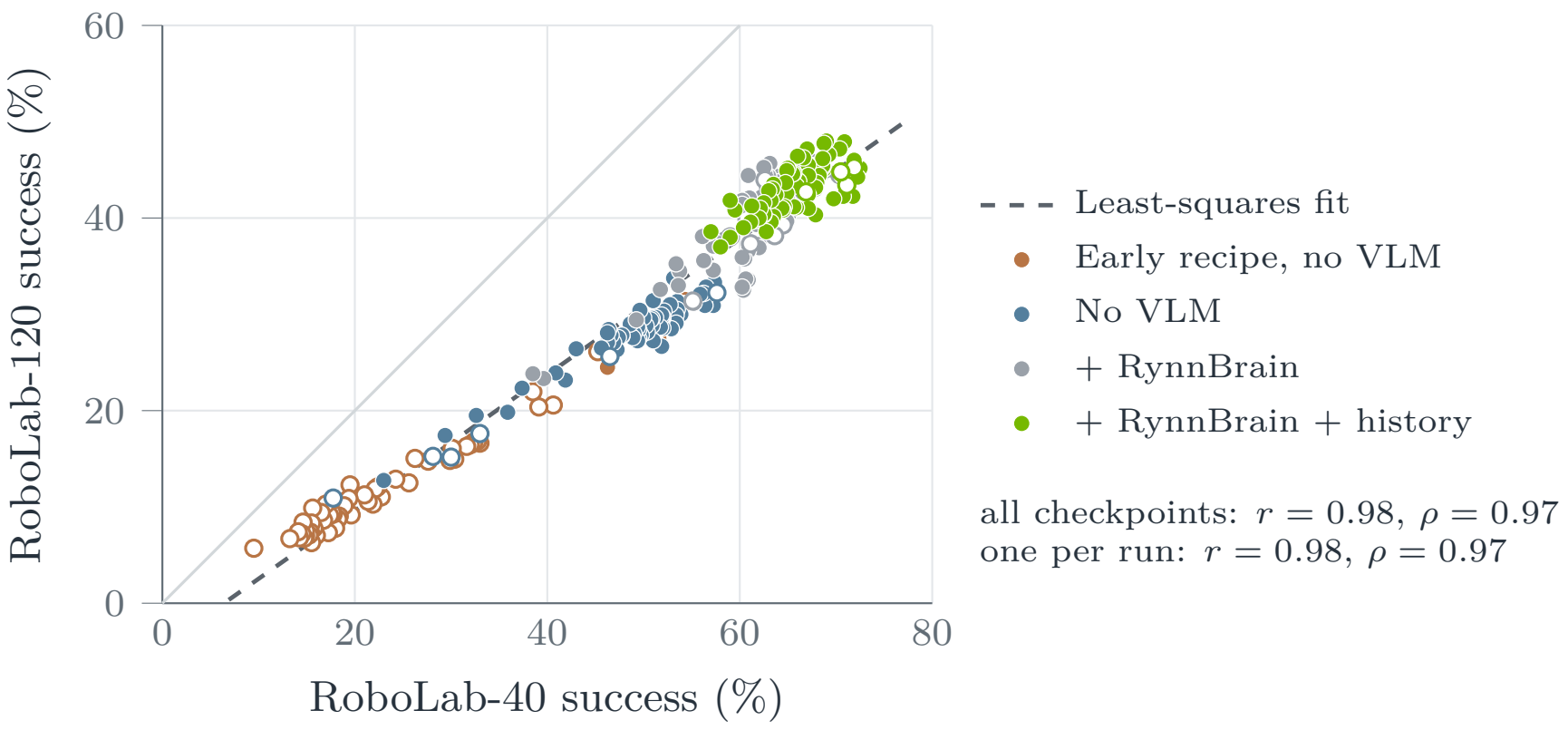
\begin{figure}[tp]
    \centering
    \begin{tikzpicture}
\begin{axis}[vam corr, width=7.2cm, xmin=0, xmax=80, ymin=0, ymax=60, clip=false,
  xtick={0,20,...,80}, ytick={0,20,40,60},
  xlabel={RoboLab-40 success (\%)}, ylabel={RoboLab-120 success (\%)},
  legend style={at={(1.04,0.5)},anchor=west,font=\scriptsize,cells={anchor=west},row sep=1pt}]
\addplot[vam diag] coordinates {(0,0)(60,60)};
\addplot[vam fit] coordinates {(6.9,0.35)(77.0,49.88)};
\addplot[vam pts,color=vamTrain] coordinates {(46.25,24.5)};
\addplot[vam pts,color=vamTrain,forget plot,mark options={fill=white,draw=vamTrain,line width=.6pt}] coordinates {(54.25,31.33) (51.38,27.42) (49.62,28.29) (45.25,26.12) (40.62,20.58) (39.12,20.38) (38.5,21.96) (33.0,16.62) (32.75,16.83) (32.38,16.75) (32.0,16.46) (31.62,16.29) (30.38,14.96) (30.12,16.08) (29.88,14.83) (27.62,14.75) (26.25,15.04) (25.62,12.5) (24.25,12.88) (22.75,11.04) (22.38,12.08) (22.12,11.88) (21.88,10.29) (21.38,10.58) (21.0,11.25) (19.62,9.17) (19.5,12.29) (19.38,10.88) (18.88,10.12) (18.38,9.04) (18.25,8.75) (18.0,7.79) (17.75,9.25) (17.62,9.42) (17.62,10.67) (17.38,9.12) (17.25,7.33) (17.0,10.29) (16.75,8.62) (16.5,9.42) (16.0,7.04) (15.75,7.79) (15.62,9.88) (15.5,8.33) (15.5,6.29) (15.38,7.38) (15.25,7.08) (14.88,7.0) (14.88,7.54) (14.75,6.75) (14.62,8.42) (14.5,7.21) (14.25,6.79) (14.12,7.42) (13.25,6.71) (9.5,5.71)};
\addplot[vam pts,color=vamVideoEdge] coordinates {(57.38,33.33) (57.25,30.92) (56.62,32.42) (56.5,32.83) (56.38,31.5) (56.38,30.92) (56.25,32.17) (55.88,32.08) (55.12,31.42) (53.88,30.0) (53.75,31.08) (53.5,31.33) (53.5,30.5) (53.38,29.92) (53.38,29.08) (53.12,33.75) (52.88,28.5) (52.75,31.0) (52.12,30.33) (52.0,29.58) (52.0,29.75) (52.0,28.58) (51.88,26.67) (51.88,29.67) (51.88,29.92) (51.75,28.67) (51.25,29.67) (51.0,27.25) (51.0,31.42) (50.88,28.83) (50.88,29.58) (50.75,29.42) (50.38,28.17) (50.25,28.83) (50.0,29.67) (49.75,27.83) (49.62,30.42) (49.5,27.5) (49.5,28.42) (49.38,27.25) (49.38,28.67) (49.0,28.0) (48.88,27.58) (48.62,29.0) (47.75,27.75) (47.75,27.83) (47.38,27.58) (47.25,26.33) (46.88,27.08) (46.62,27.83) (46.38,28.42) (46.25,27.08) (46.25,28.08) (45.62,26.5) (43.0,26.42) (41.88,23.17) (40.88,23.92) (37.38,22.33) (35.88,19.83) (32.62,19.5) (29.38,17.42) (23.0,12.75)};
\addplot[vam pts,color=vamVideoEdge,forget plot,mark options={fill=white,draw=vamVideoEdge,line width=.6pt}] coordinates {(57.62,32.25) (46.5,25.62) (33.0,17.62) (30.0,15.17) (28.12,15.25) (17.75,10.92)};
\addplot[vam pts,color=vamBaseline] coordinates {(69.0,44.92) (67.88,43.0) (66.62,44.0) (66.62,41.92) (66.5,45.25) (66.5,42.67) (65.88,43.42) (65.88,45.75) (65.75,44.5) (65.12,44.75) (65.12,40.42) (64.88,39.67) (64.88,43.33) (64.75,44.58) (64.5,43.5) (64.38,44.08) (64.0,39.58) (64.0,44.33) (64.0,43.75) (63.75,41.67) (63.12,41.17) (63.12,45.67) (63.0,44.33) (62.75,41.42) (62.62,44.58) (62.5,45.25) (62.38,40.08) (62.25,42.17) (62.0,37.25) (62.0,36.92) (61.75,39.33) (61.62,39.75) (61.0,42.08) (60.88,36.58) (60.88,33.58) (60.88,39.58) (60.88,44.42) (60.62,33.67) (60.5,35.75) (60.38,32.5) (60.25,41.83) (60.25,35.92) (60.25,32.83) (60.25,41.42) (58.25,37.75) (57.38,37.58) (57.25,34.58) (57.25,37.08) (56.75,38.42) (56.25,35.5) (56.25,35.58) (56.12,38.08) (55.25,31.17) (53.75,34.5) (53.62,33.0) (53.38,35.25) (51.75,32.58) (49.25,29.42) (39.62,23.33) (38.5,23.83)};
\addplot[vam pts,color=vamBaseline,forget plot,mark options={fill=white,draw=vamBaseline,line width=.6pt}] coordinates {(70.38,44.5) (67.5,45.67) (64.5,39.29) (63.75,42.83) (63.62,38.17) (63.0,43.12) (62.62,43.96) (61.38,40.92) (61.12,37.33) (60.75,39.92) (59.0,38.04) (55.12,31.38)};
\addplot[vam pts,color=vamOurs] coordinates {(72.5,45.17) (72.25,44.25) (71.88,46.0) (71.75,42.25) (70.88,47.92) (70.75,44.67) (70.75,42.25) (70.62,44.42) (70.38,47.17) (69.75,42.0) (69.25,46.58) (69.0,48.0) (68.75,45.08) (68.75,47.75) (68.62,45.25) (68.62,45.42) (68.62,46.17) (68.25,44.42) (68.0,43.67) (67.88,43.17) (67.88,40.33) (67.12,42.42) (67.12,45.5) (67.12,41.0) (67.12,44.42) (67.0,47.17) (66.62,46.25) (66.12,43.83) (66.0,46.42) (65.88,41.08) (65.88,43.33) (65.62,41.17) (65.62,44.67) (65.5,44.58) (65.0,45.17) (64.88,42.58) (64.88,44.92) (64.75,43.67) (64.62,41.17) (64.5,40.83) (64.38,41.0) (63.75,42.42) (63.5,43.5) (63.5,40.17) (63.38,43.0) (63.25,41.83) (63.25,39.58) (63.0,42.83) (62.75,38.58) (62.5,41.58) (62.5,40.33) (62.5,40.42) (62.12,41.0) (62.0,40.0) (61.25,41.25) (61.12,39.58) (60.38,39.0) (59.5,40.83) (59.0,41.83) (59.0,38.0) (58.0,37.0) (57.0,38.58)};
\addplot[vam pts,color=vamOurs,forget plot,mark options={fill=white,draw=vamOurs,line width=.6pt}] coordinates {(71.88,45.25) (71.12,43.42) (70.5,44.79) (66.88,42.71)};
\legend{{Least-squares fit},{Early recipe, no VLM},{No VLM},{+ RynnBrain},{+ RynnBrain + history}}
\node[anchor=west,font=\scriptsize,text=vamInk,align=left] at (rel axis cs:1.04,0.12)
  {all checkpoints: $r=0.98$, $\rho=0.97$\\one per run: $r=0.98$, $\rho=0.97$};
\end{axis}
\end{tikzpicture}%
%
    \caption{\textbf{We test whether RoboLab-40, the 40-task subset that we evaluate during training, ranks models in the same way as RoboLab-120.} Each marker is one of 263 checkpoints from 58 DROID training runs evaluated on both benchmarks; filled markers use 10 RoboLab-120 episodes per task and hollow markers 20. The dashed line is the least-squares fit and the grey line is $y = x$. Success on the two benchmarks correlates with Pearson $r = 0.98$ and Spearman $\rho = 0.97$, and RoboLab-120 success is about $0.71 \times$ RoboLab-40 success $- 4.5$ points. \emph{RoboLab-40 follows RoboLab-120 closely enough to compare design choices during training, but not to rank models within a few points of each other.}}
    \label{fig:robolab40}
\end{figure}

To test whether RoboLab-40 ranks models in the same way as RoboLab-120, we collect 263 checkpoints from 58 DROID training runs that were evaluated on both benchmarks (Figure~\ref{fig:robolab40}).
The runs span four model families, from early recipes without VLM conditioning to models with RynnBrain conditioning and observation history.
Both evaluations of a checkpoint use the same weights, EMA profile, four denoising steps, and open-loop horizon; the horizon differs between families (15 steps for models with observation history, 24 otherwise).

Success on the two benchmarks is strongly correlated.
Over all checkpoints, Pearson $r = 0.98$ (95\% CI $[0.97, 0.99]$, bootstrap resampled by run) and Spearman $\rho = 0.97$ (95\% CI $[0.91, 0.99]$).
With one checkpoint per run, the one with the highest RoboLab-40 success, $r = 0.98$ and $\rho = 0.97$ ($n = 58$).
A least-squares fit gives RoboLab-120 $\approx 0.71 \times$ RoboLab-40 $- 4.5$ points with a residual standard deviation of $2.4$ points: RoboLab-120 is harder, but the two benchmarks move together.

Three caveats apply.
First, the 40 tasks are part of RoboLab-120, so part of the correlation is built in; excluding the 80 checkpoints with a 20-episode or composed RoboLab-120 run, a non-standard horizon, or no recorded step gives $r = 0.95$ and $\rho = 0.93$ ($n = 183$).
Second, much of the correlation comes from the spread between model families; among checkpoints with at least $45\%$ RoboLab-40 success ($n = 197$), $\rho = 0.92$.
Third, RoboLab-40 does not resolve near-ties: the two best runs swap order between the benchmarks, with gaps of 2--3 points, about one binomial standard error.
Within a run, selecting the checkpoint by RoboLab-40 instead of RoboLab-120 costs $0.4$ points of RoboLab-120 success on average and at most $2.6$ points.
RoboLab-40 therefore separates design choices reliably but cannot rank models that are within a few points of each other.

\begin{table}[H]
    \centering
    \footnotesize
    \setlength{\tabcolsep}{4pt}
    \renewcommand{\arraystretch}{1.12}
    \begin{tabularx}{\linewidth}{@{}r l l X@{}}
    \toprule
    \# & Task & Difficulty & Default instruction \\
    \midrule
    1 & \texttt{SauceBottlesCrateTask} & Simple & Put the red bbq sauce bottle in the crate \\
    2 & \texttt{RubiksCubeTask} & Simple & Put the cube in the bowl \\
    3 & \texttt{MouseOnKeyboardTask} & Simple & Put the computer mouse on the keyboard \\
    4 & \texttt{MustardAboveRaisinTask} & Simple & Place the mustard on the raisin box. \\
    5 & \texttt{FruitsOnionToPlateTask} & Simple & Put the onion on the plate \\
    6 & \texttt{OneBottleInSquarePailTask} & Simple & Put any white plastic bottle in the square pail \\
    7 & \texttt{SmallerObjectButterInBinTask} & Simple & Place the smaller object in the grey bin. \\
    8 & \texttt{TakeMeasuringSpoonOutTask} & Simple & Take the white colored measuring spoon out of the red bowl and put it on the table. \\
    9 & \texttt{BowlStackingRightOnLeftTask} & Simple & Stack the right bowl on the left bowl \\
    10 & \texttt{BowlStackingLeftOnRightTask} & Simple & Stack the left bowl on the right bowl \\
    11 & \texttt{LargerObjectRaisinBoxInBinTask} & Simple & Place the larger object in the grey bin. \\
    12 & \texttt{MustardInLeftBinTask} & Simple & Put the mustard in the left bin \\
    13 & \texttt{MustardInRightBinTask} & Simple & Put the mustard in the right bin \\
    14 & \texttt{FruitsOnionTask} & Simple & Put the onion in the wood bowl \\
    15 & \texttt{BananaThenRubiksCubeTask} & Simple & put the banana then the cube in the bowl \\
    16 & \texttt{RubiksCubeThenBananaTask} & Simple & Put the cube then the banana in the bowl \\
    17 & \texttt{RubiksCubeAndBananaTask} & Simple & Put the cube and the banana in the bowl \\
    18 & \texttt{RubiksCubeOrBananaTask} & Simple & Put the cube or the banana in the bowl \\
    19 & \texttt{PickOrangeObjectTask} & Simple & Pick up the orange measuring cup \\
    20 & \texttt{PhoneOrRemoteInBinTask} & Simple & Put the phone or the remote in the grey bin \\
    21 & \texttt{RedDishesInBinTask} & Simple & Put the red dishware in the grey bin \\
    \midrule
    22 & \texttt{BananasInBinThreeTotalTask} & Moderate & Make sure there are 3 (three) bananas in the grey bin. \\
    23 & \texttt{ReorientWhiteMugsTask} & Moderate & Make sure all the white mugs are upright so that the opening is facing upwards. \\
    24 & \texttt{WhiteMugInCenterOfTableTask} & Moderate & Put the white mug in the center of the table. \\
    25 & \texttt{ReorientRedMugTask} & Moderate & Put the red mug upright so that the opening is facing upwards. \\
    26 & \texttt{ReorientJugTask} & Moderate & Stand the jug upright \\
    27 & \texttt{StackWhiteMugsTask} & Moderate & Stack the white mugs on top of each other. \\
    28 & \texttt{StackYellowOnRedTask} & Moderate & Stack the yellow block on the red block \\
    29 & \texttt{UnstackRubiksCubeTask} & Moderate & Unstack the rubiks cube tower \\
    30 & \texttt{SpoonInMugTask} & Moderate & Put the metal spoon that's in the wooden bowl in the mug \\
    31 & \texttt{MarkerInMugTask} & Moderate & Put the whiteboard marker in the mug \\
    32 & \texttt{PinkSpoonInPotTask} & Moderate & Put the pink spaghetti spoon in the pot \\
    33 & \texttt{RedItemsInBinTask} & Moderate & Put all the red things in the grey bin \\
    34 & \texttt{PutTwoMugsOnShelfTask} & Moderate & Put two (2) mugs on the wire shelf \\
    \midrule
    35 & \texttt{BlockStackingOrderAgnosticTask} & Complex & Stack the blocks into a tower \\
    36 & \texttt{BlockStackingSpecifiedOrderTask} & Complex & Stack the blocks in the order from bottom to top: red, blue, green, yellow \\
    37 & \texttt{RubiksCubesInBinTask} & Complex & Sort all rubiks cubes into the bin \\
    38 & \texttt{PlasticBottlesInSquarePailTask} & Complex & Put all the small plastic bottles in the square pail \\
    39 & \texttt{FruitsOnPlate3Task} & Complex & Put three (3) fruits on the plate \\
    40 & \texttt{GreenSpoonsInPotTask} & Complex & Put the green spoons in the pot \\
    \bottomrule
    \end{tabularx}
    \caption{\textbf{The 40 RoboLab tasks of RoboLab-40.} Task names follow RoboLab~\citep{yang2026robolab}; every task is evaluated with its default instruction and 20 episodes.}
    \label{tab:robolab40_tasks}
\end{table}

\subsection{EMA versus Raw Weights}
\label{app:ema_raw}

\begin{figure}[H]
    \centering
    \scalebox{0.93}{\input{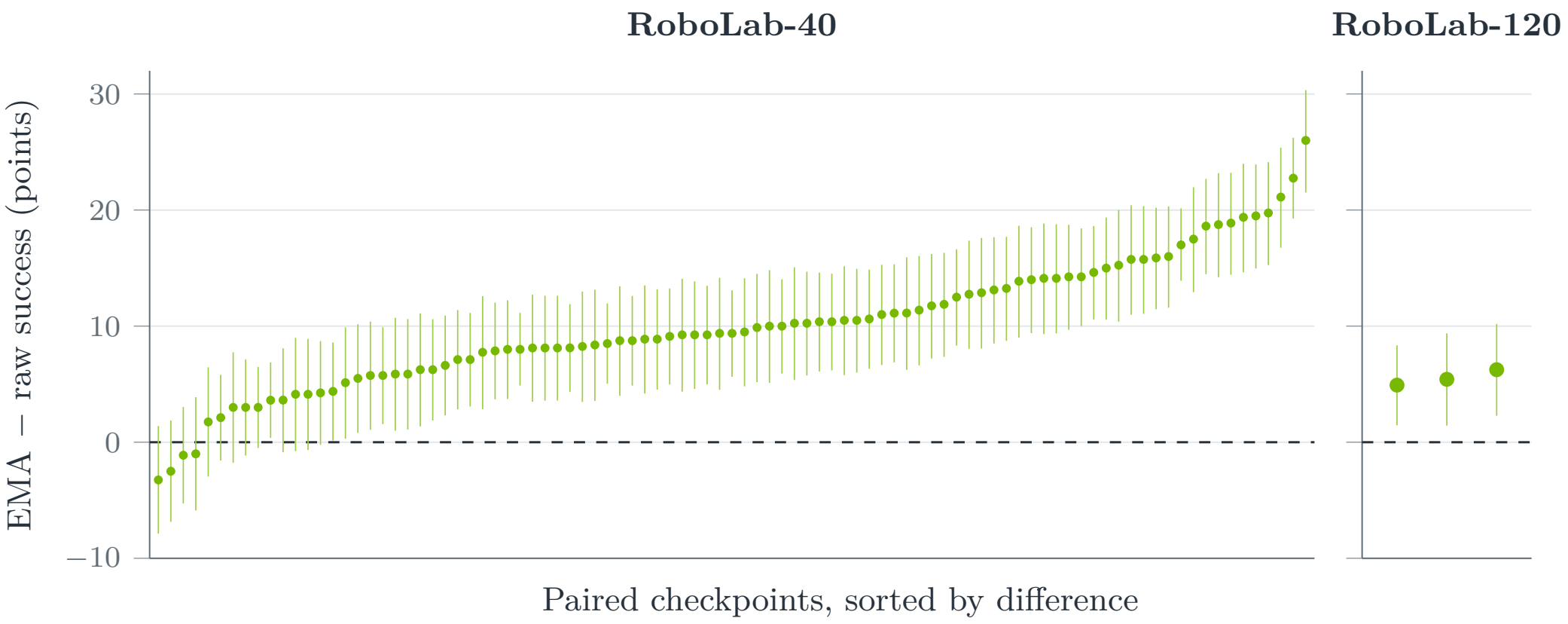}}%
    \caption{\textbf{We test whether evaluating the EMA weights instead of the raw training weights changes success.} Each dot is one WAM checkpoint that we evaluated with both weights on the same benchmark, with the same open-loop horizon and number of denoising steps; it shows the EMA minus raw success rate in points with its 95\% CI, and the dots are sorted by this difference. On RoboLab-40, the EMA weights are better for 89 of 93 checkpoints (median $+9.4$ points), and the CI excludes zero for 80 of them. On RoboLab-120, they are better for all three of our best checkpoints, by $4.9$ to $6.3$ points. \emph{EMA weights consistently outperform the raw training weights, so we evaluate only the EMA weights.}}
    \label{fig:ema_raw}
\end{figure}

All evaluations in this paper use the EMA weights (decay $0.999$, a half-life of about 690 steps).
To test this choice, we collect every WAM checkpoint that we evaluated with both the EMA weights and the raw training weights on the same benchmark, with the same open-loop horizon and number of denoising steps (Figure~\ref{fig:ema_raw}).
These are 93 checkpoints on RoboLab-40, taken between 5k and 95k training steps from several training runs, and our three best checkpoints on RoboLab-120.
The EMA weights are better for 92 of the 96 checkpoints, and for none of them does the 95\% CI of the difference lie below zero.

\subsection{Real-World Experiments}
\label{app:rw_experiments}
We evaluate eight tasks in the real-world setup of Figure~\ref{fig:real_setup}, which are listed in Table~\ref{tab:rw_tasks}.
All tasks except marker in cup and towel folding include distractor objects.
Each task is divided into three or four progress stages, and the completed fraction of these stages gives the progress score of a trial.
Table~\ref{tab:policy-metrics-per-task} reports the results per task.
We compute speed and jerk from the measured joint positions: forward kinematics gives the end-effector pose, a cubic polynomial fit over the recorded timestamps gives its velocity (first derivative) and jerk (third derivative), and speed is the norm of the velocity averaged over the trajectory.
Because the policies run synchronously, the robot stands still while it waits for each new action chunk, and these pauses are included in both metrics.
Speed and jerk therefore mix the quality of the executed motion with inference time: a policy with long pauses, such as DreamZero, has a low speed and a low jerk partly because it stands still for longer.
\begin{table*}[t]
\centering
\footnotesize
\setlength{\tabcolsep}{5pt}
\begin{tabularx}{\textwidth}{@{}l >{\raggedright\arraybackslash}p{1.6cm} >{\raggedright\arraybackslash}X >{\raggedright\arraybackslash}X >{\raggedright\arraybackslash}p{3.4cm} r@{}}
\toprule
\textbf{ID} & \textbf{Category} & \textbf{Instruction} & \textbf{Success criterion} & \textbf{Progress stages} & \textbf{Limit} \\
\midrule
T1 & Clutter              & ``Put the lemon in the basket''                     & Target fruit is in the basket and no distractor object was picked up & 1.~Identify target\newline2.~Grasp target \newline 3.~Place in basket & 60\,s \\
\midrule[0.2pt]
T2 & Unseen object        & ``Put the black drill in the bin''                      & Drill is in the bin & 1.~Identify drill \newline 2.~Grasp drill \newline 3.~Place in bin & 60\,s \\
\midrule[0.2pt]
T3 & Precision            & ``Put the marker in the cup''                           & Marker is in the cup & 1.~Grasp marker \newline 2.~Lift \newline 3.~Insert in cup & 60\,s \\
\midrule[0.2pt]
T4 & Multi-step           & ``Put the orange in the pot then close the lid on the pot'' & Orange is in the pot and the lid covers some of the pot opening & 1.~Grasp orange \newline 2.~Place in pot \newline 3.~Grasp lid \newline 4.~Place lid on pot & 120\,s \\
\midrule[0.2pt]
T5 & Affordance and motion & ``Pick up the spatula and stir the black pot''         & A stirring motion is attempted with the spatula head inside the pot & 1.~Grasp spatula \newline 2.~Spatula head in pot \newline 3.~Stirring motion & 60\,s \\
\midrule[0.2pt]
T6 & Pouring              & ``Pour the beans from the cup into the bowl''           & At least 80\% of the beans are transferred to the bowl & 1.~Grasp cup \newline 2.~Tilt cup \newline 3.~Transfer & 60\,s \\
\midrule[0.2pt]
T7 & Deformable           & ``Fold the towel in half''                              & One half of the towel covers at least 70\% of the other & 1.~Grasp corner \newline 2.~Lift \newline 3.~Fold & 120\,s \\
\midrule[0.2pt]
T8 & Precision            & ``Put the lid on the pan''                              & Lid covers at least 80\% of the pan & 1.~Grasp lid \newline 2.~Lift \newline 3.~Seat lid & 60\,s \\
\bottomrule
\end{tabularx}
\caption{\small\textbf{Real-world evaluation tasks.} Each task is specified by a language instruction and a binary success criterion that must be met within the time limit. Progress stages are the ordered sub-goals used to assign partial credit.}
\label{tab:rw_tasks}
\end{table*}

\providecommand{\ci}[2]{{\scriptsize\textcolor{black!40}{[#1,\,#2]}}}

\begin{table*}[p]
\centering
\footnotesize
\setlength{\tabcolsep}{4pt}
\resizebox{\textwidth}{!}{%
\begin{tabular}{lccccc}

\toprule
Policy & SR $\uparrow$ & Score $\uparrow$ & Speed $\uparrow$ & Jerk $\downarrow$ & Inference $\downarrow$ \\
       & {\scriptsize (\%)} & & {\scriptsize (cm/s)} & {\scriptsize (m/s$^3$)} & {\scriptsize (ms)} \\
\midrule
\multicolumn{6}{l}{\textit{Fruit in basket} --- ``Put the lemon in the basket'' {\scriptsize (20 initial conditions)}} \\
\motrynnhist   & \textbf{70.0} \ci{50.0}{90.0} & 0.750 \ci{0.567}{0.917} & 7.93 \ci{7.60}{8.27} & 6.37 \ci{6.14}{6.60} & 232.4 \ci{231.3}{233.8} \\
\motrynn       & \textbf{70.0} \ci{50.0}{90.0} & \textbf{0.817} \ci{0.667}{0.933} & \textbf{10.49} \ci{9.96}{11.03} & 6.24 \ci{6.05}{6.45} & 235.4 \ci{234.1}{236.7} \\
\dinowam       & 40.0 \ci{20.0}{60.0} & 0.617 \ci{0.450}{0.783} & 8.94 \ci{8.49}{9.38} & 5.71 \ci{5.48}{5.92} & 155.9 \ci{155.5}{156.4} \\
Cosmos3-Nano   & 55.0 \ci{35.0}{75.0} & 0.633 \ci{0.433}{0.817} & 9.31 \ci{8.63}{9.94} & 9.38 \ci{9.08}{9.68} & 402.7 \ci{401.1}{404.2} \\
DreamZero      & 60.0 \ci{40.0}{80.0} & 0.633 \ci{0.433}{0.817} & 2.94 \ci{2.52}{3.35} & \textbf{3.59} \ci{3.34}{3.90} & 1985 \ci{1976}{1995} \\
$\pi_{0.5}$    & 50.0 \ci{30.0}{70.0} & 0.650 \ci{0.467}{0.817} & 8.19 \ci{7.54}{8.88} & 5.91 \ci{5.62}{6.21} & \textbf{17.4} \ci{17.3}{17.4} \\
\midrule
\multicolumn{6}{l}{\textit{Marker in cup} --- ``Put the marker in the cup'' {\scriptsize (20 initial conditions)}} \\
\motrynnhist   & 75.0 \ci{55.0}{90.0} & 0.783 \ci{0.600}{0.950} & 5.66 \ci{5.31}{6.01} & 6.05 \ci{5.78}{6.31} & 234.7 \ci{233.5}{235.8} \\
\motrynn       & \textbf{80.0} \ci{60.0}{95.0} & 0.833 \ci{0.667}{0.983} & \textbf{8.57} \ci{8.28}{8.87} & 6.03 \ci{5.78}{6.27} & 236.1 \ci{234.5}{237.6} \\
\dinowam       & 70.0 \ci{50.0}{90.0} & 0.733 \ci{0.550}{0.900} & 7.35 \ci{7.15}{7.57} & 5.80 \ci{5.59}{6.00} & 155.7 \ci{155.5}{156.0} \\
Cosmos3-Nano   & 65.0 \ci{45.0}{85.0} & 0.850 \ci{0.733}{0.950} & 7.86 \ci{7.55}{8.20} & 9.78 \ci{9.46}{10.09} & 400.5 \ci{398.9}{402.1} \\
DreamZero      & \textbf{80.0} \ci{60.0}{95.0} & \textbf{0.933} \ci{0.867}{0.983} & 2.50 \ci{2.32}{2.68} & \textbf{3.27} \ci{3.12}{3.43} & 1974 \ci{1967}{1982} \\
$\pi_{0.5}$    & 65.0 \ci{45.0}{85.0} & 0.783 \ci{0.617}{0.917} & 7.15 \ci{6.58}{7.73} & 5.73 \ci{5.46}{6.01} & \textbf{17.4} \ci{17.3}{17.4} \\
\midrule
\multicolumn{6}{l}{\textit{Towel fold} --- ``Fold the towel in half'' {\scriptsize (20 initial conditions)}} \\
\motrynnhist   & 75.0 \ci{50.0}{88.9} & 0.722 \ci{0.500}{0.889} & 6.99 \ci{6.66}{7.31} & 7.61 \ci{7.44}{7.77} & 236.7 \ci{235.6}{237.8} \\
\motrynn       & \textbf{100.0} \ci{100.0}{100.0} & \textbf{1.000} \ci{1.000}{1.000} & \textbf{10.06} \ci{9.38}{10.77} & 6.77 \ci{6.51}{7.03} & 236.7 \ci{235.2}{238.2} \\
\dinowam       & 70.0 \ci{50.0}{88.9} & 0.907 \ci{0.833}{0.963} & 9.21 \ci{8.74}{9.67} & 6.62 \ci{6.42}{6.82} & 155.5 \ci{155.1}{155.9} \\
Cosmos3-Nano   & \textbf{100.0} \ci{100.0}{100.0} & \textbf{1.000} \ci{1.000}{1.000} & 8.99 \ci{8.49}{9.49} & 9.48 \ci{9.04}{9.93} & 398.7 \ci{397.4}{400.3} \\
DreamZero      & \textbf{100.0} \ci{100.0}{100.0} & \textbf{1.000} \ci{1.000}{1.000} & 3.40 \ci{3.12}{3.69} & \textbf{3.86} \ci{3.64}{4.07} & 1975 \ci{1969}{1984} \\
$\pi_{0.5}$    & 65.0 \ci{38.9}{83.3} & 0.759 \ci{0.574}{0.907} & 8.53 \ci{7.51}{9.58} & 6.25 \ci{5.96}{6.56} & \textbf{17.4} \ci{17.3}{17.4} \\
\midrule
\multicolumn{6}{l}{\textit{Drill in bin} --- ``Put the black drill in the bin'' {\scriptsize (20 initial conditions)}} \\
\motrynnhist   & 90.0 \ci{75.0}{100.0} & 0.933 \ci{0.833}{1.000} & 7.02 \ci{6.58}{7.47} & 6.88 \ci{6.72}{7.03} & 236.3 \ci{235.3}{237.4} \\
\motrynn       & 65.0 \ci{45.0}{85.0} & 0.800 \ci{0.667}{0.917} & \textbf{9.99} \ci{9.39}{10.58} & 6.86 \ci{6.57}{7.18} & 236.8 \ci{235.6}{238.2} \\
\dinowam       & 50.0 \ci{30.0}{70.0} & 0.683 \ci{0.533}{0.833} & 9.79 \ci{9.39}{10.19} & 5.82 \ci{5.65}{5.96} & 155.8 \ci{155.5}{156.1} \\
Cosmos3-Nano   & \textbf{100.0} \ci{100.0}{100.0} & \textbf{1.000} \ci{1.000}{1.000} & 8.60 \ci{8.13}{9.10} & 9.38 \ci{9.11}{9.65} & 399.1 \ci{397.6}{400.7} \\
DreamZero      & 95.0 \ci{85.0}{100.0} & 0.983 \ci{0.950}{1.000} & 2.80 \ci{2.48}{3.15} & \textbf{3.41} \ci{3.31}{3.50} & 1976 \ci{1968}{1985} \\
$\pi_{0.5}$    & 70.0 \ci{50.0}{90.0} & 0.883 \ci{0.800}{0.950} & 8.25 \ci{7.60}{8.89} & 6.69 \ci{6.47}{6.92} & \textbf{17.3} \ci{17.3}{17.4} \\
\midrule
\multicolumn{6}{l}{\textit{Orange and lid in pot} --- ``Put the orange in the pot then close the lid on the pot'' {\scriptsize (20 initial conditions)}} \\
\motrynnhist   & \textbf{70.0} \ci{50.0}{90.0} & \textbf{0.812} \ci{0.675}{0.938} & 6.17 \ci{5.81}{6.53} & 6.17 \ci{6.00}{6.35} & 237.7 \ci{236.5}{238.9} \\
\motrynn       & 35.0 \ci{15.0}{55.0} & 0.650 \ci{0.525}{0.775} & 6.33 \ci{5.91}{6.79} & 5.98 \ci{5.78}{6.19} & 235.1 \ci{234.1}{236.1} \\
\dinowam       & 40.0 \ci{20.0}{60.0} & 0.588 \ci{0.425}{0.750} & \textbf{7.50} \ci{7.12}{7.87} & 5.71 \ci{5.54}{5.89} & 155.6 \ci{155.3}{155.8} \\
Cosmos3-Nano   & 5.0 \ci{0.0}{15.0} & 0.463 \ci{0.375}{0.550} & 6.94 \ci{6.58}{7.34} & 9.36 \ci{9.07}{9.62} & 399.0 \ci{398.3}{399.8} \\
DreamZero      & 35.0 \ci{15.0}{55.0} & 0.550 \ci{0.375}{0.713} & 1.85 \ci{1.68}{2.03} & \textbf{2.99} \ci{2.88}{3.12} & 1968 \ci{1965}{1971} \\
$\pi_{0.5}$    & 15.0 \ci{0.0}{30.0} & 0.475 \ci{0.312}{0.637} & 6.41 \ci{6.11}{6.72} & 5.49 \ci{5.29}{5.68} & \textbf{17.3} \ci{17.3}{17.4} \\
\midrule
\multicolumn{6}{l}{\textit{Spatula stir} --- ``Pick up the spatula and stir the black pot'' {\scriptsize (20 initial conditions)}} \\
\motrynnhist   & \textbf{80.0} \ci{60.0}{95.0} & \textbf{0.833} \ci{0.667}{0.967} & 7.06 \ci{6.70}{7.40} & 6.32 \ci{6.04}{6.56} & 237.6 \ci{236.3}{238.9} \\
\motrynn       & 10.0 \ci{0.0}{25.0} & 0.367 \ci{0.250}{0.500} & \textbf{10.08} \ci{9.47}{10.71} & 6.67 \ci{6.55}{6.82} & 237.3 \ci{235.7}{239.0} \\
\dinowam       & 20.0 \ci{5.0}{40.0} & 0.350 \ci{0.200}{0.517} & 8.91 \ci{8.28}{9.54} & 5.75 \ci{5.54}{5.98} & 155.9 \ci{155.5}{156.3} \\
Cosmos3-Nano   & 40.0 \ci{20.0}{60.0} & 0.583 \ci{0.417}{0.750} & 8.30 \ci{7.97}{8.64} & 9.34 \ci{8.92}{9.79} & 398.9 \ci{397.5}{400.3} \\
DreamZero      & 60.0 \ci{40.0}{80.0} & 0.733 \ci{0.583}{0.883} & 2.63 \ci{2.44}{2.83} & \textbf{3.37} \ci{3.15}{3.62} & 1972 \ci{1969}{1974} \\
$\pi_{0.5}$    & 5.0 \ci{0.0}{15.0} & 0.083 \ci{0.000}{0.200} & 6.06 \ci{5.29}{6.83} & 5.71 \ci{5.50}{5.92} & \textbf{17.4} \ci{17.3}{17.4} \\
\midrule
\multicolumn{6}{l}{\textit{Lid on pan} --- ``Put the lid on the pan'' {\scriptsize (20 initial conditions)}} \\
\motrynnhist   & \textbf{95.0} \ci{85.0}{100.0} & \textbf{0.950} \ci{0.850}{1.000} & 6.41 \ci{6.16}{6.66} & 6.55 \ci{6.28}{6.80} & 236.5 \ci{235.7}{237.4} \\
\motrynn       & 80.0 \ci{60.0}{95.0} & 0.833 \ci{0.667}{0.967} & 7.25 \ci{6.72}{7.74} & 6.52 \ci{6.25}{6.77} & 242.9 \ci{234.9}{257.9} \\
\dinowam       & 55.0 \ci{35.0}{75.0} & 0.650 \ci{0.450}{0.833} & \textbf{8.40} \ci{7.83}{8.97} & 5.91 \ci{5.72}{6.09} & 155.5 \ci{155.2}{155.8} \\
Cosmos3-Nano   & \textbf{95.0} \ci{85.0}{100.0} & \textbf{0.950} \ci{0.850}{1.000} & 6.70 \ci{6.28}{7.14} & 10.29 \ci{9.90}{10.67} & 397.6 \ci{395.9}{399.2} \\
DreamZero      & 85.0 \ci{70.0}{100.0} & \textbf{0.950} \ci{0.900}{1.000} & 2.77 \ci{2.48}{3.05} & \textbf{3.50} \ci{3.28}{3.72} & 1973 \ci{1968}{1978} \\
$\pi_{0.5}$    & 80.0 \ci{60.0}{95.0} & 0.867 \ci{0.717}{0.983} & 7.35 \ci{6.63}{8.09} & 6.27 \ci{5.97}{6.57} & \textbf{17.4} \ci{17.4}{17.4} \\
\midrule
\multicolumn{6}{l}{\textit{Pouring} --- ``Pour the beans from the cup into the bowl'' {\scriptsize (20 initial conditions; first column is the \% of beans poured into the bowl)}} \\
\motrynnhist   & \textbf{84.8} \ci{71.2}{95.8} & \textbf{0.910} \ci{0.797}{1.000} & 6.12 \ci{5.85}{6.41} & 6.32 \ci{6.09}{6.58} & 245.2 \ci{235.6}{263.4} \\
\motrynn       & 48.1 \ci{30.9}{65.8} & 0.633 \ci{0.471}{0.795} & 7.05 \ci{6.52}{7.55} & 6.56 \ci{6.34}{6.80} & 242.7 \ci{234.8}{256.3} \\
\dinowam       & 30.5 \ci{15.5}{47.2} & 0.451 \ci{0.295}{0.618} & \textbf{8.04} \ci{7.60}{8.51} & 6.10 \ci{5.91}{6.30} & 156.3 \ci{155.8}{157.0} \\
Cosmos3-Nano   & 42.5 \ci{24.4}{60.6} & 0.558 \ci{0.385}{0.728} & 7.24 \ci{6.83}{7.63} & 8.99 \ci{8.71}{9.28} & 398.4 \ci{397.2}{399.7} \\
DreamZero      & 52.0 \ci{32.2}{71.2} & 0.606 \ci{0.406}{0.790} & 1.94 \ci{1.72}{2.15} & \textbf{3.35} \ci{3.10}{3.65} & 1974 \ci{1971}{1978} \\
$\pi_{0.5}$    & 35.0 \ci{19.6}{51.8} & 0.493 \ci{0.335}{0.657} & 6.67 \ci{6.28}{6.99} & 6.17 \ci{5.97}{6.36} & \textbf{17.5} \ci{17.3}{17.7} \\
\bottomrule
\end{tabular}}
\caption{\textbf{Real-world results per task.} Success rate (SR), progress score, end-effector
speed, RMS jerk and model inference time per policy, with 95\% bootstrap confidence intervals; the
best value in each column of each task is in bold (ties all bold). For pouring, the first column
is the mean share of the beans poured into the bowl instead of the success rate, and the score
gives 0.1 for grasping the cup, 0.1 for tilting it and the rest in proportion to the share poured,
with 80\% or more counting as complete.}
\label{tab:policy-metrics-per-task}
\end{table*}

\section{Additional Results}
\label{sec:appendix}

\subsection{World-Modeling Ablation: Success Rates and Control Checks}
\label{app:wm_controls}

\begin{table}[htp]
\centering
\small
\begin{tabular}{@{}l c c c@{}}
\toprule
Model & Video pretraining & Joint video loss & Head reads predicted future \\
\midrule
Full WAM & \checkmark & \checkmark & \checkmark \\
No video pretraining & -- & \checkmark & \checkmark \\
No future conditioning & \checkmark & \checkmark & -- \\
No video loss & \checkmark & -- & -- \\
Action only & -- & -- & -- \\
\bottomrule
\end{tabular}
\caption{\textbf{We study the three components that WAMs bundle together:} (i)~a pretrained video backbone, (ii)~a video loss in addition to the action loss, and (iii)~action generation conditioned on predicted future frames. To isolate these components, we compare five training and inference setups that combine them in different ways.}
\label{tab:wm_arms}
\end{table}

\begin{figure}[htp]
    \centering
    \scalebox{0.93}{\input{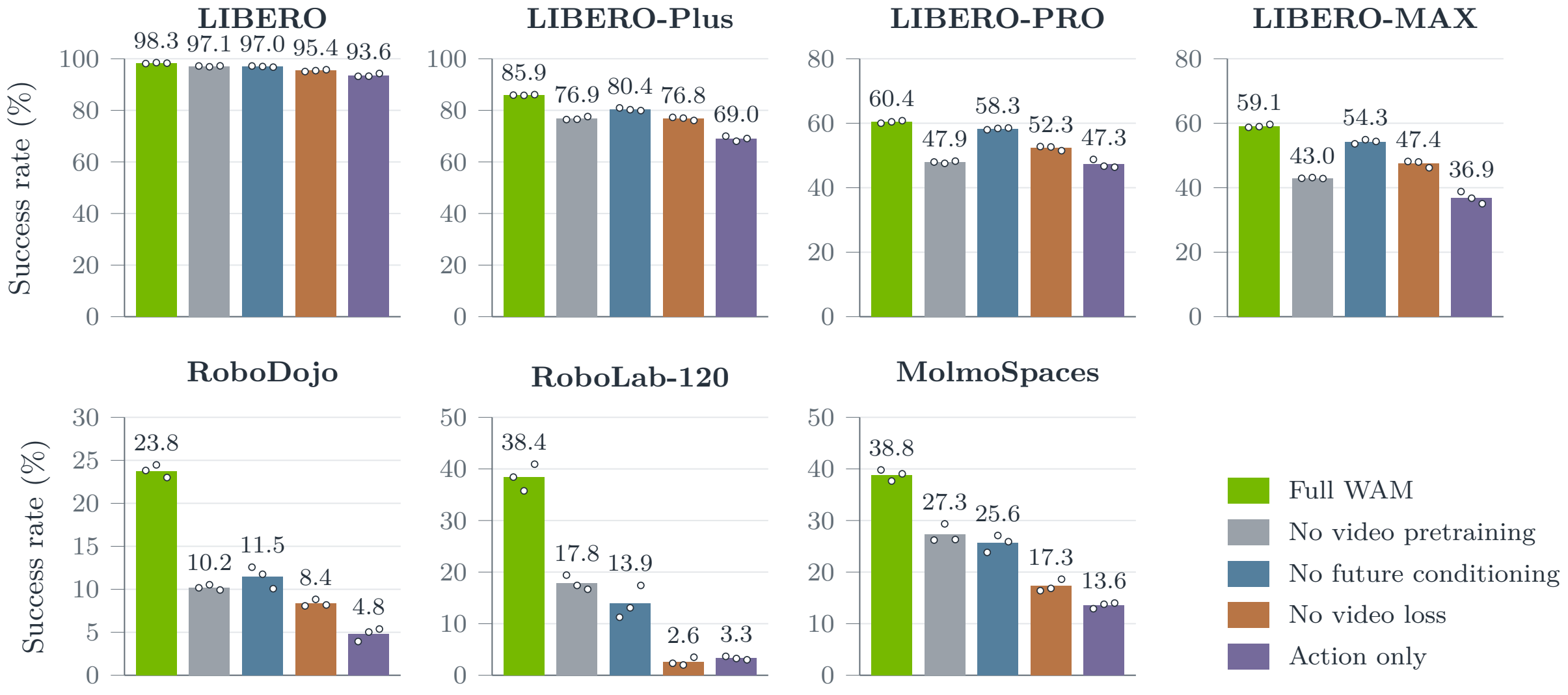}}%
    \caption{\textbf{Success rate of the five world-modeling models of Table~\ref{tab:wm_arms}.} LIBERO benchmarks and RoboDojo after 20k training steps, RoboLab-120 and MolmoSpaces after 60k steps of training on DROID. Bars show the mean over three seeds and dots the individual seeds; Figure~\ref{fig:wm_effects} shows the differences between the models.}
    \label{fig:wm_sr}
\end{figure}

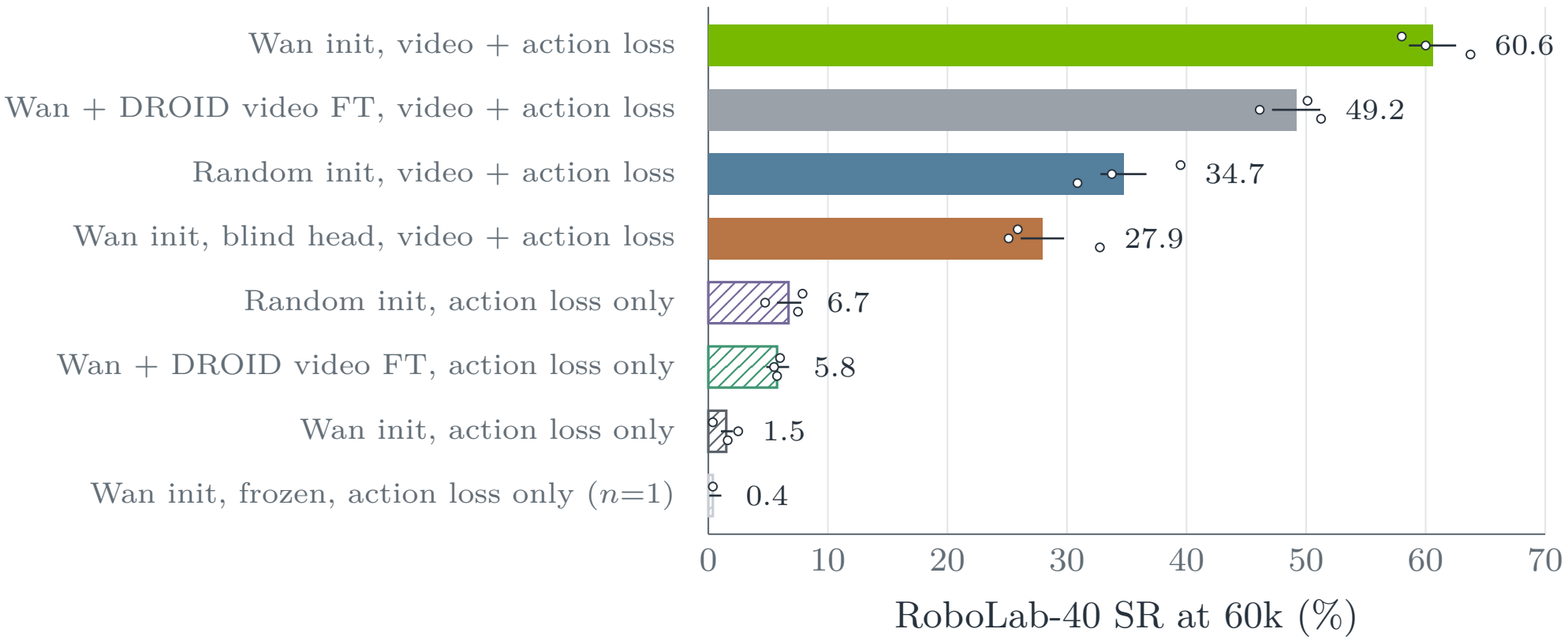
\begin{figure}
    \centering
\begin{tikzpicture}
\begin{axis}[vam conv, width=8.6cm, height=6.0cm, clip=false,
  xmin=0, xmax=70, xtick={0,10,...,70}, xlabel={RoboLab-40 SR at 60k (\%)},
  ymin=0.4, ymax=8.6, y dir=reverse, ytick={1,...,8},
  yticklabels={{Wan init, video + action loss},{Wan + DROID video FT, video + action loss},{Random init, video + action loss},{Wan init, blind head, video + action loss},{Random init, action loss only},{Wan + DROID video FT, action loss only},{Wan init, action loss only},{Wan init, frozen, action loss only ($n{=}1$)}},
  yticklabel style={font=\scriptsize}, major y tick style={draw=none},
  xmajorgrids, ymajorgrids=false]
\fill[vamOurs] (axis cs:0,0.6799999999999999) rectangle (axis cs:60.58,1.32);
\draw[vamInk,line width=.5pt] (axis cs:58.6,1) -- (axis cs:62.55,1);
\addplot[only marks,mark=*,mark size=1.0pt,mark options={fill=white,draw=vamInk,line width=.35pt},forget plot] coordinates {(58.00,0.86) (60.00,1.00) (63.75,1.14)};
\node[font=\scriptsize,text=vamInk,anchor=west] at (axis cs:64.55,1) {60.6};
\fill[vamBaseline] (axis cs:0,1.68) rectangle (axis cs:49.16,2.32);
\draw[vamInk,line width=.5pt] (axis cs:47.15,2) -- (axis cs:51.19,2);
\addplot[only marks,mark=*,mark size=1.0pt,mark options={fill=white,draw=vamInk,line width=.35pt},forget plot] coordinates {(50.12,1.86) (46.12,2.00) (51.25,2.14)};
\node[font=\scriptsize,text=vamInk,anchor=west] at (axis cs:52.05,2) {49.2};
\fill[vamVideoEdge] (axis cs:0,2.68) rectangle (axis cs:34.71,3.32);
\draw[vamInk,line width=.5pt] (axis cs:32.8,3) -- (axis cs:36.65,3);
\addplot[only marks,mark=*,mark size=1.0pt,mark options={fill=white,draw=vamInk,line width=.35pt},forget plot] coordinates {(39.50,2.86) (33.75,3.00) (30.88,3.14)};
\node[font=\scriptsize,text=vamInk,anchor=west] at (axis cs:40.30,3) {34.7};
\fill[vamTrain] (axis cs:0,3.68) rectangle (axis cs:27.92,4.32);
\draw[vamInk,line width=.5pt] (axis cs:26.13,4) -- (axis cs:29.76,4);
\addplot[only marks,mark=*,mark size=1.0pt,mark options={fill=white,draw=vamInk,line width=.35pt},forget plot] coordinates {(25.88,3.86) (25.12,4.00) (32.75,4.14)};
\node[font=\scriptsize,text=vamInk,anchor=west] at (axis cs:33.55,4) {27.9};
\path[pattern=north east lines,pattern color=vamFrozen] (axis cs:0,4.68) rectangle (axis cs:6.71,5.32);
\draw[vamFrozen,line width=.6pt] (axis cs:0,4.68) rectangle (axis cs:6.71,5.32);
\draw[vamInk,line width=.5pt] (axis cs:5.74,5) -- (axis cs:7.78,5);
\addplot[only marks,mark=*,mark size=1.0pt,mark options={fill=white,draw=vamInk,line width=.35pt},forget plot] coordinates {(7.88,4.86) (4.75,5.00) (7.50,5.14)};
\node[font=\scriptsize,text=vamInk,anchor=west] at (axis cs:8.68,5) {6.7};
\path[pattern=north east lines,pattern color=vamFuseEdge] (axis cs:0,5.68) rectangle (axis cs:5.75,6.32);
\draw[vamFuseEdge,line width=.6pt] (axis cs:0,5.68) rectangle (axis cs:5.75,6.32);
\draw[vamInk,line width=.5pt] (axis cs:4.85,6) -- (axis cs:6.76,6);
\addplot[only marks,mark=*,mark size=1.0pt,mark options={fill=white,draw=vamInk,line width=.35pt},forget plot] coordinates {(6.00,5.86) (5.50,6.00) (5.75,6.14)};
\node[font=\scriptsize,text=vamInk,anchor=west] at (axis cs:7.56,6) {5.8};
\path[pattern=north east lines,pattern color=vamGreyDark] (axis cs:0,6.68) rectangle (axis cs:1.50,7.32);
\draw[vamGreyDark,line width=.6pt] (axis cs:0,6.68) rectangle (axis cs:1.50,7.32);
\draw[vamInk,line width=.5pt] (axis cs:1.05,7) -- (axis cs:2.07,7);
\addplot[only marks,mark=*,mark size=1.0pt,mark options={fill=white,draw=vamInk,line width=.35pt},forget plot] coordinates {(0.38,6.86) (2.50,7.00) (1.62,7.14)};
\node[font=\scriptsize,text=vamInk,anchor=west] at (axis cs:3.30,7) {1.5};
\path[pattern=north east lines,pattern color=vamGreyLight] (axis cs:0,7.68) rectangle (axis cs:0.38,8.32);
\draw[vamGreyLight,line width=.6pt] (axis cs:0,7.68) rectangle (axis cs:0.38,8.32);
\draw[vamInk,line width=.5pt] (axis cs:0.08,8) -- (axis cs:1.09,8);
\addplot[only marks,mark=*,mark size=1.0pt,mark options={fill=white,draw=vamInk,line width=.35pt},forget plot] coordinates {(0.38,7.86)};
\node[font=\scriptsize,text=vamInk,anchor=west] at (axis cs:1.89,8) {0.4};
\end{axis}
\end{tikzpicture}%
\caption{\textbf{Joint video supervision is essential on RoboLab-40, and conditioning actions on predicted future frames accounts for over half of its gain.}
RoboLab-40 success rate (\%) at 60k DROID steps across eight initialization, supervision, and conditioning variants (solid bars: joint video + action loss; hatched bars: action loss only; dots: individual seeds, $n{=}3$ unless noted; whiskers: pooled 95\% Clopper--Pearson CI).
Dropping the video loss collapses every variant to $0.4\%$--$6.7\%$, including frozen Wan ($0.4\%$) and DROID video-fine-tuned Wan ($5.8\%$).
With joint video supervision, random initialization already reaches $34.7\%$ and Wan pretraining lifts success to $60.6\%$, outperforming two-stage DROID video fine-tuning ($49.2\%$), while restricting the action head to context latents (\texttt{blind head}, $27.9\%$) separates representation shaping ($+26.4$ points over $1.5\%$) from future-latent conditioning ($+32.7$ points).}
\label{fig:wamwhy-final-by-arm}
\end{figure}

\begin{figure}[htp]
    \centering
    \scalebox{0.93}{\begin{tikzpicture}
\begin{axis}[vam conv, width=6.4cm, height=5.6cm, clip=false,
  xmin=11.6, xmax=16.2, xtick={12,13,...,16}, ymin=-3, ymax=70, ytick={0,10,...,70},
  xlabel={Train action loss ($\times 10^{-3}$)}, ymajorgrids, xmajorgrids, ylabel={RoboLab-40 SR at 60k (\%)},
  legend columns=2, legend style={at={(1.09,1.03)},anchor=south,font=\scriptsize,column sep=6pt,
    draw=none,fill=none,legend cell align=left}]
\addlegendimage{only marks,mark=*,mark size=1.6pt,draw=vamGreyDark,fill=vamGreyDark}\addlegendentry{Video + action loss}
\addlegendimage{only marks,mark=o,mark size=1.6pt,draw=vamGreyDark,line width=.7pt}\addlegendentry{Action loss only}
\addplot[only marks,mark=*,mark options={fill=vamOurs,draw=vamOurs},mark size=1.6pt,forget plot] coordinates {(14.466,58.00) (14.539,60.00) (14.445,63.75)}; %
\node[font=\scriptsize,text=vamOurs,anchor=west] at (axis cs:14.62,61.0) {Wan init};
\addplot[only marks,mark=*,mark options={fill=vamBaseline,draw=vamBaseline},mark size=1.6pt,forget plot] coordinates {(15.062,50.12) (15.100,46.12) (15.309,51.25)}; %
\node[font=\scriptsize,text=vamBaseline,anchor=east] at (axis cs:14.95,49.0) {Wan + DROID video FT};
\addplot[only marks,mark=*,mark options={fill=vamVideoEdge,draw=vamVideoEdge},mark size=1.6pt,forget plot] coordinates {(13.384,39.50) (13.366,33.75) (13.323,30.88)}; %
\node[font=\scriptsize,text=vamVideoEdge,anchor=west] at (axis cs:13.48,35.0) {Random init};
\addplot[only marks,mark=*,mark options={fill=vamTrain,draw=vamTrain},mark size=1.6pt,forget plot] coordinates {(15.491,25.88) (15.726,25.12) (15.606,32.75)}; %
\node[font=\scriptsize,text=vamTrain,anchor=north] at (axis cs:15.6,21.5) {Wan init, blind head};
\addplot[only marks,mark=o,mark options={draw=vamFrozen,line width=.7pt},mark size=1.6pt,forget plot] coordinates {(12.223,7.88) (11.916,4.75) (12.071,7.50)}; %
\node[font=\scriptsize,text=vamFrozen,anchor=south] at (axis cs:12.1,9.8) {Random init};
\addplot[only marks,mark=o,mark options={draw=vamFuseEdge,line width=.7pt},mark size=1.6pt,forget plot] coordinates {(13.021,6.00) (13.007,5.50) (13.065,5.75)}; %
\node[font=\scriptsize,text=vamFuseEdge,anchor=west] at (axis cs:13.18,5.8) {Wan + DROID video FT};
\addplot[only marks,mark=o,mark options={draw=vamGreyDark,line width=.7pt},mark size=1.6pt,forget plot] coordinates {(12.483,0.38) (12.553,2.50) (12.841,1.62)}; %
\node[font=\scriptsize,text=vamGreyDark,anchor=west] at (axis cs:12.95,1.2) {Wan init};
\end{axis}
\begin{axis}[vam conv, width=6.4cm, height=5.6cm, clip=false,
  xmin=0.14, xmax=0.23, xtick={0.15,0.17,...,0.23}, ymin=-3, ymax=70, ytick={0,10,...,70},
  xlabel={Held-out action L1}, ymajorgrids, xmajorgrids, at={(7.6cm,0)}, anchor=south west]
\addplot[only marks,mark=*,mark options={fill=vamOurs,draw=vamOurs},mark size=1.6pt,forget plot] coordinates {(0.154,58.00) (0.147,60.00) (0.150,63.75)}; %
\node[font=\scriptsize,text=vamOurs,anchor=west] at (axis cs:0.1565,61.0) {Wan init};
\addplot[only marks,mark=*,mark options={fill=vamBaseline,draw=vamBaseline},mark size=1.6pt,forget plot] coordinates {(0.151,50.12) (0.152,46.12) (0.155,51.25)}; %
\node[font=\scriptsize,text=vamBaseline,anchor=west] at (axis cs:0.157,49.0) {Wan + DROID video FT};
\addplot[only marks,mark=*,mark options={fill=vamVideoEdge,draw=vamVideoEdge},mark size=1.6pt,forget plot] coordinates {(0.162,39.50) (0.164,33.75) (0.165,30.88)}; %
\node[font=\scriptsize,text=vamVideoEdge,anchor=west] at (axis cs:0.167,35.0) {Random init};
\addplot[only marks,mark=*,mark options={fill=vamTrain,draw=vamTrain},mark size=1.6pt,forget plot] coordinates {(0.151,25.88) (0.154,25.12) (0.148,32.75)}; %
\node[font=\scriptsize,text=vamTrain,anchor=west] at (axis cs:0.156,24.0) {Wan init, blind head};
\addplot[only marks,mark=o,mark options={draw=vamFrozen,line width=.7pt},mark size=1.6pt,forget plot] coordinates {(0.168,7.88) (0.175,4.75) (0.173,7.50)}; %
\node[font=\scriptsize,text=vamFrozen,anchor=east] at (axis cs:0.166,6.5) {Random init};
\addplot[only marks,mark=o,mark options={draw=vamFuseEdge,line width=.7pt},mark size=1.6pt,forget plot] coordinates {(0.189,6.00) (0.203,5.50) (0.166,5.75)}; %
\node[font=\scriptsize,text=vamFuseEdge,anchor=south] at (axis cs:0.196,9.5) {Wan + DROID video FT};
\addplot[only marks,mark=o,mark options={draw=vamGreyDark,line width=.7pt},mark size=1.6pt,forget plot] coordinates {(0.170,0.38) (0.173,2.50) (0.173,1.62)}; %
\node[font=\scriptsize,text=vamGreyDark,anchor=west] at (axis cs:0.1765,0.8) {Wan init};
\addplot[only marks,mark=o,mark options={draw=vamGreyLight,line width=.7pt},mark size=1.6pt,forget plot] coordinates {(0.223,0.38)}; %
\node[font=\scriptsize,text=vamGreyLight,anchor=south] at (axis cs:0.2234,1.8) {Wan init, frozen};
\end{axis}
\end{tikzpicture}%
}%
    \caption{\textbf{Offline action metrics do not predict closed-loop success.} RoboLab-40 success rate (\%) at 60k DROID steps against the training action loss (left, mean over steps 59k to 60k) and the held-out DROID action L1 error (right, mean over 10 sampled rollouts) for the variants of Figure~\ref{fig:wamwhy-final-by-arm}. Each dot is one seed. Filled dots use the video and action losses, and hollow dots use the action loss only.}
    \label{fig:wamwhy-offline}
\end{figure}
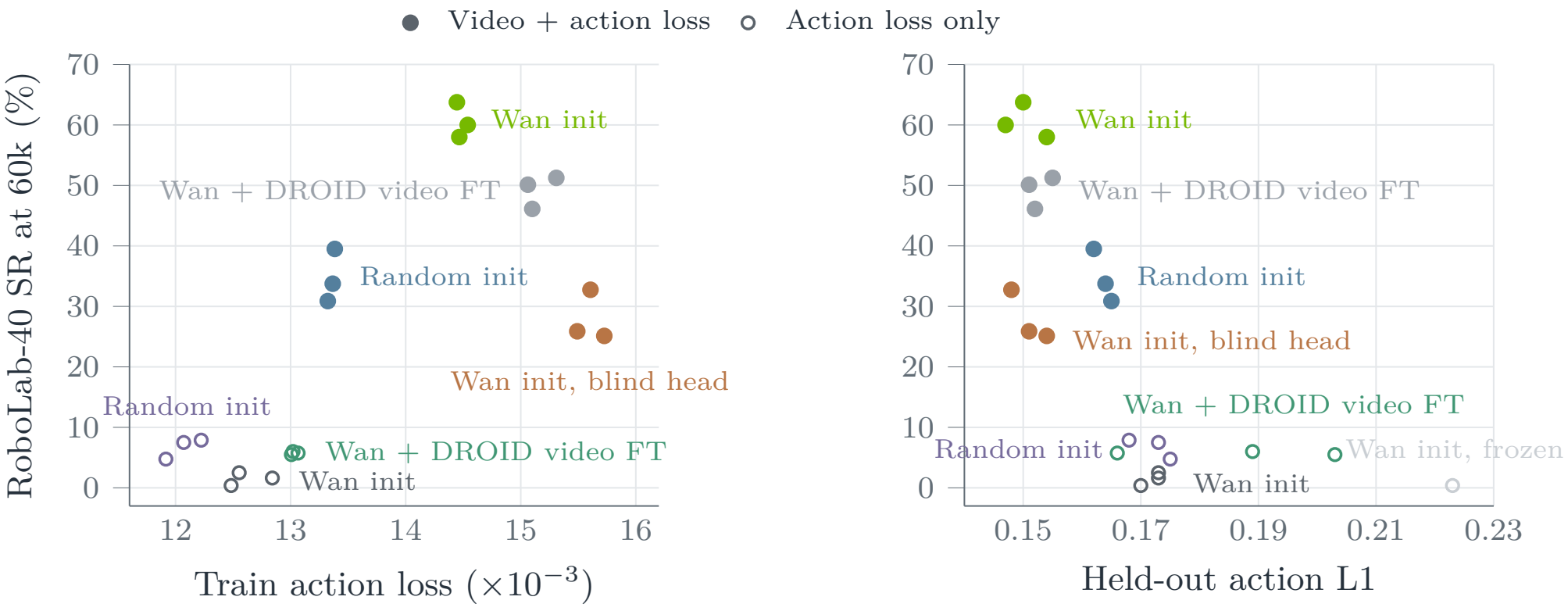

Figure~\ref{fig:wm_sr} reports the success rates of the five world-modeling models of Table~\ref{tab:wm_arms}, from which Figure~\ref{fig:wm_effects} computes the effect of each component.
Figure~\ref{fig:wamwhy-final-by-arm} adds further initialization, supervision, and conditioning variants at 60k DROID steps on RoboLab-40, including two-stage DROID video fine-tuning and two control checks that motivate our five-model design.
First, freezing the pretrained Wan backbone and training only the action head and conditioning adapters fails on RoboLab-40 ($0.4\%$, one seed), so all five main models fine-tune the backbone.
Second, dropping the video loss while leaving the action head attached to the future video slots collapses success to $1.5 \pm 1.1\%$ (\texttt{Wan init, action loss only} in Figure~\ref{fig:wamwhy-final-by-arm}) because those slots receive no supervision during training.
When we replace those untrained future slots with Gaussian noise at test time, RoboLab-40 success rises to $7.0 \pm 1.1\%$, which matches our context-only \textbf{No video loss} model ($6.4 \pm 1.9\%$).
Offline action metrics do not predict this ranking (Figure~\ref{fig:wamwhy-offline}).
Models trained with the action loss alone reach the lowest training action loss but the lowest success, and the blind-head model matches the held-out action error of the Wan-initialized model at less than half its success.

\subsection{Training Recipe and Hyperparameters}
\label{sec:recipe_hparams}

A common WAM training schedule adapts the pretrained video backbone on robot videos first and trains action prediction in a second stage.
We test this two-stage schedule on DROID under the setup of Section~\ref{sec:world_modeling} by first fine-tuning Wan~2.1 (1.3B) on DROID video prediction alone and then training video and actions jointly for 60k steps (Figure~\ref{fig:wamwhy-final-by-arm}).
Direct joint video--action fine-tuning from public Wan weights reaches $60.6\%$ on RoboLab-40 and outperforms two-stage DROID video adaptation ($49.2\%$) without requiring an extra pretraining stage. Dropping the video loss in the second stage still collapses success to $5.8\%$.
Figure~\ref{fig:robodojo_ablations} repeats the single-component ablations on RoboDojo and adds secondary choices of the recipe.
Removing the video loss or the pretrained video weights costs $18.1$ and $15.5$ points, and removing the observation history costs $8.6$ points.
In comparison, the learning-rate schedule, gripper-event sampling, a third future latent, and four instead of eight history frames change success by at most $1.9$ points, at a standard error of about $0.9$ points per evaluation.
An L1 regression head instead of the flow head and removing the proprioception token cost $4.0$ and $2.7$ points.

\subsection{Backbone Comparison Across Benchmarks}
\label{app:backbone_benchmarks}

\begin{table}[tp]
\centering
\small
\setlength{\tabcolsep}{4pt}
\begin{tabular}{@{}llccc@{}}
\toprule
Benchmark & Architecture & 1.3B (480 tok.) & 5B (120 tok.) & $\Delta$ \\
\midrule
\multirow{6}{*}{LIBERO-Plus (5k)}
  & Action Image   & 84.96 & \textbf{86.57} & $+1.61$ \\
  & Intermediate   & 83.68 & \textbf{85.67} & $+1.99$ \\
  & MoT            & 82.29 & \textbf{85.09} & $+2.80$ \\
  & Token Sequence & 82.47 & \textbf{83.90} & $+1.43$ \\
  & Fused Token    & 82.22 & \textbf{82.86} & $+0.64$ \\
  & SimpleWAM      & \textbf{75.06} & 74.22 & $-0.84$ \\
\midrule
\multirow{2}{*}{LIBERO-PRO (5k)}
  & Action Image   & 58.85 & \textbf{59.87} & $+1.02$ \\
  & Intermediate   & 58.79 & \textbf{60.45} & $+1.66$ \\
\multirow{2}{*}{LIBERO-MAX Base (5k)}
  & Action Image   & 76.93 & \textbf{78.95} & $+2.02$ \\
  & Intermediate   & 76.09 & \textbf{78.55} & $+2.46$ \\
\multirow{2}{*}{LIBERO-MAX Dynamic (5k)}
  & Action Image   & 58.62 & \textbf{60.55} & $+1.93$ \\
  & Intermediate   & 58.32 & \textbf{61.15} & $+2.83$ \\
\midrule
\multirow{2}{*}{RoboDojo (20k)$^{\dagger}$}
  & MoT            & 22.02 & \textbf{22.07} & $+0.05$ \\
  & Action Image   & 24.14 & \textbf{24.61} & $+0.47$ \\
\midrule
RoboLab-120$^{\ddagger}$   & MoT & \textbf{46.5} & 41.7 & $-4.8$ \\
RoboLab-40 (30k)           & MoT & \textbf{68.4} & 62.1 & $-6.3$ \\
MolmoSpaces 9-task (30k)   & MoT & \textbf{53.61} & 50.00 & $-3.61$ \\
MolmoSpaces-CS (30k)       & MoT & \textbf{26.04} & 24.35 & $-1.69$ \\
\bottomrule
\end{tabular}
\caption{\textbf{Wan~2.2 (5B) improves the LIBERO family by up to $2.8$ points (except with SimpleWAM), is within $0.5$ points of Wan~2.1 (1.3B) on RoboDojo, and scores below it on all four DROID evaluations.}
We compare both pretrained models at their default resolution (480 tokens per latent for 1.3B, 120 tokens per latent for 5B) at the same training step, coupling architecture, and evaluation protocol, and report success rates (\%).
LIBERO-Plus uses two denoising steps and all other benchmarks use four.
The LIBERO-PRO and LIBERO-MAX rows therefore differ from the two-step results of Tables~\ref{tab:libero_max} and~\ref{tab:libero_pro}.
The DROID rows use \textsc{MoT} with frozen RynnBrain conditioning and history.
All entries are means of three seeds unless marked.
$^{\dagger}$Two seeds.
$^{\ddagger}$Best RoboLab-40 checkpoint of each seed, as in Section~\ref{sec:vae_backbone}.}
\label{tab:backbone_scale}
\end{table}

Section~\ref{sec:vae_backbone} compares Wan~2.1 (1.3B) and Wan~2.2 (5B) with \textsc{MoT} on RoboLab.
Here we test whether this comparison holds on the other benchmarks and with other coupling architectures.
We use both pretrained models at their default resolution, so Wan~2.1 (1.3B) uses 480 tokens per latent and Wan~2.2 (5B) uses 120 tokens per latent.
As in the main text, \gls{dit} size and \gls{vae} spatial compression therefore change together.
Each pair in Table~\ref{tab:backbone_scale} uses the same training step, coupling architecture, and evaluation protocol.

\paragraph{Wan~2.1 (1.3B) leads on all DROID evaluations.}
The RoboLab result of Section~\ref{sec:vae_backbone} transfers to MolmoSpaces.
At 30k steps, Wan~2.1 (1.3B) achieves $53.6\%$ on the MolmoSpaces 9-task mean and $26.0\%$ on MolmoSpaces-CommonSense.
Wan~2.2 (5B) achieves $50.0\%$ and $24.4\%$.
On RoboLab-40 at the same step, Wan~2.1 (1.3B) achieves $68.4\%$ and Wan~2.2 (5B) $62.1\%$.
Together with the RoboLab-120 result from the main text ($46.5\%$ vs.\ $41.7\%$), the smaller model with more spatial tokens leads on all four evaluations.

\paragraph{Both models tie on RoboDojo.}
On RoboDojo, the two models are within $0.5$ points of each other.
With \textsc{MoT}, Wan~2.2 (5B) achieves $22.1\%$ success and Wan~2.1 (1.3B) $22.0\%$.
With Action Image, Wan~2.2 (5B) achieves $24.6\%$ and Wan~2.1 (1.3B) $24.1\%$ (two seeds each).
These differences are smaller than the difference between two seeds of the same configuration, which reaches $1.6$ points.

\paragraph{Wan~2.2 (5B) leads on LIBERO.}
The LIBERO family shows the opposite trend.
On LIBERO-Plus, Wan~2.2 (5B) improves five of the six architectures by $0.6$ to $2.8$ points.
The gain is largest for \textsc{MoT}, which improves from $82.3\%$ to $85.1\%$.
SimpleWAM is the only exception: Wan~2.1 (1.3B) achieves $75.1\%$ and Wan~2.2 (5B) $74.2\%$.
On LIBERO-PRO and LIBERO-MAX at four denoising steps, Wan~2.2 (5B) improves Action Image and Intermediate by $1.0$ to $2.8$ points in all six comparisons.
The ranking of the architectures does not depend on the backbone.
Action Image and Intermediate are the two best architectures with both models, and SimpleWAM is the weakest.
We hypothesize that the LIBERO scenes require less spatial detail than the cluttered DROID scenes, so 120 tokens per latent are sufficient and the larger \gls{dit} helps.
We do not test this hypothesis.

\paragraph{Discussion.}
Overall, Wan~2.2 (5B) at its default resolution is not a consistent improvement over Wan~2.1 (1.3B).
It improves success on the LIBERO family, has no measurable effect on RoboDojo, and reduces success on all four DROID evaluations.
The DROID results agree with Section~\ref{sec:vae_backbone}: at 120 tokens per latent, the larger \gls{dit} does not compensate for the higher spatial compression.
Under our full \textsc{MoT} recipe, Wan~2.2 (5B) at 120 tokens requires $31.2$\,TFLOPs per training sample and Wan~2.1 (1.3B) at 480 tokens requires $41.2$\,TFLOPs (Table~\ref{tab:wam_efficiency}).
On DROID, the additional cost of the spatial tokens therefore improves success.

\subsection{Video--Action Coupling}
\label{app:coupling_results}

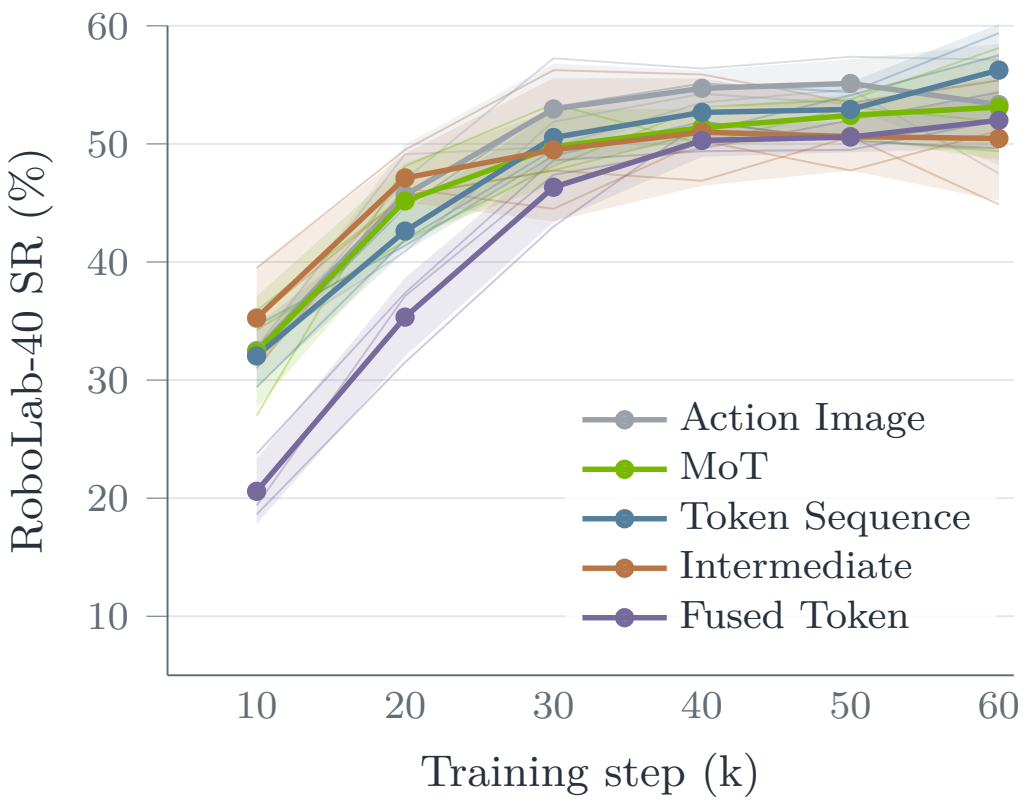
\begin{figure}[tp]
  \centering
  \begin{minipage}[c]{0.52\linewidth}
    \centering
    \scalebox{0.93}{\begin{tikzpicture}[x=1cm,y=1cm,
  hd/.style={font=\footnotesize\bfseries,text=vamInk,anchor=base},
  cell/.style={font=\footnotesize,text=vamInk,anchor=base},
  nm/.style={cell,anchor=base west}]
\def\tW{8.9}%
\node[hd,anchor=base west] at (0,0) {Architecture};
\node[hd] at (4.15,0) {R120 SR (\%)};
\node[hd] at (5.95,0) {95\% CI};
\node[hd] at (7.85,0) {Hours to best};
\draw[vamInk,line width=.6pt] (0,.42) -- (\tW,.42);
\draw[vamMuted,line width=.4pt] (0,-.22) -- (\tW,-.22);
\foreach \i/\n/\c/\sr/\ci/\hr in {
  1/Action Image/vamBaseline/30.7/{[29.2, 32.2]}/{$1363 \pm 340$},
  2/MoT/vamOurs/\textbf{32.0}/{[30.5, 33.6]}/{$1453 \pm 230$},
  3/Token Sequence/vamVideoEdge/30.8/{[29.3, 32.4]}/{$1218 \pm 73$},
  4/Intermediate/vamTrain/28.3/{[26.8, 29.8]}/{$\mathbf{1173} \pm 262$},
  5/Fused Token/vamFrozen/29.4/{[27.9, 30.9]}/{$1455 \pm 73$}}{
  \pgfmathsetmacro{\y}{-.62*\i}
  \draw[\c,line width=1.1pt] (.02,\y+.1) -- (.48,\y+.1);
  \fill[\c] (.25,\y+.1) circle (1.4pt);
  \node[nm] at (.68,\y) {\n};
  \node[cell] at (4.15,\y) {\sr};
  \node[cell] at (5.95,\y) {\ci};
  \node[cell] at (7.85,\y) {\hr};
  \ifnum\i<5 \draw[vamGrid,line width=.4pt] (0,\y-.22) -- (\tW,\y-.22);\fi
}
\draw[vamInk,line width=.6pt] (0,-3.32) -- (\tW,-3.32);
\end{tikzpicture}%
}%
  \end{minipage}\hfill
  \begin{minipage}[c]{0.44\linewidth}
    \centering
    \scalebox{0.93}{\begin{tikzpicture}
\begin{axis}[vam conv, width=7.6cm, height=6.2cm,
  xmin=4, xmax=61, ymin=5, ymax=60, xtick={10,20,...,60}, ytick={10,20,...,60},
  xlabel={Training step (k)}, ylabel={RoboLab-40 SR (\%)},
  ymajorgrids, xmajorgrids=false,
  legend style={at={(0.98,0.03)},anchor=south east,font=\footnotesize,row sep=-1pt,
    fill=white,fill opacity=.85,text opacity=1}]
\addplot[name path=uActionImage,draw=none,forget plot] coordinates {(10,32.83) (20,49.95) (30,56.82) (40,56.20) (50,57.17) (60,58.46)};
\addplot[name path=lActionImage,draw=none,forget plot] coordinates {(10,32.17) (20,41.38) (30,49.09) (40,53.22) (50,53.08) (60,48.21)};
\addplot[vamBaseline,fill opacity=.14,draw=none,forget plot] fill between[of=uActionImage and lActionImage];
\addplot[name path=uMoT,draw=none,forget plot] coordinates {(10,37.10) (20,48.38) (30,52.90) (40,52.97) (50,54.21) (60,57.63)};
\addplot[name path=lMoT,draw=none,forget plot] coordinates {(10,27.65) (20,41.95) (30,46.60) (40,49.78) (50,50.62) (60,48.62)};
\addplot[vamOurs,fill opacity=.14,draw=none,forget plot] fill between[of=uMoT and lMoT];
\addplot[name path=uTokenSequence,draw=none,forget plot] coordinates {(10,34.67) (20,44.38) (30,52.79) (40,54.84) (50,55.23) (60,60.15)};
\addplot[name path=lTokenSequence,draw=none,forget plot] coordinates {(10,29.42) (20,40.88) (30,48.29) (40,50.49) (50,50.60) (60,52.35)};
\addplot[vamVideoEdge,fill opacity=.14,draw=none,forget plot] fill between[of=uTokenSequence and lTokenSequence];
\addplot[name path=uIntermediate,draw=none,forget plot] coordinates {(10,39.50) (20,49.20) (30,55.57) (40,55.55) (50,53.50) (60,55.74)};
\addplot[name path=lIntermediate,draw=none,forget plot] coordinates {(10,31.00) (20,45.05) (30,43.43) (40,46.45) (50,47.75) (60,45.18)};
\addplot[vamTrain,fill opacity=.14,draw=none,forget plot] fill between[of=uIntermediate and lIntermediate];
\addplot[name path=uFusedToken,draw=none,forget plot] coordinates {(10,23.35) (20,38.66) (30,49.29) (40,51.67) (50,51.87) (60,54.38)};
\addplot[name path=lFusedToken,draw=none,forget plot] coordinates {(10,17.81) (20,32.01) (30,43.38) (40,48.91) (50,49.30) (60,49.62)};
\addplot[vamFrozen,fill opacity=.14,draw=none,forget plot] fill between[of=uFusedToken and lFusedToken];
\addplot[vamBaseline,line width=.4pt,opacity=.35,mark=none,forget plot] coordinates {(10,32.62) (20,40.88) (30,51.88) (40,54.25) (50,53.38) (60,55.38)}; %
\addplot[vamBaseline,line width=.4pt,opacity=.35,mark=none,forget plot] coordinates {(10,32.12) (20,47.00) (30,57.25) (40,56.38) (50,57.38) (60,57.12)}; %
\addplot[vamBaseline,line width=.4pt,opacity=.35,mark=none,forget plot] coordinates {(10,32.75) (20,49.12) (30,49.75) (40,53.50) (50,54.62) (60,47.50)}; %
\addplot[vamOurs,line width=.4pt,opacity=.35,mark=none,forget plot] coordinates {(10,35.88) (20,45.62) (30,47.75) (40,51.00) (50,50.38) (60,49.38)}; %
\addplot[vamOurs,line width=.4pt,opacity=.35,mark=none,forget plot] coordinates {(10,34.25) (20,41.75) (30,48.12) (40,53.12) (50,53.75) (60,58.12)}; %
\addplot[vamOurs,line width=.4pt,opacity=.35,mark=none,forget plot] coordinates {(10,27.00) (20,48.12) (30,53.38) (40,50.00) (50,53.12) (60,51.88)}; %
\addplot[vamVideoEdge,line width=.4pt,opacity=.35,mark=none,forget plot] coordinates {(10,29.38) (20,41.88) (30,49.50) (40,51.00) (50,54.12) (60,57.50)}; %
\addplot[vamVideoEdge,line width=.4pt,opacity=.35,mark=none,forget plot] coordinates {(10,34.62) (20,41.38) (30,49.00) (40,51.88) (50,50.25) (60,51.88)}; %
\addplot[vamVideoEdge,line width=.4pt,opacity=.35,mark=none,forget plot] coordinates {(10,32.12) (20,44.62) (30,53.12) (40,55.12) (50,54.38) (60,59.38)}; %
\addplot[vamTrain,line width=.4pt,opacity=.35,mark=none,forget plot] coordinates {(10,39.50) (20,49.50) (30,56.25) (40,55.88) (50,53.50) (60,55.38)}; %
\addplot[vamTrain,line width=.4pt,opacity=.35,mark=none,forget plot] coordinates {(10,35.25) (20,45.62) (30,47.75) (40,46.88) (50,50.62) (60,44.88)}; %
\addplot[vamTrain,line width=.4pt,opacity=.35,mark=none,forget plot] coordinates {(10,31.00) (20,46.25) (30,44.50) (40,50.25) (50,47.75) (60,51.12)}; %
\addplot[vamFrozen,line width=.4pt,opacity=.35,mark=none,forget plot] coordinates {(10,23.75) (20,37.38) (30,48.62) (40,49.38) (50,49.50) (60,52.00)}; %
\addplot[vamFrozen,line width=.4pt,opacity=.35,mark=none,forget plot] coordinates {(10,18.62) (20,31.50) (30,43.00) (40,51.88) (50,50.25) (60,49.62)}; %
\addplot[vamFrozen,line width=.4pt,opacity=.35,mark=none,forget plot] coordinates {(10,19.38) (20,37.12) (30,47.38) (40,49.62) (50,52.00) (60,54.38)}; %
\addplot[vamBaseline,line width=1.1pt,mark=*,mark size=1.4pt,mark options={fill=vamBaseline,solid}] coordinates {(10,32.50) (20,45.67) (30,52.96) (40,54.71) (50,55.12) (60,53.33)};
\addlegendentry{Action Image}
\addplot[vamOurs,line width=1.1pt,mark=*,mark size=1.4pt,mark options={fill=vamOurs,solid}] coordinates {(10,32.38) (20,45.17) (30,49.75) (40,51.38) (50,52.42) (60,53.12)};
\addlegendentry{MoT}
\addplot[vamVideoEdge,line width=1.1pt,mark=*,mark size=1.4pt,mark options={fill=vamVideoEdge,solid}] coordinates {(10,32.04) (20,42.62) (30,50.54) (40,52.67) (50,52.92) (60,56.25)};
\addlegendentry{Token Sequence}
\addplot[vamTrain,line width=1.1pt,mark=*,mark size=1.4pt,mark options={fill=vamTrain,solid}] coordinates {(10,35.25) (20,47.12) (30,49.50) (40,51.00) (50,50.62) (60,50.46)};
\addlegendentry{Intermediate}
\addplot[vamFrozen,line width=1.1pt,mark=*,mark size=1.4pt,mark options={fill=vamFrozen,solid}] coordinates {(10,20.58) (20,35.33) (30,46.33) (40,50.29) (50,50.58) (60,52.00)};
\addlegendentry{Fused Token}
\end{axis}
\end{tikzpicture}%
}%
  \end{minipage}
  \caption{\textbf{Video--action coupling choice barely changes peak performance.} All five joint architectures train on DROID with the Wan~2.1 (1.3B) backbone under a matched setup across three seeds.
\textbf{Left:} Peak RoboLab-120 success rate (\texttt{R120 SR}, 1{,}200 episodes, with 95\% CI) and GPU-hours to reach that checkpoint (\texttt{Hours to best}: steps $\times$ s/step $\times$ 16 GB300 GPUs, mean $\pm$ s.d.).
\textbf{Right:} RoboLab-40 success rate (800 episodes) over training steps (mean $\pm$ 1 s.d., with thin lines showing individual seeds).}
  \label{fig:novlm-integrations}
\end{figure}

Figure~\ref{fig:novlm-integrations} reports peak RoboLab-120 success, training GPU-hours to reach the best checkpoint, and RoboLab-40 learning curves over training for the five joint coupling architectures of Section~\ref{sec:architectures}.
We train SimpleWAM on DROID for only 10k steps, because its success had already plateaued by that point in our early experiments. Its DROID results in Table~\ref{tab:integration} therefore use the 10k checkpoint.

\subsection{Sequence Design: Observation History and Future Horizon}
\label{app:sequence_design}

\begin{figure}[tp]
	\centering
	\scalebox{0.93}{\begin{tikzpicture}
\begin{axis}[vam conv, scale only axis, width=4.55cm, height=3.0cm, at={(0.00cm,0cm)}, anchor=north west, title={(a) Future latents, stride 3}, xmin=7, xmax=63, xtick={10,20,...,60}, xlabel={Training step (k)}, ymin=25, ymax=60, ytick={30,40,50,60}, ylabel={RoboLab-40 success (\%)}, legend columns=1, legend cell align=left, legend style={at={(0.5,-0.36)}, anchor=north, font=\footnotesize, draw=none, fill=none, row sep=-1pt}]
\addplot[name path=u00,draw=none,forget plot] coordinates {(10,35.50) (20,50.50) (30,60.70) (40,59.80) (50,60.80) (60,60.60)};
\addplot[name path=l00,draw=none,forget plot] coordinates {(10,28.90) (20,43.50) (30,53.70) (40,52.90) (50,53.90) (60,53.60)};
\addplot[vamOurs,fill opacity=.12,draw=none,forget plot] fill between[of=u00 and l00];
\addplot[name path=u01,draw=none,forget plot] coordinates {(10,38.30) (20,46.60) (30,50.20) (40,53.30) (50,51.90) (60,51.80)};
\addplot[name path=l01,draw=none,forget plot] coordinates {(10,31.60) (20,39.70) (30,43.10) (40,46.20) (50,44.90) (60,44.70)};
\addplot[vamBaseline,fill opacity=.12,draw=none,forget plot] fill between[of=u01 and l01];
\addplot[name path=u02,draw=none,forget plot] coordinates {(10,33.10) (20,44.40) (30,52.20) (40,50.20) (50,52.40) (60,53.60)};
\addplot[name path=l02,draw=none,forget plot] coordinates {(10,26.60) (20,37.40) (30,45.10) (40,43.10) (50,45.40) (60,46.60)};
\addplot[vamVideoEdge,fill opacity=.12,draw=none,forget plot] fill between[of=u02 and l02];
\addplot[vamBaseline, line width=.8pt, mark=*, mark size=1.1pt, mark options={fill=vamBaseline,solid}] coordinates {(10,34.88) (20,43.12) (30,46.62) (40,49.75) (50,48.38) (60,48.25)};
\addlegendentry{2 latents (1.6\,s)}
\addplot[vamOurs, line width=1.1pt, mark=*, mark size=1.1pt, mark options={fill=vamOurs,solid}] coordinates {(10,32.12) (20,47.00) (30,57.25) (40,56.38) (50,57.38) (60,57.12)};
\addlegendentry{3 latents (2.4\,s)}
\addplot[vamVideoEdge, line width=.8pt, mark=*, mark size=1.1pt, mark options={fill=vamVideoEdge,solid}] coordinates {(10,29.75) (20,40.88) (30,48.62) (40,46.62) (50,48.88) (60,50.12)};
\addlegendentry{4 latents (3.2\,s)}
\end{axis}
\begin{axis}[vam conv, scale only axis, width=4.55cm, height=3.0cm, at={(5.75cm,0cm)}, anchor=north west, title={(b) Stride, 2 future latents}, xmin=7, xmax=63, xtick={10,20,...,60}, xlabel={Training step (k)}, ymin=25, ymax=60, ytick={30,40,50,60}, legend columns=1, legend cell align=left, legend style={at={(0.5,-0.36)}, anchor=north, font=\footnotesize, draw=none, fill=none, row sep=-1pt}]
\addplot[name path=u10,draw=none,forget plot] coordinates {(10,35.50) (20,50.50) (30,60.70) (40,59.80) (50,60.80) (60,60.60)};
\addplot[name path=l10,draw=none,forget plot] coordinates {(10,28.90) (20,43.50) (30,53.70) (40,52.90) (50,53.90) (60,53.60)};
\addplot[vamOurs,fill opacity=.12,draw=none,forget plot] fill between[of=u10 and l10];
\addplot[name path=u11,draw=none,forget plot] coordinates {(10,38.30) (20,46.60) (30,50.20) (40,53.30) (50,51.90) (60,51.80)};
\addplot[name path=l11,draw=none,forget plot] coordinates {(10,31.60) (20,39.70) (30,43.10) (40,46.20) (50,44.90) (60,44.70)};
\addplot[vamTrain,fill opacity=.12,draw=none,forget plot] fill between[of=u11 and l11];
\addplot[name path=u12,draw=none,forget plot] coordinates {(10,39.70) (20,48.00) (30,52.90) (40,55.80) (50,55.50) (60,51.40)};
\addplot[name path=l12,draw=none,forget plot] coordinates {(10,32.90) (20,41.00) (30,45.90) (40,48.70) (50,48.50) (60,44.40)};
\addplot[vamBaseline,fill opacity=.12,draw=none,forget plot] fill between[of=u12 and l12];
\addplot[name path=u13,draw=none,forget plot] coordinates {(10,37.70) (20,50.50) (30,50.00) (40,54.80) (50,53.50) (60,50.40)};
\addplot[name path=l13,draw=none,forget plot] coordinates {(10,31.00) (20,43.50) (30,43.00) (40,47.70) (50,46.50) (60,43.40)};
\addplot[vamVideoEdge,fill opacity=.12,draw=none,forget plot] fill between[of=u13 and l13];
\addplot[vamTrain, line width=.8pt, mark=*, mark size=1.1pt, mark options={fill=vamTrain,solid}] coordinates {(10,34.88) (20,43.12) (30,46.62) (40,49.75) (50,48.38) (60,48.25)};
\addlegendentry{stride 3 (1.6\,s)}
\addplot[vamOurs, line width=1.1pt, mark=*, mark size=1.1pt, mark options={fill=vamOurs,solid}] coordinates {(10,32.12) (20,47.00) (30,57.25) (40,56.38) (50,57.38) (60,57.12)};
\addlegendentry{stride 3 (2.4\,s)}
\addplot[vamBaseline, line width=.8pt, mark=*, mark size=1.1pt, mark options={fill=vamBaseline,solid}] coordinates {(10,36.25) (20,44.50) (30,49.38) (40,52.25) (50,52.00) (60,47.88)};
\addlegendentry{stride 4 (2.1\,s)}
\addplot[vamVideoEdge, line width=.8pt, mark=*, mark size=1.1pt, mark options={fill=vamVideoEdge,solid}] coordinates {(10,34.25) (20,47.00) (30,46.50) (40,51.25) (50,50.00) (60,46.88)};
\addlegendentry{stride 5 (2.7\,s)}
\end{axis}
\begin{axis}[vam conv, scale only axis, width=4.55cm, height=3.0cm, at={(11.50cm,0cm)}, anchor=north west, title={(c) Stride, 3 future latents}, xmin=7, xmax=63, xtick={10,20,...,60}, xlabel={Training step (k)}, ymin=25, ymax=60, ytick={30,40,50,60}, legend columns=1, legend cell align=left, legend style={at={(0.5,-0.36)}, anchor=north, font=\footnotesize, draw=none, fill=none, row sep=-1pt}]
\addplot[name path=u20,draw=none,forget plot] coordinates {(10,35.50) (20,50.50) (30,60.70) (40,59.80) (50,60.80) (60,60.60)};
\addplot[name path=l20,draw=none,forget plot] coordinates {(10,28.90) (20,43.50) (30,53.70) (40,52.90) (50,53.90) (60,53.60)};
\addplot[vamOurs,fill opacity=.12,draw=none,forget plot] fill between[of=u20 and l20];
\addplot[name path=u21,draw=none,forget plot] coordinates {(10,33.60) (20,39.90) (30,48.40) (40,55.40) (50,52.30) (60,52.30)};
\addplot[name path=l21,draw=none,forget plot] coordinates {(10,27.10) (20,33.20) (30,41.40) (40,48.30) (50,45.20) (60,45.20)};
\addplot[vamTrain,fill opacity=.12,draw=none,forget plot] fill between[of=u21 and l21];
\addplot[name path=u22,draw=none,forget plot] coordinates {(10,31.40) (20,54.40) (30,54.50) (40,53.30) (50,55.40) (60,46.40)};
\addplot[name path=l22,draw=none,forget plot] coordinates {(10,25.00) (20,47.40) (30,47.50) (40,46.20) (50,48.30) (60,39.40)};
\addplot[vamVideoEdge,fill opacity=.12,draw=none,forget plot] fill between[of=u22 and l22];
\addplot[name path=u23,draw=none,forget plot] coordinates {(10,37.40) (20,54.00) (30,54.30) (40,58.90) (50,55.10) (60,47.90)};
\addplot[name path=l23,draw=none,forget plot] coordinates {(10,30.70) (20,47.00) (30,47.20) (40,51.90) (50,48.10) (60,40.90)};
\addplot[vamBaseline,fill opacity=.12,draw=none,forget plot] fill between[of=u23 and l23];
\addplot[vamTrain, line width=.8pt, mark=*, mark size=1.1pt, mark options={fill=vamTrain,solid}] coordinates {(10,30.25) (20,36.50) (30,44.88) (40,51.88) (50,48.75) (60,48.75)};
\addlegendentry{stride 2 (1.6\,s)}
\addplot[vamOurs, line width=1.1pt, mark=*, mark size=1.1pt, mark options={fill=vamOurs,solid}] coordinates {(10,32.12) (20,47.00) (30,57.25) (40,56.38) (50,57.38) (60,57.12)};
\addlegendentry{stride 3 (2.4\,s)}
\addplot[vamVideoEdge, line width=.8pt, mark=*, mark size=1.1pt, mark options={fill=vamVideoEdge,solid}] coordinates {(10,28.12) (20,50.88) (30,51.00) (40,49.75) (50,51.88) (60,42.88)};
\addlegendentry{stride 4 (3.2\,s)}
\addplot[vamBaseline, line width=.8pt, mark=*, mark size=1.1pt, mark options={fill=vamBaseline,solid}] coordinates {(10,34.00) (20,50.50) (30,50.75) (40,55.38) (50,51.62) (60,44.38)};
\addlegendentry{stride 5 (4.0\,s)}
\end{axis}
\end{tikzpicture}}%
	\caption{\textbf{How far into the future and how densely should a WAM predict?} RoboLab-40 success over training of the 1.3B \textsc{Action Image} WAM without VLM on DROID when we vary the number of future latents and the temporal stride between them (one seed, 800 episodes per point; bands are 95\% Clopper--Pearson CIs). Green is the best setting, three latents at stride 3; the time in brackets is the span of the predicted video and the action chunk. (a) Going from two to three latents raises the mean success over 20k--60k steps from $47.2\%$ to $55.0\%$, but a fourth latent lowers it to $47.0\%$. (b, c) A wider stride helps up to a point: with two latents, stride 4 beats stride 3 ($49.2\%$ vs.\ $47.2\%$) and stride 5 adds nothing ($48.3\%$); with three latents, stride 3 beats stride 2 ($46.2\%$), and strides 4 and 5 fall back to $49.3\%$ and $50.5\%$. \emph{A longer predicted future helps up to about 2.4\,s; adding more latents or spacing them further apart beyond that lowers success.}}
	\label{fig:latent_stride}
\end{figure}
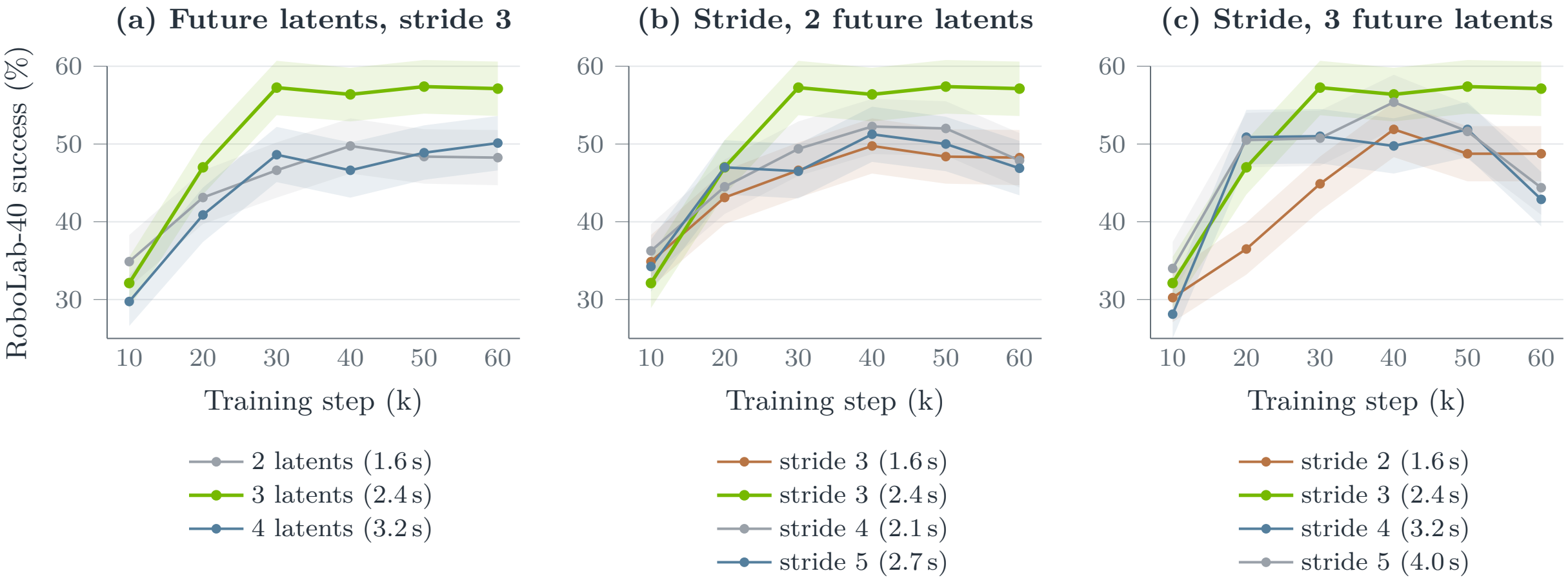

\paragraph{Predicted future horizon and stride.}
\label{app:horizon}
A \gls{wam} predicts $L$ future latents of four frames each at temporal stride $s$, so the predicted horizon spans $4Ls$ steps (with matching action chunks of $24$--$60$ steps, or $1.6$--$4.0$\,s at 15\,Hz).
We sweep $(L, s)$ on DROID with a single seed of 1.3B \textsc{Action Image} without \gls{vlm}.
We execute the first 24 actions open loop and average RoboLab-40 success over 20k--60k steps (Figure~\ref{fig:latent_stride}).
At stride 3, increasing $L$ from 2 to 3 raises mean success from $47.2\%$ to $55.0\%$.
A fourth latent lowers it to $47.0\%$, although it adds tokens and extends the horizon to $3.2$\,s.
At $L{=}3$, stride 3 ($55.0\%$) outperforms stride 2 ($46.2\%$), stride 4 ($49.3\%$), and stride 5 ($50.5\%$).
Horizon alone does not explain this result, because both $3.2$\,s settings trail the $2.4$\,s setting by $5.7$--$8.0$ points.
RoboLab-120 reproduces the same ranking ($31.4\%$ vs.\ $25.5\%$--$28.9\%$ for the three other evaluated settings).
We therefore fix $L{=}3$ at stride 3 ($2.4$\,s) throughout.
Because this sweep uses a single seed and our recipe was tuned around this default, the ranking among weaker settings is less certain than their gap to the best one.
The packing of the observation history into context latents is shown in Figure~\ref{fig:history-packing} (Appendix~\ref{app:history_packing}).

\begin{table*}[t]
\centering
\small
\begin{minipage}[t]{0.53\textwidth}\centering
\textbf{(a) RoboDojo} (success rate, \%)\\[2pt]
\resizebox{\linewidth}{!}{%
\begin{tabular}{@{}lrrrrrr@{}}
\toprule
 & \multicolumn{3}{c}{Action Image} & \multicolumn{3}{c}{MoT} \\
\cmidrule(lr){2-4}\cmidrule(l){5-7}
Dimension / task & No hist. & Hist. & $\Delta$ & No hist. & Hist. & $\Delta$ \\
\midrule
Generalization & 13.2 & 18.2 & \textbf{+5.0} & 14.2 & 18.1 & +3.9 \\
Precision & 24.0 & 29.6 & \textbf{+5.6} & 23.6 & 21.5 & $-$2.1 \\
Long-Horizon & 26.4 & 29.5 & +3.1 & 25.5 & 29.8 & +4.3 \\
Open & 1.4 & 2.5 & +1.1 & 0.8 & 1.7 & +0.9 \\
Memory & 8.2 & 40.8 & \textbf{+32.6} & 7.3 & 39.0 & \textbf{+31.7} \\
\quad\textit{cover blocks} & 17.0 & 100.0 & \textbf{+83.0} & 11.0 & 100.0 & \textbf{+89.0} \\
\quad\textit{match and pick from conveyor} & 31.0 & 78.0 & \textbf{+47.0} & 32.0 & 76.0 & \textbf{+44.0} \\
\quad\textit{swap T} & 0.0 & 7.0 & \textbf{+7.0} & 0.0 & 14.0 & \textbf{+14.0} \\
\quad\textit{press by number} & 0.0 & 1.0 & +1.0 & 0.0 & 0.0 & 0.0 \\
\quad\textit{swap blocks} & 0.0 & 59.0 & \textbf{+59.0} & 0.0 & 44.0 & \textbf{+44.0} \\
\quad\textit{imitate sorting sequence} & 1.0 & 0.0 & $-$1.0 & 1.0 & 0.0 & $-$1.0 \\
\midrule
Overall & 14.63 & 24.14 & \textbf{+9.5} & 14.28 & 22.02 & \textbf{+7.7} \\
\bottomrule
\end{tabular}}
\end{minipage}\hfill
\begin{minipage}[t]{0.44\textwidth}\centering
\textbf{(b) MolmoSpaces} (oracle success, \%)\\[2pt]
\resizebox{\linewidth}{!}{%
\begin{tabular}{@{}lrrrrr@{}}
\toprule
 & \multicolumn{2}{c}{Action Image} & \multicolumn{3}{c}{MoT} \\
\cmidrule(lr){2-3}\cmidrule(l){4-6}
Task & No hist. & Hist. & No hist. & Hist. & $\Delta$ \\
\midrule
Open & -- & 48.8 & 23.0 & 39.0 & \textbf{+16.0} \\
Close & -- & 76.6 & 78.4 & 80.9 & +2.5 \\
Pick (v1.5) & -- & 82.3 & 65.8 & 82.0 & \textbf{+16.2} \\
Pick (classic) & -- & 52.3 & 30.5 & 53.2 & \textbf{+22.7} \\
Pick (filament) & -- & 47.3 & 35.3 & 53.2 & \textbf{+17.9} \\
Pick (rand.\ camera) & -- & 34.6 & 21.6 & 36.8 & \textbf{+15.2} \\
Pick \& place & -- & 48.9 & 37.9 & 47.9 & \textbf{+10.0} \\
P\&P next-to & -- & 32.8 & 26.8 & 37.3 & \textbf{+10.5} \\
P\&P colour & -- & 50.6 & 38.4 & 51.5 & \textbf{+13.1} \\
\midrule
9-task mean & -- & 52.69 & 39.74 & 53.53 & \textbf{+13.8} \\
\bottomrule
\end{tabular}}
\end{minipage}
\caption{\textbf{Per-category effect of observation history.}
(a) RoboDojo full official protocol (2{,}100 episodes), Wan2.1-1.3B without VLM, 20k steps, fast EMA, 4 denoising steps, simulator IK; mean over two training seeds.
Indented rows are the six memory tasks.
(b) MolmoSpaces 9-task benchmark (8{,}915 episodes), zero-shot from DROID, Wan2.1-1.3B with RynnBrain, seed 42, fast EMA, 4 denoising steps.
MoT: both arms at 30k steps; no history served with 24-step action chunks, history with 15 (each arm's best).
$\Delta$ = history minus no history; bold marks gains of at least 5 points.}
\label{tab:history_per_category}
\end{table*}

\begin{table*}[t]
\centering
\scriptsize
\setlength{\tabcolsep}{4pt}
\begin{tabular}{@{}lrrrrrrrr@{}}
\toprule
 & \multicolumn{4}{c}{Action Image} & \multicolumn{4}{c}{MoT} \\
\cmidrule(lr){2-5}\cmidrule(l){6-9}
 & \multicolumn{2}{c}{No history} & History & & \multicolumn{2}{c}{No history} & History & \\
\cmidrule(lr){2-3}\cmidrule(lr){4-4}\cmidrule(lr){6-7}\cmidrule(lr){8-8}
Task & H24 & H15 & H15 & $\Delta_{15}$ & H24 & H15 & H15 & $\Delta_{15}$ \\
\midrule
Mustard In Right Bin & 5 & 0 & 13 & \textbf{+13} & 4 & 0 & 20 & \textbf{+20} \\
Stack Yellow On Red & 1 & 0 & 14 & \textbf{+14} & 6 & 1 & 16 & \textbf{+15} \\
Block Stacking Order Agnostic & 1 & 1 & 18 & \textbf{+17} & 6 & 3 & 15 & \textbf{+12} \\
Unstack Rubiks Cube & 11 & 2 & 20 & \textbf{+18} & 19 & 10 & 20 & \textbf{+10} \\
Mustard In Left Bin & 11 & 0 & 11 & \textbf{+11} & 0 & 1 & 17 & \textbf{+16} \\
Pick Orange Object & 0 & 0 & 15 & \textbf{+15} & 7 & 6 & 18 & \textbf{+12} \\
Bowl Stacking Left On Right & 2 & 0 & 7 & \textbf{+7} & 3 & 1 & 10 & \textbf{+9} \\
Marker In Mug & 8 & 1 & 10 & \textbf{+9} & 10 & 6 & 13 & \textbf{+7} \\
Red Items In Bin & 4 & 3 & 4 & +1 & 9 & 2 & 13 & \textbf{+11} \\
White Mug In Center Of Table & 4 & 1 & 8 & \textbf{+7} & 1 & 0 & 4 & +4 \\
Fruits Onion To Plate & 5 & 2 & 17 & \textbf{+15} & 16 & 13 & 9 & $-$4 \\
Phone Or Remote In Bin & 6 & 2 & 14 & \textbf{+12} & 17 & 13 & 12 & $-$1 \\
Mustard Above Raisin & 18 & 14 & 19 & \textbf{+5} & 16 & 13 & 18 & \textbf{+5} \\
Red Dishes In Bin & 15 & 10 & 11 & +1 & 11 & 11 & 19 & \textbf{+8} \\
Stack White Mugs & 2 & 0 & 4 & +4 & 2 & 2 & 7 & \textbf{+5} \\
Spoon In Mug & 13 & 7 & 13 & \textbf{+6} & 9 & 7 & 9 & +2 \\
Bowl Stacking Right On Left & 0 & 1 & 8 & \textbf{+7} & 8 & 3 & 3 & 0 \\
Banana Then Rubiks Cube & 13 & 12 & 11 & $-$1 & 18 & 11 & 19 & \textbf{+8} \\
Fruits On Plate3 & 19 & 18 & 15 & $-$3 & 19 & 9 & 18 & \textbf{+9} \\
Reorient Red Mug & 1 & 0 & 1 & +1 & 5 & 0 & 5 & \textbf{+5} \\
Take Measuring Spoon Out & 20 & 20 & 20 & 0 & 18 & 15 & 20 & \textbf{+5} \\
Green Spoons In Pot & 1 & 0 & 4 & +4 & 7 & 3 & 4 & +1 \\
Put Two Mugs On Shelf & 0 & 0 & 1 & +1 & 1 & 0 & 3 & +3 \\
Plastic Bottles In Square Pail & 18 & 17 & 18 & +1 & 18 & 17 & 19 & +2 \\
Larger Object Raisin Box In Bin & 0 & 0 & 1 & +1 & 0 & 0 & 1 & +1 \\
Smaller Object Butter In Bin & 20 & 18 & 20 & +2 & 20 & 19 & 19 & 0 \\
Mouse On Keyboard & 7 & 5 & 10 & \textbf{+5} & 13 & 8 & 5 & $-$3 \\
Rubiks Cube And Banana & 19 & 16 & 19 & +3 & 19 & 20 & 19 & $-$1 \\
Rubiks Cube Then Banana & 20 & 16 & 18 & +2 & 20 & 18 & 18 & 0 \\
Fruits Onion & 16 & 17 & 18 & +1 & 18 & 20 & 20 & 0 \\
Rubiks Cube & 20 & 19 & 20 & +1 & 20 & 20 & 20 & 0 \\
Rubiks Cubes In Bin & 18 & 15 & 16 & +1 & 16 & 17 & 17 & 0 \\
Rubiks Cube Or Banana & 20 & 20 & 20 & 0 & 20 & 20 & 20 & 0 \\
Sauce Bottles Crate & 20 & 20 & 20 & 0 & 20 & 20 & 20 & 0 \\
Block Stacking Specified Order & 0 & 0 & 0 & 0 & 0 & 0 & 0 & 0 \\
Pink Spoon In Pot & 1 & 0 & 0 & 0 & 4 & 2 & 2 & 0 \\
Bananas In Bin Three Total & 20 & 20 & 19 & $-$1 & 20 & 20 & 20 & 0 \\
Reorient White Mugs & 11 & 10 & 12 & +2 & 11 & 12 & 9 & $-$3 \\
Reorient Jug & 4 & 4 & 6 & +2 & 8 & 7 & 1 & $-$6 \\
One Bottle In Square Pail & 20 & 19 & 19 & 0 & 20 & 20 & 15 & $-$5 \\
\midrule
Total (/800) & 394 & 310 & 494 & \textbf{+184} & 459 & 370 & 517 & \textbf{+147} \\
Mean episode duration (s) & 45.6 & 49.8 & 41.1 & & 42.8 & 47.5 & 38.5 & \\
Gripper closed on nothing / ep. & 4.30 & 4.44 & 2.06 & & 3.82 & 3.86 & 2.17 & \\
Target object dropped / ep. & 3.40 & 4.37 & 3.00 & & 3.88 & 5.07 & 3.15 & \\
\bottomrule
\end{tabular}
\caption{\textbf{Per-task effect of observation history on RoboLab-40.}
Successes out of 20 episodes per task (800 in total) for DROID-trained Wan2.1-1.3B with RynnBrain at 20k steps, seed 42, fast EMA, 4 denoising steps.
H24/H15: executed action-chunk length.
$\Delta_{15}$ compares history and no history at the same chunk length (15); bold marks gains of at least 5 successes.
Tasks are sorted by the combined gain of both integrations.
The bottom rows average over all 800 episodes: episode duration (failed episodes run to the time limit), and two RoboLab grasp events, the gripper closing fully without an object and the target object being dropped.}
\label{tab:history_robolab_mo40}
\end{table*}

\subsection{Visual Representations with the 1.3B DiT on DROID}
\label{app:visual_rep_13b}

\begin{figure}[tp]
    \centering
    \scalebox{0.93}{\begin{tikzpicture}
\begin{groupplot}[group style={group size=3 by 1,horizontal sep=1.1cm},
  vam conv, height=4.6cm, ymin=0, ymajorgrids, xmajorgrids=false]
\nextgroupplot[title={RoboLab-120}, width=5.8cm, clip=false, xmin=0.4, xmax=4.6, xtick=\empty, ymax=50, ytick={0,10,...,50}, ylabel={Success rate (\%)}]
\fill[vamBaseline] (axis cs:0.64,0) rectangle (axis cs:1.36,17.84);
\addplot[only marks,mark=*,mark size=1.1pt,mark options={fill=white,draw=vamInk,line width=.35pt},forget plot] coordinates {(0.82,19.42) (1.00,17.42) (1.18,16.67)};
\node[font=\fontsize{7.5}{8.5}\selectfont,text=vamInk,anchor=south] at (axis cs:1,20.02) {17.8};
\fill[vamOurs] (axis cs:1.64,0) rectangle (axis cs:2.36,19.25);
\addplot[only marks,mark=*,mark size=1.1pt,mark options={fill=white,draw=vamInk,line width=.35pt},forget plot] coordinates {(1.82,22.17) (2.00,12.33) (2.18,23.25)};
\node[font=\fontsize{7.5}{8.5}\selectfont,text=vamInk,anchor=south] at (axis cs:2,23.85) {19.2};
\fill[vamVideoEdge] (axis cs:2.64,0) rectangle (axis cs:3.36,16.11);
\addplot[only marks,mark=*,mark size=1.1pt,mark options={fill=white,draw=vamInk,line width=.35pt},forget plot] coordinates {(2.82,14.42) (3.00,16.08) (3.18,17.83)};
\node[font=\fontsize{7.5}{8.5}\selectfont,text=vamInk,anchor=south] at (axis cs:3,18.43) {16.1};
\fill[vamTrain] (axis cs:3.64,0) rectangle (axis cs:4.36,14.33);
\addplot[only marks,mark=*,mark size=1.1pt,mark options={fill=white,draw=vamInk,line width=.35pt},forget plot] coordinates {(3.82,12.67) (4.00,15.33) (4.18,15.00)};
\node[font=\fontsize{7.5}{8.5}\selectfont,text=vamInk,anchor=south] at (axis cs:4,15.93) {14.3};
\nextgroupplot[title={MolmoSpaces}, width=5.8cm, clip=false, xmin=0.4, xmax=4.6, xtick=\empty, ymax=50, ytick={0,10,...,50}, legend columns=4, legend style={at={(0.5,1.27)},anchor=south,font=\footnotesize,column sep=4pt}]
\addlegendimage{area legend,fill=vamBaseline,draw=vamBaseline}\addlegendentry{Wan VAE}
\addlegendimage{area legend,fill=vamOurs,draw=vamOurs}\addlegendentry{DINOv2}
\addlegendimage{area legend,fill=vamVideoEdge,draw=vamVideoEdge}\addlegendentry{V-JEPA 2}
\addlegendimage{area legend,fill=vamTrain,draw=vamTrain}\addlegendentry{Point tracks}
\fill[vamBaseline] (axis cs:0.64,0) rectangle (axis cs:1.36,27.29);
\addplot[only marks,mark=*,mark size=1.1pt,mark options={fill=white,draw=vamInk,line width=.35pt},forget plot] coordinates {(0.82,26.21) (1.00,29.35) (1.18,26.31)};
\node[font=\fontsize{7.5}{8.5}\selectfont,text=vamInk,anchor=south] at (axis cs:1,29.95) {27.3};
\fill[vamOurs] (axis cs:1.64,0) rectangle (axis cs:2.36,35.81);
\addplot[only marks,mark=*,mark size=1.1pt,mark options={fill=white,draw=vamInk,line width=.35pt},forget plot] coordinates {(1.82,36.51) (2.00,34.38) (2.18,36.54)};
\node[font=\fontsize{7.5}{8.5}\selectfont,text=vamInk,anchor=south] at (axis cs:2,37.14) {35.8};
\fill[vamVideoEdge] (axis cs:2.64,0) rectangle (axis cs:3.36,29.94);
\addplot[only marks,mark=*,mark size=1.1pt,mark options={fill=white,draw=vamInk,line width=.35pt},forget plot] coordinates {(2.82,27.75) (3.00,30.59) (3.18,31.47)};
\node[font=\fontsize{7.5}{8.5}\selectfont,text=vamInk,anchor=south] at (axis cs:3,32.07) {29.9};
\fill[vamTrain] (axis cs:3.64,0) rectangle (axis cs:4.36,26.57);
\addplot[only marks,mark=*,mark size=1.1pt,mark options={fill=white,draw=vamInk,line width=.35pt},forget plot] coordinates {(3.82,26.02) (4.00,26.88) (4.18,26.82)};
\node[font=\fontsize{7.5}{8.5}\selectfont,text=vamInk,anchor=south] at (axis cs:4,27.48) {26.6};
\node[font=\footnotesize\bfseries\boldmath,text=vamMuted,anchor=south] at (axis cs:2,41.54) {$+8.5$ pts};
\nextgroupplot[title={RoboLab-40 over training}, width=7.5cm, xmin=8, xmax=62, xtick={10,20,...,60}, ymax=60, ytick={0,10,...,60}, xlabel={Training step (k)}]
\addplot[name path=uWAN0,draw=none,forget plot] coordinates {(10,13.64) (20,27.90) (30,35.28) (40,39.43) (50,42.02) (60,39.10)};
\addplot[name path=lWAN0,draw=none,forget plot] coordinates {(10,10.45) (20,23.34) (30,27.13) (40,32.24) (50,30.73) (60,30.32)};
\addplot[vamBaseline,fill opacity=.14,draw=none,forget plot] fill between[of=uWAN0 and lWAN0];
\addplot[vamBaseline,line width=.4pt,opacity=.35,mark=none,forget plot] coordinates {(10,11.25) (20,26.75) (30,32.12) (40,39.88) (50,42.75) (60,39.50)}; %
\addplot[vamBaseline,line width=.4pt,opacity=.35,mark=none,forget plot] coordinates {(10,13.88) (20,27.12) (30,34.75) (40,33.00) (50,34.38) (60,33.75)}; %
\addplot[vamBaseline,line width=.4pt,opacity=.35,mark=none,forget plot] coordinates {(10,11.00) (20,23.00) (30,26.75) (40,34.62) (50,32.00) (60,30.88)}; %
\addplot[name path=uDINOF0,draw=none,forget plot] coordinates {(10,18.47) (20,27.76) (30,38.40) (40,42.14) (50,44.25) (60,40.73)};
\addplot[name path=lDINOF0,draw=none,forget plot] coordinates {(10,14.78) (20,23.32) (30,28.59) (40,29.37) (50,26.83) (60,27.44)};
\addplot[vamOurs,fill opacity=.14,draw=none,forget plot] fill between[of=uDINOF0 and lDINOF0];
\addplot[vamOurs,line width=.4pt,opacity=.35,mark=none,forget plot] coordinates {(10,15.75) (20,23.00) (30,39.12) (40,39.50) (50,41.00) (60,36.88)}; %
\addplot[vamOurs,line width=.4pt,opacity=.35,mark=none,forget plot] coordinates {(10,18.75) (20,27.12) (30,30.12) (40,28.38) (50,25.50) (60,26.50)}; %
\addplot[vamOurs,line width=.4pt,opacity=.35,mark=none,forget plot] coordinates {(10,15.38) (20,26.50) (30,31.25) (40,39.38) (50,40.12) (60,38.88)}; %
\addplot[name path=uVJEPAF0,draw=none,forget plot] coordinates {(10,18.69) (20,29.97) (30,24.90) (40,29.04) (50,33.36) (60,33.31)};
\addplot[name path=lVJEPAF0,draw=none,forget plot] coordinates {(10,13.81) (20,20.78) (30,23.52) (40,26.53) (50,25.32) (60,27.78)};
\addplot[vamVideoEdge,fill opacity=.14,draw=none,forget plot] fill between[of=uVJEPAF0 and lVJEPAF0];
\addplot[vamVideoEdge,line width=.4pt,opacity=.35,mark=none,forget plot] coordinates {(10,16.12) (20,29.62) (30,23.88) (40,27.62) (50,25.88) (60,27.38)}; %
\addplot[vamVideoEdge,line width=.4pt,opacity=.35,mark=none,forget plot] coordinates {(10,13.88) (20,26.00) (30,23.75) (40,26.62) (50,28.38) (60,32.50)}; %
\addplot[vamVideoEdge,line width=.4pt,opacity=.35,mark=none,forget plot] coordinates {(10,18.75) (20,20.50) (30,25.00) (40,29.12) (50,33.75) (60,31.75)}; %
\addplot[name path=uTracksF0,draw=none,forget plot] coordinates {(10,13.61) (20,15.27) (30,20.88) (40,26.45) (50,29.38) (60,30.89)};
\addplot[name path=lTracksF0,draw=none,forget plot] coordinates {(10,7.22) (20,10.23) (30,14.96) (40,16.05) (50,21.37) (60,24.95)};
\addplot[vamTrain,fill opacity=.14,draw=none,forget plot] fill between[of=uTracksF0 and lTracksF0];
\addplot[vamTrain,line width=.4pt,opacity=.35,mark=none,forget plot] coordinates {(10,10.62) (20,11.75) (30,14.50) (40,15.62) (50,20.75) (60,24.62)}; %
\addplot[vamTrain,line width=.4pt,opacity=.35,mark=none,forget plot] coordinates {(10,13.50) (20,15.62) (30,19.75) (40,25.88) (50,27.75) (60,28.75)}; %
\addplot[vamTrain,line width=.4pt,opacity=.35,mark=none,forget plot] coordinates {(10,7.12) (20,10.88) (30,19.50) (40,22.25) (50,27.62) (60,30.38)}; %
\addplot[vamBaseline,line width=1.1pt,mark=*,mark size=1.4pt,mark options={fill=vamBaseline,solid},forget plot] coordinates {(10,12.04) (20,25.62) (30,31.21) (40,35.83) (50,36.38) (60,34.71)};
\addplot[vamOurs,line width=1.1pt,mark=*,mark size=1.4pt,mark options={fill=vamOurs,solid},forget plot] coordinates {(10,16.63) (20,25.54) (30,33.50) (40,35.75) (50,35.54) (60,34.09)};
\addplot[vamVideoEdge,line width=1.1pt,mark=*,mark size=1.4pt,mark options={fill=vamVideoEdge,solid},forget plot] coordinates {(10,16.25) (20,25.37) (30,24.21) (40,27.79) (50,29.34) (60,30.54)};
\addplot[vamTrain,line width=1.1pt,mark=*,mark size=1.4pt,mark options={fill=vamTrain,solid},forget plot] coordinates {(10,10.41) (20,12.75) (30,17.92) (40,21.25) (50,25.37) (60,27.92)};
\end{groupplot}
\end{tikzpicture}%
}%
    \caption{\textbf{We repeat the DROID comparison of Figure~\ref{fig:visual_rep} with the 1.3B DiT, which uses the Wan~2.1 VAE for the Wan VAE model.} Left: success after 60k steps of training on DROID; bars show the mean over three seeds and dots the individual seeds, and the number above the bars gives the gain of DINOv2 over the Wan VAE where its 95\% Welch CI excludes zero. Right: RoboLab-40 success every 10k steps; lines show the mean and bands $\pm 1$ standard deviation. DINOv2 improves MolmoSpaces by $8.5$ points, but its seeds vary strongly on RoboLab-120, and its RoboLab-40 curve stays within about two points of the Wan VAE from 20k steps on. \emph{With the 1.3B DiT, semantic features help only under the strongest distribution shift.}}
    \label{fig:visual_rep_droid_13b}
\end{figure}
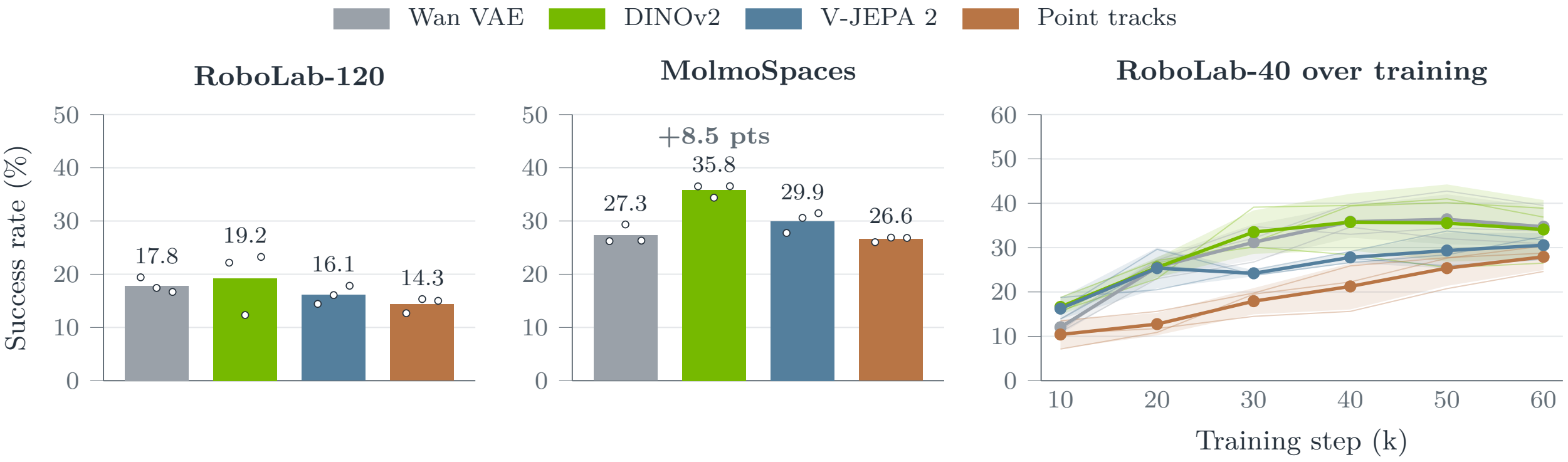

This section reports the comparison of Section~\ref{sec:visual_rep} on DROID with the 1.3B DiT, which uses the Wan~2.1 VAE for the Wan VAE model (Figure~\ref{fig:visual_rep_droid_13b}).
On MolmoSpaces, predicting DINOv2 features raises success from $27.3 \pm 1.8\%$ to $35.8 \pm 1.2\%$, an improvement of $8.5$ points (95\% CI $[4.9, 12.2]$), and every DINOv2 seed outperforms every Wan VAE seed.
V-JEPA~2 features improve MolmoSpaces by a smaller and not significant $2.6$ points, and point tracks do not improve it at all.
On RoboLab, the differences between representations are smaller than the variation across seeds.
DINOv2 is the strongest representation on RoboLab-120 for two of the three seeds ($22.2\%$ and $23.2\%$, compared with $16.7$--$19.4\%$ for the Wan VAE), but its third seed stops improving after 30k steps and reaches only $12.3\%$.
As a result, we detect no difference between DINOv2 and the Wan VAE on RoboLab-120 at three seeds.
Over training, the RoboLab-40 curves of DINOv2 and the Wan VAE stay within about two points of each other from 20k steps on.
Point tracks give the lowest success on both benchmarks, so predicting motion alone does not make a good target.

\subsection{Linear Probes of Visual Representations}
\label{app:probes}

\begin{figure}[tp]
    \centering
    \scalebox{0.93}{\begin{tikzpicture}
\begin{groupplot}[group style={group size=2 by 1,horizontal sep=1.7cm},
  vam conv, height=5.0cm, clip=false, ymajorgrids, xmajorgrids=false,
  xticklabel style={font=\footnotesize,align=center,text=vamInk}, major x tick style={draw=none}]
\nextgroupplot[width=9.0cm, title={Robot state in the future target latent}, xmin=0.25, xmax=4.75, xtick={1.00,2.50,4.00},
  ymin=0, ymax=0.45, ytick={0,0.1,...,0.4}, yticklabel style={/pgf/number format/.cd,fixed,precision=1},
  ylabel={Linear probe $R^2$}, xticklabels={{End-effector\\position},{Joint\\positions},{End-effector\\motion}},
  legend columns=5, legend style={at={(1.0,1.20)},anchor=south,font=\footnotesize,column sep=4pt}]
\addlegendimage{area legend,fill=vamFrozen,draw=vamFrozen}\addlegendentry{Raw pixels}
\addlegendimage{area legend,fill=vamBaseline,draw=vamBaseline}\addlegendentry{Wan VAE}
\addlegendimage{area legend,fill=vamOurs,draw=vamOurs}\addlegendentry{DINOv2}
\addlegendimage{area legend,fill=vamVideoEdge,draw=vamVideoEdge}\addlegendentry{V-JEPA~2}
\addlegendimage{area legend,fill=vamTrain,draw=vamTrain}\addlegendentry{Point tracks}
\fill[vamFrozen] (axis cs:0.435,0) rectangle (axis cs:0.605,0.041);
\draw[vamInk,line width=.4pt] (axis cs:0.520,0.028) -- (axis cs:0.520,0.052);
\fill[vamBaseline] (axis cs:0.675,0) rectangle (axis cs:0.845,0.159);
\draw[vamInk,line width=.4pt] (axis cs:0.760,0.139) -- (axis cs:0.760,0.176);
\node[font=\fontsize{7.5}{8.5}\selectfont,text=vamInk,anchor=south,inner sep=1pt] at (axis cs:0.760,0.182) {0.16};
\fill[vamOurs] (axis cs:0.915,0) rectangle (axis cs:1.085,0.397);
\draw[vamInk,line width=.4pt] (axis cs:1.000,0.376) -- (axis cs:1.000,0.418);
\node[font=\fontsize{7.5}{8.5}\selectfont,text=vamInk,anchor=south,inner sep=1pt] at (axis cs:1.000,0.424) {0.40};
\fill[vamVideoEdge] (axis cs:1.155,0) rectangle (axis cs:1.325,0.267);
\draw[vamInk,line width=.4pt] (axis cs:1.240,0.247) -- (axis cs:1.240,0.286);
\fill[vamTrain] (axis cs:1.395,0) rectangle (axis cs:1.565,0.094);
\draw[vamInk,line width=.4pt] (axis cs:1.480,0.084) -- (axis cs:1.480,0.103);
\node[font=\fontsize{7.5}{8.5}\selectfont,text=vamInk,anchor=south,inner sep=1pt] at (axis cs:1.480,0.109) {0.09};
\fill[vamFrozen] (axis cs:1.935,0) rectangle (axis cs:2.105,0.009);
\draw[vamInk,line width=.4pt] (axis cs:2.020,0.005) -- (axis cs:2.020,0.013);
\fill[vamBaseline] (axis cs:2.175,0) rectangle (axis cs:2.345,0.041);
\draw[vamInk,line width=.4pt] (axis cs:2.260,0.033) -- (axis cs:2.260,0.049);
\fill[vamOurs] (axis cs:2.415,0) rectangle (axis cs:2.585,0.167);
\draw[vamInk,line width=.4pt] (axis cs:2.500,0.154) -- (axis cs:2.500,0.180);
\fill[vamVideoEdge] (axis cs:2.655,0) rectangle (axis cs:2.825,0.102);
\draw[vamInk,line width=.4pt] (axis cs:2.740,0.092) -- (axis cs:2.740,0.113);
\fill[vamTrain] (axis cs:2.895,0) rectangle (axis cs:3.065,0.028);
\draw[vamInk,line width=.4pt] (axis cs:2.980,0.022) -- (axis cs:2.980,0.032);
\fill[vamFrozen] (axis cs:3.435,0) rectangle (axis cs:3.605,0.077);
\draw[vamInk,line width=.4pt] (axis cs:3.520,0.066) -- (axis cs:3.520,0.087);
\fill[vamBaseline] (axis cs:3.675,0) rectangle (axis cs:3.845,0.157);
\draw[vamInk,line width=.4pt] (axis cs:3.760,0.141) -- (axis cs:3.760,0.173);
\fill[vamOurs] (axis cs:3.915,0) rectangle (axis cs:4.085,0.160);
\draw[vamInk,line width=.4pt] (axis cs:4.000,0.145) -- (axis cs:4.000,0.173);
\fill[vamVideoEdge] (axis cs:4.155,0) rectangle (axis cs:4.325,0.143);
\draw[vamInk,line width=.4pt] (axis cs:4.240,0.130) -- (axis cs:4.240,0.157);
\fill[vamTrain] (axis cs:4.395,0) rectangle (axis cs:4.565,0.317);
\draw[vamInk,line width=.4pt] (axis cs:4.480,0.299) -- (axis cs:4.480,0.332);
\node[font=\fontsize{7.5}{8.5}\selectfont,text=vamInk,anchor=south,inner sep=1pt] at (axis cs:4.480,0.338) {0.32};
\nextgroupplot[width=7.0cm, title={Real-to-sim transfer of joint probes}, xmin=0.25, xmax=3.25, xtick={1.00,2.50},
  ymin=-0.2, ymax=0.8, ytick={-0.2,0,...,0.8}, yticklabel style={/pgf/number format/.cd,fixed,precision=1},
  ylabel={Pearson $r$ on RoboLab}, xticklabels={{Joint\\positions},{Joint\\motion}}, extra y ticks={0},
  extra y tick style={grid style={vamMuted,line width=.5pt}}]
\fill[vamFrozen] (axis cs:0.435,0) rectangle (axis cs:0.605,-0.076);
\draw[vamInk,line width=.4pt] (axis cs:0.520,-0.108) -- (axis cs:0.520,-0.044);
\fill[vamBaseline] (axis cs:0.675,0) rectangle (axis cs:0.845,-0.006);
\draw[vamInk,line width=.4pt] (axis cs:0.760,-0.034) -- (axis cs:0.760,0.019);
\fill[vamOurs] (axis cs:0.915,0) rectangle (axis cs:1.085,0.391);
\draw[vamInk,line width=.4pt] (axis cs:1.000,0.370) -- (axis cs:1.000,0.411);
\node[font=\fontsize{7.5}{8.5}\selectfont,text=vamInk,anchor=south,inner sep=1pt] at (axis cs:1.000,0.417) {0.39};
\fill[vamVideoEdge] (axis cs:1.155,0) rectangle (axis cs:1.325,0.188);
\draw[vamInk,line width=.4pt] (axis cs:1.240,0.161) -- (axis cs:1.240,0.213);
\fill[vamTrain] (axis cs:1.395,0) rectangle (axis cs:1.565,0.327);
\draw[vamInk,line width=.4pt] (axis cs:1.480,0.307) -- (axis cs:1.480,0.346);
\node[font=\fontsize{7.5}{8.5}\selectfont,text=vamInk,anchor=south,inner sep=1pt] at (axis cs:1.480,0.352) {0.33};
\fill[vamFrozen] (axis cs:1.935,0) rectangle (axis cs:2.105,0.163);
\draw[vamInk,line width=.4pt] (axis cs:2.020,0.136) -- (axis cs:2.020,0.186);
\fill[vamBaseline] (axis cs:2.175,0) rectangle (axis cs:2.345,0.173);
\draw[vamInk,line width=.4pt] (axis cs:2.260,0.152) -- (axis cs:2.260,0.192);
\fill[vamOurs] (axis cs:2.415,0) rectangle (axis cs:2.585,0.244);
\draw[vamInk,line width=.4pt] (axis cs:2.500,0.225) -- (axis cs:2.500,0.265);
\node[font=\fontsize{7.5}{8.5}\selectfont,text=vamInk,anchor=south,inner sep=1pt] at (axis cs:2.500,0.271) {0.24};
\fill[vamVideoEdge] (axis cs:2.655,0) rectangle (axis cs:2.825,0.216);
\draw[vamInk,line width=.4pt] (axis cs:2.740,0.194) -- (axis cs:2.740,0.237);
\fill[vamTrain] (axis cs:2.895,0) rectangle (axis cs:3.065,0.572);
\draw[vamInk,line width=.4pt] (axis cs:2.980,0.554) -- (axis cs:2.980,0.591);
\node[font=\fontsize{7.5}{8.5}\selectfont,text=vamInk,anchor=south,inner sep=1pt] at (axis cs:2.980,0.597) {0.57};
\end{groupplot}
\end{tikzpicture}%
}%
    \caption{\textbf{We measure how easily the robot state can be read out of each target latent, and whether this readout transfers from real to simulated frames.} Left: $R^2$ of linear probes that predict the robot state from the last future latent of each target on 4{,}500 held-out DROID windows. Right: Pearson correlation on RoboLab frames of the same probes fit on real DROID frames. Error bars show 95\% bootstrap CIs over episodes. DINOv2 gives the highest $R^2$ for the end-effector and joint positions and transfers the joint positions best, whereas point tracks carry the most motion and transfer the joint motion best. \emph{Semantic features keep robot geometry readable across the real-to-sim shift, while point tracks keep only motion.}}
    \label{fig:visual_rep_probes}
\end{figure}
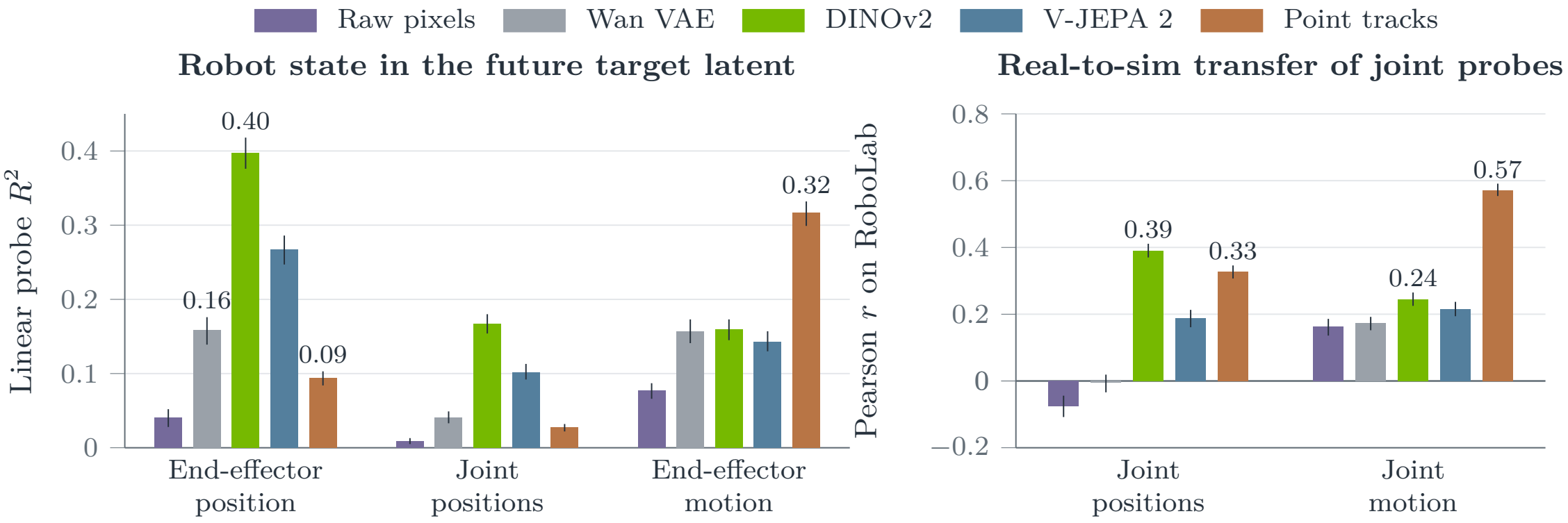

This section describes the linear-probe study of Section~\ref{sec:visual_rep} and reports the full results (Figure~\ref{fig:visual_rep_probes} and Tables~\ref{tab:probes_frozen}--\ref{tab:probes_dit}).

\paragraph{Windows and features.}
We draw three windows from each of 1{,}500 episodes of the held-out DROID split, which gives 4{,}500 windows.
Each window holds the 13 camera frames of one training sample (both views at $192 \times 320$), so it maps to one context latent and three future latents.
We encode every window with the frozen tokenizer of each model through the training encoding path, so a probe sees exactly the latent that the DiT was trained on.
All targets share the same grid of $2 \times 12 \times 20$ tokens per latent frame.
We compare them with two baselines on the same token grid.
\emph{Raw pixels} represent each $16 \times 16$ cell by its $4 \times 4$ average-pooled RGB values, and \emph{random features} pass each cell through a frozen random patch embedding with 128 channels, a GELU, and a LayerNorm.
Like the DINOv2 and V-JEPA~2 targets, both baselines stack the four frames of each latent group along the channel dimension.
For the real-to-sim analysis, we encode 1{,}452 windows from 363 RoboLab rollouts in the same way, with the over-the-shoulder and wrist cameras and the input preprocessing of our policy server.

\paragraph{Probes.}
Each probe is a ridge regression on the flattened latent of one latent frame, with every channel standardized without labels.
We report the $R^2$ of out-of-fold predictions from a five-fold cross-validation in which all windows of an episode fall into the same fold.
The ridge strength is chosen from 17 log-spaced values by an inner three-fold cross-validation on each training fold, again grouped by episode.
For targets with several dimensions, we average $R^2$ over the dimensions.
The 95\% confidence intervals come from 1{,}000 bootstrap resamples of episodes.
State targets refer to the last frame of a latent group; motion targets are the change between the first frame of the window and the last frame of the third future latent.
For the transfer analysis, we fit each probe on all DROID windows and apply it unchanged to the RoboLab windows.

\paragraph{Robot state in the target latents.}
Table~\ref{tab:probes_frozen} lists all probes on the frozen target latents.
DINOv2 gives the highest $R^2$ for every static state target; only the gripper, which is visible in the wrist camera, is decoded almost perfectly by every representation.
The Wan VAE latent is only modestly better than raw pixels and random features.
Point tracks carry the most motion: the change in end-effector position and joints is about twice as easy to decode from their future latents as from any other target, and the change in gripper state is also decoded best.
Their static state in the future latents is weaker than that of the Wan VAE, because a track encodes displacement rather than appearance.

\begin{table}[htp]
\centering
\small
\setlength{\tabcolsep}{3pt}
\begin{tabular}{@{}l l c c c c c c@{}}
\toprule
Latent & Target & Raw pixels & Random features & Wan VAE & DINOv2 & V-JEPA~2 & Point tracks \\
\midrule
Context & End-effector position & 0.055 & 0.076 & 0.163 & \textbf{0.403} & 0.290 & 0.163$^\dagger$ \\
 & End-effector rotation & 0.023 & 0.029 & 0.079 & \textbf{0.237} & 0.177 & 0.079$^\dagger$ \\
 & Joint positions & 0.027 & 0.030 & 0.066 & \textbf{0.188} & 0.138 & 0.066$^\dagger$ \\
 & Gripper & 0.873 & 0.884 & 0.954 & \textbf{0.964} & 0.962 & 0.954$^\dagger$ \\
\midrule
Last future & End-effector position & 0.041 & 0.068 & 0.159 & \textbf{0.397} & 0.267 & 0.094 \\
 & Joint positions & 0.009 & 0.014 & 0.041 & \textbf{0.167} & 0.102 & 0.028 \\
 & $\Delta$ end-effector position & 0.077 & 0.082 & 0.157 & 0.160 & 0.143 & \textbf{0.317} \\
 & $\Delta$ joint positions & 0.031 & 0.032 & 0.055 & 0.064 & 0.061 & \textbf{0.131} \\
 & $\Delta$ gripper & 0.349 & 0.315 & 0.625 & 0.414 & 0.420 & \textbf{0.873} \\
\bottomrule
\end{tabular}
\caption{\textbf{We probe how much robot state each frozen target latent encodes, compared with raw pixels and random features on the same token grid.} Linear-probe $R^2$ on 4{,}500 held-out DROID windows, for the context latent and the last future latent; $\Delta$ targets are the change from the first frame of the window to the last future latent, and all 95\% CIs are within $\pm 0.025$. DINOv2 gives the highest $R^2$ for every static state target, and point tracks give the highest $R^2$ for every motion target. \emph{Semantic features encode robot geometry, and point tracks encode its motion.} $^\dagger$The context latent of the point-track model is the Wan VAE latent.}
\label{tab:probes_frozen}
\end{table}

\paragraph{Real-to-sim transfer.}
Table~\ref{tab:probes_transfer} applies the DROID probes to the RoboLab frames.
The information itself is present in simulation: probes fit directly on RoboLab windows reach $R^2 > 0.9$ for the end-effector position with every representation.
What differs is whether the mapping learned on real frames still holds.
For the end-effector position, only the DINOv2 probe transfers ($R^2 = 0.32$, $r = 0.69$); the V-JEPA~2 probe keeps a moderate correlation ($r = 0.43$) but not the scale, and the Wan VAE probe fails completely ($R^2 = -1.13$, $r \approx 0$).
No representation transfers the joint positions in $R^2$, although DINOv2 keeps the highest correlation.
The gripper state transfers for all four tokenizers and much less for the two baselines.
On the last future latent, DINOv2 again transfers the end-effector and joint positions best ($r = 0.69$ and $0.39$); the point-track latent follows ($r = 0.48$ and $0.33$), although even a probe fit on RoboLab itself reads the end-effector position from it with only $R^2 = 0.70$.
Motion probes on the same latent transfer differently: point tracks transfer the change in joint positions ($R^2 = 0.30$, $r = 0.57$) and in gripper state ($R^2 = 0.84$, $r = 0.92$) far better than every other target, whose joint-motion probes reach at most $R^2 = 0.03$.

\begin{table}[htp]
\centering
\small
\setlength{\tabcolsep}{2pt}
\begin{tabular}{@{}l l c c c c c c@{}}
\toprule
Target & Metric & Raw pixels & Random features & Wan VAE & DINOv2 & V-JEPA~2 & Point tracks \\
\midrule
\multicolumn{8}{@{}l}{\emph{Context latent}} \\
End-effector position & $R^2$ & $-0.22$ & $-0.12$ & $-1.13$ & \textbf{0.32} & $-0.04$ & $-1.13^\dagger$ \\
 & Pearson $r$ & $-0.07$ & 0.03 & $-0.01$ & \textbf{0.69} & 0.43 & $-0.01^\dagger$ \\
 & $R^2$, fit on RoboLab & 0.94 & 0.94 & 0.96 & 0.97 & 0.92 & 0.96$^\dagger$ \\
\midrule
Joint positions & $R^2$ & $-0.21$ & $-0.23$ & $-0.87$ & $-0.69$ & $-0.19$ & $-0.87^\dagger$ \\
 & Pearson $r$ & $-0.04$ & $-0.04$ & $-0.13$ & \textbf{0.41} & 0.22 & $-0.13^\dagger$ \\
 & $R^2$, fit on RoboLab & 0.77 & 0.76 & 0.81 & 0.84 & 0.73 & 0.81$^\dagger$ \\
\midrule
Gripper & $R^2$ & 0.43 & 0.35 & 0.90 & 0.93 & \textbf{0.94} & 0.90$^\dagger$ \\
 & Pearson $r$ & 0.83 & 0.79 & 0.96 & \textbf{0.99} & 0.98 & 0.96$^\dagger$ \\
\midrule
\multicolumn{8}{@{}l}{\emph{Last future latent}} \\
End-effector position & $R^2$ & $-0.32$ & $-0.32$ & $-1.03$ & \textbf{0.12} & $-0.15$ & 0.11 \\
 & Pearson $r$ & $-0.08$ & 0.06 & 0.12 & \textbf{0.69} & 0.41 & 0.48 \\
 & $R^2$, fit on RoboLab & 0.93 & 0.93 & 0.96 & 0.96 & 0.91 & 0.70 \\
\midrule
Joint positions & $R^2$ & $-0.44$ & $-0.44$ & $-0.63$ & $-0.79$ & $-0.27$ & $-0.14$ \\
 & Pearson $r$ & $-0.08$ & $-0.12$ & $-0.01$ & \textbf{0.39} & 0.19 & 0.33 \\
 & $R^2$, fit on RoboLab & 0.76 & 0.77 & 0.81 & 0.85 & 0.74 & 0.45 \\
\midrule
$\Delta$ joint positions & $R^2$ & $-0.05$ & $-0.02$ & $-0.17$ & $-0.03$ & 0.03 & \textbf{0.30} \\
 & Pearson $r$ & 0.16 & 0.17 & 0.17 & 0.24 & 0.22 & \textbf{0.57} \\
 & $R^2$, fit on RoboLab & 0.40 & 0.41 & 0.48 & 0.50 & 0.44 & 0.59 \\
\midrule
$\Delta$ gripper & $R^2$ & 0.29 & 0.21 & 0.21 & 0.23 & 0.36 & \textbf{0.84} \\
 & Pearson $r$ & 0.56 & 0.46 & 0.53 & 0.61 & 0.61 & \textbf{0.92} \\
 & $R^2$, fit on RoboLab & 0.54 & 0.56 & 0.66 & 0.63 & 0.60 & 0.95 \\
\bottomrule
\end{tabular}
\caption{\textbf{We test whether probes fit on real DROID frames still hold on simulated RoboLab frames.} Probes fit on 4{,}500 real DROID windows and evaluated on 1{,}452 RoboLab windows; ``fit on RoboLab'' is a probe fit and cross-validated on the RoboLab windows themselves and shows that the information is present in simulation. DINOv2 transfers the end-effector and joint positions best and point tracks transfer the joint and gripper motion best, whereas every position probe of the Wan VAE fails ($R^2 \le -0.63$). \emph{Robot geometry transfers best with DINOv2 features, and motion with point tracks.} $^\dagger$The point-track model shares the Wan VAE context latent.}
\label{tab:probes_transfer}
\end{table}

\paragraph{Probes on the trained models.}
We also probe the hidden states of the trained DiTs (EMA weights at 60k steps, all three seeds of each target).
We run each model on the clean context and the real future latents noised to a level $\sigma$, mean-pool every block output per latent frame and view, and fit the same grouped ridge probes.
We focus on block~15, from which the action head reads, at $\sigma = 1$, which is what the policy sees at the start of denoising.
Table~\ref{tab:probes_dit} shows that the Wan VAE model has the most action-decodable features: its readout block predicts the action chunk with $R^2 = 0.36$, compared with $0.28$ for DINOv2.
The same holds for the robot state at the current frame and, by a small margin, for the policy actions themselves.
The advantage of DINOv2 on MolmoSpaces is therefore not more in-domain action information.
The futures that the models generate keep most of the state information of their targets: a probe fit on the real DINOv2 latents reads the end-effector position from the generated third future latent with $R^2 = 0.335$, compared with $0.397$ on the real latents, and $0.140$ compared with $0.159$ for the Wan VAE.

\begin{table}[htp]
\centering
\small
\setlength{\tabcolsep}{5pt}
\begin{tabular}{@{}l c c c c@{}}
\toprule
 & Wan VAE & DINOv2 & V-JEPA~2 & Point tracks \\
\midrule
Action chunk, block 15, $\sigma = 1$ & \textbf{0.364} $\pm$ 0.002 & 0.283 $\pm$ 0.003 & 0.298 $\pm$ 0.005 & 0.325 $\pm$ 0.005 \\
Action chunk, best block, $\sigma = 1$ & \textbf{0.376} $\pm$ 0.007 & 0.291 $\pm$ 0.000 & 0.298 $\pm$ 0.005 & 0.343 $\pm$ 0.004 \\
Action chunk, block 15, $\sigma = 0$ & \textbf{0.540} $\pm$ 0.015 & 0.328 $\pm$ 0.002 & 0.320 $\pm$ 0.014 & 0.447 $\pm$ 0.005 \\
End-effector position, block 15, $\sigma = 1$ & \textbf{0.896} $\pm$ 0.007 & 0.833 $\pm$ 0.007 & 0.831 $\pm$ 0.011 & 0.862 $\pm$ 0.009 \\
Joint positions, block 15, $\sigma = 1$ & \textbf{0.849} $\pm$ 0.008 & 0.734 $\pm$ 0.008 & 0.756 $\pm$ 0.020 & 0.834 $\pm$ 0.018 \\
\midrule
Policy actions, joint generation & \textbf{0.353} $\pm$ 0.004 & 0.346 $\pm$ 0.004 & 0.329 $\pm$ 0.008 & 0.344 $\pm$ 0.006 \\
\bottomrule
\end{tabular}
\caption{\textbf{We probe the hidden states of the trained DiTs to test whether the target changes how much in-domain action information the policy has.} $R^2$ of linear probes on block outputs at noise level $\sigma$ (block 15 feeds the action head) and $R^2$ of the action chunks that each policy generates, on 4{,}500 held-out DROID windows; mean $\pm$ SD over three seeds. The Wan VAE model has the features from which actions and robot state are easiest to decode, and all four policies predict the actions about equally well ($R^2 = 0.33$--$0.35$). \emph{The advantage of DINOv2 under distribution shift does not come from more in-domain action information.}}
\label{tab:probes_dit}
\end{table}

\paragraph{Relation to success rate.}
Across the four representations, the end-effector-position probe on the context latent correlates with MolmoSpaces success (Pearson $r = 0.98$) but much less with RoboLab-40 ($r = 0.35$) and RoboLab-120 ($r = 0.64$).
Across the 12 trained checkpoints, the action decodability of the readout block correlates \emph{negatively} with MolmoSpaces success ($r = -0.77$, 95\% bootstrap CI $[-0.92, -0.53]$), while the end-effector-position probe on the target latent correlates positively ($r = 0.92$, $[0.77, 0.98]$).
Because the checkpoints cluster by representation, these correlations mostly reflect the four representations and not variation within one representation, so we read them as descriptive and not as evidence of a causal link.

\subsection{Action Representation}
\label{app:action_repr}

Does a WAM favor a particular action representation?
We study this question with the model, data, and training recipe fixed, and vary two axes: joint versus end-effector (EE) actions, and absolute versus relative actions.
EE poses consist of a position and a continuous 6D rotation~\citep{zhou2019rotation}, and inverse kinematics converts them to joint commands at execution time.
Relative actions are expressed with respect to the proprioceptive state at the start of each action chunk.
The gripper is always commanded in absolute terms.
On DROID, the gripper command is binarized at execution time.
On RoboDojo, the joint-action models use a binarized gripper command, whereas the absolute EE model sends a continuous one.
Table~\ref{tab:action_space} reports results on DROID (RoboLab-40) and on the bimanual RoboDojo benchmark.

\textbf{Absolute vs.\ relative.}
On DROID, relative actions perform better.
Relative joint and relative EE actions achieve 69.6\% and 68.3\%, while absolute actions achieve 63.4--65.2\%.
On RoboDojo, the ranking reverses.
Absolute EE actions achieve 17.3\%, compared with 9.6\% for relative EE actions, and absolute joint actions achieve 3.8\%, compared with 1.1\% for relative joint actions.
The better choice therefore depends on the setup, not on the WAM.

\textbf{Joint vs.\ EE.}
With relative actions, joint and EE space perform within 1.4 points of each other on DROID.
On RoboDojo, EE actions outperform joint actions for both absolute (17.3\% vs.\ 3.8\%) and relative targets (9.6\% vs.\ 1.1\%).
This comparison also changes the gripper command: binarizing the gripper command of the absolute EE model lowers its success from $17.9\%$ to $8.2\%$ (one seed).
The gap between joint and EE actions on RoboDojo may therefore partly come from the gripper command and not from the arm action space.

\textbf{Normalization.}
Relative action magnitudes grow with the horizon step, so we also normalize each step with its own statistics.
Per-horizon normalization has no effect on DROID (67.6\% vs.\ 68.3\%, two seeds each).

\begin{table}[tp]
\centering
\small
\begin{tabular}{llcc}
\toprule
Action & Proprio. & DROID RoboLab-40 (\%) & RoboDojo (\%)$^\dagger$ \\
\midrule
Relative joint        & joint & 69.6 & 1.1 \\
Relative EE           & joint & 68.3 & 9.6 \\
Relative EE, per-horizon norm. & joint & 67.6 & -- \\
Absolute joint        & joint & 65.2 & 3.8 \\
Absolute EE           & joint & 64.8 & -- \\
Absolute joint        & EE    & 63.4 & -- \\
Absolute EE           & EE    & 63.6 & 17.3 \\
\bottomrule
\end{tabular}
\caption{\textbf{No action representation is best across embodiments.}
Relative actions perform best on DROID, while absolute EE actions perform best on RoboDojo.
DROID: RoboLab-40 success after 30k steps, 800 episodes per entry.
RoboDojo: success rate after 20k steps on a development subset of 540 episodes (10 for each of the 54 task configurations), with simulator IK for EE actions; these numbers are not comparable with the full protocol of Table~\ref{tab:robodojo_leaderboard}.
All models use the same Wan~2.1 (1.3B) MoT recipe.
$^\dagger$On RoboDojo, both EE models use EE proprioception and both joint models use joint proprioception.
Seeds: two seeds per model, mean reported. DROID: relative joint 70.5 and 68.8, relative EE 69.5 and 67.0, relative EE with per-horizon normalization 68.5 and 66.6, absolute joint with joint proprioception 63.3 and 67.1, absolute EE with joint proprioception 64.4 and 65.1, absolute joint with EE proprioception 63.0 and 63.8, absolute EE with EE proprioception 62.0 and 65.1. RoboDojo: absolute EE 17.9 and 16.7, relative EE 10.7 and 8.6, absolute joint 4.3 and 3.3, relative joint 1.2 and 1.1.}
\label{tab:action_space}
\end{table}

\section{Compute and Efficiency}
\label{app:compute_efficiency}

\subsection{Training FLOPs, Serving Latency, and Feature Caching}
\label{app:efficiency}

\begin{table}[tp]
\centering
\small
\setlength{\tabcolsep}{4pt}
\resizebox{\linewidth}{!}{%
\begin{tabular}{@{}l r r r r r@{}}
\toprule
 & Tokens & Train & \multicolumn{2}{c}{H100 latency (ms)} & H100 mem. \\
\cmidrule(lr){4-5}
Configuration & (video+action) & TFLOPs & benchmark & deployed & (GiB) \\
\midrule
\multicolumn{6}{@{}l}{\emph{Coupling architecture: Wan~2.1 (1.3B), no VLM, no history}} \\
Fused Token                   & 1{,}920      & 25.1 & 148 & 116$^{\ddagger}$ & 16.0 \\
Token Sequence                & 1{,}920+36   & 25.2 & 152 & 111$^{\ddagger}$ & 15.3 \\
Action Image                  & 1{,}920+480  & 29.7 & 156 & 76 & 15.3 \\
Intermediate                  & 1{,}920+36   & 25.2 & 188 & 132$^{\ddagger}$ & 16.3 \\
Mixture of Transformers (MoT) & 1{,}920+36   & 25.0 & 230 & 103 & 16.4 \\
SimpleWAM ($\lambda_v{=}0$)   & 480+36       & 11.0$^{\ast}$ & 128 & 107$^{\ddagger}$ & 15.4 \\
\midrule
\multicolumn{6}{@{}l}{\emph{Recipe add-ons: Wan~2.1 (1.3B)}} \\
Action Image + VLM            & 1{,}920+480  & 31.1 & 213 & 128 & 19.6 \\
Action Image + History        & 2{,}880+480  & 44.9 & 222$^{\dagger}$ & 135$^{\dagger}$ & 15.3 \\
Action Image + VLM + History  & 2{,}880+480  & 46.4 & 287 & 181 & 19.6 \\
MoT + VLM                     & 1{,}920+36   & 26.4 & 295 & 175 & 20.7 \\
MoT + History                 & 2{,}880+36   & 39.8 & 245 & 150 & 16.5 \\
\textbf{MoT + VLM + History (full recipe)} & \textbf{2{,}880+36} & \textbf{41.2} & \textbf{365} & \textbf{208} & \textbf{20.7} \\
\midrule
\multicolumn{6}{@{}l}{\emph{Backbone and VAE scale: MoT + VLM + History}} \\
Wan~2.2 (5B), $16\times$ VAE, $192{\times}640$ input (120 tok./lat.)  & 720+36     & 31.2  & 293 & 183 & 29.4 \\
Wan~2.2 (5B), $16\times$ VAE, $384{\times}1280$ input (480 tok./lat.) & 2{,}880+36 & 124.0 & 531 & 303 & 31.5 \\
\bottomrule
\end{tabular}}
\caption{\textbf{Token count drives training compute across WAM design axes, whereas serving latency is governed by attention kernels and fixed encoder overheads.}
\emph{Tokens}: video tokens denoised by the backbone plus action tokens (Action Image tiles the actions into one extra latent of 480 tokens; Fused Token adds none).
\emph{Train TFLOPs}: forward and backward pass of the denoiser plus the live frozen VAE (8.2\,TFLOPs for 13 frames, 13.1 for 21 frames with history) and, where used, VLM encoding per training sample; text embeddings are cached.
\emph{H100 latency}: median end-to-end time per action chunk on one H100 with \texttt{torch.compile}, batch size 1, over 60 timed calls after 60 warm-up calls, all rows on one code revision.
It includes VAE, text (about 16\,ms) and, where used, VLM encoding (about 55\,ms).
\emph{benchmark} is the setting of our simulation evaluations: four denoising steps and VAE encoding of the full clip (46\,ms, 73\,ms with history).
\emph{deployed} is a low-latency serving setting: two denoising steps and VAE encoding of the context frames only (6\,ms, 33\,ms with history).
With 15 executed actions at 15\,Hz and inference overlapped with execution, a call below about 470\,ms gives uninterrupted control; every 1.3B configuration meets this on an H100 in both settings.
In the deployed setting the frozen VLM encode is the largest fixed cost: it adds 52\,ms to a 76\,ms Action Image call.
Latency repeats within about 20\,ms between runs, so differences below that are not resolved.
In the benchmark setting MoT has the fewest denoising FLOPs but the highest latency because its joint attention runs through masked \texttt{FlexAttention}.
\emph{H100 mem.}: peak allocated GPU memory of the server, including the text encoder and VAE.
$^{\ast}$As trained, with the full clip VAE-encoded; SimpleWAM reads only the context frame, and encoding that frame alone would lower this to about 3.6\,TFLOPs.
$^{\dagger}$Measured on a 10k-step checkpoint of the same architecture.
$^{\ddagger}$Two steps with the full-clip VAE encode; our server implements the context-only encode for MoT and Action Image only, so these rows are not comparable with the others in this column.}
\label{tab:wam_efficiency}
\end{table}

Table~\ref{tab:wam_efficiency} reports compiled single-GPU serving latency and peak allocated memory on one H100 GPU (\texttt{torch.compile}, bf16, batch size $1$, median over $60$ timed calls following $60$ warm-up calls) in the benchmark setting with four denoising steps and in the deployed setting.
Because the context VAE latents, UMT5 text embeddings, and frozen RynnBrain features depend only on the clean observation prefix and language instruction, the policy server computes each of them once per action chunk and reuses the cached tensors across all denoising steps.
As a result, the $57$--$65$\,ms serving overhead of frozen RynnBrain~1.1 (2B) in the benchmark setting without history comes from one VLM forward pass per chunk plus parallel cross-attention over the fused VLM tokens in every second DiT block.
During training and offline evaluations on fixed instruction sets, UMT5 text embeddings are precomputed once and cached on disk.

\subsection{Robot-Stage Training Compute Estimates}
\label{app:compute}

Figure~\ref{fig:pareto_compute} compares models by their robot-stage training compute.
This quantity covers robot and video mid-training plus benchmark post-training, and it excludes the foundation pretraining of the image or video backbone.
We estimate it for every model with the same formula, $6 \cdot N \cdot T$ FLOPs, where $N$ is the number of trainable (active) backbone parameters and $T$ is the number of training samples times the backbone tokens per sample.
The formula excludes attention, frozen encoders (VAE, text encoder, VLM) and action heads, so it is a lower estimate for all models.
Table~\ref{tab:compute_inputs} lists the inputs.
When a source is ambiguous, we report both readings as a range. When a training stage is unreported, we count only the reported stages and mark the result as a lower bound.
We do not plot models whose robot pretraining compute is unpublished, because only their fine-tuning stage could be counted.

For reference, $0.078$\,ZFLOPs correspond to one GB300 GPU-day at 40\% utilization of the dense BF16 peak.
This conversion is a hardware-neutral reference and not our wall-clock time.
Our Action Image run to 60k steps took about 140 GB300 GPU-days, because the wall-clock time also includes the frozen VLM, VAE encoding and data loading.

\begin{table}[htp]
\centering
\small
\begin{tabular}{llccr}
\toprule
Model and stage & $N$ & Steps $\times$ batch & Tokens & ZFLOPs \\
\midrule
\multicolumn{5}{l}{\textit{RoboLab-120}} \\
Ours: MoT & 1.42B$^\ast$ & $50\text{k} \times 2048$ & 2{,}880 & 2.5 \\
Ours: Action Image & 1.42B & $60\text{k} \times 2048$ & 3{,}360 & 3.5 \\
Praxis-1~\citep{gupta2026praxis}, mid-training & 2.8B & \multicolumn{2}{c}{2.2 to 3.3T tokens in total} & 37 to 55 \\
Praxis-1, DROID & 2.8B & $50\text{k} \times 128$ & 12{,}400$^\dagger$ & 1.3 \\
Cosmos 3-Nano~\citep{nvidia2026cosmos3}, mid-training & 8B & \multicolumn{2}{c}{0.6 to 2.4T tokens in total} & 28.8 to 115.2 \\
Cosmos 3-Nano, DROID & 8B & $10\text{k} \times 8192$ & 3{,}519 & 13.8 \\
DreamZero~\citep{ye2026dreamzero} & 14B & $100\text{k} \times 128$ & 15{,}940 & 17.1 \\
Cosmos 3-Edge, DROID$^\ddagger$ & 2B & $10\text{k} \times 8192$ & 3{,}519 & $\geq$3.5 \\
$\pi_{0.5}$~\citep{pi2025pi05}, DROID$^\ddagger$ & 3.3B & $100\text{k} \times 256$ & 985 & $\geq$0.50 \\
$\pi_0$-FAST~\citep{pertsch2025fast}, DROID$^\ddagger$ & 3.0B & $100\text{k} \times 256$ & 948 & $\geq$0.44 \\
\midrule
\multicolumn{5}{l}{\textit{RoboDojo}} \\
Ours: MoT & 1.42B$^\ast$ & $20\text{k} \times 1024$ & 1{,}950 & 0.34 \\
Ours: Action Image & 1.42B & $20\text{k} \times 1024$ & 2{,}340 & 0.41 \\
OpenWAM-$\alpha$~\citep{wang2026openwam}, pretraining & 5B & $155{,}862 \times 3072$ & 360 & 5.17 \\
OpenWAM-$\alpha$, RoboDojo & 5B & $60\text{k} \times 256$ & 360 & 0.17 \\
InternW0-$\Delta$~\citep{miao2026internw0}$^\ddagger$ & 5B & $245\text{k} \times 4096$ & 576 & $\geq$17.3 \\
VPP2~\citep{guo2026vpp2}, stage 1$^\ddagger$ & 14B & $30\text{k} \times 1024$ & 5{,}070 & 13.1 \\
VPP2, stage 2 & 14B & $10\text{k} \times 832$ & 2{,}730 & 1.9 \\
VPP2, stage 3 & 14B & $100\text{k} \times 288$ & 1{,}950 & 4.7 \\
Bagel-Robotics-1, pruning$^\S$ & 16.4B, 12.5B & $3\text{k} \times 256$, $1\text{k} \times 256$ & 1{,}950$^\dagger$ & 0.18 \\
\bottomrule
\end{tabular}
\caption{\textbf{Inputs to the compute estimate.} $N$ is the trainable backbone size, and the last column is the result in ZFLOPs ($10^{21}$ FLOPs). $^\ast$\,plus the trainable action expert (about 0.25B parameters), which processes only the 36 action tokens and adds under 0.5\% of the FLOPs. $^\dagger$\,tokens per sample unreported and assumed. $^\ddagger$\,an earlier training stage is unreported, so the total is a lower bound. $^\S$\,added on top of the VPP2 total.}
\label{tab:compute_inputs}
\end{table}

\end{document}